\documentclass[10pt]{article}
\usepackage[preprint]{tmlr}

\usepackage[T1]{fontenc}
\usepackage[utf8]{inputenc}
\usepackage{amsmath,amssymb,amsthm,mathtools}
\usepackage{booktabs,array}
\usepackage{enumitem}
\usepackage{graphicx}
\usepackage[table]{xcolor}
\usepackage{needspace}
\usepackage{tikz}
\usetikzlibrary{positioning,arrows.meta,calc,decorations.pathreplacing}
\usepackage{hyperref}
\hypersetup{colorlinks=true,linkcolor=[RGB]{15,77,146},citecolor=[RGB]{15,77,146},urlcolor=[RGB]{15,77,146}}
\usepackage[nameinlink,capitalise,noabbrev]{cleveref}
\newcommand{\R}{\mathbb{R}}
\newcommand{\Z}{\mathbb{Z}}
\newcommand{\E}{\mathbb{E}}
\renewcommand{\P}{\mathbb{P}}
\newcommand{\N}{\mathcal{N}}
\newcommand{\Loss}{\mathcal{R}}
\newcommand{\T}{\top}
\newcommand{\norm}[1]{\left\lVert #1\right\rVert}
\newcommand{\abs}[1]{\left\lvert #1\right\rvert}
\newcommand{\inner}[2]{\left\langle #1,#2\right\rangle}
\newcommand{\avg}[1]{\left\langle #1\right\rangle_t}
\newcommand{\ind}{\mathbf 1}
\newcommand{\dist}{\operatorname{dist}}
\newcommand{\sign}{\operatorname{sgn}}
\newcommand{\Span}{\operatorname{span}}
\newcommand{\sech}{\operatorname{sech}}
\newcommand{\Var}{\operatorname{Var}}
\newcommand{\diag}{\operatorname{diag}}
\newcommand{\tr}{\operatorname{tr}}

\newcommand{\Pinit}{\P_{\mathrm{init}}}
\newcommand{\Psgd}{\P_{\mathrm{SGD}}}
\newcommand{\Esgd}{\E_{\mathrm{SGD}}}
\newcommand{\pmin}{p_{\min}}
\newcommand{\gdel}{g_\Delta}
\newcommand{\zbig}{Z_*}

\newcommand{\sbar}{\bar\sigma}
\newcommand{\Qw}{\mathcal Q}
\newcommand{\hV}{\widehat V}
\newcommand{\hv}{\widehat v}
\newcommand{\hW}{\widehat W}
\newcommand{\hw}{\widehat w}
\newcommand{\dw}{\Delta_{\mathrm w}}
\newcommand{\phit}{\varphi_\theta}

\newtheorem{theorem}{Theorem}
\newtheorem{proposition}[theorem]{Proposition}
\newtheorem{corollary}[theorem]{Corollary}
\newtheorem{lemma}{Lemma}[section]
\theoremstyle{definition}
\newtheorem{definition}[lemma]{Definition}
\theoremstyle{remark}

\setlist{itemsep=2pt,topsep=3pt,parsep=0pt}

\title{What Does Straight-Through SGD Converge To?\\ Rounded Activations and Quantized Weights}

\author{\name Arian Eamaz \\
      \addr Department of Electrical and Computer Engineering, University of Illinois Chicago}

\def\month{MM}
\def\year{YYYY}
\def\openreview{\url{https://openreview.net/forum?id=XXXX}}
\begin{document}
\maketitle

\begin{abstract}
Networks with few-bit weights and activations are cheap to run but hard to train, because the derivative of rounding is zero almost everywhere. The standard remedy is the straight-through estimator (STE), a deliberate fiction in which the forward pass rounds and the backward pass ignores the rounding. Although the STE has trained one-bit language models, its steps do not follow the gradient of the loss, and standard theory does not say where training ends. We aim to answer this question for stochastic gradient descent, and the answer depends on whether the error can vanish. If activations and outputs are rounded and the targets lie on the output grid, wide deep networks reach exactly zero training loss from a random start at a geometric rate, whereas for targets off the grid, training with bounded features almost surely never settles at the best rounded prediction. If the weights have few bits and stop changing although the step sizes still allow motion, then the last layer is optimal: for every convex loss, no real-valued last layer within the range of the grid has a lower training loss. Weights that keep changing, however, prove nothing: in two runs of one network every weight changes at every step, yet one run stays at the lowest possible loss and the other at the highest. From a random start the motion is nevertheless cheap in wide deep networks with bounded activations. With full batches and a training time that grows with the width, the average loss exceeds the loss of the best real-valued last layer in the same range on the initial features by at most order $1/K^2$, where $K+1$ is the number of levels of a last-layer weight, up to terms that vanish as the width grows.
\end{abstract}

\section{Introduction}
\label{sec:intro}

Modern neural networks are expensive to store and to run. One remedy is to keep every number in only a few bits: weights and activations are rounded to a coarse grid of allowed values, which saves memory and arithmetic \citep{hubara2018quantized}. Language models with up to 30 billion parameters have been trained from scratch with weights that are either $-1$ or $1$ \citep{wang2025bitnet}. The success hides a puzzle: \emph{how can a rounded network learn at all?} Gradient descent asks how the loss changes when a weight moves a little, and after rounding the answer is almost always: not at all. A small move leaves the rounded weight, and hence the loss, unchanged, so the derivative is zero and points nowhere. The standard way out is a deliberate fiction. The forward pass rounds, and the backward pass computes derivatives as if rounding had not happened. The rule, called the straight-through estimator (STE) \citep{bengio2013estimating}, also trained one-bit language models \citep{wang2025bitnet,ma2024era}.

The fiction works in practice, but a fiction comes without a guarantee. On a smooth loss, a small gradient step lowers the loss, and the steps shrink as training approaches a minimum. A straight-through step does not follow the gradient of the rounded loss, so a step can raise the loss, and the steps can keep their size forever. \emph{Where, then, does stochastic gradient descent (SGD) with the STE end?}

\begin{figure}[t]
\centering
\includegraphics[width=\textwidth]{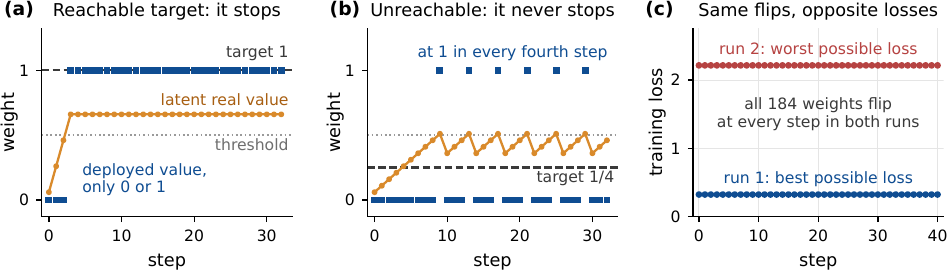}
\caption{\textbf{Training stops where the error can vanish; where training never stops, the motion does not reveal the loss.} \textbf{(a,\,b)} One weight that the network may use only as $0$ or $1$. Training moves a latent real value (orange), and the network uses the nearer of the two levels (blue). \textbf{(a)} The target $1$ is a level: the weight arrives and stops. \textbf{(b)} The target $\frac14$ is not a level: the weight jumps forever and equals the target on average. \textbf{(c)} Training loss in two runs of one network. In both runs every weight changes at every step; a change of a deployed weight is called a flip (\cref{thm:twins}).}
\label{fig:story}
\end{figure}

A single weight already shows two different endings. Let the network use the weight only as $0$ or $1$, and let the weight match a target under the squared loss. Training keeps a real number behind the weight, the \emph{latent} value. The network uses the nearer of the two levels, the \emph{deployed} value, and every step moves the latent value against the error of the deployed one. \Citet[Section 2.2]{nagel2022overcoming} explain the jumps of weights with the same example. First let the target be $1$ (\cref{fig:story}a). The deployed weight is $0$, the error pushes the latent value upwards, the value crosses the threshold $\frac12$, and the deployed weight becomes $1$. Now the error is zero, and so is every later update. Training has arrived, and training stops. Next let the target be $\frac14$ (\cref{fig:story}b). Neither level has zero error. While $0$ is deployed the latent value creeps up, and as soon as $1$ is deployed the latent value is thrown back three times as far. The deployed weight equals $1$ in every fourth step, forever. \emph{The weight is wrong at every step and right on average.}

One question separates the two endings, and the question applies to every network: \emph{can the error vanish?} Every update of the STE is proportional to an \emph{error signal}, the derivative of the loss at the output. Once the rounded network has zero error signal, all updates are zero and training stops at a perfect fit. If no rounded network has zero error signal, the latent values in general keep moving and cross thresholds again and again. What holds for one weight is not obvious for a network, and each ending raises a question.

\emph{If the error can vanish, does training find a network without error?} Without rounding, wide networks reach zero training loss from a random start, and the loss shrinks by a constant factor per step \citep{du2019gradientdeep,allenzhu2019convergence}. The proofs follow the gradient of the loss, which rounding destroys. If an exact fit survives rounding, we also want to know its price: the width of the network and the additional steps for a finer grid or a deeper network.

\emph{If the error cannot vanish, how should we read a run whose weights never stop changing?} Endless jumps of deployed weights have been blamed for missing the best minimum, and remedies dampen the jumps or freeze the weights \citep{nagel2022overcoming}; other work credits the jumps with robustness \citep{wenshoj2025oscillations}. The single weight suggests two rules: a weight at rest has found its target, and a weight that keeps jumping hovers around the best value. We ask which of the two rules survive in a network, and what the jumps cost.

\begin{table}[t]
\centering
\footnotesize
\renewcommand{\arraystretch}{1.25}
\caption{\textbf{What was known and what this paper adds.} The middle column gives the closest earlier result that we know of, with its conditions; the shaded column gives our result, with the new part in bold. ``Planted'' labels come from a network of the same form.}
\label{tab:position}
\vspace{3pt}
\begin{tabular}{@{}>{\raggedright\arraybackslash}p{0.165\textwidth}>{\raggedright\arraybackslash}p{0.335\textwidth}>{\columncolor[RGB]{231,238,247}\raggedright\arraybackslash}p{0.44\textwidth}@{}}
\toprule
Question & Closest earlier result & This paper \\
\midrule
Does rounded training reach zero loss? & Loss at most $\varepsilon>0$ for one trained hidden layer whose width grows like $\varepsilon^{-4}$ \citep{daliri2024unlocking}; planted labels, one trained layer, Gaussian inputs \citep{jeong2025beyond} & \textbf{Exactly zero loss at any depth}, with all layers trained and any labels on the grid, \textbf{after order $\log(1/\Delta)$ steps, which is necessary} (\cref{thm:rate}, \cref{prop:lower}) \\
Which width is enough? & None for an exact fit of a rounded network & \textbf{Order $1/\Delta$; only order $\log^2(1/\Delta)$} for full batches at a fixed step size if just the last two layers are trained; \textbf{order $\log H$} in the depth $H$ at a fixed spacing (\cref{thm:rate,thm:polylog,thm:depthwidth}) \\
How much can a bad order of the examples hurt? & Zigzags between hyperplanes have finite length \citep{gunturk2023unrestricted}; the bound on the length is not sharp & \textbf{The sharp bound}, for every number of hyperplanes and every volume of their normals (\cref{thm:path}) \\
What if the error cannot vanish? & Planted model with one hidden layer and infinitely many examples: the best weights are visited infinitely often \citep{long2023recurrence} & \textbf{No rest at the best prediction} at any depth, for bounded last features; \textbf{accumulated excess loss at least of order $T$} after $T$ steps for almost all targets, and of expected order at least $\sqrt T$ whenever the best prediction is unique (\cref{thm:offgrid}) \\
What do weights at rest prove? & One-bit weights, full batches: every gradient keeps its weight in place \citep{bai2019proxquant} & \textbf{The last layer is the best real one} in the range of the grid, for every finite grid, depth and convex loss (\cref{thm:rest}) \\
What do weights in motion prove? & Experiments that disagree \citep{nagel2022overcoming,wenshoj2025oscillations} & \textbf{Nothing: identical flips at the lowest and at the highest loss} (\cref{thm:twins}) \\
What does constant flipping cost? & Averaged latent weights, excess loss linear in the spacing \citep{li2017training} & \textbf{Deployed weights, excess loss quadratic in the spacing}, with a sharp constant and from every start for one trained layer (\cref{thm:price}), \textbf{and in deep networks} from a random start (\cref{thm:typical}) \\
\bottomrule
\end{tabular}
\end{table}

\paragraph{Contributions.} The \emph{width} $m$ of a network is the number of units in each hidden layer, the \emph{depth} $H$ is the number of hidden layers, and a grid has the \emph{spacing} $\Delta$ if neighboring values differ by $\Delta$. A \emph{flip} is a change of one deployed weight. \Cref{tab:position} sets our results against the closest earlier ones. The first two results round the activations and the output and keep the weights real. Rounding then acts on the outputs of the units instead of the weights, and the question whether the error can vanish stays the same. The other four results quantize the weights.
\begin{enumerate}[leftmargin=1.6em]
\item \textbf{Rounded networks can be trained to exactly zero loss.} Let the targets lie on the grid. From a random start, deep networks of width of order $1/\Delta$ reach exactly zero training loss with high probability. The expected loss shrinks geometrically, and the number of steps grows only like $\log(1/\Delta)$, which no order of the examples can avoid (\cref{thm:rate}, \cref{prop:lower}, \cref{fig:main}). The width can be much smaller: with full batches the loss falls to order $\Delta^2$ at a width that does not depend on the grid (\cref{cor:approx}), and at a fixed step size a width of order $\log^2(1/\Delta)$ gives the exact fit if only the last two layers are trained (\cref{thm:polylog}). The fit survives even if an adversary orders the examples, as long as every example keeps returning, and we find the sharp bound for the detour that a bad order can cause (\cref{cor:recurrent}, \cref{thm:path}). In sufficiently wide networks each additional layer slows training down by a factor between $2.0$ and $2.5$, but only until rounding takes over (\cref{thm:depthtime}, \cref{fig:depth}).
\item \textbf{If the targets lie between the grid points, training does not settle.} If the features of the last hidden layer are bounded, then for almost every choice of the targets the loss never converges, while the errors, averaged over the examples and over time, tend to zero. For almost every choice of the targets the accumulated excess loss over the best rounded prediction grows at least linearly in the number of steps, and whenever the best rounded prediction is unique, the mean grows at least like the square root of the number of steps (\cref{thm:offgrid}).
\item \textbf{Weights at rest prove that the last layer is optimal.} The first rule thus survives for the last layer. If the flips stop although the step sizes add up to infinity, then no choice of real last-layer weights within the range of the grid has a lower training loss. The result holds for networks of every depth, every data set and every convex loss (\cref{thm:rest}). In the smallest example the noise in the labels decides whether training comes to rest at all (\cref{thm:threshold}).
\item \textbf{Weights in motion prove nothing about the loss.} The second rule fails. There are two runs of one network in which every weight flips at every step. One run stays at the lowest loss that the network can have, the other at the highest (\cref{thm:twins}, \cref{fig:story}c).
\item \textbf{Flipping is nevertheless cheap from a typical start.} If only the last layer is trained, the average excess loss is at most a constant times the squared spacing of the weights, from every start, and the constant is sharp (\cref{thm:price}). In a wide deep network with bounded activations in which all weights are quantized, and the activations too if desired, few hidden weights flip during a training time that grows with the width. Over this time the average loss exceeds the loss of the best real last layer in the same range on the initial features only by order $K^{-2}$, where $K+1$ is the number of levels of the last layer, and by terms that vanish for full batches as the width grows (\cref{thm:typical}).
\item \textbf{Two certificates replace the counting of flips.} A certificate is a number, computed from the training errors, that bounds how far the loss is from the best possible one. The first certificate concerns the last layer, the second all networks of the same size (\cref{thm:certificate,thm:netcert}).
\end{enumerate}
The theorems on zero loss and \cref{thm:typical} concern wide networks, and the other results hold at every width.

To our knowledge, no earlier result proves that a finite deep network with rounded hidden layers and rounded output reaches zero loss from a random start, or that identical flips can accompany the best and the worst loss. For one-bit weights and full batches \citet{bai2019proxquant} characterize rest by a sign condition on every single gradient; \cref{thm:rest} covers all finite grids and minibatches and concludes that the last layer is optimal. For arbitrary orders of the examples we build on \citet[Theorem 1.1]{gunturk2023unrestricted}, who prove that repeated projections in any order have a path of finite length. For quantized weights we use a potential function from the theory of dual averaging, an optimization method that adds up all past gradients; the STE has been related to this method \citep{bai2019proxquant,dockhorn2021demystifying}. \Cref{app:related} discusses further related work.

\section{Preliminaries}
\label{sec:setting}

\paragraph{Network.} For a spacing $0<\Delta\le1$ let $Q_\Delta(s)=\Delta\lfloor s/\Delta+\frac12\rfloor$ round each coordinate to the nearest point of the grid $\Delta\Z$. We call $Q_\Delta(s)$ the \emph{code} of $s$. Fix distinct inputs $x_1,\dots,x_N\in\R^d$, targets (labels) $y_1,\dots,y_N\in\R^k$ and a depth $H\ge1$. Every hidden layer has width $m$. With $h_{0,i}=x_i$ the network computes
\begin{equation}
h_{\ell,i}=\sigma\big(Q_\Delta(W_\ell h_{\ell-1,i}+b_\ell)\big)\quad(1\le\ell\le H),\qquad
\phi_i=\begin{pmatrix}h_{H,i}\\1\end{pmatrix},\qquad
q_i=Q_\Delta(V\phi_i).
\label{eq:net}
\end{equation}
Each hidden layer thus applies weights $W_\ell$ and biases $b_\ell$, rounds the result, the \emph{preactivation}, and applies the activation $\sigma$. The activation is one of four functions: the hyperbolic tangent ($\tanh$), the rectified linear unit (ReLU) $\max\{x,0\}$ \citep{nair2010rectified}, the Gaussian error linear unit (GELU) $x\,\Phi(x)$ with the standard normal distribution function $\Phi$ \citep{hendrycks2016gaussian}, and the sigmoid linear unit (SiLU) $x/(1+e^{-x})$ \citep{elfwing2018sigmoid}. For the three unbounded activations we assume $\norm{x_i}\le\sqrt d$. Results on rounded activations hold for each of the four functions unless a statement names a single one. The vector $\phi_i\in\R^{m+1}$ collects the last hidden features and a constant entry. The last layer $V\in\R^{k\times(m+1)}$ is called the \emph{readout}, and its last column is the output bias. A superscript $t$ marks quantities at step $t$. The vector $\psi_t$ collects all hidden weights and biases, $\norm\cdot$ is the Euclidean norm, and $\norm\cdot_F$ is the Euclidean norm of the entries of a matrix.

\paragraph{Training.} Let $p_i>0$ with $\sum_ip_i=1$ be sampling probabilities and $\pmin=\min_ip_i$. Step $t$ weights the examples by numbers $\pi_i^t\ge0$ with $\sum_i\pi_i^t=1$. For a minibatch, $\pi_i^t$ is the fraction of draws equal to $i$; for full batches $\pi_i^t=p_i$. We call the numbers $\pi_i^t$ the \emph{schedule}, because the numbers encode the order of the examples. Write
\[
r_i^t=q_i^t-y_i,\qquad \Loss_t=\tfrac12\sum_ip_i\norm{r_i^t}^2,\qquad \tau=\inf\{t\ge0:\Loss_t=0\}
\]
for the residuals, the rounded training loss, and the first step with an exact fit. The residuals are the error signals of the introduction. The backward pass uses the value one for the derivative of $Q_\Delta$ at every hidden layer and at the output, and the derivative $\sigma'$ at the rounded preactivation. For ReLU the value $\sigma'(0)\in[0,1]$ is arbitrary but fixed. Let $D_{\ell,i}$ be the diagonal matrix with the entries $\sigma'(Q_\Delta(W_\ell h_{\ell-1,i}+b_\ell))$. With $\bar V$ the readout without its bias column, the backpropagated signals of example $i$ are
\[
\delta_{H,i}=D_{H,i}\bar V^\T r_i,\qquad \delta_{\ell,i}=D_{\ell,i}W_{\ell+1}^\T\delta_{\ell+1,i}\quad(\ell<H),
\]
and the update directions for $W_\ell$ and $b_\ell$ at step $t$ are $\sum_i\pi_i^t\delta_{\ell,i}h_{\ell-1,i}^\T$ and $\sum_i\pi_i^t\delta_{\ell,i}$. All parameters move at the same time with the common step $\eta=\alpha/m$, $0<\alpha\le\frac14$. The readout moves by
\begin{equation}
V_{t+1}=V_t-\eta\sum_i\pi_i^tr_i^t(\phi_i^t)^\T .
\label{eq:readoutrule}
\end{equation}
Since every update is proportional to a residual, all parameters stay fixed from step $\tau$ on.

\paragraph{Initialization.} The entries of $W_1$ are independent $\N(0,1/d)$, the entries of $W_2,\dots,W_H$ are independent $\N(0,1/m)$, the hidden biases are independent $\N(0,1)$, and $V_0=0$. We write $\Pinit$ for the initialization and $\Psgd,\Esgd$ for the minibatch draws at a fixed initialization.

\begin{table}[t]
\centering
\footnotesize
\renewcommand{\arraystretch}{1.1}
\caption{\textbf{Whether the error signal can vanish decides how training ends.} The first row holds with high probability over the random start. The second row needs bounded outputs of the last hidden layer. The letter $C$ stands for constants that depend on the data and the depth, $\dw$ is the spacing of the weight grid, and $T$ is the number of steps.}
\label{tab:spine}
\vspace{3pt}
\begin{tabular}{@{}>{\raggedright\arraybackslash}p{0.235\textwidth}>{\raggedright\arraybackslash}p{0.13\textwidth}>{\raggedright\arraybackslash}p{0.41\textwidth}>{\raggedright\arraybackslash}p{0.15\textwidth}@{}}
\toprule
What is rounded & Zero error signal? & How training ends & Results \\
\midrule
Activations and output, targets on the grid & possible & At zero loss, at a geometric rate, at width $C/\Delta$. With full batches the loss falls to order $\Delta^2$ already at width $C$, and the width $\frac C\alpha\log^2\frac e\Delta$ gives zero loss if only the last two layers are trained & \cref{thm:rate,thm:travel,thm:polylog,thm:random,thm:depthtime,thm:depthwidth}, \cref{cor:approx} \\
Activations and output, targets off the grid & impossible & Never at the best rounded prediction; the summed excess loss grows linearly in $T$ for almost all targets & \cref{thm:offgrid} \\
All weights, any architecture & impossible in general & If the weights stop changing, the last layer is optimal. If the weights never stop, the loss can be the best or the worst & \cref{thm:rest,thm:threshold,thm:twins} \\
All weights, wide network, random start & impossible in general & Few hidden weights flip during a time that grows with the width; the average loss is within order $K^{-2}$ of the best real last layer in the same range on the initial features, for $K+1$ levels of the last layer & \cref{thm:typical} \\
Weights of the last layer & impossible in general & Average loss within order $\dw^2$ of the best real weights from every start & \cref{thm:price,thm:certificate} \\
\bottomrule
\end{tabular}
\end{table}

\paragraph{Road map.} \Cref{tab:spine} lists the settings. The example of \cref{fig:story} rounds a weight, but the logic is the same for rounded activations: training stops where the error signal can vanish. \Cref{sec:rate,sec:price,sec:depth,sec:offgrid} keep the weights real and round the hidden layers and the output on the unbounded grid $\Delta\Z$. In \cref{sec:rate,sec:price,sec:depth}, except in \cref{cor:approx}, the targets lie on the grid, $y_i\in(\Delta\Z)^k$, with $\norm{Y}_F\le B$ for $Y=[y_1,\dots,y_N]$, so the error signal can vanish. In \cref{sec:offgrid} the targets lie off the grid. \Cref{sec:weights} quantizes the weights and leaves the output real.

\paragraph{Constants.} The letters $C,C_0,C_1,c,\lambda>0$ denote constants that depend on the inputs, $N,d,k,B,H$ and $\pmin$. In \cref{sec:rate,sec:price} constants never depend on $m,\Delta,\alpha$, the step $t$ or the batch size. The data enter mainly through the \emph{feature conditioning} $\kappa\in(0,1]$, which depends only on the data, the depth and the activation. The number $\kappa$ measures how well a random network separates the inputs: \cref{app:init} shows $\kappa>0$ for distinct inputs, and with high probability the matrix of inner products of the initial features satisfies $(\inner{\phi_i^0}{\phi_j^0})_{i,j}\succeq\kappa mI$.

\section{Training reaches zero loss at a geometric rate}
\label{sec:rate}

We begin with the case of \cref{fig:story}a: zero error is within reach, because the targets lie on the grid. Rounded networks with zero error exist, but \emph{does training find such a network?} The rounded loss is piecewise constant, so descent arguments for smooth losses do not apply. The first theorem still says yes, and gives a rate, for all but rare random starts of a wide network. The expectation runs over all minibatch draws.

\begin{figure}[t]
\centering
\includegraphics[width=\textwidth]{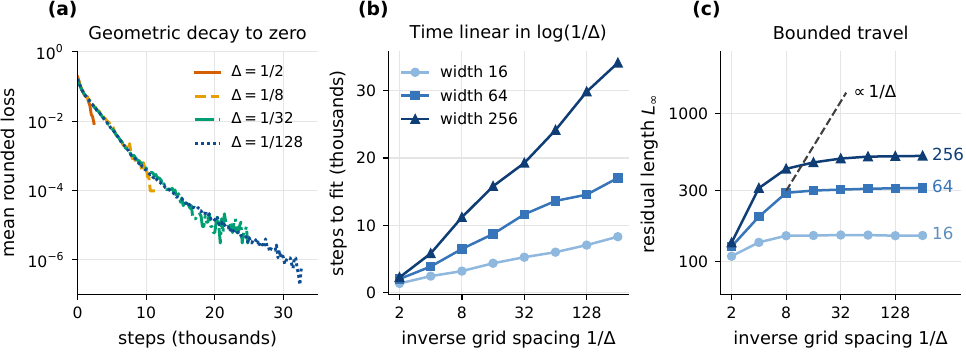}
\caption{\textbf{The rounded loss vanishes geometrically, in time proportional to $\log(1/\Delta)$.} Two hidden $\tanh$ layers of width $m$, $N=8$ random unit inputs, one random example per step, scaled step size $\alpha=\frac14$, grid spacing $\Delta$. \textbf{(a)} Mean rounded loss over 20 runs at width 64; a curve ends once all runs have zero loss. \textbf{(b)} Median number of steps to the exact fit. The times grow with the width towards a finite limit (\cref{app:experiments}). \textbf{(c)} Median of the summed length $L_\infty=\alpha\sum_t\sum_i\pi_i^t\norm{r_i^t}$ of all residuals, which controls how far the hidden weights move. The sum stays bounded as the grid is refined; the dashed line shows growth like $1/\Delta$.}
\label{fig:main}
\end{figure}

\begin{theorem}[Geometric convergence to an exact fit]
\label{thm:rate}
There are positive constants $C_0,C,c,\lambda$ with the following property. For every $0<\Delta\le1$ and every $m\ge C_0/\Delta$ there is an initialization event $\mathcal G$ with $\Pinit(\mathcal G)\ge1-Ce^{-cm}$. Fix any initialization in $\mathcal G$ and let every minibatch consist of a fixed number of fresh independent draws with probabilities $p_i$. Then for every $t\ge0$
\begin{equation}
\Esgd[\Loss_t]\le C(1-\lambda\alpha)^t,\qquad
\Psgd(\tau>t)\le\min\{1,\,C\Delta^{-2}(1-\lambda\alpha)^t\},
\label{eq:rate}
\end{equation}
\begin{equation}
\Psgd(\tau<\infty)=1,\qquad \Esgd[\tau]\le\frac C\alpha\big(1+\log(1/\Delta)\big).
\label{eq:time}
\end{equation}
\end{theorem}

\emph{In plain terms,} the jumps of the rounded loss do not destroy the geometric rate: the bound on the expected loss shrinks by a constant factor per unit of scaled time $\alpha t$, the loss becomes exactly zero (\cref{fig:main}a), and the bound on the mean time grows only logarithmically as the grid is refined. The price of a finer grid is the width $C_0/\Delta$; \cref{thm:polylog} below shows that a much smaller width can be enough.

The logarithm in \eqref{eq:time} could be an artifact of the proof or of random sampling. The next proposition rules out both: no order of the examples, not even one that adapts to the run, avoids the logarithm.

\begin{proposition}[The logarithm is necessary for every order]
\label{prop:lower}
Let $Y\ne0$. On the event $\mathcal G$ of \cref{thm:rate}, for every schedule $\pi^t$, including adaptive choices,
\begin{equation}
\tau\ \ge\ \frac1{3\alpha}\,\log\frac{c_Y}{\Delta},\qquad c_Y=\frac{4\,\norm{Y}_F}{5N}\sqrt{\frac\kappa k}.
\label{eq:lower}
\end{equation}
\end{proposition}

One step shrinks the distance of the readout from an exact fit by at most a constant factor, and the distance has to fall from order one to order $\Delta$, which takes order $\log(1/\Delta)$ steps. So the mean fitting time has the exact order $\alpha^{-1}\log(1/\Delta)$ (proofs in \cref{app:rate,app:lower}).

\paragraph{Where the width $1/\Delta$ comes from.} The random initial features separate the data, so there is a readout that fits all targets on the \emph{initial} features. The proof of \cref{thm:rate} shows that every step moves the actual readout towards such a readout (\cref{lem:drift}). A nonzero residual has length at least $\Delta$, so such a readout has to fit the targets on the current features up to a small multiple of $\Delta$ until the last residual vanishes. The features must therefore change by less than such a multiple, and so must the hidden weights. Their travel $\sum_t\norm{\psi_{t+1}-\psi_t}$ is at most $CL_\infty/m$, where $L_n=\alpha\sum_{t<n}\sum_i\pi_i^t\norm{r_i^t}$ sums the residual lengths. The usual bound on the summed \emph{squared} residuals gives $L_\infty\le C/\Delta$ and the width condition $m\ge C/\Delta^2$. \Cref{thm:travel} below bounds $L_\infty$ itself by a constant (\cref{fig:main}c), and the width condition becomes $m\ge C/\Delta$.

Only the last grid step needs such accuracy. The next result asks for a loss of order $\Delta^2$ instead of an exact fit. For targets off the grid no smaller order is possible in general, because the distance of a target to the grid is of order $\Delta$.

\begin{proposition}[A loss of order $\Delta^2$ at a width independent of the grid]
\label{cor:approx}
Let $\norm Y_F\le B$, with targets on or off the grid, and train with full batches. There are constants $C_1,c>0$ that do not depend on $m,\Delta,\alpha$ and $t$ such that for every $\Delta\le c$ and every $m\ge C_1$, with probability at least $1-C_1e^{-cm}$ over the initialization,
\begin{equation}
\Loss_t\ \le\ C_1(1-c\,\alpha)^t+C_1\Delta^2\qquad\text{for all $t$ with }\alpha t\le c/\Delta .
\label{eq:approx}
\end{equation}
\end{proposition}

So the loss falls geometrically down to the resolution of the grid at a width that does not grow as the grid is refined (proof in \cref{app:approx}). The bound on $L_\infty$ is still missing. The next theorem gives the bound for every order of the examples, including an order chosen by an adversary.

\begin{theorem}[Total travel of the hidden weights for every order]
\label{thm:travel}
Under the conditions of \cref{thm:rate} on the network, the width and the step, the following holds on the same event $\mathcal G$. For every schedule $\pi_i^t\ge0$ with $\sum_i\pi_i^t=1$, including choices that depend on the past,
\begin{equation}
\sum_{t\ge0}\norm{\psi_{t+1}-\psi_t}\le\frac Cm,\qquad
\alpha\sum_{t\ge0}\sum_i\pi_i^t\big(\norm{r_i^t}+\norm{r_i^t}^2\big)\le C .
\label{eq:travel}
\end{equation}
\end{theorem}

The hidden weights thus move only by order one over the width in total, and the features stay close to their random start. Consequently cyclic passes, random reshuffling and every other order of minibatches of a fixed size that keeps revisiting all examples reach the exact fit in finitely many steps (\cref{cor:recurrent}). The proofs (outline in \cref{app:exact}) use only the lengths of the hidden updates, not that the STE approximates a gradient.

\paragraph{Does an exact fit need the width $1/\Delta$?} The proof of \cref{thm:rate} asks that almost no hidden code changes during training. The condition is convenient but not necessary: a code that changes moves its output only by order $\Delta$, so changes are harmless as long as few of them happen while the residuals are already small. If only the last two layers are trained, the changes can be counted for all possible runs at once, and the power of $1/\Delta$ disappears from the width.

\begin{theorem}[A width polylogarithmic in the spacing]
\label{thm:polylog}
Train the last hidden layer and the readout with full batches and keep the lower hidden layers, if there are any, at their random start. There are constants $C,c>0$ that do not depend on $m,\Delta,\alpha$ and $t$ such that for every $0<\Delta\le1$ and every
\begin{equation}
m\ \ge\ \frac C\alpha\,\log^2\frac e\Delta ,
\label{eq:polylog}
\end{equation}
with probability at least $1-Ce^{-cm}$ over the initialization, $\Loss_t\le C(1-c\alpha)^t$ for all $t$, and the loss is exactly zero after at most $\frac C\alpha\log\frac e\Delta$ steps.
\end{theorem}

The rate and the time are those of \cref{thm:rate} for full batches. For one hidden layer the theorem covers the training of all layers, so with full batches the smaller of the widths $C_0/\Delta$ and $\frac C\alpha\log^2\frac e\Delta$ is enough, and at a fixed step size such as $\alpha=\frac14$ the second width is far smaller on a fine grid (proof in \cref{app:polylog}). In simulations with one hidden layer even a fixed width is enough: all 400 runs at the widths 16 to 128 reach an exact fit, also at the spacing $2^{-14}$, where $m\Delta\le0.008$ (\cref{app:experiments}).

\section{The price of an arbitrary order}
\label{sec:price}

\Cref{thm:rate} holds for random minibatches. \emph{How much can a bad order of the examples hurt?} The answer has a geometric picture. For one output, the readouts that fit one example form a hyperplane, and a step on that example moves the readout towards the hyperplane. Training on one example after the other zigzags between $n=N$ hyperplanes, and we ask how long the zigzag can be. Let $x_t$ be the scaled difference between one row of the readout and a readout that fits the data, and let $a_i=\phi_i^0/\norm{\phi_i^0}$ be the unit normals of the hyperplanes. On $\mathcal G$ the difference evolves by averaged projections, up to small perturbations $z_t$ that come from the motion of the features:
\begin{equation}
x_{t+1}=\Big(I-\sum_iw_i^ta_ia_i^\T\Big)x_t+z_t,\qquad w_i^t\ge0,\quad \sum_iw_i^t\le1,
\label{eq:recursion}
\end{equation}
where the weight $w_i^t$ is $\alpha\pi_i^t$ times a bounded factor that absorbs the rounding of the output. The number $w_i^t\abs{a_i^\T x_t}$ is proportional to the residual length, so summed residual lengths are the \emph{length of a path} that is repeatedly projected towards hyperplanes. Such iterations go back to \citet{kaczmarz1937}, and for every order the iterates stay bounded \citep{aharoni1984successive,meshulam1996products}; \citet{amaldi2005boundedness} bound the iterates of a related method through spanned volumes. Bounded iterates can still travel infinitely far. \Citet[Theorem 1.1]{gunturk2023unrestricted} proved the decisive property: every positive power of the step lengths is summable. The result holds for finitely many subspaces of finite dimension or codimension, for every order, and for steps that may stop short of a subspace or overshoot by a bounded factor. So the path length is finite, which is the background of \cref{thm:travel}. For networks the \emph{size} of the bound decides the width. The constant of \citet[Remark 4.1]{gunturk2023unrestricted} depends on the angles between all intersections of the subspaces and is at least $4^{n^2-1}$ for $n$ hyperplanes; whether a smaller constant is possible is not discussed. For linearly independent normals the next theorem finds the best constant that depends only on $n$ and on the volume that the normals span.

\begin{theorem}[The sharp path length of weighted projections]
\label{thm:path}
Let $a_1,\dots,a_n$ be linearly independent unit vectors in a Euclidean space with Gram matrix $G$, and let $\nu=\sqrt{\det G}\in(0,1]$ be the volume of the parallelepiped that the vectors span. Put
\begin{equation}
K_n(\nu)=\inf_{y>1}\sqrt{\frac{y^n-\nu^2}{(y-1)\,\nu^2}}\ \le\ \frac{\sqrt{e\,n}}\nu .
\label{eq:Kn}
\end{equation}
\begin{enumerate}[label=(\roman*)]
\item Every recursion \eqref{eq:recursion} satisfies, for every $T$,
\begin{equation}
\sum_{t<T}\sum_iw_i^t\abs{a_i^\T x_t}\le K_n(\nu)\Big(\norm{x_0}+\sum_{t<T}\norm{z_t}\Big).
\label{eq:path}
\end{equation}
\item The constant is the best possible for every $n$ and every $\nu$: there are unit vectors that span the volume $\nu$ and for which \eqref{eq:path} fails for every smaller constant, even with $z_t=0$ and a single projection per step. In particular $K_n(1)=\sqrt n$ and $K_2(\nu)=\frac1\nu\sqrt{2+2\sqrt{1-\nu^2}}$.
\item If $G\succeq cI_n$ with $0<c\le1$, then $\nu\ge c^{(n-1)/2}$ and $K_n(\nu)\le\sqrt{en}\,c^{-(n-1)/2}$. Growth that is exponential in $n$ cannot be avoided: for every fixed $0<c<1$ there is $c'>0$ such that for all large $n$ there are unit vectors with $cI_n\preceq G\preceq(2-c)I_n$ for which \eqref{eq:path} fails for every constant smaller than $e^{c'n}$.
\end{enumerate}
\end{theorem}

\emph{In plain terms,} a zigzag between $n$ hyperplanes is at most $\sqrt{en}/\nu$ times as long as the initial distance, no bound in terms of $n$ and $\nu$ can be smaller than $K_n(\nu)$, and even well-conditioned hyperplanes allow a length that is exponential in $n$ (proof in \cref{app:path}). The proof turns the length of the zigzag into the distance from the origin that a single point can reach by projections and pushes of length at most one. Fresh random minibatches almost never produce such a long zigzag, and the next theorem turns the observation into a width bound. Let $M$ denote the number of independent draws per step, and put $\rho=1-\alpha/(4C_2)$ with the constant $C_2=\max\{1,(2+25Nk/32)/(\kappa\,\pmin)\}$ of \cref{lem:drift}.

\begin{theorem}[Polynomial width for random minibatches]
\label{thm:random}
Fix the depth $H$ and a bound on the input norms. There are positive numbers $c_1,C$ and $C_1$ with the following two properties. The numbers $1/c_1$, $C$ and $C_1$ are bounded by a polynomial in $N,k,1+B,\kappa^{-1}$ and $\pmin^{-1}$ whose degree depends only on $H$. For $m\ge C_1/\Delta$ the following holds with probability at least $1-e^{-c_1m}$ over the initialization. There is an event $\mathcal A$ of the minibatch draws with
\begin{equation}
\Psgd(\mathcal A^c)\le\exp\!\Big(-\frac{c_1\,M\,(m\Delta)^2}{\alpha}\Big),\qquad
\Esgd[\Loss_t\ind_{\mathcal A}]\le C\rho^t,\qquad
\Psgd(\tau>t)\le\Psgd(\mathcal A^c)+\frac{C}{\Delta^2}\rho^t .
\label{eq:random}
\end{equation}
On $\mathcal A$ almost every run reaches an exact fit. For full batches $\mathcal A$ is certain.
\end{theorem}

The bound for adversarial orders is exponential in $N$, and \cref{thm:path}(iii) shows that exponential growth cannot be avoided for general hyperplanes. For random minibatches a width polynomial in $N$ and the other data constants is enough at a fixed depth, and larger batches and smaller steps make an unlucky order exponentially less likely (proof in \cref{app:random}).

\section{Depth slows training down until rounding takes over}
\label{sec:depth}

Deep networks squeeze their inputs together, and features that look alike are slow to separate. \emph{Does a deeper network then take longer to fit the data?} We fix the data, with $\norm{x_i}\le\sqrt d$ and labels that are not all equal, and the sampling probabilities, and let $H$ grow.

\subsection{The fitting time}
\label{sec:depthtime}

Without rounding, the squared distance between the features of two inputs shrinks by a constant factor in every layer \citep{poole2016exponential,schoenholz2017deep}. The factor $\chi_\sigma$ depends on the initialization of \cref{sec:setting}. For a standard Gaussian $G$ let $v_\sigma$ be the solution of $v=\E\sigma(\sqrt{1+v}\,G)^2$, the squared length per unit at which the features of a deep network settle, and let $\chi_\sigma=\E\sigma'(\sqrt{1+v_\sigma}\,G)^2$. The factor is $\chi_\sigma=0.40$, $0.50$, $0.49$ and $0.41$ for $\tanh$, ReLU, GELU and SiLU, so fitting slows down by $1/\chi_\sigma$ per layer, a factor between $2.0$ and $2.5$. Rounding ends the slowdown, as the next theorem shows. Let $\Gamma_\ell=\big(\frac1m\inner{h^0_{\ell,i}}{h^0_{\ell,j}}\big)_{i,j}$ be the normalized matrix of inner products (the Gram matrix) of the initial features of layer $\ell$, with smallest eigenvalue $\lambda_{\min}(\Gamma_\ell)$.

\begin{theorem}[Fitting time across depths]
\label{thm:depthtime}
There are constants $c,C>0$ that depend only on the data, the labels and the sampling probabilities, and for every depth $H$ a constant $C_H$, with the following property. Let $0<\Delta\le1$ be a spacing for which the labels lie on the grid, and let $m\ge C_H/\Delta$. With probability at least $1-C_He^{-m/C_H}$ over the initialization:
\begin{enumerate}[label=(\roman*)]
\item $c\,(\chi_\sigma^\ell+\Delta^2)\le\lambda_{\min}(\Gamma_\ell)\le C\,(\chi_\sigma^\ell+\Delta^2)$ for all $1\le\ell\le H$.
\item For fresh independent minibatches
\begin{equation}
\frac{c\,\log(e/\Delta)}{\alpha\,(\chi_\sigma^H+\Delta^2)}\ \le\ \Esgd[\tau]\ \le\ \frac{C\,\log(e/\Delta)}{\alpha\,(\chi_\sigma^H+\Delta^2)} ,
\label{eq:depthtime}
\end{equation}
and the lower bound holds for $\tau$ itself and every schedule $\pi^t$.
\end{enumerate}
\end{theorem}

\begin{figure}[t]
\centering
\includegraphics[width=\textwidth]{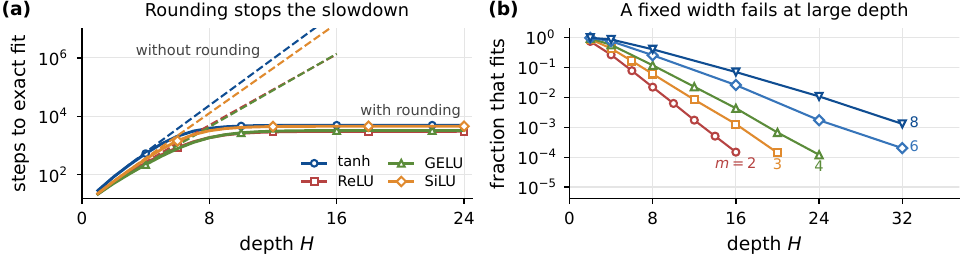}
\caption{\textbf{Rounding stops the slowdown with depth, and a fixed width fails at large depth.} The data are two opposite inputs $\pm1$ with labels $\pm1$ (\cref{app:experiments}). \textbf{(a)} Steps to the exact fit against the number $H$ of hidden layers, in the limit of infinite width at the spacing $\Delta=\frac14$, without (dashed) and with (solid) rounding of the hidden layers. \textbf{(b)} Fraction of random starts from which training reaches an exact fit; $\tanh$, $\Delta=1$, layers of $m$ units.}
\label{fig:depth}
\end{figure}

\emph{In plain terms,} up to constant factors every additional layer multiplies the fitting time by $1/\chi_\sigma$ until the depth reaches $2\log(1/\Delta)/\log(1/\chi_\sigma)$. From then on additional layers cost no additional time, as long as the network is wide enough (\cref{fig:depth}a). The reason is that two nearly equal preactivations sometimes lie on different sides of a threshold. Rounding then separates the two values by a full grid step, which outweighs the contraction at distances below $\Delta$.

\subsection{The width}
\label{sec:depthwidth}

In \cref{thm:depthtime} the constant $C_H$ may grow with $H$ in any way. At a fixed spacing a width of order $\log H$ is enough, and the same time law holds. Let $p_H(m)=\P_{\mathrm{init,SGD}}(\tau<\infty)$ be the probability that training ever fits. The minibatches are drawn independently of the start, with $\E_t\pi_i^t=p_i$ for the conditional mean $\E_t$ given the past. We call a minibatch \emph{centered} if $\sum_i\pi_i^ty_i=0$, as for pairs with opposite labels.

\begin{theorem}[Width of order $\log H$]
\label{thm:depthwidth}
Fix the data, the labels, $0<\Delta\le1$ and $0<\alpha\le\frac14$. \begin{enumerate}[label=(\roman*)]
\item \emph{Logarithmic width suffices.} There is a constant $C$ such that $p_H(m)\ge1-\delta$ for all $\delta\in(0,1)$, all $H\ge1$ and all $m\ge\exp(C\delta^{-C})+C\log(2H)$. Moreover the law of \cref{thm:depthtime} persists: with probability at least $1-\delta$ over the start and the minibatches
\begin{equation}
c_1\log\frac e\Delta\ \le\ \alpha\,(\chi_\sigma^H+\Delta^2)\,\tau\ \le\ C_1\log\frac e{\Delta\delta},
\label{eq:depthlaw}
\end{equation}
where $c_1,C_1>0$ depend only on the data, the labels and the $p_i$, and not on $\Delta$, $\delta$, $H$, $m$ or $\alpha$.
\item \emph{Logarithmic width is necessary.} If all minibatches are centered, then $p_H(m)\le2\exp(-\frac14\mathsf b^mH)$ with $\mathsf b=(\Delta/(20N))^N$. Hence $p_H(m)\to0$ as $H\to\infty$ if $m\le c\log H$ with $c<1/\log(1/\mathsf b)$.
\end{enumerate}
\end{theorem}

A width of order $\log H$ is thus enough for training to succeed at depth $H$, and for centered minibatches also necessary; at a fixed width training fails from most starts once the network is deep (\cref{fig:depth}b). For ReLU the same order is known to decide whether a network is constant at the start \citep{lu2020dying,rister2020probabilistic}; \cref{thm:depthwidth} adds what training does. The large width $\exp(C\delta^{-C})$ controls the layers next to the output, whose features could otherwise change (proofs in \cref{app:depth}).

\section{Targets off the grid: no rest at the best prediction}
\label{sec:offgrid}

We turn to targets between the grid points, where zero error is out of reach. Like the single weight, a network of any width with bounded last features and a trainable output bias never settles at the best rounded prediction. We take scalar outputs. Let $c_i=Q_\Delta(y_i)$ be the nearest grid point, $o_i=c_i-y_i$ its offset from the target, $\bar o=\sum_ip_io_i$, and $\Loss_{\mathrm{grid}}=\frac12\sum_ip_io_i^2$, the smallest loss that any grid-valued prediction can have. An \emph{attainable} prediction is a vector $u=(u_i)$ that the rounded network outputs for at least one choice of parameters, and the best rounded prediction is the attainable one with the smallest loss.

\begin{theorem}[Training never settles for targets off the grid]
\label{thm:offgrid}
Fix a grid $\Delta>0$ and a network whose last hidden feature, with a constant entry appended, has norm at most $\bar B$. Train the readout, and the hidden layers if desired, by SGD with the STE, with minibatches of a fixed number of independent draws and a step $0<\eta\le1/(2\bar B^2)$, from any start. Almost surely:
\begin{enumerate}[label=(\roman*)]
\item The errors average to zero along the features, $\frac1T\sum_{t<T}\sum_ip_ir_i^t\phi_i^t\to0$, and in particular $\frac1T\sum_{t<T}\sum_ip_ir_i^t\to0$. If the hidden layers are fixed and the vectors $\phi_i$ are linearly independent, the average error of every single example tends to zero.
\item For Lebesgue-almost every target vector, that is, outside a set of targets of volume zero, the sequence $\Loss_t$ has no limit. If the best attainable prediction is unique and has positive loss, then the loss does not converge to the optimum. The predictions cannot stay at any fixed vector other than $y$.
\item The average loss exceeds the best grid loss by at least an explicit gap, $\liminf_T\frac1T\sum_{t<T}(\Loss_t-\Loss_{\mathrm{grid}})\ge(\frac\Delta2-\max_i\abs{o_i})\abs{\bar o}$. Suppose that the best attainable prediction $u$ is unique and has positive loss $\Loss(u)$, and let $E_T=\sum_{t<T}(\Loss_t-\Loss(u))$ be the accumulated excess loss. If $\sum_ip_i(u_i-y_i)\ne0$, then $\liminf_TE_T/T>0$. All three conditions hold for Lebesgue-almost every target vector. Even without the third condition, for every fixed start there are $c,\gamma>0$ with $\E E_T\ge c\sqrt T$ for all large $T$, and $E_T\ge\sqrt T/(\log T)^{\mathsf a}$ for all large $T$ if $\mathsf a>1/(2\gamma)$.
\end{enumerate}
\end{theorem}

\emph{In plain terms,} the errors cancel if we average over the examples and over time, whereas for almost every choice of the targets the loss does not converge and the excess adds up at a linear rate. Even if the errors of the best prediction cancel exactly, the mean accumulated excess grows at least like $\sqrt T$. The reason is the output bias: at a constant prediction $u\ne y$ the bias performs a random walk with increments proportional to the batch residual, and the walk eventually crosses the next threshold (proof in \cref{app:offgrid}). The last features are bounded for $\tanh$, and for every activation if the features are normalized without a trainable scale, or quantized to a finite number of levels.

\section{Quantized weights: rest, motion and the loss}
\label{sec:weights}

We now quantize the weights, as in \cref{fig:story}: every weight is deployed on a finite grid, and training keeps a real \emph{latent} value $w$ of every weight. The forward pass uses the deployed value $\hw=\Qw(w)$, the nearest level of a finite set $\mathcal L=\{l_1<\dots<l_n\}$ of at least two levels, which may differ between weights, with a fixed tie rule, and the STE updates $w$ with the derivative with respect to $\hw$ \citep{courbariaux2015binaryconnect}. We write $V$ and $\hV$ for the latent and the deployed readout. The vector of all deployed weights is the \emph{weight code}, and a \emph{flip} is a change of one deployed weight. The \emph{box} $\mathsf B$ of a readout is the set of all real readouts whose entries lie between the smallest and the largest level of their grids. The output is no longer rounded: the network has real outputs, the \emph{logits} $z_i=\hV\phi_i$, example $i$ has a differentiable loss $\ell_i(z)$, and $r_i=\nabla\ell_i(z_i)$ and $\Loss=\sum_ip_i\ell_i(z_i)$ take the place of the residual and the loss. The latent readout still moves by \eqref{eq:readoutrule}, with steps $\eta_t$ that may vary. For cross-entropy $r_i$ never vanishes, and for the squared loss a finite set of weight codes contains an exact fit only by coincidence. Three questions guide the section: \emph{what does rest prove, what does motion prove, and what does permanent flipping cost?}

\subsection{Rest: the last layer is optimal}
\label{sec:rest}

If the flips stop, has training found a network with a low loss? The next theorem answers for the last layer. The last features $\phi_i$ may be any function of the input and the deployed hidden weights, so the depth and the form of the hidden layers do not matter.

\begin{theorem}[At rest the last layer is optimal]
\label{thm:rest}
Let every weight be deployed on a finite grid. Let the step sizes $\eta_t>0$ be deterministic and bounded with $\sum_t\eta_t=\infty$, and let the minibatches be independent of each other and of the start with $\E\pi_i^t=p_i$. Almost surely the following holds: if the weight code changes only finitely often, then the final readout $\hV$ and the final features $\phi_i$ satisfy
\begin{equation}
\sum_ip_i\inner{\nabla\ell_i(\hV\phi_i)}{(\hV-V)\phi_i}\ \le\ 0\qquad\text{for every real readout }V\in\mathsf B .
\label{eq:rest}
\end{equation}
\begin{enumerate}[label=(\roman*),leftmargin=2em]
\item If the losses $\ell_i$ are convex, then $\sum_ip_i\ell_i(\hV\phi_i)=\min_{V\in\mathsf B}\sum_ip_i\ell_i(V\phi_i)$.
\item If $0\in\mathsf B$, then the final logits satisfy
\begin{equation}
\sum_ip_i\inner{z_i}{\nabla\ell_i(z_i)}\ \le\ 0 .
\label{eq:overconf}
\end{equation}
\item For the squared loss and Lebesgue-almost every choice of the targets, every final readout weight sits at the smallest or the largest level of its grid, unless its feature vanishes on all examples.
\end{enumerate}
The same holds if every latent readout weight is projected onto an interval that contains its grid, and for full-batch Adam \citep{kingma2015adam} without weight decay.
\end{theorem}

In short, a network at rest cannot be improved by retraining its last layer, not even with real weights in the same range. The proof is short (\cref{app:rest}). Once the deployed weights are constant, every latent weight drifts on average with the constant speed $-g$, where $g$ is its average gradient. A weight between two other levels can rest only if $g=0$, and a weight at the end of its grid only if the drift does not point inward. The two conditions are exactly the conditions for a minimum over the box. The argument needs latent weights that follow their gradients. A projection of the latent weights onto an interval is allowed, but not a backward pass that switches off the updates of latent weights beyond the last level: such a weight can get stuck at the wrong end of its grid. For binary weights and full batches the condition on the sign of each single gradient is due to \citet[Theorem 5.3]{bai2019proxquant}.

Part (ii) says that a network at rest is not overconfident on its training data. The left side of \eqref{eq:overconf} is the derivative of $\sum_ip_i\ell_i(\mathsf s z_i)$ at $\mathsf s=1$, and a positive value would mean that smaller logits lower the training loss, as in temperature scaling \citep{guo2017calibration}. Part (iii) is the counterpart of \cref{thm:offgrid}: for the squared loss and almost all targets, a last layer with intermediate levels rests only after all its weights have moved to the ends of their grids. If no weight code satisfies \eqref{eq:rest}, training never comes to rest.

\subsection{When does training come to rest?}
\label{sec:threshold}

\Cref{thm:rest} leaves open whether training does come to rest. For the smallest network in which a hidden layer and a readout have to agree, the noise in the labels decides. The network has one hidden unit, $d$ one-hot inputs $e_i$ (the unit vectors), $k$ outputs and a scale $a>0$. The latent weights $\xi=(w,v)\in\R^{d+k}$ give input $e_i$ the hidden unit $h_i=\sign(w_i)$ and the logits $z_i=a\,h_i\sign(v)\in\R^k$. A pair $(i,j)$, drawn with probability $\mu_i\nu_j>0$, has the label $y=\varepsilon_i\varepsilon_{d+j}$ for fixed signs $\varepsilon\in\{-1,1\}^{d+k}$, flipped with probability $0\le\theta<\frac12$, and the loss $\log(1+e^{-yz_{ij}})$ of output $j$ on input $e_i$. Averaged over the labels, the pair has the loss $\phit(\varepsilon_i\varepsilon_{d+j}z_{ij})$ with $\phit(s)=(1-\theta)\log(1+e^{-s})+\theta\log(1+e^{s})$, which for $\theta>0$ is smallest at $s_\theta=\log\frac{1-\theta}\theta$; put $s_0=\infty$. The best weight codes are $\sign(\xi)=\pm\varepsilon$, with the loss $\Loss_*=\phit(a)$. The backward pass uses the identity for every sign, and SGD trains all latent weights with independent draws, a constant step and a fixed batch size.

\begin{theorem}[A sharp noise threshold for rest]
\label{thm:threshold}
Let $d+k\ge3$ and $\theta_c=1/(1+e^{a})$, so that $\theta<\theta_c$ exactly if $a<s_\theta$. From every latent start $\xi_0$, and from every Gaussian start with a nonsingular covariance:
\begin{enumerate}[label=(\roman*),leftmargin=2em]
\item If $\theta<\theta_c$, the weight code almost surely settles at a best code, and $\P(\Loss_u>\Loss_*\text{ for some }u\ge t)\le C\exp(C\norm{\xi_0}_1-ct)$ with $c,C>0$ independent of the start. For a Gaussian start $\E[\Loss_t-\Loss_*]=e^{-\Theta(t)}$.
\item If $\theta=\theta_c$, almost surely $\Loss_t>\Loss_*$ infinitely often and $\frac1T\sum_{t<T}\Loss_t\to\Loss_*$, and $\frac1T\sum_{t<T}\E[\Loss_t-\Loss_*]$ is of exact order $T^{-1/2}\log T$.
\item If $\theta>\theta_c$, almost surely $\Loss_t>\Loss_*$ infinitely often, and $\liminf_t\E[\Loss_t-\Loss_*]>0$.
\end{enumerate}
\end{theorem}

The label noise decides: below the critical level $\theta_c$ training rests at a best network, and from $\theta_c$ on training leaves the best networks again and again. \Cref{thm:rest} explains the threshold, because the left side of \eqref{eq:overconf} equals $a\,\phit'(a)=a(\theta-\theta_c)$ at a best code: above $\theta_c$ even the best code is overconfident. At $\theta=\theta_c$ \eqref{eq:overconf} holds with equality, yet training never settles, so the condition is necessary and not sufficient (proof in \cref{app:threshold}).

\subsection{Motion: flips do not reveal the loss}
\label{sec:twins}

Flips are often recorded as a sign of unstable training \citep{liu2021adam,nagel2022overcoming}. \emph{Does the pattern of flips separate a low loss from a high loss?} The next theorem says no, already for networks with one-bit weights and activations \citep{courbariaux2016binarized}. The idea is simple. If all outputs are too large, every gradient pulls its weight back through zero, and all weights change their signs at once. Reversing the signs of an even number of layers ($H+1$ layers with $H$ odd) leaves the output unchanged, so the same happens in the next step. Whether the outputs are too large with the right sign or with the wrong sign makes no difference to the flips, but all the difference to the loss.

Put $h_{0,i}=x_i$ and
\begin{equation}
h_{\ell,i}=\sign(\hW_\ell h_{\ell-1,i})\quad(1\le\ell\le H),\qquad z_i=\hv^\T h_{H,i},
\label{eq:onebit}
\end{equation}
with $\hW_1\in\{-1,1\}^{m\times d}$, $\hW_\ell\in\{-c,c\}^{m\times m}$ for $\ell\ge2$ and a fixed $0<c<1/m$, and $\hv\in\{-a,a\}^m$ with a scale $a>0$. The backward pass uses the derivative $\ind\{\abs s<1\}$ for the sign activations and $\ind\{\abs w<l\}$ for a weight with the levels $\pm l$, so a latent weight beyond the levels is not updated. The labels are $y_i\in\{-1,1\}$, and the loss is cross-entropy with label smoothing $0<\theta<\frac12$ \citep{szegedy2016rethinking}, $\ell_i(z)=\phit(y_iz)$ with the function $\phit$ of \cref{sec:threshold}: label smoothing and label noise give the same loss. The margin $y_iz_i$ takes the values $-am,-am+2a,\dots,am$. We assume only that the largest margin is too large,
\begin{equation}
am>s_\theta .
\label{eq:window}
\end{equation}
The largest margin is still the best one that the network can have if, in addition,
\begin{equation}
\phit(am)\le\phit(am-2a).
\label{eq:window2}
\end{equation}
For every width there are scales that satisfy both conditions: all $s_\theta/m<a\le s_\theta/(m-1)$ if $m\ge2$, and all $a>s_\theta$ if $m=1$ (\cref{lem:twinscales}).

\begin{theorem}[Two runs with the same flips and opposite losses]
\label{thm:twins}
Let $H$ be odd, let $x_i=y_iu_i$ with the coordinates of $u_i$ in $[A,B]$ and $0<A\le B<1/d$, and assume \eqref{eq:window}. For every sufficiently small step $\eta>0$ there is a nonempty open set $\mathcal S_+$ of latent starts with the following property. Let $\mathcal S_-$ be the set that arises from $\mathcal S_+$ if all latent readout weights change their signs. Train with full batches and the constant step $\eta$. From every start in $\mathcal S_+\cup\mathcal S_-$ every deployed weight flips at every step, and for all $t\ge0$
\[
\Loss_t=\phit(am)\quad\text{from every start in }\mathcal S_+,\qquad
\Loss_t=\phit(-am)=\phit(am)+(1-2\theta)\,am\quad\text{from every start in }\mathcal S_- .
\]
The second loss is the largest that any weight code of the network has, and under \eqref{eq:window2} the first is the smallest. If every step also multiplies all latent weights by a sufficiently small constant factor (strong decoupled weight decay), the same holds for every order of the minibatches, for SGD and, if the averaging parameter of the gradient satisfies $\beta_1<A/B$, for Adam with decoupled weight decay (AdamW) \citep{loshchilov2019decoupled}; \cref{app:twins} gives the full condition \eqref{eq:adamw}.
\end{theorem}

\emph{In plain terms,} the two runs share the data, the step, the magnitudes of all latent weights at the start and all flips, and, for the scales in \eqref{eq:window2}, one run is optimal forever while the other is as bad as the network can be (\cref{fig:story}c, proof in \cref{app:twins}). The construction is special on purpose: one example is enough to show that no rule that reads only the flips can bound the loss. The next subsection turns to typical runs.

\begin{figure}[t]
\centering
\includegraphics[width=\textwidth]{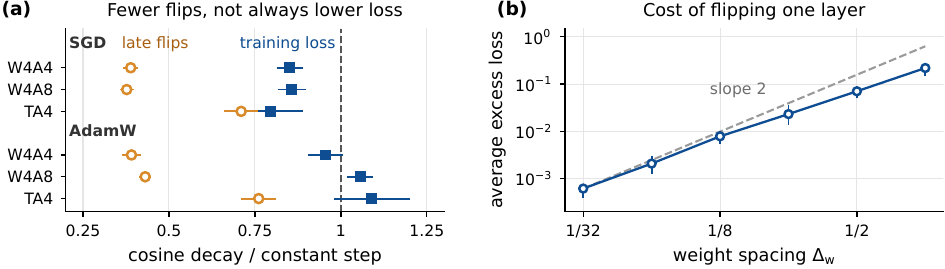}
\caption{\textbf{Fewer flips do not always mean a lower loss, and the cost of flipping one layer falls with the spacing.} \textbf{(a)} Digit images, all weights quantized. A step size that decays along a cosine is compared with a constant step size that has the same sum of steps. The marks show the ratio, cosine divided by constant, of the flips in the last eight epochs (circles) and of the final training loss (squares); a mark left of the dashed line at $1$ means that cosine decay gives the smaller value. Mean and standard error over ten seeds. The networks have 4-bit weights and 4-bit activations (W4A4), 4-bit weights and 8-bit activations (W4A8), or ternary weights and 4-bit activations (TA4). \textbf{(b)} Only the last layer is trained and quantized, with weight spacing $\dw$: average excess of the training loss over the best real weights, mean and range over six random hidden layers. The dashed line has slope two, the order of \cref{thm:price}.}
\label{fig:flips}
\end{figure}

\subsection{What permanent flipping costs}
\label{sec:pricew}

\Cref{thm:twins} rules out a guarantee for deep networks from every start. If only the last layer is trained, such a guarantee exists. Let the hidden layers be fixed, so that the deployed readout $\hV\in\R^{k\times P}$ produces the logits $z=\hV\phi$ from $P$ fixed features $\phi\in\R^P$. Every readout entry has its own grid, and $\dw$ is the largest gap between neighboring levels. A pair $(\phi,\ell)$ of features and a convex loss is drawn from a law $\mathcal D$: either from finitely many examples, where $(\phi_i,\ell_i)$ has probability $p_i$, or from a population of which every step draws fresh examples. Put $F(V)=\E_{\mathcal D}\,\ell(V\phi)$.

\begin{theorem}[The price of flipping is quadratic in the spacing]
\label{thm:price}
Let the losses be twice continuously differentiable, and let $\E\norm\phi_1^2$, $\E\abs{\ell(0)}$ and $\E\sup_{V\in\mathsf B}\norm{\nabla\ell(V\phi)}^2\norm\phi^2$ be finite. Train the latent readout by SGD with the STE from any start, with full batches or minibatches of independent draws and deterministic nonincreasing steps $\eta_t\to0$ whose total $\Omega_T=\sum_{t<T}\eta_t$ tends to infinity, and let $\hV_t$ be the deployed readout.
\begin{enumerate}[label=(\roman*),leftmargin=2em]
\item If $0\preceq\nabla^2\ell\preceq\beta I_k$ for every loss, then
\begin{equation}
\limsup_{T\to\infty}\frac1{\Omega_T}\sum_{t<T}\eta_t\,\E F(\hV_t)\ \le\ \min_{V\in\mathsf B}F(V)+\frac{\beta k}8\,\dw^2\,\E\norm\phi_1^2 ,
\label{eq:price}
\end{equation}
and the constant $\frac{\beta k}8$ is sharp for every $P$ and $k$.
\item For softmax cross-entropy, with hard or soft labels, \eqref{eq:price} holds with $\min\{\frac k{16},\frac14\}$ in place of $\frac{\beta k}8$, and with $\frac18$ if $\nabla F$ vanishes at a minimizer over $\mathsf B$.
\end{enumerate}
For even $P$ the constant in (i) stays sharp if the minimum runs over the weight codes only.
\end{theorem}

A last layer that flips forever therefore loses, on average, at most the order of $\dw^2$ against the best \emph{real} weights in the range of the grid, the same comparison as in \cref{thm:rest}. Halving the spacing divides the bound on the price by four, and the measured price falls by factors between 2.9 and 3.8 (\cref{fig:flips}b). \Cref{prop:price} in \cref{app:price} gives the bound for every finite number of steps and for constant steps. The constant in (ii) does not grow with the number of classes, because the second derivative of softmax cross-entropy is the covariance matrix of a one-hot vector drawn from the softmax probabilities. The price can come from the training rule and not from the grid. In the example that proves the sharpness, a weight code with zero loss exists for even $P$, but all weights of an output receive the same gradient and flip together, so training pays the full price forever. More generally, for $N$ examples whose feature entries are at most one in absolute value there is always a weight code whose predictions differ from those of the best real weights by at most a constant times $\sqrt N\,\dw$, however many features there are \citep{spencer1985six,lovasz1986discrepancy}, whereas \eqref{eq:price} grows with the number of features. \Cref{app:price} proves \cref{thm:price}.

The two runs of \cref{thm:twins} have special starts. \emph{What does flipping cost a deep network from a typical start?} Let every weight be quantized in the network
\begin{equation}
h_{0,i}=x_i\in[-1,1]^d,\qquad h_{\ell,i}=\sigma\big(\hW_\ell h_{\ell-1,i}/\sqrt{n_\ell}\big)\quad(1\le\ell\le H),\qquad z_i=\hV h_{H,i}\in\R^k,
\label{eq:typnet}
\end{equation}
where $n_1=d$ and $n_\ell=m\ge d$ for $\ell\ge2$. The activation $\sigma:\R\to[-1,1]$ has Lipschitz constant one between a finite number of jumps, possibly none, so $\sigma$ may be quantized as well. Examples are $\tanh$, the sign function, and every rounding of $\tanh$ to a finite number of levels. The backward pass may use any slopes in $[-1,1]$ for $\sigma$ and uses the identity for $\Qw$. The hidden weights have a finite grid that is symmetric about zero, such as $\{-1,1\}$, and independent latent starts with a bounded symmetric density. Each readout weight has $K+1$ equally spaced levels in $[-\frac bm,\frac bm]$ and starts in this interval. The losses are convex and twice continuously differentiable with $\nabla^2\ell_i\preceq\beta I_k$ and $\norm{\nabla\ell_i(0)}\le g$. Every step uses $M$ independent draws, or full batches, for which we put $M=\infty$, and the step size $\eta=s/m$ with $\beta s<1$. Let $\Loss_0^*$ be the smallest loss of a real readout with entries in $[-\frac bm,\frac bm]$ on the features of the start.

\begin{theorem}[The price of flipping from a typical start]
\label{thm:typical}
Call $S=sT$ the scaled training time. If $\sigma$ has jumps, consider only starts from which the features do not collapse: their squared lengths are at least $c_0m$ in every layer below the last one (\cref{app:typical}). For weights and activations with the values $\pm1$ every start qualifies. There are constants $C,c>0$ that do not depend on $m,K,N,d,s,M$ and $T$ such that for $S\le cm$ and $e^{-cm}\le\delta<1$ the probability over the start that such a start violates one of the following statements is at most $\delta$:
\begin{enumerate}[label=(\roman*),leftmargin=2em]
\item at most $C(S+\log\frac2\delta)$ hidden weights ever flip during the first $T$ steps, whatever the minibatches;
\item averaged over the minibatches, $\displaystyle\frac1T\sum_{t<T}\E\Loss_t\ \le\ \Loss_0^*+\frac{\beta kb^2}{2(1-\beta s)K^2}+C\Big(\frac1S+\frac sM+\omega\Big)$, where $\omega=\frac Sm+\frac{\log(2/\delta)}{\sqrt m}$ if $\sigma$ has no jumps and $\omega=\big(\frac{S+\log(2/\delta)}m\big)^{2^{-H}}\log m$ otherwise.
\end{enumerate}
\end{theorem}

In a wide network each hidden weight receives a tiny update, so only the few weights that start next to a threshold can flip. The features hardly move, and the last layer alone pays (proof in \cref{app:typical}). The bound on the price falls like $K^{-2}$: twice as many levels in the last layer divide the bound by four. For full batches and the scaled time $S=\sqrt m$ the last term vanishes as $m\to\infty$, even with one-bit weights and one-bit activations in all hidden layers. Minibatches add a term of order $s/M$, which small steps or large batches reduce. The comparison loss $\Loss_0^*$ belongs to the random features of the start. If these features separate the data and the range $b$ of the last layer is large enough, $\Loss_0^*=0$ for the squared loss (\cref{app:typical}), and a wide network with one-bit hidden layers fits the data up to an error of order $b^2/K^2$. The sufficient range $b$ grows with the number of examples, so the last layer then needs correspondingly more levels.

\subsection{Certificates that do not look at the flips}
\label{sec:certificate}

If the flips are silent about the loss, \emph{which quantity computed during training is not?} For the last layer, a time average of the Frank--Wolfe gap answers. For one readout $\hV_t$ this gap is the largest decrease of the loss that the gradient at $\hV_t$ promises inside the box, and we average the gradients over the run before we take the maximum. For minibatch gradients $\mathsf G_t$ and latent readouts $V_t$ in \cref{thm:price} put
\begin{equation}
\Gamma_T=\max_{V\in\mathsf B}\frac1{\Omega_T}\sum_{t<T}\eta_t\inner{\nabla F(\hV_t)}{\hV_t-V},\qquad
\widehat\Gamma_T=\frac1{\Omega_T}\sum_{t<T}\eta_t\inner{\mathsf G_t}{\hV_t}-\min_{V\in\mathsf B}\Big\langle\frac{V_0-V_T}{\Omega_T},V\Big\rangle .
\label{eq:certificate}
\end{equation}
Training computes all terms of $\widehat\Gamma_T$ anyway, because $V_0-V_T=\sum_{t<T}\eta_t\mathsf G_t$.

\begin{theorem}[A certificate for flipping runs]
\label{thm:certificate}
In the setting of \cref{thm:price} put $\mathsf R^2=\frac{\beta k}4\,\dw^2\,\E\norm\phi_1^2$ under (i), twice the price in \eqref{eq:price}, and $\mathsf R^2=\frac14\,\dw^2\,\E\norm\phi_1^2$ for cross-entropy. For every $T$ the average excess $\frac1{\Omega_T}\sum_{t<T}\eta_tF(\hV_t)-\min_{\mathsf B}F$ is at most $\Gamma_T$, and its expectation is at most $\E\widehat\Gamma_T$. Moreover $\limsup_{T\to\infty}\Gamma_T\le\mathsf R^2$ for full batches and $\limsup_{T\to\infty}\E\widehat\Gamma_T\le\mathsf R^2$ for minibatches, and the constant is sharp under (i). If the hidden layers are trained as well and the last features are bounded, put any fixed real readout $V\in\mathsf B$ on top of the same moving features: $\E\widehat\Gamma_T$ still bounds by how much the average loss of the run exceeds the average loss of $V$, in expectation.
\end{theorem}

So the certificate also applies to the last layer of a network that is trained as a whole, and for fixed features the certificate exceeds the bound \eqref{eq:price} on the price by at most a factor of two in the long run. A deep network can also be bad because of its hidden layers. If the units can be chosen freely, a test of one additional unit certifies optimality, because the loss is convex in the logits \citep{bengio2005convex,bach2017breaking}. The same test works for quantized hidden weights. For scalar logits $z_i=\sum_{j\le m}\hv_jh_j(x_i)$ with $\abs{\hv_j}\le a$ let $\mathcal H$ be the finite set of functions $h$ that a unit of the last hidden layer can compute, assume $\abs h\le1$, and put
\begin{equation}
\Gamma_{\mathrm{net}}=\sum_ip_ir_iz_i+am\max_{h\in\mathcal H}\Big|\sum_ip_ir_ih(x_i)\Big| .
\label{eq:netcert}
\end{equation}

\begin{theorem}[A certificate for the whole network]
\label{thm:netcert}
Let the losses $\ell_i$ be convex.
\begin{enumerate}[label=(\roman*),leftmargin=2em]
\item No choice of the hidden weights and of readout weights in $[-a,a]$ gives a loss below $\Loss-\Gamma_{\mathrm{net}}$.
\item If $\ell_i''\le\beta$, then $m$ additional units from $\mathcal H$, each with its own lower layers, and suitable real readout weights in $[-a,a]$ lower the loss by at least $\min\{\frac12\Gamma_{\mathrm{net}},\,\Gamma_{\mathrm{net}}^2/(8\beta a^2m^2)\}$.
\item In \cref{thm:twins}, $\Gamma_{\mathrm{net}}=2am\,\phit'(am)$ at every step of the runs from $\mathcal S_+$ and $\Gamma_{\mathrm{net}}=-2am\,\phit'(-am)$ from $\mathcal S_-$. The second value exceeds twice the gap $(1-2\theta)am$ between the losses.
\end{enumerate}
\end{theorem}

A small value proves that no network of the same size has a much lower loss, and a large value proves that more units lower the loss. The search runs over single units with their lower layers, not over whole networks. Even the search can be avoided: $\sum_ip_i\abs{r_i}$ in place of the maximum gives a bound from the outputs alone. The first term is the left side of \eqref{eq:overconf}, so a network at rest is nearly optimal unless a new unit correlates with its errors. The certificate separates the two runs of \cref{fig:story}c, which no count of flips can do: its values are $0.065$ and $3.84$, and the losses are $0.33$ and $2.21$ (proofs in \cref{app:certificate}).

\section{Experiments}
\label{sec:experiments}

The experiments check the statements where the theorems apply, and the comparison of flips with the loss also goes beyond the theorems; \cref{app:experiments} gives all settings.

\emph{Does training reach zero loss?} All 420 runs of $\tanh$ networks with two hidden layers and random grid targets, at widths from 4 to 256 and spacings from $1/2$ to $1/256$, end with zero rounded loss (\cref{fig:main}). So do 179 of 180 further runs at widths up to 4{,}096, and the remaining one was stopped after 120{,}000 steps. In the 180 runs the time per halving of the grid grows with the width, from $7$ percent of its value at infinite width for the width 16 to $69$ percent for the width 4{,}096. With targets off the grid and full batches the loss stays below $0.4\,\Delta^2$ in the second half of training at the widths 8, 32 and 128 and the spacings $1/2$, $1/8$, $1/32$ and $1/128$, for a much longer time than \cref{cor:approx} guarantees. With single random examples, every one of 16 runs reaches the best rounded prediction thousands of times and always moves on (\cref{thm:offgrid}).

\emph{Do flips predict the loss?} We train networks on $8\times8$ digit images \citep{alpaydin1998optical} with all weights quantized, rounded activations and a trainable scale factor for every unit \citep{esser2020learned}, and compare a cosine decay of the step size with a constant step size that has the \emph{same sum of steps}. The decay reduces the late flips in 58 of 60 pairs. The training loss falls as well in 27 of 30 pairs with SGD, but only in 14 of 30 with AdamW (\cref{fig:flips}a). On the color photographs of the data set CIFAR-10 \citep{krizhevsky2009learning} we train a residual network with 20 layers (ResNet-20) \citep{he2016deep} whose weights and activations have two bits. The decay divides the late flips by about eight and lowers the training loss in all six pairs. Adam, however, makes between $19$ and $33$ percent more late flips than SGD in all six pairs, and still reaches a lower loss in five of them (\cref{tab:cifar}). Fewer flips can thus go along with a lower or with a higher loss, and the flips do not tell which.

\emph{Is the last layer optimal at rest, and is motion cheap?} We train only the last layer on the digit images, with two or four weight levels and ranges from $2^{-12}$ to $1$. With full batches the flips stop in all 30 runs in which every weight of the best real last layer sits at an end of the range, and the loss at rest equals the best real loss. In the other 54 runs the flips do not stop (\cref{thm:rest}). In networks with one-bit weights and one-bit activations that start at random, at most 15 of 134 million hidden weights ever flip during $8\sqrt m$ steps at the width $m=8{,}192$, and the average loss falls from at most $0.046$ at width 64 to at most $0.0064$ at width 8{,}192 (\cref{thm:typical}).

\section{Conclusion, scope and open questions}
\label{sec:scope}

Where the error signal can vanish and the network is wide, straight-through training finds an exact fit and stops. Where the targets lie between the grid points, training with bounded features never settles, and the errors cancel only on average over examples and time. Few-bit weights that come to rest although the step sizes add up to infinity prove that the last layer is optimal. Few-bit weights in motion prove nothing about the loss. From a typical start of a wide network the motion is cheap, at least for a time that grows with the width, and certificates computed from the training errors bound how far the loss is from the best one. In short: counting flips is no substitute for measuring the loss.

\paragraph{Scope.} The theorems on zero loss concern the training loss, and their proofs need $m+1\ge N$. Their constants are far beyond practical widths, while networks of width 4 already fit in our experiments. A finite grid instead of the unbounded one changes only the constants in \cref{thm:rate,thm:travel,thm:random} and \cref{prop:lower,cor:approx} (\cref{app:finite}). \Cref{thm:rest} concerns the last layer; whether the hidden layers are poor can in principle be tested at any time with the certificate of \cref{thm:netcert}. \Cref{thm:threshold} treats the smallest network in which two layers have to agree. \Cref{thm:twins} uses structured data, which is enough for a counterexample. \Cref{thm:price} concerns one trained layer, and \cref{thm:typical} extends the price to deep networks as long as few hidden weights flip.

\paragraph{Open questions.} The first question is whether a width polylogarithmic in $1/\Delta$ is enough when \emph{all} layers of a deep network are trained. The proof of \cref{thm:polylog} counts the changed codes for all possible runs at once. The units of the last hidden layer react to a short list of residuals, but the signals that reach the lower layers depend on all weights above, and the list of possible runs becomes too long. The second question concerns every upper bound for deep networks in this paper, because all of them rest on features that stay close to the random start: how long does training take, and where does training end, once training has replaced these features?

\subsubsection*{Broader Impact Statement}
Reliable low-precision training can reduce the energy needed for machine learning. We see no negative impact that is specific to the results.

\subsubsection*{Reproducibility}
The appendix contains the proof of every result, and \cref{app:experiments} gives the settings and outcomes of all experiments.

\subsubsection*{Use of artificial intelligence (AI) tools}
Artificial intelligence (AI) tools were used to generate the figures in this paper, to perform literature search and proofreading, and to draft, restructure and format text and references from the author's manuscript. Aside from these uses and the collaboration described next, all the content of this paper was generated by the author. Anthropic's Claude Opus 5.6 helped in refining theorems beyond some simple special cases that did not need assistance. Claude especially helped to sharpen these results: the best constant in \cref{thm:path}, by a separate budget for every subset of the vectors; the bound without a logarithm in \cref{thm:offgrid}, by independent blocks of steps; the sharp constant in \cref{thm:price}, by a shift that balances the rounding errors; and the exponent in \cref{thm:typical}, by a union bound over all patterns of flipped weights. The theorems of the author's manuscript were verified separately by the author and partly by Lean code.

\bibliography{refs}
\bibliographystyle{tmlr}
\newpage
\appendix
\section{Conditions of the results, notation and related work}
\label{app:map}

\paragraph{Conditions of the results.} The first row of \cref{tab:spine} rests on wide networks: some readout fits all targets on the initial features as soon as $F^\T F\succeq\kappa mI_N$ for the matrix $F$ of these features, which forces $m+1\ge N$. The constants of these results are large. The other rows of the table hold for every number of examples. Unless a statement says otherwise, every result on rounded activations holds for each of the four activations.

\begin{table}[h]
\centering
\footnotesize
\renewcommand{\arraystretch}{1.08}
\caption{\textbf{Main symbols.} Sans-serif letters other than $\mathsf B$ are local to one proof or to one group of related results.}
\label{tab:notation}
\vspace{3pt}
\begin{tabular}{@{}>{\raggedright\arraybackslash}p{0.13\textwidth}>{\raggedright\arraybackslash}p{0.335\textwidth}@{\hspace{1.5em}}>{\raggedright\arraybackslash}p{0.13\textwidth}>{\raggedright\arraybackslash}p{0.335\textwidth}@{}}
\toprule
Symbol & Meaning & Symbol & Meaning \\
\midrule
$\Delta$, $\dw$ & spacing of the activation grid and of the weight grid & $\eta=\alpha/m$, $\eta_t$ & step size \\
$Q_\Delta$, $\Qw$ & rounding of activations and of weights & $\Omega_T$ & sum of the first $T$ step sizes \\
$m$, $H$ & width and depth & $M$ & independent draws per step \\
$N$, $d$, $k$ & numbers of examples, inputs and outputs & $p_i$, $\pi_i^t$ & sampling probability of example $i$; schedule \\
$h_{\ell,i}$, $\phi_i$ & features of layer $\ell$; last features with a constant entry & $\tau$ & first step with zero loss \\
$V$, $\hV$ & latent and deployed readout & $L_\infty$ & summed residual length \\
$q_i$, $z_i$ & rounded prediction; real logits & $\kappa$ & feature conditioning \\
$r_i$ & error signal (residual) & $\chi_\sigma$ & contraction factor per layer \\
$\Loss_t$, $F$ & training loss; loss of a readout on fixed features (in \cref{app:exact,app:random}, $F$ is the matrix of the initial features) & $\mathsf B$ & box of real readouts in the range of the grid \\
$\mathcal G$ & event of typical random starts & $\Gamma_T$, $\widehat\Gamma_T$, $\Gamma_{\mathrm{net}}$ & certificates \\
\bottomrule
\end{tabular}
\end{table}

\label{app:related}
\paragraph{Rounded activations.} \Citet[Theorem 1]{yin2019understanding} treat one hidden layer with binary activations, Gaussian inputs, planted labels and the population loss. If the backward pass uses the derivative of a rectified linear function, the loss decreases and the iterates approach a saddle point or a local minimizer; zero loss is not claimed, and the identity estimator can fail near spurious minimizers. \Citet{yin2019blended} blend latent and deployed weights to restore descent. \Cref{thm:rate} does not contradict the negative result, because a wide random layer separates the data. \Citet{daliri2024unlocking} binarize the weights of one hidden layer with a fixed readout and bound the loss by any $\varepsilon>0$ at a width that grows like $\varepsilon^{-4}$. \Citet{jeong2025beyond} train one layer of binary weights under a known readout, with Gaussian inputs and planted labels, and recover the planted weights from order $n^2$ samples in dimension $n$ by averaging. \Cref{thm:rate} has no planted model: all layers are trained, the labels are arbitrary grid points, and the loss is exactly zero. As in lazy training \citep{jacot2018neural,chizat2019lazy}, our rates rest on features that stay close to their start; rounded features jump, so threshold crossings have to be counted. \Citet{long2021learning} treat classification under structural assumptions on the data, \citet{wei2026snn} assume a Polyak--{\L}ojasiewicz inequality, \citet{ying2026stability} studies the stability of the identity STE, and \citet{ichikawa2026high} derive the limiting learning curve of linear regression with quantized weights and inputs in high dimension. At the random start, the depth scales behind \cref{thm:depthtime} are known \citep{poole2016exponential,schoenholz2017deep,blumenfeld2019mean,xiao2020disentangling}; the theorem adds two-sided bounds for the training time.

\paragraph{Projections and randomized solvers.} The recursion \eqref{eq:recursion} is a perturbed, weighted form of the iteration of \citet{kaczmarz1937}, for which randomized selection gives geometric convergence in expectation \citep{strohmer2009randomized,needell2016stochastic,ma2018power}. For an arbitrary order \citet{gunturk2023unrestricted} prove that the step lengths of relaxed projections onto subspaces are summable with every positive power (Theorem 1.1), and that the $n$-th largest step decays like $\exp(-c\,n^{1/N})$ for $N$ subspaces (Theorem 5.3). Their results cover subspaces in Hilbert space and over-relaxed steps, which \cref{thm:path} does not. \Cref{thm:path} covers averages of several projections in one step and perturbations, which networks need, and its constant is sharp. The theorem of \citet{gunturk2023unrestricted} has been extended to polyhedral cones \citep{bauschke2026gt}, and related work treats orbits of relaxed \citep{bauschke2025result,bauschke2026} and of perturbed and averaged projections \citep{reem2026boundedness}. \Citet{amaldi2005boundedness} bound the iterates of the relaxation method for linear inequalities through spanned volumes; their bound concerns the iterates and not the length of the path.

\paragraph{Quantized weights and convex losses.} \Citet{li2017training} bound the loss of averaged latent weights with an error that is linear in the spacing and leave the deployed weights open, and \citet{hou2019analysis} bound the average regret of the latent weights up to an error that depends on the spacing and the dimension. If the iterates themselves are stored on a grid by random unbiased rounding, the error floor of strongly convex problems has a linear and a quadratic part in the spacing \citep{li2019dimension}. Averaging the iterates in full precision leaves a quadratic floor \citep[Theorem 2]{yang2019swalp}, but the average is not on the grid, so the bound does not concern a deployed network. The STE has been read as mirror descent \citep{ajanthan2021mirror} and as dual averaging \citep{bai2019proxquant,dockhorn2021demystifying}; \citet{dockhorn2021demystifying} bound the loss of the averaged deployed weights with an error term that is not evaluated for rounding to a grid. \Cref{thm:price} uses a potential of the same kind for deterministic rounding and shows that the error of the deployed weights themselves is quadratic in the spacing, with the sharp constant. \Citet{jin2025parq} prove last-iterate convergence for a proximal method whose limiting form is the STE, and \citet{wei2025roste} for a rotated STE on a least-squares problem.

\paragraph{Quantized weights in networks.} Recent theorems on deployed weights in deep networks are conditional. \Citet{counathe2026quasar} assume a gradient inequality of Polyak--{\L}ojasiewicz type on the whole parameter space, and their bound contains the rounding error as a measured quantity that is not bounded by the spacing. \Citet{li2026understanding} assume a local geometry of the loss, a low-loss basin around a smooth manifold with steep walls, and bound the time until training enters the basin. \Citet{xu2026beyond} bound the change of the deployed loss in one step, and their bound in expectation rests on the model that weights are uniformly distributed between two thresholds. None of the three bounds the long-run loss of training with the STE without such an assumption. \Cref{thm:price} assumes convexity in the trained layer only, and \cref{thm:typical} derives from the random start that few hidden weights flip. For binary weights under stochastic rounding, \citet{zhang2022binary} derive the tangent kernel of a smooth surrogate network; \cref{thm:typical} concerns the deployed weights themselves. For planted models the iterates return to the optimum infinitely often \citep{long2023recurrence,jeong2025beyond}; \cref{thm:threshold} shows for one hidden unit that the label noise decides whether the iterates also stay there. Empirical reports disagree on whether oscillation harms \citep{nagel2022overcoming,wenshoj2025oscillations}, and the share of flipped weights serves as a measure of stability \citep{liu2021adam}; by \cref{thm:twins} flips alone support neither view. The certificate of \cref{thm:netcert} transfers the optimality test for networks with a free choice of units, one linear problem over single units \citep{bengio2005convex,bach2017breaking}, to quantized hidden weights.

\section{Exact fits with rounded activations}
\label{app:exact}

This section proves \cref{thm:rate,thm:travel,thm:path,thm:polylog,thm:random} and \cref{prop:lower,cor:approx}. The section is built from the bottom up, and every proof uses only results that stand before it.
\begin{enumerate}
\item \Cref{app:act} collects properties of the activations and of rounding.
\item \Cref{app:init} studies the random start. The last features separate the data, few preactivations lie close to a rounding threshold, and a short motion of the hidden weights therefore changes the features only little.
\item \Cref{app:readout} studies one training step while the hidden weights are close to their start. The readout moves towards the readouts that fit the data, and the hidden weights move at most in proportion to the residuals.
\item \Cref{app:path} bounds the length of projected paths. This part is independent of neural networks.
\item \Cref{app:travel} combines the last two parts: the summed residuals are bounded, so the hidden weights stay close to their start forever. \Cref{app:rate,app:lower,app:approx,app:polylog,app:random} derive the remaining results.
\end{enumerate}
\subsection{Activations and rounding}
\label{app:act}

\paragraph{Definitions.} ReLU, GELU and SiLU have the form
\begin{equation}
\sigma(x)=x\,\mathsf h(x),\qquad \mathsf h=\ind_{(0,\infty)},\quad \mathsf h=\Phi,\quad \mathsf h(x)=\frac1{1+e^{-x}},
\label{eq:gate}
\end{equation}
with an increasing \emph{gate} $\mathsf h$ that satisfies $\mathsf h(-x)=1-\mathsf h(x)$ for $x\ne0$. For ReLU the value $\sigma'(0)\in[0,1]$ is arbitrary. We write
\[
\sbar=1.14,\qquad \gdel=\sigma\circ Q_\Delta\quad(0<\Delta\le1),\qquad g_0=\sigma .
\]
The first lemma shows that $\sbar$ bounds all slopes $\abs{\sigma'}$.

\begin{lemma}[Slopes and symmetry]
\label{lem:slopes}
Let $\sigma$ be $\tanh$, ReLU, GELU or SiLU.
\begin{enumerate}[label=(\alph*)]
\item $\sigma(0)=0$, $\sigma\le0$ on $(-\infty,0]$, $\sigma$ is increasing on $[0,\infty)$ with $\sigma'\ge\sech^2(2)$ on $(0,2]$, $\abs{\sigma'}\le\sbar$, and $\sigma'$ has bounded variation on $\R$.
\item For ReLU, GELU and SiLU and $x\ne0$,
\[
\sigma(x)-\sigma(-x)=x,\qquad\sigma(x)^2+\sigma(-x)^2\le x^2,\qquad\tfrac12\big(\sigma'(x)^2+\sigma'(-x)^2\big)\le\tfrac23 .
\]
\end{enumerate}
\end{lemma}

\begin{proof}
\emph{(a)} The claims are immediate for $\tanh$ and ReLU. For GELU and SiLU and $x>0$ we have $\sigma'(x)=\mathsf h(x)+x\,\mathsf h'(x)\ge\frac12$. For GELU let $\varphi=\Phi'$. Then $\sigma''(x)=(2-x^2)\varphi(x)$, so $\sigma'$ is largest at $x=\sqrt2$. The inequality $1-\Phi(x)\ge x\varphi(x)/(1+x^2)$ bounds the maximum by $1+\frac{2\sqrt2}3\varphi(\sqrt2)=1+\frac2{3e\sqrt\pi}<\sbar$. For SiLU and $x>0$ we have $\sigma'(x)-1=(1-\mathsf h(x))(x\mathsf h(x)-1)\le(x-1)_+e^{-x}\le e^{-2}<0.14$. For $x<0$ the symmetry of the gate gives $\sigma'(x)=1-\sigma'(-x)$, so $\abs{\sigma'(x)}\le\sbar$ as well. In both cases $\sigma''$ is integrable, so $\sigma'$ has bounded variation.

\emph{(b)} By \eqref{eq:gate}, $\sigma(x)-\sigma(-x)=x\big(\mathsf h(x)+\mathsf h(-x)\big)=x$, and $\sigma(x)^2+\sigma(-x)^2=x^2\big(\mathsf h(x)^2+(1-\mathsf h(x))^2\big)\le x^2$. Differentiating the first identity gives $\sigma'(-x)=1-\sigma'(x)$. For $x>0$ part (a) and its proof give $\frac12\le\sigma'(x)\le\sbar$, hence
\[
\tfrac12\big(\sigma'(x)^2+\sigma'(-x)^2\big)=\tfrac14+\big(\sigma'(x)-\tfrac12\big)^2\le\tfrac14+0.64^2<\tfrac23 .\qedhere
\]
\end{proof}

\begin{lemma}[Rounding]
\label{lem:round}
The following statements hold.
\begin{enumerate}[label=(Q\arabic*)]
\item\label{q1} \emph{Half-step bound.} $\abs{Q_\Delta(s)-s}\le\Delta/2$ and $\abs{\gdel(s)-\sigma(s)}\le\sbar\Delta/2$ for $s\in\R$.
\item\label{q2} \emph{Grid gap.} If $r\in(\Delta\Z)^k$, then $\Delta\norm{r}_1\le\norm{r}^2$. In particular a nonzero $r$ has $\norm r\ge\Delta$ and $\Delta\norm r\le\norm r^2$.
\item\label{q3} \emph{Jumps of the activation.} $\abs{\gdel(u)-\gdel(v)}\le\sbar\big(\abs{u-v}+\Delta\,\ind\{Q_\Delta(u)\ne Q_\Delta(v)\}\big)$ for $u,v\in\R$.
\end{enumerate}
\end{lemma}

\begin{proof}
The first part of \ref{q1} is the definition of the nearest grid point, and the second part follows from $\abs{\sigma'}\le\sbar$. For \ref{q2} every nonzero coordinate of $r$ has absolute value at least $\Delta$, so $\Delta\abs{r_j}\le r_j^2$ for all $j$; sum over $j$ and use $\norm r\le\norm r_1$. For \ref{q3}, if the codes of $u$ and $v$ are equal, the left side is zero and nothing is to be shown. If the codes differ, \ref{q1} gives $\abs{Q_\Delta(u)-Q_\Delta(v)}\le\abs{u-v}+\Delta$, and $\sigma$ is Lipschitz continuous with constant $\sbar$.
\end{proof}

\begin{lemma}[Moments of a rounded Gaussian]
\label{lem:moments}
Let $X\sim\N(0,s)$ with $s\ge1$ and let $0<\Delta\le1$. Then
\[
(1-2e^{-2\pi^2})\,s\le\E[XQ_\Delta(X)]\le s,\qquad \E Q_\Delta(X)^2\le s+\frac{\Delta^2}{12},
\]
and for ReLU, GELU and SiLU $\E\gdel(X)^2\le\frac s2+\frac{\Delta^2}{24}$.
\end{lemma}

\begin{proof}
Let $\varphi_s$ be the density of $X$. Integration by parts on the rounding cells and the Poisson summation formula give
\[
\E[XQ_\Delta(X)]=s\,\Delta\sum_{j\in\Z}\varphi_s\big((j+\tfrac12)\Delta\big)=s\Big(1+2\sum_{n\ge1}(-1)^ne^{-2\pi^2n^2s/\Delta^2}\Big).
\]
The series alternates with decreasing terms, which proves the first claim. The square of the rounding error has period $\Delta$ as a function of $x$, with the Fourier series
\[
(Q_\Delta(x)-x)^2=\Delta^2\Big(\frac1{12}+\sum_{n\ge1}\frac{(-1)^n}{\pi^2n^2}\cos\frac{2\pi nx}\Delta\Big).
\]
Its mean under $\varphi_s$ is again at most the first term, so $\E(Q_\Delta(X)-X)^2\le\Delta^2/12$, and
\[
\E Q_\Delta(X)^2=\E(Q_\Delta(X)-X)^2+2\E[XQ_\Delta(X)]-s\le s+\frac{\Delta^2}{12}.
\]
The law of $Q_\Delta(X)$ is symmetric, so \cref{lem:slopes}(b) gives $\E\sigma(Q_\Delta(X))^2\le\frac12\E Q_\Delta(X)^2$.
\end{proof}

The squared slope of the activation is below one on average. A random layer therefore brings nearby inputs closer together. The next lemma gives the bounds.

\begin{lemma}[Average slopes]
\label{lem:contract}
Let $(U,\mathsf E)$ be centered and jointly Gaussian with $\Var U\ge1$. Then
\begin{enumerate}[label=(\alph*)]
\item $\E[\mathsf E^2\sigma'(U)^2]\le\frac23\Var\mathsf E$,
\item $\E[\mathsf E^2\sigma'(Q_\Delta(U))^2]\le0.88\,\Var\mathsf E$ for $0<\Delta\le1$.
\end{enumerate}
\end{lemma}

\begin{proof}
\emph{An association inequality.} By Gaussian regression $\E[\mathsf E^2\mid U]=\mathsf a+\mathsf b\,U^2$ with $\mathsf a,\mathsf b\ge0$, which is nondecreasing in $\abs U$. If $f(U)\ge0$ is nonincreasing in $\abs U$, Chebyshev's association inequality therefore gives
\begin{equation}
\E[\mathsf E^2f(U)]\le\Var\mathsf E\;\E f(U).
\label{eq:association}
\end{equation}

\emph{ReLU, GELU and SiLU.} The pairs $(U,\mathsf E)$ and $(-U,-\mathsf E)$ have the same law. Hence $\E[\mathsf E^2\sigma'(U)^2]=\frac12\E[\mathsf E^2(\sigma'(U)^2+\sigma'(-U)^2)]$, and \cref{lem:slopes}(b) proves (a). The code $Q_\Delta(U)$ is odd in $U$ outside a null set. So the same argument proves (b) for GELU and SiLU, where $\sigma'(0)=\frac12$ covers the code zero. For ReLU $\frac12(\sigma'(x)^2+\sigma'(-x)^2)$ equals $\frac12$ for $x\ne0$ and is at most one for $x=0$, so \eqref{eq:association} gives
\[
\E[\mathsf E^2\sigma'(Q_\Delta(U))^2]\le\tfrac12\Var\mathsf E+\tfrac12\E\big[\mathsf E^2\,\ind\{\abs U\le\tfrac\Delta2\}\big]\le\Big(\frac12+\frac1{2\sqrt{2\pi}}\Big)\Var\mathsf E ,
\]
because $\P(\abs U\le\frac12)\le1/\sqrt{2\pi}$. The factor is at most $0.70$.

\emph{The hyperbolic tangent.} Both $\sigma'(U)^2=\sech^4U$ and $\sech^4Q_\Delta(U)$ are nonincreasing in $\abs U$. By \eqref{eq:association}, (a) holds since $\E\sech^4U\le\frac1{\sqrt{2\pi}}\int\sech^4<0.54$. If $\abs U\ge1$, then $\abs{Q_\Delta(U)}\ge\frac12$, so $\E\sech^4Q_\Delta(U)\le1-\P(\abs U\ge1)\big(1-\sech^4(\tfrac12)\big)<0.88$, which proves (b).
\end{proof}

\subsection{The random start}
\label{app:init}

\subsubsection{The first layer separates the inputs}

Let $w\sim\N(0,I_d)$ and $c\sim\N(0,1)$ be independent, and put $z_i=w^\T x_i/\sqrt d+c$. The vector $z=(z_1,\dots,z_N)$ has the law of the preactivations of one unit of the first layer. For a spacing $h\in[0,1]$ let $g_h(z)=(g_h(z_1),\dots,g_h(z_N))$ and define
\[
\zeta_*=\min\Big\{1,\min_{0\le h\le1}\lambda_{\min}\big(\E\big[g_h(z)g_h(z)^\T\big]\big)\Big\}.
\]
The number $\zeta_*$ measures how well one random unit separates the $N$ inputs, in the worst case over all spacings.

\begin{lemma}
\label{lem:firstgram}
For distinct inputs $\zeta_*>0$.
\end{lemma}

\begin{proof}
Let $\lambda(h)$ be the smallest eigenvalue of $\E[g_h(z)g_h(z)^\T]$. The function $\lambda$ is continuous on $[0,1]$ by dominated convergence, since $\abs{g_h(z_i)}\le\sbar(\abs{z_i}+1)$: at $h>0$ thresholds have probability zero, and at $h=0$ the rounding error vanishes uniformly. So it suffices to show $\lambda(h)>0$ for every $h\in[0,1]$. Suppose that $\lambda(h)=0$. Then there is a unit vector $v\in\R^N$ with $\sum_iv_ig_h(z_i)=0$ for almost all $(w,c)$. We show $v=0$, a contradiction.

\emph{Case $h>0$.} For almost every $w$ no difference $w^\T(x_i-x_j)/\sqrt d$ with $i\ne j$ is a multiple of $h$. Fix such a $w$ and view the sum as a function of $c$. The $i$-th term jumps at the points $c=(l+\frac12)h-w^\T x_i/\sqrt d$ with $l\in\Z$, and the jump points of different terms are disjoint. At a point with $l\ge0$ the $i$-th term jumps by $v_i(\sigma((l+1)h)-\sigma(lh))$, and the bracket is positive by \cref{lem:slopes}(a). Since the sum vanishes almost everywhere, $v_i=0$ for every $i$.

\emph{Case $h=0$.} By continuity $\sum_iv_i\sigma(z_i)=0$ for all $(w,c)$. For ReLU choose $w$ with distinct projections $w^\T x_i$. The $i$-th term has a kink at $c=-w^\T x_i/\sqrt d$, and the kinks are disjoint, so $v=0$. The other three activations are analytic and not polynomials, so no derivative $\sigma^{(j)}$ vanishes identically. Replace $w$ by $\mathsf tw$ and differentiate $j$ times at $\mathsf t=0$. The result is $\sigma^{(j)}(c)\sum_iv_i(w^\T x_i/\sqrt d)^j=0$ for all $c$, hence $\sum_iv_i(w^\T x_i/\sqrt d)^j=0$ for $j=0,\dots,N-1$. For distinct projections the Vandermonde matrix is invertible, so $v=0$.
\end{proof}

\subsubsection{Every further layer keeps the separation}

For $Z_s\sim\N(0,s^2)$ define
\[
a_*=\min_{1\le s\le2,\;0\le h\le1}\frac{\E[Z_s\,g_h(Z_s)]}{s^2} .
\]

\begin{lemma}
\label{lem:astar}
$0<a_*\le1$.
\end{lemma}

\begin{proof}
For $\tanh$ the product $Z_sg_h(Z_s)$ is nonnegative and at least $\tanh(1/2)$ on $1\le\abs{Z_s}\le2$, so $a_*>0$, and $a_*\le1$ follows from the Cauchy--Schwarz inequality. For the other activations \cref{lem:slopes}(b) and the symmetry of $Z_s$ give $\E[Z_sg_h(Z_s)]=\frac12\E[Z_sQ_h(Z_s)]$ (with $Q_0(s)=s$), so $\frac12-e^{-2\pi^2}\le a_*\le\frac12$ by \cref{lem:moments}.
\end{proof}

\begin{lemma}[One random layer]
\label{lem:popstep}
Let $z\in\R^N$ be a centered Gaussian vector with covariance $\Sigma$, and let the diagonal entries of $\Sigma$ lie in $[1,\frac{11}5]$. Then $\E[\gdel(z)\gdel(z)^\T]\succeq a_*^2\lambda_{\min}(\Sigma)I_N$, and the diagonal entries of this matrix are at most $1.15$.
\end{lemma}

\begin{proof}
Put $a_i=\E[z_i\gdel(z_i)]/\Sigma_{ii}\ge a_*$ and $D_a=\diag(a_i)$. Gaussian regression gives $\E[z_l\mid z_i]=(\Sigma_{il}/\Sigma_{ii})z_i$, so
\[
\E[\gdel(z_i)z_l]=\frac{\Sigma_{il}}{\Sigma_{ii}}\E[\gdel(z_i)z_i]=a_i\Sigma_{il},\qquad\text{that is}\qquad \E\big[(\gdel(z)-D_az)z^\T\big]=0 .
\]
Hence $\E[\gdel(z)\gdel(z)^\T]=D_a\Sigma D_a+\E[(\gdel(z)-D_az)(\gdel(z)-D_az)^\T]\succeq D_a\Sigma D_a\succeq a_*^2\lambda_{\min}(\Sigma)I_N$. The diagonal entries are at most one for $\tanh$, and at most $\frac12\cdot\frac{11}5+\frac1{24}<1.15$ for the other activations by \cref{lem:moments}.
\end{proof}

We now pass from expectations to $m$ actual units.

\begin{lemma}[Sampling error of one layer]
\label{lem:concentration}
Let $z^{(1)},\dots,z^{(m)}$ be independent copies of a centered Gaussian vector $z\in\R^N$. For the unbounded activations let its variances be at most $\frac{11}5$. There is an absolute constant $c_A>0$ such that for $0<\varepsilon\le1$, except with probability $2N^2e^{-c_Am\varepsilon^2}$, every entry of the matrix $\frac1m\sum_j\gdel(z^{(j)})\gdel(z^{(j)})^\T$ differs from its mean by at most $\varepsilon$.
\end{lemma}

\begin{proof}
Fix an entry $(i,l)$ and put $\mathsf x=\gdel(z_i)\gdel(z_l)$. For $\tanh$ $\abs{\mathsf x}\le1$, and for the other activations $\abs{\mathsf x}\le\sbar^2(1+\abs{z_i})(1+\abs{z_l})$. In both cases $\E e^{s_0\abs{\mathsf x}}$ is bounded for an absolute $s_0>0$. Hence $\log\E e^{s(\mathsf x-\E\mathsf x)}\le Cs^2$ for $\abs s\le s_0/2$. Markov's inequality with $s$ proportional to $\varepsilon$ shows that the average of $m$ copies deviates from its mean by more than $\varepsilon$ with probability at most $2e^{-c_Am\varepsilon^2}$. Add the probabilities of the $N^2$ entries.
\end{proof}

Define the numbers
\begin{equation}
\zeta_\ell=\zeta_*\Big(\frac{a_*^2}2\Big)^{\ell-1}\quad(1\le\ell\le H),\qquad\kappa=\frac{\zeta_H}2 .
\label{eq:kappa}
\end{equation}
By \cref{lem:firstgram,lem:astar} and $\zeta_*\le1$ we have $\kappa\in(0,\frac12]$. The number $\kappa$ is the \emph{feature conditioning}.

\begin{lemma}[The features at the start]
\label{lem:gram}
Let $F=[\phi_1^0,\dots,\phi_N^0]\in\R^{(m+1)\times N}$ and $m\ge4$. There is an absolute constant $c_B\in(0,1]$ such that with probability at least $1-2HN^2e^{-c_Bm\kappa^2/N^2}-2He^{-m}$
\begin{equation}
F^\T F\succeq\kappa m I_N,\qquad\norm{h_{\ell,i}^0}^2\le\tfrac65m,\qquad\norm{\phi_i^0}^2\le\tfrac32m,\qquad\norm{W_\ell^0}_{\mathrm{op}}\le8\quad(2\le\ell\le H).
\label{eq:gram}
\end{equation}
\end{lemma}

So at a typical start readouts of moderate size fit all targets, at every spacing.

\begin{proof}
Let $G_\ell\in\R^{m\times N}$ be the matrix of the initial features of layer $\ell$.

\emph{Claim.} We show by induction on $\ell$: outside $\ell$ exceptional events, each of probability at most $2N^2e^{-c_Bm\kappa^2/N^2}$ with $c_B=\min\{1,c_A/100\}$,
\begin{equation}
G_{\ell}^\T G_{\ell}/m\succeq\tfrac{\zeta_{\ell}}2I_N,\qquad\text{and all diagonal entries of }G_{\ell}^\T G_{\ell}/m\text{ are at most }\tfrac65 .
\label{eq:gramind}
\end{equation}

\emph{Layer $1$.} The rows of $G_1$ are independent copies of $\gdel(z)$ with the vector $z$ in the definition of $\zeta_*$. Its variances are at most two for the unbounded activations, since $\norm{x_i}^2\le d$. The mean of $G_1^\T G_1/m$ is at least $\zeta_*I_N=\zeta_1I_N$, and its diagonal entries are at most $1.15$ by \cref{lem:moments}, and at most one for $\tanh$. Apply \cref{lem:concentration} with $\varepsilon=\zeta_1/(20N)$. As $\zeta_1\ge2\kappa$, the exceptional probability is at most the stated number. Otherwise $G_1^\T G_1/m$ differs from its mean by a matrix of operator norm at most $N\varepsilon=\zeta_1/20$, and each diagonal entry by at most $\frac1{20}$. Hence \eqref{eq:gramind} holds for $\ell=1$.

\emph{From layer $\ell-1$ to layer $\ell$.} Let \eqref{eq:gramind} hold for $\ell-1$. Given the earlier layers, the rows of $G_\ell$ are independent copies of $\gdel(z)$ for a centered Gaussian vector $z\in\R^N$ with covariance $\Sigma_\ell=G_{\ell-1}^\T G_{\ell-1}/m+\mathbf1\mathbf1^\T$. The diagonal entries of $\Sigma_\ell$ lie in $[1,\frac{11}5]$, and $\lambda_{\min}(\Sigma_\ell)\ge\zeta_{\ell-1}/2$. By \cref{lem:popstep} the conditional mean of $G_\ell^\T G_\ell/m$ is at least $a_*^2\frac{\zeta_{\ell-1}}2I_N=\zeta_\ell I_N$, with diagonal entries at most $1.15$. Apply \cref{lem:concentration} with $\varepsilon=\zeta_\ell/(20N)$ and use $\zeta_\ell\ge2\kappa$ as before. Hence \eqref{eq:gramind} holds for $\ell$.

\emph{Last layer.} For $\ell=H$ we have $G_H^\T G_H\succeq\kappa mI_N$. The constant row of $F$ adds a positive semidefinite matrix, and $\norm{\phi_i^0}^2\le\frac65m+1\le\frac32m$.

\emph{Operator norms.} Take $\frac14$-nets of the two unit spheres of $\R^m$ with at most $9^m$ points each. The operator norm of $W_\ell^0$ is at most twice the maximum of $\abs{u^\T W_\ell^0v}$ over the nets. Each form has law $\N(0,1/m)$, so $\P(\norm{W_\ell^0}_{\mathrm{op}}>8)\le2\cdot9^{2m}e^{-8m}\le2e^{-m}$.
\end{proof}

\subsubsection{Few preactivations lie close to a threshold}

A feature jumps by an amount of order $\Delta$ when its preactivation crosses a threshold. The thresholds of $Q_\Delta$ are the points of $\Delta(\Z+\frac12)$.

\begin{lemma}[One preactivation]
\label{lem:onecount}
Condition on all earlier layers and on $W_j$. For $\beta\ge0$ the probability that a given initial preactivation of layer $j$ lies within distance $\beta\Delta$ of a threshold is at most $3\beta$.
\end{lemma}

\begin{proof}
The preactivation equals a fixed number plus a standard Gaussian bias. Let $\varphi$ be the standard Gaussian density. For $0<\Delta\le1$ and every shift $u$,
\[
\Delta\sum_{l\in\Z}\varphi(\Delta(l+u))\le1+\Delta\varphi(0)\le\tfrac32 .
\]
Indeed the lattice point closest to zero contributes at most $\Delta\varphi(0)$. Every other lattice point contributes at most the integral of $\varphi$ over the cell between the point and its neighbor closer to zero, and these cells are disjoint. Hence the preactivation modulo $\Delta$ has density at most $\frac3{2\Delta}$, and the set of points within $\beta\Delta$ of a threshold has length at most $2\beta\Delta$ modulo $\Delta$.
\end{proof}

\begin{lemma}[All preactivations of a layer]
\label{lem:count}
Fix a layer $j$, an example $i$ and $0<\beta<\frac14$. Except with probability $e^{-m\beta/2}$ at most $5\beta m$ of the $m$ initial preactivations of layer $j$ on example $i$ lie within distance $\beta\Delta$ of a threshold.
\end{lemma}

\begin{proof}
Let $\mathsf n$ be the number of units with this property. Given the earlier layers and $W_j$, the units are independent. By \cref{lem:onecount}, with $u=\log\frac53$,
\[
\E e^{u\mathsf n}\le\big(1+3\beta(e^u-1)\big)^m=(1+2\beta)^m\le e^{2\beta m}.
\]
Markov's inequality gives $\P(\mathsf n\ge5\beta m)\le\exp\{-\beta m(5\log\frac53-2)\}\le e^{-\beta m/2}$, since $5\log\frac53>2.55$.
\end{proof}

\subsubsection{A short motion changes the features only little}

Let $\psi$ be a vector of hidden weights and biases, let $\psi_0$ be the start, and put $d_h(\psi)=\norm{\psi-\psi_0}$. Define the constants
\begin{equation}
R_x=\max\Big\{2,\max_i\sqrt{1+\norm{x_i}^2}\Big\},\qquad D=10+R_x,\qquad A=\max\{1,B/\sqrt\kappa\},
\label{eq:constants}
\end{equation}
and, backwards from the last layer, the tolerances
\begin{equation}
\varepsilon_H=\frac1{24A},\qquad \beta_j=\frac{\varepsilon_j^2}{20\sbar^2},\qquad \varepsilon_{j-1}=\frac{\varepsilon_j\beta_j}{8\sbar D}\quad(j=H,\dots,1),\qquad \delta=\varepsilon_0,\quad \beta_*=\min_j\beta_j .
\label{eq:tolerances}
\end{equation}
The sequence $\varepsilon_j$ increases in $j$. With these choices each of the two terms in \cref{lem:onemotion} below is at most $\frac{\varepsilon_j}2\Delta$. The value of $\varepsilon_H$ is chosen such that a readout of norm at most $3A/\sqrt m$ changes its outputs by at most $\Delta/8$ when the features move.

\begin{definition}[Initialization event]
\label{def:event}
$\mathcal G$ is the event on which \eqref{eq:gram} holds and, for every layer $j$ and every example $i$, at most $5\beta_jm$ initial preactivations lie within $\beta_j\Delta$ of a threshold. By \cref{lem:gram,lem:count},
\begin{equation}
\Pinit(\mathcal G^c)\le D_0e^{-qm},\qquad D_0=2HN^2+HN+2H,\quad q=\min\Big\{1,\frac{c_B\kappa^2}{N^2},\frac{\beta_*}2\Big\}.
\label{eq:eventprob}
\end{equation}
\end{definition}

For an example $i$ let $v_{j,i}$ and $a_{j,i}$ be the Euclidean norms of the changes of the preactivation and of the activation of layer $j$ between $\psi_0$ and $\psi$, divided by $\sqrt m$. Put $v_j=\max_iv_{j,i}$, $a_j=\max_ia_{j,i}$ and $a_0=0$.

\begin{lemma}[Motion through one layer]
\label{lem:onemotion}
On $\mathcal G$ let $a_{j-1}\le\frac1{24}$. Then
\[
v_j\le D\,\big(d_h(\psi)+a_{j-1}\big),\qquad a_j\le\frac{2\sbar}{\beta_j}\,v_j+\frac{\varepsilon_j}2\,\Delta .
\]
\end{lemma}

\begin{proof}
\emph{Preactivations.} For $j\ge2$ the change of the preactivation is $W_j^0(h-h^0)+(W_j-W_j^0)h+(b_j-b_j^0)$, where $h,h^0$ are the current and the initial features of layer $j-1$. By \eqref{eq:gram} and $a_{j-1}\le\frac1{24}$ we have $\norm{(h,1)}\le2\sqrt m$, so $v_j\le8a_{j-1}+2d_h(\psi)$. For $j=1$ only the weights change, and $v_1\le R_xd_h(\psi)/\sqrt m$.

\emph{Activations.} A code can change only if its preactivation starts within $\beta_j\Delta$ of a threshold or moves by at least $\beta_j\Delta$. On $\mathcal G$ there are at most $5\beta_jm$ units of the first kind, and there are at most $mv_j^2/(\beta_j\Delta)^2$ units of the second kind. By \ref{q3} and the triangle inequality in $\R^m$,
\[
a_j\le\sbar v_j+\sbar\Delta\Big(\sqrt{5\beta_j}+\frac{v_j}{\beta_j\Delta}\Big)\le\frac{2\sbar}{\beta_j}v_j+\sbar\Delta\sqrt{5\beta_j},
\]
because $1+1/\beta_j\le2/\beta_j$. By \eqref{eq:tolerances} $\sbar\sqrt{5\beta_j}=\varepsilon_j/2$.
\end{proof}

\begin{lemma}[Stability]
\label{lem:stability}
On $\mathcal G$, every hidden parameter vector with $d_h(\psi)\le\delta\Delta$ satisfies $\norm{h_{\ell,i}(\psi)-h_{\ell,i}^0}\le\frac{\sqrt m}{24}$ for all $\ell,i$, and
\begin{equation}
\max_i\norm{\phi_i(\psi)-\phi_i^0}\le\frac{\Delta\sqrt m}{24A},\qquad\max_i\norm{\phi_i(\psi)}^2\le2m .
\label{eq:stability}
\end{equation}
\end{lemma}

\begin{proof}
We show $a_j\le\varepsilon_j\Delta$ by induction on $j$. The claim holds for $j=0$. Let $a_{j-1}\le\varepsilon_{j-1}\Delta$. Then $a_{j-1}\le\frac1{24}$, and $d_h(\psi)\le\varepsilon_0\Delta\le\varepsilon_{j-1}\Delta$. \Cref{lem:onemotion} gives $v_j\le2D\varepsilon_{j-1}\Delta$ and
\[
a_j\le\frac{4\sbar D}{\beta_j}\,\varepsilon_{j-1}\Delta+\frac{\varepsilon_j}2\Delta=\varepsilon_j\Delta,
\]
since $\varepsilon_{j-1}=\varepsilon_j\beta_j/(8\sbar D)$. Since $\varepsilon_j\Delta\le\frac1{24}$, the claimed bound holds for every layer. The case $j=H$ is the first part of \eqref{eq:stability}, because the constant entry of $\phi_i$ does not change. The second part follows from $\norm{\phi_i^0}\le\sqrt{3m/2}$ and $\sqrt{3/2}+\frac1{24}<\sqrt2$.
\end{proof}

\subsection{One training step near the start}
\label{app:readout}

This section studies a step at which the hidden weights are still close to their start. We first define the readouts that fit the data, then compare the residuals with the distance to such readouts, and then bound the motion of the hidden weights. In all lemmas an initialization in $\mathcal G$ and a schedule $\pi^t$ are fixed.

\subsubsection{Averages and fitting readouts}

For numbers, vectors or matrices $u_1,\dots,u_N$ write $\avg u=\sum_i\pi_i^tu_i$ for the average with the weights of step $t$. Three averages of the residuals occur:
\begin{equation}
X_t=\avg{\norm{r^t}},\qquad s_t=\avg{\norm{r^t}^2},\qquad S_t=\sum_ip_i\norm{r_i^t}^2=2\Loss_t .
\label{eq:averages}
\end{equation}
Jensen's inequality gives $X_t^2\le s_t$. A readout $U$ fits all targets on the \emph{initial} features if $UF=Y$ with the feature matrix $F$ of \cref{lem:gram}. We define the set of these readouts, one element of the set, and the scaled distance of the current readout to the set:
\begin{equation}
\mathcal S=\{U\in\R^{k\times(m+1)}:UF=Y\},\qquad V_*=Y(F^\T F)^{-1}F^\T,\qquad \mathsf d_t=\sqrt m\,\dist_F(V_t,\mathcal S).
\label{eq:fitting}
\end{equation}

\begin{lemma}[The smallest fitting readout]
\label{lem:interp}
$V_*$ is the element of $\mathcal S$ of smallest Frobenius norm, and $\norm{V_*}_F\le A/\sqrt m$. In particular $\mathsf d_0=\sqrt m\,\norm{V_*}_F\le A$.
\end{lemma}

\begin{proof}
The matrix $F^\T F$ is invertible by \eqref{eq:gram}, and $V_*F=Y$. For $U\in\mathcal S$ we have $(U-V_*)F=0$, hence $(U-V_*)V_*^\T=0$ and $\norm U_F^2=\norm{V_*}_F^2+\norm{U-V_*}_F^2$. So $V_*$ has the smallest norm, and $\mathsf d_0=\sqrt m\norm{V_*}_F$ follows from $V_0=0$. By \eqref{eq:gram} $\norm{V_*}_F^2=\operatorname{tr}\big(Y(F^\T F)^{-1}Y^\T\big)\le\norm Y_F^2/(\kappa m)\le B^2/(\kappa m)\le A^2/m$.
\end{proof}

\subsubsection{The residuals point away from fitting readouts}

\begin{lemma}[Alignment]
\label{lem:align}
Let $d_h(\psi_t)\le\delta\Delta$, and let $U\in\mathcal S$ with $\norm U_F\le3A/\sqrt m$. Then for every example $i$ there is a vector $e$ with
\begin{equation}
(V_t-U)\phi_i^t=r_i^t+e,\qquad\norm e_\infty\le\tfrac58\Delta,\qquad\inner{r_i^t}{(V_t-U)\phi_i^t}\ge\tfrac38\norm{r_i^t}^2 .
\label{eq:align}
\end{equation}
\end{lemma}

\begin{proof}
Since $U\phi_i^0=y_i$, \cref{lem:stability} gives $\norm{U\phi_i^t-y_i}_\infty\le\norm U_F\norm{\phi_i^t-\phi_i^0}\le\Delta/8$. The prediction $q_i^t=Q_\Delta(V_t\phi_i^t)$ differs from $V_t\phi_i^t$ by at most $\Delta/2$ in every coordinate. Subtract both estimates and recall $r_i^t=q_i^t-y_i$; this proves the first two claims. The residual lies on the grid because the targets do. So \ref{q2} gives $\inner{r_i^t}{r_i^t+e}\ge\norm{r_i^t}^2-\frac58\Delta\norm{r_i^t}_1\ge\frac38\norm{r_i^t}^2$.
\end{proof}

\begin{lemma}[One step of the readout]
\label{lem:onestep}
Under the conditions of \cref{lem:align}
\begin{equation}
\norm{V_{t+1}-U}_F^2\le\norm{V_t-U}_F^2-\tfrac\eta4s_t .
\label{eq:onestep}
\end{equation}
\end{lemma}

\begin{proof}
The update \eqref{eq:readoutrule} reads $V_{t+1}=V_t-\eta\,\mathsf G$ with $\mathsf G=\avg{r^t(\phi^t)^\T}$. By Jensen's inequality and $\norm{\phi_i^t}^2\le2m$ from \eqref{eq:stability}, $\norm{\mathsf G}_F^2\le2ms_t$. By \eqref{eq:align} $\inner{\mathsf G}{V_t-U}=\avg{\inner{r^t}{(V_t-U)\phi^t}}\ge\frac38s_t$. Expand the square and use $\eta m=\alpha\le\frac14$:
\[
\norm{V_{t+1}-U}_F^2=\norm{V_t-U}_F^2-2\eta\inner{\mathsf G}{V_t-U}+\eta^2\norm{\mathsf G}_F^2\le\norm{V_t-U}_F^2-\eta\big(\tfrac34-2\alpha\big)s_t,
\]
and $\frac34-2\alpha\ge\frac14$.
\end{proof}

\subsubsection{Three consequences for a run}

The first consequence bounds the readout and the summed squared residuals.

\begin{lemma}[Energy]
\label{lem:energy}
Suppose $d_h(\psi_t)\le\delta\Delta$ for all $0\le t<T$. Then for $0\le t\le T$
\begin{equation}
\norm{V_t-V_*}_F\le\frac A{\sqrt m},\qquad\norm{V_t}_F\le\frac{2A}{\sqrt m},\qquad \alpha\sum_{j<T}s_j\le4A^2 .
\label{eq:energy}
\end{equation}
\end{lemma}

\begin{proof}
By \cref{lem:interp} we may take $U=V_*$ in \cref{lem:onestep}. Summing \eqref{eq:onestep} over the steps before $t$, starting from $V_0=0$, gives
\[
\norm{V_t-V_*}_F^2+\frac\eta4\sum_{j<t}s_j\le\norm{V_*}_F^2\le\frac{A^2}m .
\]
The first claim follows, the second follows by the triangle inequality, and the third follows with $t=T$ and $\eta=\alpha/m$.
\end{proof}

The rounded loss can rise from one step to the next. The distance $\mathsf d_t$ to the fitting readouts cannot, and the distance is comparable to the loss, as the next two lemmas show.

\begin{lemma}[Lower bound for the residuals]
\label{lem:lowerloss}
Under the hypothesis of \cref{lem:energy}, for $0\le t\le T$ with $d_h(\psi_t)\le\delta\Delta$,
\begin{equation}
\mathsf d_t^2\le\frac1\kappa\sum_i\Big(\norm{r_i^t}+\tfrac58\sqrt k\,\Delta\Big)^2 .
\label{eq:lowerloss}
\end{equation}
\end{lemma}

\begin{proof}
The matrix $V_t-(V_tF-Y)(F^\T F)^{-1}F^\T$ lies in $\mathcal S$. So $\mathsf d_t^2\le m\norm{(V_tF-Y)(F^\T F)^{-1}F^\T}_F^2\le\frac1\kappa\norm{V_tF-Y}_F^2$ by \eqref{eq:gram}. Column $i$ of $V_tF-Y$ is
\[
V_t\phi_i^0-y_i=r_i^t+\big(V_t\phi_i^t-q_i^t\big)+V_t\big(\phi_i^0-\phi_i^t\big).
\]
The first bracket has sup norm at most $\frac\Delta2$. The last term has norm at most $\frac{2A}{\sqrt m}\cdot\frac{\Delta\sqrt m}{24A}=\frac\Delta{12}$ by \eqref{eq:energy} and \eqref{eq:stability}. Both together have sup norm at most $\frac58\Delta$ and hence Euclidean norm at most $\frac58\sqrt k\,\Delta$.
\end{proof}

\begin{lemma}[Descent of the distance]
\label{lem:drift}
Put
\begin{equation}
\zbig=\frac{128}9,\qquad C_2=\max\Big\{1,\frac{2+25Nk/32}{\kappa\,\pmin}\Big\} .
\label{eq:C2}
\end{equation}
Under the hypothesis of \cref{lem:energy}, for $0\le t<T$ and all $i$,
\begin{equation}
\mathsf d_{t+1}^2\le \mathsf d_t^2-\frac\alpha4s_t,\qquad \norm{r_i^t}^2\le\zbig\,\mathsf d_t^2,\qquad S_t>0\ \Longrightarrow\ \mathsf d_t^2\le C_2S_t .
\label{eq:drift}
\end{equation}
\end{lemma}

So every step with a nonzero weighted residual brings the readout closer to an exact fit, as long as the hidden weights stay near their start.

\begin{proof}
Let $U_t$ be the point of $\mathcal S$ closest to $V_t$. By \eqref{eq:energy} $\norm{U_t}_F\le\norm{V_t}_F+\norm{V_t-V_*}_F\le3A/\sqrt m$, so \cref{lem:align,lem:onestep} apply with $U=U_t$.

\emph{First part.} The left side of \eqref{eq:onestep} is at least $\mathsf d_{t+1}^2/m$, and $\norm{V_t-U_t}_F^2=\mathsf d_t^2/m$. Multiply by $m$.

\emph{Second part.} By \eqref{eq:align}, the Cauchy--Schwarz inequality and $\norm{\phi_i^t}\le\sqrt{2m}$, $\frac38\norm{r_i^t}^2\le\norm{r_i^t}\,\norm{V_t-U_t}_F\sqrt{2m}=\sqrt2\,\norm{r_i^t}\,\mathsf d_t$. Hence $\norm{r_i^t}\le\frac{8\sqrt2}3\mathsf d_t$, and the square of the factor is $\zbig$.

\emph{Third part.} Let $S_t>0$. Then $\sum_i\norm{r_i^t}^2\le S_t/\pmin$, and $\Delta^2\le S_t/\pmin$ by \ref{q2}. By \cref{lem:lowerloss} and $(u+v)^2\le2u^2+2v^2$,
\[
\mathsf d_t^2\le\frac1\kappa\Big(2\sum_i\norm{r_i^t}^2+2Nk\cdot\frac{25}{64}\Delta^2\Big)\le\frac1{\kappa\,\pmin}\Big(2+\frac{25Nk}{32}\Big)S_t .\qedhere
\]
\end{proof}

\subsubsection{The hidden weights move at most in proportion to the residuals}

\begin{lemma}[Hidden motion]
\label{lem:motion}
Put
\begin{equation}
C_h=2AR_x\sqrt H\,\sbar\,(9\sbar)^{H-1} .
\label{eq:Ch}
\end{equation}
Under the hypothesis of \cref{lem:energy}, for $0\le t<T$,
\[
\norm{\psi_{t+1}-\psi_t}\le\frac{C_h}m\,\alpha X_t .
\]
With $L_T=\alpha\sum_{t<T}X_t$ therefore $d_h(\psi_T)\le\frac{C_h}mL_T$.
\end{lemma}

A bound on $L_T$ that does not depend on the spacing therefore gives the width condition $m\ge C/\Delta$.

\begin{proof}
Consider one example $i$ with residual $r$, and let $\delta_{\ell,i}$ be its backpropagated signals.

\emph{The signals.} The signal of the last hidden layer is $\delta_{H,i}=D_{H,i}\bar V_t^\T r$. The entries of $D_{H,i}$ have absolute value at most $\sbar$, so $\norm{\delta_{H,i}}\le2\sbar A\norm r/\sqrt m$ by \eqref{eq:energy}. For $\ell<H$ we have $\delta_{\ell,i}=D_{\ell,i}W_{\ell+1}^\T\delta_{\ell+1,i}$. The matrix $W_{\ell+1}$ with $\ell+1\ge2$ has operator norm at most $8+\delta\Delta\le9$ by \eqref{eq:gram}. So every further layer multiplies the norm by at most $9\sbar$, and $\norm{\delta_{\ell,i}}\le2\sbar A(9\sbar)^{H-1}\norm r/\sqrt m$ for all $\ell$.

\emph{The gradients.} The gradient for $(W_\ell,b_\ell)$ is the outer product of $\delta_{\ell,i}$ with the input of layer $\ell$, extended by the entry one. The norm of the extended input is at most $R_x$ for $\ell=1$ and at most $2\sqrt m$ for $\ell\ge2$ by \eqref{eq:gram} and \cref{lem:stability}, and both are at most $R_x\sqrt m$ since $R_x\ge2$. The gradient of all $H$ layers together has norm at most $\sqrt H\cdot2\sbar A(9\sbar)^{H-1}R_x\norm r=C_h\norm r$.

\emph{The step.} Average over the minibatch and multiply by $\eta=\alpha/m$. The last claim follows by summation.
\end{proof}
\subsection{Path length of weighted projections (\cref{thm:path})}
\label{app:path}

We first treat words of single projections and then pass to weights and perturbations. The order is as follows: the path length of a word is the norm of a pushed point (\cref{lem:dual}); the geometry of one additional vector (\cref{lem:onemore}); a family of numbers $r_S$ and their properties (\cref{lem:budget}); a bounded region that contains every pushed point (\cref{prop:region}); weights (\cref{lem:weights}); the three parts of the theorem.

\subsubsection{Words and pushed points}

Let $a_1,\dots,a_n$ be linearly independent unit vectors in a Euclidean space, with Gram matrix $G$ and $\nu=\sqrt{\det G}$. Let
\[
P_i=I-a_ia_i^\T
\]
be the orthogonal projection that removes the component along $a_i$. A \emph{word} is a finite list $i_1,\dots,i_T$ of indices from $\{1,\dots,n\}$. For a start $x$ the word produces the points $x^{(0)}=x$ and $x^{(t)}=P_{i_t}x^{(t-1)}$. Step $t$ moves the point by $\norm{x^{(t-1)}-P_{i_t}x^{(t-1)}}=\abs{a_{i_t}^\T x^{(t-1)}}$. The \emph{path length} of the word is the sum of these distances,
\begin{equation}
\ell(x)=\sum_{t=1}^T\abs{a_{i_t}^\T x^{(t-1)}}=\sum_{t=1}^T\abs{a_{i_t}^\T P_{i_{t-1}}\cdots P_{i_1}x} .
\label{eq:wordlength}
\end{equation}
For an index $i$, a number $u\in[-1,1]$ and a vector $\mathsf v$ we define the \emph{update}
\begin{equation}
\mathsf v^+=P_i\mathsf v+u\,a_i .
\label{eq:dual}
\end{equation}
The update first removes the component of $\mathsf v$ along $a_i$ and then pushes the point along $a_i$ by the distance $\abs u\le1$. A point is \emph{reachable} if finitely many updates, with arbitrary indices and arbitrary numbers $u\in[-1,1]$, lead from $\mathsf v=0$ to the point.

\begin{lemma}[Dual form]
\label{lem:dual}
Fix a word $i_1,\dots,i_T$. Then $\sup_{\norm x\le1}\ell(x)$ equals the largest norm of a point that is reached from $\mathsf v=0$ by $T$ updates with the indices $i_T,i_{T-1},\dots,i_1$, in this order. In particular $\ell(x)\le\norm x\,\sup\{\norm{\mathsf v}:\mathsf v\text{ reachable}\}$.
\end{lemma}

\begin{proof}
For real $s$ we have $\abs s=\max_{\abs u\le1}us$. Insert this formula with a separate number $u_t$ into each term of \eqref{eq:wordlength}. The matrices $P_i$ are symmetric, so moving them to the other side of the inner product reverses their order:
\[
\ell(x)=\max_{\abs{u_1},\dots,\abs{u_T}\le1}\inner x{\mathsf v(u)},\qquad \mathsf v(u)=\sum_{t=1}^TP_{i_1}\cdots P_{i_{t-1}}u_ta_{i_t} .
\]
The supremum of $\inner x{\mathsf v(u)}$ over $\norm x\le1$ is $\norm{\mathsf v(u)}$. It remains to recognize $\mathsf v(u)$. Define $\mathsf v_{T+1}=0$ and $\mathsf v_t=P_{i_t}\mathsf v_{t+1}+u_ta_{i_t}$ for $t=T,\dots,1$; these are updates \eqref{eq:dual} with the indices $i_T,\dots,i_1$. Inserting the recursion into itself gives $\mathsf v_1=u_1a_{i_1}+P_{i_1}u_2a_{i_2}+P_{i_1}P_{i_2}u_3a_{i_3}+\dots=\mathsf v(u)$. The last claim follows since $\ell(x)=\norm x\,\ell(x/\norm x)$ for $x\ne0$.
\end{proof}

So a bound on the norm of all reachable points is a bound on the path length of all words.

\subsubsection{The geometry of one additional vector}

For a set $S\subseteq\{1,\dots,n\}$ let
\[
V_S=\Span\{a_j:j\in S\},\qquad \Pi_S=\text{orthogonal projection onto }V_S,\qquad \nu_S=\text{volume spanned by }\{a_j:j\in S\},
\]
that is, $\nu_S^2=\det(\mathsf A^\T\mathsf A)$ for the matrix $\mathsf A$ with the columns $a_j$, $j\in S$. For the empty set $V_\emptyset=\{0\}$, $\Pi_\emptyset=0$ and $\nu_\emptyset=1$. The distance of $\mathsf v$ to $V_S$ is $\dist(\mathsf v,V_S)=\norm{\mathsf v-\Pi_S\mathsf v}$, and $\dist(\mathsf v,V_\emptyset)=\norm{\mathsf v}$. For $i\notin S$ define
\begin{equation}
S'=S\cup\{i\},\qquad\varsigma=\dist(a_i,V_S),\qquad\vartheta=\sqrt{1-\varsigma^2} .
\label{eq:sine}
\end{equation}
The number $\varsigma$ is the sine and $\vartheta$ is the cosine of the angle between $a_i$ and $V_S$. Linear independence gives $\varsigma>0$, and $\varsigma\le\norm{a_i}=1$.

\begin{lemma}[One additional vector]
\label{lem:onemore}
Let $i\notin S$, and let $S',\varsigma,\vartheta$ be as in \eqref{eq:sine}.
\begin{enumerate}[label=(\alph*)]
\item \emph{Base times height:} $\nu_{S'}=\varsigma\,\nu_S$.
\item There are a unit vector $\mathsf e\in V_{S'}$ and a vector $b\in V_{S'}$ with $\norm b\le1$ and $b^\T a_i=0$ such that $\mathsf e=\varsigma a_i+\vartheta b$ and, for every vector $\mathsf v$,
\[
\dist(\mathsf v,V_S)^2=\dist(\mathsf v,V_{S'})^2+(\mathsf e^\T\mathsf v)^2 .
\]
\item For the vector $b$ of (b) and every vector $\mathsf v$,
\[
(b^\T\mathsf v)^2+\dist(\mathsf v,V_{S'})^2\le\dist(\mathsf v,V_{\{i\}})^2 .
\]
\end{enumerate}
\end{lemma}

\begin{proof}
\emph{(a)} For $S=\emptyset$ both sides are one. Otherwise the Schur complement formula for the determinant gives
\[
\nu_{S'}^2=\det\begin{pmatrix}\mathsf A^\T\mathsf A&\mathsf A^\T a_i\\ a_i^\T\mathsf A&1\end{pmatrix}
=\nu_S^2\,\big(1-a_i^\T\mathsf A(\mathsf A^\T\mathsf A)^{-1}\mathsf A^\T a_i\big).
\]
The matrix $\mathsf A(\mathsf A^\T\mathsf A)^{-1}\mathsf A^\T$ is $\Pi_S$, so the bracket is $1-\norm{\Pi_Sa_i}^2=\norm{a_i-\Pi_Sa_i}^2=\varsigma^2$.

\emph{(b)} Put $\mathsf e=(a_i-\Pi_Sa_i)/\varsigma$. This unit vector lies in $V_{S'}$, is orthogonal to $V_S$, and satisfies $a_i^\T\mathsf e=\norm{a_i-\Pi_Sa_i}^2/\varsigma=\varsigma$. An orthonormal basis of $V_S$ together with $\mathsf e$ is an orthonormal basis of $V_{S'}$, so $\Pi_{S'}=\Pi_S+\mathsf e\mathsf e^\T$ and
\[
\mathsf v-\Pi_S\mathsf v=(\mathsf e^\T\mathsf v)\,\mathsf e+(\mathsf v-\Pi_{S'}\mathsf v).
\]
The first term lies in $V_{S'}$ and the second is orthogonal to $V_{S'}$. Pythagoras gives the formula for the distances. The vector $\mathsf e-\varsigma a_i\in V_{S'}$ is orthogonal to $a_i$ and has the squared length $1-\varsigma^2=\vartheta^2$. If $\vartheta>0$, put $b=(\mathsf e-\varsigma a_i)/\vartheta$, and if $\vartheta=0$, put $b=0$.

\emph{(c)} Let $\mathsf m=P_i\mathsf v=\mathsf v-(a_i^\T\mathsf v)\,a_i$. The vector $\mathsf m$ is the component of $\mathsf v$ orthogonal to $a_i$, so $\norm{\mathsf m}=\dist(\mathsf v,V_{\{i\}})$. Since $\Pi_{S'}a_i=a_i$, the multiple of $a_i$ cancels in
\[
\mathsf m-\Pi_{S'}\mathsf m=\mathsf v-\Pi_{S'}\mathsf v,\qquad\text{so}\qquad\norm{\mathsf m}^2=\norm{\Pi_{S'}\mathsf m}^2+\dist(\mathsf v,V_{S'})^2 .
\]
Since $b^\T a_i=0$ and $b\in V_{S'}$, we have $b^\T\mathsf v=b^\T\mathsf m=b^\T\Pi_{S'}\mathsf m$, and the Cauchy--Schwarz inequality with $\norm b\le1$ gives $(b^\T\mathsf v)^2\le\norm{\Pi_{S'}\mathsf m}^2$.
\end{proof}

The next lemma describes what one update does to the distances.

\begin{lemma}[One update]
\label{lem:update}
Let $\mathsf v^+=P_i\mathsf v+u\,a_i$ with $\abs u\le1$.
\begin{enumerate}[label=(\alph*)]
\item If $i\in S$, then $\dist(\mathsf v^+,V_S)=\dist(\mathsf v,V_S)$.
\item If $i\notin S$, then, with $S',\varsigma,\vartheta$ from \eqref{eq:sine} and $b$ from \cref{lem:onemore}(b),
\[
\dist(\mathsf v^+,V_S)^2=\dist(\mathsf v,V_{S'})^2+(\varsigma u+\vartheta\,b^\T\mathsf v)^2 .
\]
\end{enumerate}
\end{lemma}

\begin{proof}
We have $\mathsf v^+-\mathsf v=(u-a_i^\T\mathsf v)\,a_i$. A shift by a multiple of $a_i$ does not change the distance to a space that contains $a_i$. So (a) holds, and $\dist(\mathsf v^+,V_{S'})=\dist(\mathsf v,V_{S'})$ in (b). Moreover $a_i^\T\mathsf v^+=u$, because $a_i^\T P_i=0$, and $b^\T\mathsf v^+=b^\T\mathsf v$, because $b^\T a_i=0$. Hence $\mathsf e^\T\mathsf v^+=\varsigma u+\vartheta\,b^\T\mathsf v$. Insert both facts into the formula of \cref{lem:onemore}(b) for $\mathsf v^+$.
\end{proof}

\subsubsection{The numbers \texorpdfstring{$r_S$}{r\_S}}

Fix a real number $y>1$. For every set $S\subseteq\{1,\dots,n\}$ define
\begin{equation}
r_S=\frac{y^{\abs S}-\nu_S^2}{(y-1)\,\nu_S^2},\qquad r_*=r_{\{1,\dots,n\}}=\frac{y^n-\nu^2}{(y-1)\,\nu^2} .
\label{eq:budget}
\end{equation}

\begin{lemma}[Properties of $r_S$]
\label{lem:budget}
Let $i\notin S$, and let $S',\varsigma,\vartheta$ be as in \eqref{eq:sine}.
\begin{enumerate}[label=(\alph*)]
\item $r_\emptyset=0$, $r_{\{i\}}=1$, and $r_S\ge0$.
\item $\displaystyle\varsigma^2\,(r_{S'}-1)=y\,r_S+\frac y{y-1}\,\vartheta^2$.
\item $r_{S'}\ge1$ and $\varsigma\sqrt{r_{S'}-1}\ge\sqrt{r_S}+\vartheta$.
\item $r_S\le r_*$.
\end{enumerate}
\end{lemma}

\begin{proof}
\emph{(a)} The first two values follow from $\nu_\emptyset=1$ and $\nu_{\{i\}}=\norm{a_i}=1$. By \cref{lem:onemore}(a) every volume $\nu_S$ is a product of numbers $\varsigma\le1$, so $\nu_S^2\le1\le y^{\abs S}$.

\emph{(b)} Insert $\abs{S'}=\abs S+1$ and $\nu_{S'}=\varsigma\nu_S$ into \eqref{eq:budget}:
\[
\varsigma^2r_{S'}-\varsigma^2=\frac{y^{\abs S+1}-\varsigma^2\nu_S^2}{(y-1)\nu_S^2}-\varsigma^2=\frac{y^{\abs S+1}}{(y-1)\nu_S^2}-\frac{y\,\varsigma^2}{y-1} .
\]
The right side of the claim is, with $\vartheta^2=1-\varsigma^2$,
\[
y\,r_S+\frac{y\,(1-\varsigma^2)}{y-1}=\frac{y^{\abs S+1}-y\,\nu_S^2}{(y-1)\nu_S^2}+\frac y{y-1}-\frac{y\,\varsigma^2}{y-1}=\frac{y^{\abs S+1}}{(y-1)\nu_S^2}-\frac{y\,\varsigma^2}{y-1} .
\]

\emph{(c)} The right side of (b) is nonnegative, so $r_{S'}\ge1$. The weights $\frac1y$ and $\frac{y-1}y$ are positive and add up to one. Since the square is convex,
\[
\big(\sqrt{r_S}+\vartheta\big)^2=\Big(\frac1y\cdot y\sqrt{r_S}+\frac{y-1}y\cdot\frac{y\,\vartheta}{y-1}\Big)^2\le\frac1y\,y^2r_S+\frac{y-1}y\cdot\frac{y^2\vartheta^2}{(y-1)^2}=y\,r_S+\frac y{y-1}\,\vartheta^2 .
\]
By (b) the right side is $\varsigma^2(r_{S'}-1)$. Take square roots.

\emph{(d)} By (c) and $\varsigma\le1$ we have $r_{S'}\ge1+r_S$. So $r_S$ grows with every added vector, and the full set has the largest value.
\end{proof}

Property (b) explains the definition: starting from $r_\emptyset=0$, the numbers \eqref{eq:budget} are the only solution of the recursion (b).

\subsubsection{A region that contains every reachable point}

\begin{proposition}[Bounded region]
\label{prop:region}
For every $y>1$, every reachable point $\mathsf v$ satisfies
\begin{equation}
\dist(\mathsf v,V_S)^2\le r_*-r_S\qquad\text{for every }S\subseteq\{1,\dots,n\}.
\label{eq:invariant}
\end{equation}
In particular $\norm{\mathsf v}\le\sqrt{r_*}$.
\end{proposition}

\begin{proof}
We use induction over the number of updates. The start $\mathsf v=0$ satisfies \eqref{eq:invariant}, because $r_S\le r_*$ by \cref{lem:budget}(d). Suppose that $\mathsf v$ satisfies \eqref{eq:invariant} for all sets, and let $\mathsf v^+=P_i\mathsf v+u\,a_i$ with $\abs u\le1$. Fix a set $S$.

\emph{Case $i\in S$.} By \cref{lem:update}(a) the distance to $V_S$ does not change.

\emph{Case $i\notin S$.} Let $S',\varsigma,\vartheta,b$ be as in \cref{lem:onemore}, and put $\varrho=\dist(\mathsf v,V_{S'})$. The induction hypothesis for the set $\{i\}$, with $r_{\{i\}}=1$, and the one for the set $S'$ say
\begin{equation}
\dist(\mathsf v,V_{\{i\}})^2\le r_*-1,\qquad\varrho^2\le r_*-r_{S'} .
\label{eq:twohyp}
\end{equation}
By \cref{lem:onemore}(c) the first inequality gives $(b^\T\mathsf v)^2+\varrho^2\le r_*-1$. So the number $\mathsf x=\sqrt{r_*-1-\varrho^2}$ is well defined, and $\abs{b^\T\mathsf v}\le\mathsf x$. \Cref{lem:update}(b) and $\abs u\le1$ give
\begin{equation}
\dist(\mathsf v^+,V_S)^2\le\varrho^2+(\varsigma+\vartheta\,\mathsf x)^2 .
\label{eq:afterpush}
\end{equation}
The second inequality in \eqref{eq:twohyp} gives $\mathsf x^2\ge r_{S'}-1$, and \cref{lem:budget}(c) then gives $\varsigma\,\mathsf x\ge\sqrt{r_S}+\vartheta$. Since $\varsigma^2+\vartheta^2=1$,
\[
\mathsf x^2+1-(\varsigma+\vartheta\,\mathsf x)^2=(\varsigma\,\mathsf x-\vartheta)^2\ge r_S .
\]
Insert $(\varsigma+\vartheta\mathsf x)^2\le\mathsf x^2+1-r_S$ into \eqref{eq:afterpush}. The right side becomes at most $\varrho^2+\mathsf x^2+1-r_S=r_*-r_S$, which is \eqref{eq:invariant} for $\mathsf v^+$. The last claim is \eqref{eq:invariant} for $S=\emptyset$, since $V_\emptyset=\{0\}$ and $r_\emptyset=0$.
\end{proof}

\begin{corollary}[Words of single projections]
\label{cor:words}
Every word satisfies $\ell(x)\le K_n(\nu)\,\norm x$ for every $x$, with $K_n(\nu)$ from \eqref{eq:Kn}.
\end{corollary}

\begin{proof}
\Cref{lem:dual} and \cref{prop:region} give $\ell(x)\le\sqrt{r_*}\,\norm x$ for every $y>1$. The left side does not depend on $y$. By \eqref{eq:budget} the infimum of $\sqrt{r_*}$ over $y>1$ is $K_n(\nu)$.
\end{proof}

\subsubsection{Weights and proof of part (i)}

\begin{lemma}[Weights]
\label{lem:weights}
Let $w_i^t\ge0$ with $\sum_iw_i^t\le1$ be given numbers, and let $x_{t+1}=\big(I-\sum_iw_i^ta_ia_i^\T\big)x_t$ for $t<T$. Then $\sum_{t<T}\sum_iw_i^t\abs{a_i^\T x_t}\le K_n(\nu)\norm{x_0}$.
\end{lemma}

\begin{proof}
Define random points by $\Xi_0=x_0$ and, independently for each $t$, $\Xi_{t+1}=P_i\Xi_t$ with probability $w_i^t$ and $\Xi_{t+1}=\Xi_t$ with the remaining probability $1-\sum_iw_i^t$. The expectation satisfies $\E\Xi_{t+1}=\big(I-\sum_iw_i^ta_ia_i^\T\big)\E\Xi_t$, hence $\E\Xi_t=x_t$. Every realization follows a word with idle steps, so by \cref{cor:words} its length is at most $K_n(\nu)\norm{x_0}$. Given $\Xi_t$, the expected length of step $t$ is $\sum_iw_i^t\abs{a_i^\T\Xi_t}$. Therefore
\[
\sum_{t<T}\sum_iw_i^t\abs{a_i^\T x_t}=\sum_{t<T}\sum_iw_i^t\abs{\E\,a_i^\T\Xi_t}\le\E\sum_{t<T}\sum_iw_i^t\abs{a_i^\T\Xi_t}\le K_n(\nu)\norm{x_0} .\qedhere
\]
\end{proof}

\begin{proof}[Proof of \cref{thm:path}(i)]
Fix the realized weights; they may have been chosen from the iterates. For fixed weights the recursion \eqref{eq:recursion} is linear in $x_0$ and in the perturbations. So $x_t$ is the sum of the unperturbed path that starts at time $0$ in $x_0$ and, for each $j<t$, of the unperturbed path that starts at time $j+1$ in $z_j$. By \cref{lem:weights} these paths contribute at most $K_n(\nu)\norm{x_0}$ and $K_n(\nu)\norm{z_j}$ to the left side of \eqref{eq:path}. The triangle inequality proves \eqref{eq:path}.

It remains to prove $K_n(\nu)\le\sqrt{en}/\nu$. For $n=1$ we have $\nu=1$ and $K_1(1)=1$. For $n\ge2$ take $y=n/(n-1)$ in \eqref{eq:Kn}. The square of the constant is less than $\frac{y^n}{(y-1)\nu^2}=\frac n{\nu^2}\big(1+\frac1{n-1}\big)^{n-1}<\frac{en}{\nu^2}$.
\end{proof}

\subsubsection{Sharpness: proof of part (ii)}

We construct vectors that form a chain: each new vector leans against the farthest point that the earlier ones can reach. Let $n\ge2$ and $0<\nu\le1$. The function $y\mapsto y^{n-1}(n-(n-1)y)$ has the derivative $n(n-1)y^{n-2}(1-y)$, so it decreases from one to zero on $[1,\frac n{n-1}]$. Let $y$ be the point of this interval at which the function equals $\nu^2$. For $1\le j\le n$ define
\begin{equation}
\mu_j=y^{j-1}\big(j-(j-1)y\big).
\label{eq:mu}
\end{equation}
Then $\mu_1=1$, $\mu_n=\nu^2$ and
\begin{equation}
\mu_j-\mu_{j+1}=j\,y^{j-1}(y-1)^2\ \ge\ 0 ,
\label{eq:mudrop}
\end{equation}
so all $\mu_j$ are positive. Define
\[
\varsigma_j=\sqrt{\mu_{j+1}/\mu_j}\in(0,1],\qquad\vartheta_j=\sqrt{1-\varsigma_j^2}\qquad(1\le j<n).
\]
Let $e_1,\dots,e_n$ be orthonormal vectors. Define vectors $a_j$ and points $p_j$ by $a_1=p_1=e_1$ and, for $1\le j<n$,
\begin{equation}
a_{j+1}=-\vartheta_j\frac{p_j}{\norm{p_j}}+\varsigma_je_{j+1},\qquad p_{j+1}=p_j+\frac{1+\vartheta_j\norm{p_j}}{\varsigma_j}\,e_{j+1} .
\label{eq:chain}
\end{equation}
Both $a_j$ and $p_j$ lie in $\Span\{e_1,\dots,e_j\}=\Span\{a_1,\dots,a_j\}$, and all $a_j$ are unit vectors.

\begin{lemma}[The chain]
\label{lem:chain}
The vectors \eqref{eq:chain} span the volume $\nu$, and $\norm{p_n}\ge K_n(\nu)$.
\end{lemma}

\begin{proof}
The distance of $a_{j+1}$ to $\Span\{a_1,\dots,a_j\}$ is $\varsigma_j$. By \cref{lem:onemore}(a) the volume is $\prod_{j<n}\varsigma_j=\sqrt{\mu_n/\mu_1}=\nu$. Next we show
\[
\mu_j\norm{p_j}^2=j\,y^{j-1}\qquad(1\le j\le n)
\]
by induction. The claim holds for $j=1$. By \eqref{eq:chain}, $\varsigma_j^2\norm{p_{j+1}}^2=\varsigma_j^2\norm{p_j}^2+(1+\vartheta_j\norm{p_j})^2=\norm{p_j}^2+1+2\vartheta_j\norm{p_j}$. Multiply by $\mu_j$ and use $\mu_j\varsigma_j^2=\mu_{j+1}$, $\mu_j\vartheta_j^2=\mu_j-\mu_{j+1}$, \eqref{eq:mudrop} and the claim for $j$:
\begin{align*}
\mu_{j+1}\norm{p_{j+1}}^2&=\mu_j\norm{p_j}^2+\mu_j+2\sqrt{\mu_j-\mu_{j+1}}\,\sqrt{\mu_j\norm{p_j}^2}\\
&=y^{j-1}\big(j+j-(j-1)y+2j(y-1)\big)=(j+1)\,y^j .
\end{align*}
For $j=n$ this gives $\norm{p_n}^2=n\,y^{n-1}/\nu^2$. If $\nu<1$, then $y>1$, and the equation $\nu^2=y^{n-1}(n-(n-1)y)$ means $y^n-\nu^2=n\,y^{n-1}(y-1)$. So $\norm{p_n}^2=\frac{y^n-\nu^2}{(y-1)\nu^2}$ is one of the values over which \eqref{eq:Kn} takes the infimum. If $\nu=1$, then $y=1$ and $\norm{p_n}^2=n$, which is the limit of the values in \eqref{eq:Kn} for $\nu=1$ and $y\downarrow1$.
\end{proof}

\begin{lemma}[The point $p_n$ can be approached]
\label{lem:approach}
Let $1\le j\le n$. From every point $\mathsf v$, finitely many updates \eqref{eq:dual} with the vectors $a_1,\dots,a_j$ of \eqref{eq:chain} lead to points whose coordinates along $e_1,\dots,e_j$ are arbitrarily close to those of $p_j$. The coordinates along $e_{j+1},\dots,e_n$ do not change.
\end{lemma}

\begin{proof}
The last claim holds because $a_1,\dots,a_j\in\Span\{e_1,\dots,e_j\}$. The first claim is shown by induction. For $j=1$ one update with $a_1=e_1$ and $u=1$ sets the first coordinate to one. Let the claim hold for some $j<n$. Let $w$ be the coordinate of the current point along $e_{j+1}$, and suppose first that the coordinates along $e_1,\dots,e_j$ equal those of $p_j$. Then $a_{j+1}^\T\mathsf v=\varsigma_jw-\vartheta_j\norm{p_j}$, and the update with $a_{j+1}$ and $u=1$ replaces $w$ by
\[
w+\varsigma_j\big(1+\vartheta_j\norm{p_j}-\varsigma_jw\big)=(1-\varsigma_j^2)\,w+\varsigma_j^2\,\bar w,\qquad\bar w=\frac{1+\vartheta_j\norm{p_j}}{\varsigma_j} .
\]
The number $\bar w$ is the coordinate of $p_{j+1}$ along $e_{j+1}$, and the distance $\abs{w-\bar w}$ shrinks by the factor $1-\varsigma_j^2<1$. Now repeat two moves: steer the first $j$ coordinates close to those of $p_j$, which is possible by the induction hypothesis and leaves $w$ unchanged, and then update with $a_{j+1}$ and $u=1$. An error in the first $j$ coordinates changes the new value of $w$ by at most $\varsigma_j\vartheta_j$ times the error. So $w$ comes arbitrarily close to $\bar w$. A last move of the first $j$ coordinates completes the induction.
\end{proof}

\begin{proof}[Proof of \cref{thm:path}(ii)]
For $n=1$ we have $\nu=1$, and one projection of $x=a_1$ has the length $1=K_1(1)$. Let $n\ge2$ and take the vectors \eqref{eq:chain}, which span the volume $\nu$ by \cref{lem:chain}. By \cref{lem:approach} for $j=n$ there are reachable points with a norm arbitrarily close to $\norm{p_n}\ge K_n(\nu)$. By \cref{lem:dual} there are words and starts $x$ with $\ell(x)\ge(K_n(\nu)-\epsilon)\norm x$ for every $\epsilon>0$. The path length of a word is the left side of \eqref{eq:path} for weights in $\{0,1\}$ and $z_t=0$, so \eqref{eq:path} fails for every smaller constant. By part (i) then $K_n(\nu)=\norm{p_n}$. Hence $K_n(1)=\sqrt n$. For $n=2$ the equation $y(2-y)=\nu^2$ has the solution $y=1+\sqrt{1-\nu^2}$, and $K_2(\nu)^2=2y/\nu^2$.
\end{proof}

\subsubsection{Well-conditioned normals: proof of part (iii)}

Well-conditioned vectors can still act as a chain if every link of the chain consists of many vectors. Let $q$ be a power of two, and let $\mathsf H$ be a symmetric orthogonal $q\times q$ matrix with entries $\pm1/\sqrt q$, a tensor power of the normalized $2\times2$ Hadamard matrix. Let $0<\delta_0<\frac12$ and $L\ge1$. Define the numbers
\[
\omega_0=1,\qquad\omega_j^2=1-\frac{\delta_0^2}{\omega_{j-1}^2}\qquad(1\le j\le L).
\]
By induction $\omega_j^2\in[\frac12,1]$, because $1-2\delta_0^2\ge\frac12$. Let $e_{ji}$, $0\le j\le L$, $1\le i\le q$, be orthonormal vectors, and define $q(L+1)$ vectors in $L+1$ blocks by
\begin{equation}
a_{0i}=e_{0i},\qquad a_{ji}=\omega_je_{ji}+\frac{\delta_0}{\omega_{j-1}}\sum_{l=1}^q\mathsf H_{li}\,e_{j-1,l}\qquad(1\le j\le L).
\label{eq:blocks}
\end{equation}

\begin{lemma}[A chain of blocks]
\label{lem:blocks}
The vectors \eqref{eq:blocks} are unit vectors, and the spectrum of their Gram matrix lies in $[1-2\delta_0,1+2\delta_0]$.
\end{lemma}

\begin{proof}
Since $\mathsf H$ is orthogonal, $\inner{a_{ji}}{a_{ji'}}=\big(\omega_j^2+\delta_0^2/\omega_{j-1}^2\big)\ind\{i=i'\}=\ind\{i=i'\}$. For neighboring blocks $\inner{a_{ji}}{a_{j-1,l}}=\frac{\delta_0}{\omega_{j-1}}\mathsf H_{li}\,\omega_{j-1}=\delta_0\mathsf H_{li}$, and vectors of blocks that are not neighbors are orthogonal. So the Gram matrix is $I$ plus a block tridiagonal matrix with the blocks $\delta_0\mathsf H$ and $\delta_0\mathsf H^\T$ next to the diagonal. Each of the two off-diagonal parts has operator norm at most $\delta_0$.
\end{proof}

\begin{lemma}[Reachable boxes]
\label{lem:box}
Put $\varrho_l=(\delta_0\sqrt q)^l$, let $\mathsf v_{li}$ be the coordinate of $\mathsf v$ along $e_{li}$, and let $0\le j\le L$. From every point, updates \eqref{eq:dual} with the vectors of the blocks $0,\dots,j$ lead arbitrarily close to every prescribed values of the coordinates of these blocks with $\abs{\mathsf v_{li}}\le\varrho_l$ for $0\le l\le j$. The coordinates of later blocks do not change.
\end{lemma}

\begin{proof}
The last claim holds because the vectors of the blocks $0,\dots,j$ have no component in later blocks. The first claim is shown by induction. For $j=0$ the update with $a_{0i}=e_{0i}$ replaces the coordinate $\mathsf v_{0i}$ by an arbitrary $u\in[-1,1]$. Let the claim hold for $j-1$, and fix a target value $s$ with $\abs s\le\varrho_j$ for one coordinate $\mathsf v_{ji}$. The induction hypothesis allows us to steer the coordinates of block $j-1$ arbitrarily close to values with
\[
\frac{\delta_0}{\omega_{j-1}}\sum_l\mathsf H_{li}\mathsf v_{j-1,l}=-\omega_js .
\]
Such values exist in the box: for $\abs{\mathsf v_{j-1,l}}\le\varrho_{j-1}$ the left side ranges over an interval of radius $\delta_0\sqrt q\,\varrho_{j-1}/\omega_{j-1}\ge\varrho_j\ge\omega_j\abs s$. Then $a_{ji}^\T\mathsf v=\omega_j(\mathsf v_{ji}-s)$, and the update with $a_{ji}$ and $u=0$ replaces $\mathsf v_{ji}$ by $(1-\omega_j^2)\mathsf v_{ji}+\omega_j^2s$ and changes no other coordinate of block $j$. Repeat the two moves. The distance to $s$ shrinks at least by the factor $1-\omega_j^2\le\frac12$ each time, up to the small error of the first move. Treat the coordinates of block $j$ one after the other, and finally steer the earlier blocks to their prescribed values.
\end{proof}

\begin{proof}[Proof of \cref{thm:path}(iii)]
\emph{Upper bound.} The $n$ eigenvalues of $G$ are at least $c$ and add up to the trace $n$, so the largest one is at least one, and $\nu^2=\det G\ge c^{n-1}$. Insert this into \eqref{eq:Kn}.

\emph{Lower bound.} Given $0<c<1$ take $\delta_0=(1-c)/2$, a fixed power of two $q$ with $\delta_0\sqrt q\ge2$, and $L=\lfloor n/q\rfloor-1$, which is at least one for large $n$. Take the vectors \eqref{eq:blocks}, and if $q$ does not divide $n$, add unit vectors that are orthogonal to all others. By \cref{lem:blocks} $cI_n\preceq G\preceq(2-c)I_n$. By \cref{lem:box} there are reachable points with a norm arbitrarily close to $\varrho_L=(\delta_0\sqrt q)^L\ge2^L$. By \cref{lem:dual} there are words whose path length is at least $2^L\norm x$ up to an arbitrarily small error, and $2^L\ge e^{c'n}$ for some $c'>0$ and all large $n$.
\end{proof}

\subsection{Travel of the hidden weights (\cref{thm:travel})}
\label{app:travel}

By \cref{lem:motion} the hidden weights stay near their start if the summed residual length $L_T$ is bounded. We now show that every output coordinate of the readout follows a path of weighted projections, so that \cref{thm:path} bounds $L_T$.

\subsubsection{One output coordinate is a path of weighted projections}

Let
\begin{equation}
e_i=\frac{\phi_i^0}{\sqrt m},\qquad a_i=\frac{e_i}{\norm{e_i}}\qquad(1\le i\le N)
\label{eq:units}
\end{equation}
be the scaled initial features and their unit vectors. By \eqref{eq:gram} $\kappa\le\norm{e_i}^2\le\frac32$, and the Gram matrix of $a_1,\dots,a_N$ is at least $\frac{2\kappa}3I_N$. For an output coordinate $j\in\{1,\dots,k\}$ let $r_{ij}^t$ be the $j$-th entry of $r_i^t$, and let
\begin{equation}
x_t=\sqrt m\,\big((V_t-V_*)_{j,:}\big)^\T
\label{eq:xt}
\end{equation}
be the scaled difference between row $j$ of the readout and row $j$ of $V_*$.

\begin{lemma}[Projection recursion]
\label{lem:coordinate}
On $\mathcal G$ suppose $d_h(\psi_t)\le\delta\Delta$ for all $0\le t<T$, and fix $j$. For $t<T$ the vectors $x_t$ satisfy the recursion \eqref{eq:recursion} with the unit vectors $a_i$, with weights $w_i^t\ge0$, $\sum_iw_i^t\le\frac9{10}$, and with perturbations $z_t$ such that
\begin{equation}
w_i^t\,\abs{a_i^\T x_t}\ge\sqrt\kappa\,\alpha\,\pi_i^t\abs{r_{ij}^t},\qquad\norm{z_t}\le\frac\alpha{24A}\sum_i\pi_i^t\abs{r_{ij}^t}^2 .
\label{eq:coordinate}
\end{equation}
\end{lemma}

\begin{proof}
\emph{Residuals as multiples of inner products.} Since $V_*\phi_i^0=y_i$, we have $e_i^\T x_t=(V_t\phi_i^0-y_i)_j$. The residual $r_{ij}^t$ differs from this number by the rounding of the output and by the motion of the features, so by \eqref{eq:energy} and \eqref{eq:stability}
\[
\abs{r_{ij}^t-e_i^\T x_t}\le\frac\Delta2+\norm{V_t}_F\norm{\phi_i^t-\phi_i^0}\le\frac\Delta2+\frac\Delta{12}=\frac7{12}\Delta .
\]
If $r_{ij}^t\ne0$, then $\abs{r_{ij}^t}\ge\Delta$. So $e_i^\T x_t$ has the sign of $r_{ij}^t$ and absolute value at least $\frac5{12}\abs{r_{ij}^t}$. Hence there is a number $\gamma_i^t$ with
\[
r_{ij}^t=\gamma_i^t\,e_i^\T x_t,\qquad0\le\gamma_i^t\le\tfrac{12}5,
\]
where we put $\gamma_i^t=0$ if $r_{ij}^t=0$.

\emph{The recursion.} Row $j$ of the update \eqref{eq:readoutrule}, multiplied by $\sqrt m$, is
\[
x_{t+1}=x_t-\frac\alpha{\sqrt m}\sum_i\pi_i^tr_{ij}^t\phi_i^t=x_t-\alpha\sum_i\pi_i^tr_{ij}^te_i+z_t,\qquad z_t:=-\frac\alpha{\sqrt m}\sum_i\pi_i^tr_{ij}^t(\phi_i^t-\phi_i^0).
\]
Insert $r_{ij}^te_i=\gamma_i^t(e_i^\T x_t)e_i=\gamma_i^t\norm{e_i}^2a_ia_i^\T x_t$. The result is \eqref{eq:recursion} with $w_i^t=\alpha\,\pi_i^t\gamma_i^t\norm{e_i}^2$, and $\sum_iw_i^t\le\frac14\cdot\frac{12}5\cdot\frac32=\frac9{10}$.

\emph{The two bounds.} We have $w_i^t\abs{a_i^\T x_t}=\alpha\pi_i^t\norm{e_i}\,\gamma_i^t\abs{e_i^\T x_t}=\alpha\pi_i^t\norm{e_i}\abs{r_{ij}^t}$ and $\norm{e_i}\ge\sqrt\kappa$. By \eqref{eq:stability} $\norm{z_t}\le\frac{\alpha\Delta}{24A}\sum_i\pi_i^t\abs{r_{ij}^t}$, and $\Delta\abs{r_{ij}^t}\le\abs{r_{ij}^t}^2$ by \ref{q2}.
\end{proof}

\subsubsection{The summed residual length is bounded}

Define
\begin{equation}
K=\sqrt{eN}\,\Big(\frac{2\kappa}3\Big)^{-(N-1)/2},\qquad L_*=\frac{AK}{\sqrt\kappa}\Big(\sqrt k+\frac16\Big),\qquad C_0=\max\Big\{4,N,\frac{C_hL_*}\delta\Big\}.
\label{eq:Lstar}
\end{equation}
By \cref{thm:path}(iii), $K$ bounds the constant $K_N(\nu)$ of the unit vectors $a_1,\dots,a_N$. None of the three numbers depends on $m$, $\Delta$ or $\alpha$.

\begin{lemma}[Residual length]
\label{lem:residuallength}
On $\mathcal G$ suppose $d_h(\psi_t)\le\delta\Delta$ for all $0\le t<T$. Then $L_T=\alpha\sum_{t<T}X_t\le L_*$.
\end{lemma}

\begin{proof}
Fix an output coordinate $j$. \Cref{thm:path}(i) for the recursion of \cref{lem:coordinate}, together with \eqref{eq:coordinate}, gives
\[
\sqrt\kappa\;\alpha\sum_{t<T}\sum_i\pi_i^t\abs{r_{ij}^t}\le K\Big(\norm{x_0}+\frac\alpha{24A}\sum_{t<T}\sum_i\pi_i^t\abs{r_{ij}^t}^2\Big).
\]
Sum over the $k$ coordinates. On the left side the Euclidean norm of a residual is at most the sum of the absolute values of its entries, so the sum is at least $\sqrt\kappa\,L_T$. On the right side the norms $\norm{x_0}$ are $\sqrt m$ times the norms of the rows of $V_*$, and their sum is at most $\sqrt k\sqrt m\norm{V_*}_F\le\sqrt kA$ by \cref{lem:interp}. The squared residuals add up to $\alpha\sum_{t<T}s_t\le4A^2$ by \eqref{eq:energy}. Hence
\begin{equation}
\sqrt\kappa\,L_T\le K\Big(\sqrt kA+\frac{4A^2}{24A}\Big)=KA\Big(\sqrt k+\frac16\Big)=\sqrt\kappa\,L_* .\qedhere
\label{eq:LT}
\end{equation}
\end{proof}

\begin{proposition}[The hidden weights stay close to their start]
\label{prop:stay}
Let $m\ge C_0/\Delta$. On $\mathcal G$, for every schedule, $d_h(\psi_t)\le\delta\Delta$ for all $t\ge0$ and $L_\infty=\alpha\sum_{t\ge0}X_t\le L_*$. Consequently all estimates of \cref{app:readout} hold at all times.
\end{proposition}

\begin{proof}
We show $d_h(\psi_t)\le\delta\Delta$ by induction on $t$. The claim holds for $t=0$. Suppose the claim holds for all $t<T$ with $T\ge1$. Then \cref{lem:motion,lem:residuallength} give $d_h(\psi_T)\le\frac{C_h}mL_T\le\frac{C_hL_*}m$. The width satisfies $m\ge C_0/\Delta\ge C_hL_*/(\delta\Delta)$, so $d_h(\psi_T)\le\delta\Delta$. The induction is complete, and \cref{lem:residuallength} with $T\to\infty$ gives $L_\infty\le L_*$.
\end{proof}

\subsubsection{Proof of the theorem and a consequence}

\begin{proof}[Proof of \cref{thm:travel}]
By \cref{prop:stay} the bounds of \cref{lem:energy,lem:motion} hold for every $T$. Summing the bound of \cref{lem:motion} gives $\sum_t\norm{\psi_{t+1}-\psi_t}\le\frac{C_h}mL_\infty\le\frac{C_hL_*}m$. Moreover $\alpha\sum_t\sum_i\pi_i^t\norm{r_i^t}=L_\infty\le L_*$ and $\alpha\sum_t\sum_i\pi_i^t\norm{r_i^t}^2\le4A^2$. The two bounds are \eqref{eq:travel}.
\end{proof}

For fixed passes, reshuffling and curricula, the theorem has the following consequence.

\begin{corollary}[Recurrent schedules]
\label{cor:recurrent}
On the event of \cref{thm:travel} let every example receive positive weight infinitely often, and let every positive weight be at least $u>0$, for instance $u=1/M$ for minibatches of size $M$. Then training reaches zero rounded loss after finitely many steps and stays there, whatever the order.
\end{corollary}

\begin{proof}
A step that gives weight at least $u$ to a wrongly predicted example contributes at least $\alpha u\Delta$ to $L_\infty$, because a nonzero residual has norm at least $\Delta$. Since $L_\infty\le L_*$ by \cref{prop:stay}, there are at most $L_*/(\alpha u\Delta)$ such steps. After the last one every positively weighted residual vanishes, so every update vanishes and the state is constant. Each example still receives positive weight at a later time, and its residual at the constant state is zero.
\end{proof}
\subsection{Geometric rate (\cref{thm:rate})}
\label{app:rate}

Take the event $\mathcal G$ of \cref{def:event} and the constant $C_0$ of \eqref{eq:Lstar}, and let $m\ge C_0/\Delta$. By \cref{prop:stay} the estimates \eqref{eq:drift} hold at all times and for every sequence of minibatches. With the constants of \eqref{eq:C2} put
\begin{equation}
\rho=1-\frac\alpha{4C_2},\qquad D_t=\mathsf d_t^2\,\ind\{\tau>t\} .
\label{eq:rho-rate}
\end{equation}

\begin{lemma}[Contraction in conditional mean]
\label{lem:contraction}
On $\mathcal G$, for minibatches of fresh independent draws with probabilities $p_i$, $\Esgd D_t\le A^2\rho^t$ for all $t\ge0$. Moreover $\Loss_t\le\frac12\zbig D_t$, and $S_t\ge\pmin\Delta^2$ on $\{\tau>t\}$.
\end{lemma}

\begin{proof}
Let $\E_t$ be the expectation over the minibatch of step $t$ given the past. The weights $\pi_i^t$ have the conditional means $p_i$, so $\E_ts_t=S_t$. On $\{\tau>t\}$ the first and the third part of \eqref{eq:drift} give
\[
\E_tD_{t+1}\le\mathsf d_t^2-\frac\alpha4S_t\le\Big(1-\frac\alpha{4C_2}\Big)\mathsf d_t^2=\rho D_t .
\]
After the first exact fit both sides are zero. At $t=0$ the variable $D_t$ is at most $\mathsf d_0^2\le A^2$ by \cref{lem:interp}, so iteration gives the first claim. The bound for $\Loss_t=\frac12S_t$ is the second part of \eqref{eq:drift} before the fit, and both sides are zero after the fit. On $\{\tau>t\}$ at least one residual is nonzero, and its norm is at least $\Delta$.
\end{proof}

\begin{proof}[Proof of \cref{thm:rate}]
\emph{Probability.} \eqref{eq:eventprob} bounds $\Pinit(\mathcal G^c)$.

\emph{Loss.} By \cref{lem:contraction} $\Esgd\Loss_t\le\frac12\zbig A^2\rho^t$. The bound is the first part of \eqref{eq:rate} with $\lambda=1/(4C_2)$.

\emph{Tail of the fitting time.} On $\{\tau>t\}$ we have $\zbig D_t\ge S_t\ge\pmin\Delta^2$. Markov's inequality and \cref{lem:contraction} give
\[
\Psgd(\tau>t)\le\min\{1,G_\Delta\rho^t\},\qquad G_\Delta:=\frac{\zbig A^2}{\pmin\Delta^2}.
\]
The bound is the second part of \eqref{eq:rate}. Letting $t\to\infty$ shows $\tau<\infty$ almost surely.

\emph{Mean of the fitting time.} Put $t_*=\lceil\log(\max\{1,G_\Delta\})/(1-\rho)\rceil$. Since $\rho\le e^{-(1-\rho)}$, $G_\Delta\rho^{t_*}\le1$ and
\[
\Esgd\tau=\sum_{t\ge0}\Psgd(\tau>t)\le t_*+\sum_{j\ge0}\rho^j\le\frac{\log(\max\{1,G_\Delta\})}{1-\rho}+1+\frac1{1-\rho}.
\]
With $1-\rho=\alpha/(4C_2)$ and $\alpha\le\frac14$ the right side is at most $\frac C\alpha(1+\log(1/\Delta))$, which proves \eqref{eq:time}.
\end{proof}
\subsection{The logarithm is necessary (\cref{prop:lower})}
\label{app:lower}

The distance $\mathsf d_t$ starts at order one, must be of order $\Delta$ at an exact fit, and cannot shrink by more than a constant factor per step. The next lemma makes the three statements precise. Put
\begin{equation}
\mathsf h=\frac{5\sqrt{2k}}{16}\,\Delta .
\label{eq:hlower}
\end{equation}
The shift $\mathsf h$ is chosen such that the recursion in part (b) has no constant term: $2\alpha\,\mathsf h=\alpha\sqrt2\cdot\frac58\sqrt k\,\Delta$.

\begin{lemma}[The distance along a run]
\label{lem:distance}
Under the conditions of \cref{prop:stay}, for every schedule:
\begin{enumerate}[label=(\alph*)]
\item $\mathsf d_0\ge\norm Y_F/\sqrt{3N/2}$.
\item $\mathsf d_{t+1}+\mathsf h\ge(1-2\alpha)(\mathsf d_t+\mathsf h)$ for all $t\ge0$.
\item If $\tau<\infty$, then $\mathsf d_\tau+\mathsf h\le\frac{15}{16}\sqrt{Nk/\kappa}\,\Delta$.
\end{enumerate}
\end{lemma}

\begin{proof}
\emph{(a)} By \cref{lem:interp} $\mathsf d_0=\sqrt m\,\norm{V_*}_F$. As $Y=V_*F$ and $\norm F_{\mathrm{op}}^2\le\norm F_F^2\le\frac32Nm$ by \eqref{eq:gram}, $\norm Y_F\le\sqrt{\frac32Nm}\,\norm{V_*}_F$.

\emph{(b)} Let $U_t$ be the point of $\mathcal S$ closest to $V_t$. As in the proof of \cref{lem:drift}, $\norm{U_t}_F\le3A/\sqrt m$, so \cref{lem:align} gives $r_i^t=(V_t-U_t)\phi_i^t-e$ with $\norm e_\infty\le\frac58\Delta$. Since $\norm{\phi_i^t}\le\sqrt{2m}$, $\norm{r_i^t}\le\sqrt2\,\mathsf d_t+\frac58\sqrt k\,\Delta$. In step $t$ the readout moves by at most $\eta\max_i\norm{r_i^t}\norm{\phi_i^t}$, and the distance to $\mathcal S$ changes by at most the length of the move. Hence
\[
\mathsf d_{t+1}\ge\mathsf d_t-\alpha\sqrt2\,\Big(\sqrt2\,\mathsf d_t+\tfrac58\sqrt k\,\Delta\Big)=(1-2\alpha)\,\mathsf d_t-2\alpha\,\mathsf h .
\]

\emph{(c)} At $t=\tau$ all residuals vanish, and \cref{lem:lowerloss} gives $\mathsf d_\tau\le\frac58\sqrt{Nk/\kappa}\,\Delta$. Since $\kappa\le\frac12$, $\mathsf h\le\frac5{16}\sqrt{k/\kappa}\,\Delta$.
\end{proof}

\begin{proof}[Proof of \cref{prop:lower}]
Let $\tau<\infty$; otherwise nothing is to be shown. For $0<\alpha\le\frac14$ the convexity of $-\log(1-2\alpha)$ gives $-\log(1-2\alpha)\le4\alpha\log2\le3\alpha$. Iterating \cref{lem:distance}(b) and using (a) and (c),
\[
e^{-3\alpha\tau}\le(1-2\alpha)^\tau\le\frac{\mathsf d_\tau+\mathsf h}{\mathsf d_0+\mathsf h}\le\frac{15}{16}\sqrt{\frac32}\;N\sqrt{\frac k\kappa}\,\frac\Delta{\norm Y_F}\le\frac\Delta{c_Y}.
\]
Taking logarithms proves \eqref{eq:lower}.
\end{proof}
\subsection{A loss of order \texorpdfstring{$\Delta^2$}{Delta squared} at a width independent of the spacing (\cref{cor:approx})}
\label{app:approx}

Only the exact fit needs hidden weights that travel less than the spacing. For a loss of order $\Delta^2$ we compare the rounded network with the unrounded network at the \emph{same} weights: the outputs differ by order $\Delta$, and the unrounded outputs move continuously.

\paragraph{Definitions.} Let $\mathcal G'$ be the event \eqref{eq:gram}. By \cref{lem:gram} its probability is at least $1-C_1e^{-cm}$, uniformly in $\Delta$. In this section the initialization lies in $\mathcal G'$ and the batches are full, so $X_t=\sum_ip_i\norm{r_i^t}$. For hidden parameters $\psi$ let $\tilde\phi_i(\psi)$ be the last feature vector of example $i$ in the network \emph{without} rounding in the hidden layers, and write $\tilde\phi_i^t=\tilde\phi_i(\psi_t)$. Put
\begin{equation}
v_t=\sqrt m\,\norm{V_t}_F,\qquad E_t=\Big[\sqrt{p_i}\,\big(V_t\tilde\phi_i^t-y_i\big)\Big]_{i=1}^N,\qquad R_t=\Big[\sqrt{p_i}\,r_i^t\Big]_{i=1}^N,\qquad\lambda=\kappa\,\pmin .
\label{eq:approxdefs}
\end{equation}
So $E_t$ collects the errors of the unrounded network, $R_t$ collects the residuals of the rounded network, $\Loss_t=\frac12\norm{R_t}_F^2$, and $X_t\le\norm{R_t}_F$. The letters $C,c$ denote constants that do not depend on $m,\Delta,\alpha,t$ or on a bound for $v_t$.

\begin{lemma}[Features without counting]
\label{lem:stabnc}
There are constants $C_3$ and $\delta_1\in(0,1]$ such that on $\mathcal G'$, if $\Delta$, $d_h(\psi)$ and $d_h(\psi')$ are at most $\delta_1$,
\begin{equation}
\begin{gathered}
\norm{\phi_i(\psi)-\tilde\phi_i(\psi)}\le C_3\Delta\sqrt m,\qquad\norm{\tilde\phi_i(\psi)-\tilde\phi_i(\psi')}\le C_3\norm{\psi-\psi'}\sqrt m,\\
\norm{\phi_i(\psi)-\phi_i^0}\le C_3\big(d_h(\psi)+\Delta\big)\sqrt m,\qquad\norm{\phi_i(\psi)}^2\le2m .
\end{gathered}
\label{eq:stabnc}
\end{equation}
The features $h_{\ell,i}(\psi)$ of all hidden layers have norm at most $2\sqrt m$. If $\Delta$ and $d_h(\psi_t)$ are at most $\delta_1$, then also $\norm{\psi_{t+1}-\psi_t}\le\frac{C\alpha}mv_tX_t$.
\end{lemma}

\begin{proof}
All matrices $W_\ell$ with $\ell\ge2$ have operator norm at most nine, $\sigma$ is Lipschitz continuous, and rounding changes a preactivation by at most $\Delta/2$. Induction over the layers gives the first two bounds, and in the same way the bound for the other hidden layers. The third bound follows from the first two, and the fourth from the third and $\norm{\phi_i^0}^2\le\frac32m$ if $\delta_1$ is small. The last claim is proved like \cref{lem:motion}, where the bound $2A$ for $\sqrt m\norm{V_t}_F$ is replaced by $v_t$.
\end{proof}

\begin{lemma}[One step of the unrounded error]
\label{lem:approxstep}
There is a constant $\delta_2\in(0,\delta_1]$ such that on $\mathcal G'$, if $\Delta$ and $d_h(\psi_t)$ are at most $\delta_2$, then $\norm{R_t-E_t}_F\le C(1+v_t)\Delta$. If in addition $d_h(\psi_{t+1})\le\delta_2$, then
\begin{equation}
\norm{E_{t+1}}_F\le\Big(1-\frac{\lambda\alpha}2+\frac{C\alpha}mv_tv_{t+1}\Big)\norm{E_t}_F+C\alpha\Big(1+\frac{v_tv_{t+1}}m\Big)(1+v_t)\Delta .
\label{eq:approxstep}
\end{equation}
\end{lemma}

\begin{proof}
\emph{The two errors.} Column $i$ of $R_t-E_t$ is $\sqrt{p_i}$ times $Q_\Delta(V_t\phi_i^t)-V_t\phi_i^t+V_t(\phi_i^t-\tilde\phi_i^t)$. By \ref{q1} and \eqref{eq:stabnc} its norm is at most $C(1+v_t)\Delta$.

\emph{The recursion.} Define the matrix $K_t=\big(\sqrt{p_ip_j}\inner{\phi_i^t}{\tilde\phi_j^t}/m\big)_{i,j}$ and the matrix $M_t$ with the columns $\sqrt{p_i}\,V_{t+1}(\tilde\phi_i^{t+1}-\tilde\phi_i^t)$. Inserting the update \eqref{eq:readoutrule} gives
\[
E_{t+1}=E_t-\alpha R_tK_t+M_t=E_t(I-\alpha K_t)-\alpha(R_t-E_t)K_t+M_t .
\]

\emph{The three terms.} By \eqref{eq:stabnc} $K_t$ differs by at most $C(d_h(\psi_t)+\Delta)$ from the symmetric matrix $\big(\sqrt{p_ip_j}\inner{\phi_i^0}{\phi_j^0}/m\big)_{i,j}$, whose eigenvalues lie in $[\lambda,\frac32]$ by \eqref{eq:gram}. For small $\delta_2$ therefore $\norm{I-\alpha K_t}_{\mathrm{op}}\le1-\frac12\lambda\alpha$ and $\norm{K_t}_{\mathrm{op}}\le2$. By \cref{lem:stabnc}
\[
\norm{M_t}_F\le\norm{V_{t+1}}_F\max_i\norm{\tilde\phi_i^{t+1}-\tilde\phi_i^t}\le\frac{C\alpha}m\,v_tv_{t+1}X_t,\qquad X_t\le\norm{R_t}_F\le\norm{E_t}_F+C(1+v_t)\Delta .
\]
Adding the three bounds proves \eqref{eq:approxstep}.
\end{proof}

\begin{proof}[Proof of \cref{cor:approx}]
\emph{The constants, in the order of their choice.} Put $\bar L=4B/\lambda+1$ and $\bar v=\sqrt2\,\bar L$. Let $C_4=\frac{8C}\lambda(1+\bar v)$ with the constant $C$ of \eqref{eq:approxstep}. After $\bar v$ and $C_4$ we choose the window constant $c\le\delta_2$, small enough for the conditions below, and at the end the width constant $C_1$, large enough for the conditions below. Let $\Delta\le c$ and $m\ge C_1$.

\emph{Claim.} For all $t$ with $\alpha t\le c/\Delta$
\begin{equation}
v_t\le\bar v,\qquad d_h(\psi_t)\le\frac{C\bar v\bar L}m,\qquad\norm{E_t}_F\le B\Big(1-\frac{\lambda\alpha}4\Big)^t+C_4\Delta .
\label{eq:approxclaim}
\end{equation}
The claim holds at $t=0$, because $V_0=0$ gives $v_0=0$ and $\norm{E_0}_F\le\norm Y_F\le B$. Suppose the claim holds for all times up to $t$, and let $\alpha(t+1)\le c/\Delta$.

\emph{The summed residuals.} By \cref{lem:approxstep} $X_s\le\norm{E_s}_F+C(1+\bar v)\Delta$ for $s\le t$. Summing the last bound in \eqref{eq:approxclaim} gives
\[
\alpha\sum_{s\le t}X_s\le\frac{4B}\lambda+C(1+\bar v+C_4)\,\Delta\,\alpha(t+1)\le\frac{4B}\lambda+C(1+\bar v+C_4)\,c\le\bar L
\]
for small $c$.

\emph{Readout and hidden weights.} By \eqref{eq:readoutrule} and \eqref{eq:stabnc} $v_{s+1}\le v_s+\sqrt2\,\alpha X_s$, so $v_{t+1}\le\sqrt2\,\bar L=\bar v$. \Cref{lem:stabnc} gives $d_h(\psi_{t+1})\le\frac Cm\bar v\,\alpha\sum_{s\le t}X_s\le\frac{C\bar v\bar L}m$, which is at most $\delta_2$ for large $C_1$.

\emph{The error.} For $m\ge4C\bar v^2/\lambda$ the bracket in \eqref{eq:approxstep} is at most $1-\frac14\lambda\alpha$, and $v_tv_{t+1}/m\le1$. So $\norm{E_{t+1}}_F\le(1-\frac14\lambda\alpha)\norm{E_t}_F+2C\alpha(1+\bar v)\Delta$, and $2C(1+\bar v)=\frac14\lambda C_4$. The last bound in \eqref{eq:approxclaim} passes from $t$ to $t+1$. The claim is proved.

\emph{Conclusion.} $\Loss_t=\frac12\norm{R_t}_F^2\le\norm{E_t}_F^2+\norm{R_t-E_t}_F^2$, and \eqref{eq:approxclaim} with \cref{lem:approxstep} gives \eqref{eq:approx} with a larger constant $C_1$ and a smaller constant $c$.
\end{proof}
\subsection{A width polylogarithmic in the spacing (\cref{thm:polylog})}
\label{app:polylog}

The width $C/\Delta$ comes from \cref{lem:stability}, which asks that almost no code changes during the whole run. The proof below lets many codes change. It uses two facts instead. First, only the change of the features \emph{within a short window} disturbs the descent, and a window with a small sum of residual lengths changes few codes. Second, when only the last hidden layer moves, all its units react to the same short list of residuals, so a law of large numbers over the units holds for all possible runs at once.

The proof is built in three parts. The first part shows what the descent needs from the features, and it fixes all constants. The second part counts code changes. The third part puts the two parts together.

\subsubsection{Setting}

The first part, on the descent, works on the event \eqref{eq:gram}. The second part, on counting, conditions on the lower layers, with $\norm{h_{\ell,i}^0}^2\le\frac65m$ for $\ell<H$, and uses only the randomness of the last hidden layer. The batches are full, so $X_t=\sum_ip_i\norm{r_i^t}$ and $S_t=\sum_ip_i\norm{r_i^t}^2$. Put $L_t=\alpha\sum_{u<t}X_u$. By \ref{q2} and Jensen's inequality
\begin{equation}
\Delta X_t\le S_t\le X_t^2/\pmin,\qquad X_t\le\sqrt{S_t},\qquad S_t>0\ \Longrightarrow\ S_t\ge\pmin\Delta^2 .
\label{eq:XS}
\end{equation}
Let $K_{il}=\inner{\phi_i^0}{\phi_l^0}/m$, so $K\succeq\kappa I_N$ and $K_{ii}\le\frac32$ by \eqref{eq:gram}. Let
\begin{equation}
w_i^t=y_i-V_t\phi_i^t
\label{eq:wdef}
\end{equation}
be the error of example $i$ \emph{before} the output is rounded; in this section $w_i^t$ is not a weight. For $w=(w_1,\dots,w_N)\in(\R^k)^N$ define the energy
\begin{equation}
\mathcal E(w)=\sum_{i,l}(K^{-1})_{il}\inner{w_i}{w_l},\qquad\text{so that}\qquad\norm{w_i}^2\le\tfrac32\,\mathcal E(w),\quad\mathcal E(w)\le\frac1\kappa\sum_i\norm{w_i}^2 .
\label{eq:energyK}
\end{equation}
The first bound is the Cauchy--Schwarz inequality for the form $K^{-1}$ with $K_{ii}\le\frac32$. The square root $\sqrt{\mathcal E}$ is a norm.

\begin{lemma}[Residuals and errors]
\label{lem:rw}
For all $i$ and $t$,
\begin{equation}
-\inner{r_i^t}{w_i^t}\ge\tfrac12\norm{r_i^t}^2,\qquad\norm{r_i^t}\le2\norm{w_i^t},\qquad S_t>0\ \Longrightarrow\ \mathcal E(w^t)\le C_3S_t,\quad C_3=\frac{2+Nk/2}{\kappa\,\pmin} .
\label{eq:rw}
\end{equation}
\end{lemma}

\begin{proof}
We have $r_i^t=Q_\Delta(V_t\phi_i^t)-y_i=-w_i^t+e$ with $\norm e_\infty\le\frac\Delta2$. By \ref{q2} $-\inner{r_i^t}{w_i^t}=\inner{r_i^t}{r_i^t-e}\ge\norm{r_i^t}^2-\frac\Delta2\norm{r_i^t}_1\ge\frac12\norm{r_i^t}^2$, and the second claim follows with the Cauchy--Schwarz inequality. Moreover $\sum_i\norm{w_i^t}^2\le2\sum_i\norm{r_i^t}^2+\frac{Nk}2\Delta^2\le(2+\frac{Nk}2)S_t/\pmin$ if $S_t>0$. Insert the bound into \eqref{eq:energyK}.
\end{proof}

\subsubsection{Descent from window to window}

If the features never moved, the errors would follow the recursion $w_i^{t+1}=w_i^t+\alpha\sum_lp_lK_{il}r_l^t$. The next definition allows a small deviation.

\begin{definition}[Window property]
\label{def:window}
Let $\varepsilon'>0$. A run has the window property with the number $\varepsilon'$ up to time $t$ if for all $s<s'\le t$ and all $i$
\begin{equation}
w_i^{s'}=w_i^s+\alpha\sum_{u=s}^{s'-1}\sum_lp_lK_{il}r_l^u+E_i^{s,s'},\qquad\norm{E_i^{s,s'}}\le\varepsilon'\,(L_{s'}-L_s+\Delta).
\label{eq:window4}
\end{equation}
\end{definition}

The run is cut into windows. The first window starts at $t_0=0$. The window that starts at $t_n$ ends at the first time $t_{n+1}>t_n$ with $L_{t_{n+1}}-L_{t_n}\ge\Delta$. Inside a window we compare $w^u$ with the recursion without deviation, that is, with
\begin{equation}
\bar w^{t_n}=w^{t_n},\qquad\bar w_i^{u+1}=\bar w_i^u+\alpha\sum_lp_lK_{il}r_l^u\quad(t_n\le u<t_{n+1}),\qquad a_u=\sqrt{\mathcal E(\bar w^u)} .
\label{eq:wbar}
\end{equation}
If a window never ends, put $t_{n+1}=\infty$. In a statement about the window that starts at $t_n$, the symbols $\bar w^u,a_u$ with $t_n\le u\le t_{n+1}$ belong to this window. So $a_{t_{n+1}}$ is its last value, and the next window starts again from $\sqrt{\mathcal E(w^{t_{n+1}})}$.

With $C_3$ from \cref{lem:rw} define the constants
\begin{equation}
C_4=\sqrt{C_3}+\frac1{16}\sqrt{\frac N{\kappa\,\pmin}},\qquad c_2=\frac1{8C_4},\qquad\varepsilon'_0=\min\Big\{\frac1{32},\ \frac{c_2}2\sqrt{\frac\kappa N},\ \frac{\sqrt{\pmin}}8\Big\} .
\label{eq:polyconst}
\end{equation}
The first number in the minimum is used for the decrease in one step, the second for the end of a window, and the third for the rate.

\begin{lemma}[One step inside a window]
\label{lem:instep}
Let the run have the window property with a number $\varepsilon'\le\varepsilon'_0$ up to time $u$, let $u$ lie in the window that starts at $t_n$, that is, $t_n\le u<t_{n+1}$, and let $S_u>0$. Then
\begin{equation}
\norm{w_i^u-\bar w_i^u}\le2\varepsilon'\Delta,\qquad a_u\le C_4\sqrt{S_u},\qquad a_{u+1}\le a_u-2c_2\,\alpha\sqrt{S_u} .
\label{eq:rootstep}
\end{equation}
\end{lemma}

\begin{proof}
\emph{First bound.} The difference is $E_i^{t_n,u}$, and $L_u-L_{t_n}<\Delta$ inside the window.

\emph{Second bound.} By \eqref{eq:rw} $\sqrt{\mathcal E(w^u)}\le\sqrt{C_3S_u}$. By \eqref{eq:energyK} and the first bound $\sqrt{\mathcal E(w^u-\bar w^u)}\le\sqrt{N/\kappa}\,2\varepsilon'\Delta\le\frac1{16}\sqrt{N/\kappa}\,\Delta$, and $\Delta\le\sqrt{S_u/\pmin}$ by \eqref{eq:XS}. Add both bounds.

\emph{Third bound.} Expand the square in $\mathcal E(\bar w^{u+1})$. The matrix $K^{-1}$ cancels against $K$:
\[
\mathcal E(\bar w^{u+1})=\mathcal E(\bar w^u)+2\alpha\sum_lp_l\inner{\bar w_l^u}{r_l^u}+\alpha^2\sum_{l,l'}p_lp_{l'}K_{ll'}\inner{r_l^u}{r_{l'}^u} .
\]
The last sum is $\frac1m\norm{\sum_lp_lr_l^u(\phi_l^0)^\T}_F^2\le\frac32S_u$ by Jensen's inequality. In the middle sum replace $\bar w_l^u$ by $w_l^u$; by the first bound the replacement costs at most $4\varepsilon'\alpha\Delta X_u\le4\varepsilon'\alpha S_u$. By \eqref{eq:rw} $2\alpha\sum_lp_l\inner{w_l^u}{r_l^u}\le-\alpha S_u$. With $\varepsilon'\le\frac1{32}$ and $\alpha\le\frac14$ together
\[
a_{u+1}^2\le a_u^2-\alpha S_u\big(1-4\varepsilon'-\tfrac32\alpha\big)\le a_u^2-\tfrac12\alpha S_u .
\]
In particular $a_u>0$. Since $\sqrt{a^2-x}\le a-x/(2a)$ for $0\le x\le a^2$, $a_{u+1}\le a_u-\alpha S_u/(4a_u)$, and $a_u\le C_4\sqrt{S_u}$ gives the claim.
\end{proof}

\begin{lemma}[From window to window]
\label{lem:windowstep}
Let the run have the window property with a number $\varepsilon'\le\varepsilon'_0$ up to the end $t_{n+1}$ of a window, and let $S_u>0$ for $u<t_{n+1}$. Then
\begin{equation}
\sqrt{\mathcal E(w^{t_{n+1}})}\le a_{t_{n+1}}+c_2\,\alpha\sum_{u=t_n}^{t_{n+1}-1}\sqrt{S_u}\le\sqrt{\mathcal E(w^{t_n})}-c_2\,\alpha\sum_{u=t_n}^{t_{n+1}-1}\sqrt{S_u}.
\label{eq:windowstep}
\end{equation}
\end{lemma}

\begin{proof}
At the end of the window $L_{t_{n+1}}-L_{t_n}\ge\Delta$. So the deviation satisfies $\norm{E_i^{t_n,t_{n+1}}}\le2\varepsilon'(L_{t_{n+1}}-L_{t_n})=2\varepsilon'\alpha\sum_uX_u\le2\varepsilon'\alpha\sum_u\sqrt{S_u}$. By \eqref{eq:energyK} the deviation changes $\sqrt{\mathcal E}$ by at most $\sqrt{N/\kappa}\,2\varepsilon'\alpha\sum_u\sqrt{S_u}\le c_2\alpha\sum_u\sqrt{S_u}$. The first inequality follows. The second follows by summing the last bound in \eqref{eq:rootstep} over the window, since $a_{t_n}=\sqrt{\mathcal E(w^{t_n})}$.
\end{proof}

Now define the remaining constants of the descent. The number $C_r$ will bound the residuals, $\Lambda$ their sum, and $c_3$ is the rate:
\begin{equation}
C_r=\frac{\sqrt6\,B}{\sqrt\kappa}+1,\qquad\Lambda=\frac B{c_2\sqrt\kappa}+C_r,\qquad c_3=\frac{c_2}{C_4+c_2/\pmin} .
\label{eq:polyconst2}
\end{equation}

\begin{lemma}[What the window property implies]
\label{lem:windowrun}
Let the run have the window property with a number $\varepsilon'\le\varepsilon'_0$ up to time $t$, and let $S_u>0$ for all $u<t$. Then for all $u\le t$
\begin{equation}
\norm{r_i^u}\le C_r,\qquad L_{u+1}\le\Lambda,\qquad S_u\le\frac{24B^2}\kappa\,(1-c_3\alpha)^{2u} .
\label{eq:windowrun}
\end{equation}
\end{lemma}

\begin{proof}
If $S_t=0$, the claims for $u=t$ are trivial or contained in the claims for smaller times. So let $S_u>0$ for all $u\le t$. Since $V_0=0$, $w_i^0=y_i$ and $\sqrt{\mathcal E(w^0)}\le B/\sqrt\kappa$. Let $u\le t$ lie in the window that starts at $t_n$.

\emph{Residuals.} By \eqref{eq:windowstep} and \eqref{eq:rootstep} $a_u\le\sqrt{\mathcal E(w^{t_n})}\le B/\sqrt\kappa$. So $\norm{w_i^u}\le\sqrt{\frac32}\,a_u+2\varepsilon'\Delta\le\sqrt{\frac32}\frac B{\sqrt\kappa}+\frac1{16}$, and $\norm{r_i^u}\le2\norm{w_i^u}\le C_r$.

\emph{Summed residuals.} Add \eqref{eq:windowstep} over the closed windows and \eqref{eq:rootstep} over the steps of the current window before $u$. The result is $c_2\alpha\sum_{u'<u}\sqrt{S_{u'}}\le\sqrt{\mathcal E(w^0)}\le B/\sqrt\kappa$. As $X_{u'}\le\sqrt{S_{u'}}$, $L_u\le B/(c_2\sqrt\kappa)$. The step $u$ adds $\alpha X_u\le C_r$.

\emph{Rate.} Put $\tilde a_u=a_u+c_2\alpha\sum_{t_n\le u'<u}\sqrt{S_{u'}}$. Inside the window $\alpha\sum_{t_n\le u'<u}X_{u'}<\Delta$, so by \eqref{eq:XS} the sum in $\tilde a_u$ is at most $c_2\Delta/\sqrt\pmin\le c_2\sqrt{S_u}/\pmin$. With $a_u\le C_4\sqrt{S_u}$ we get $\tilde a_u\le(C_4+c_2/\pmin)\sqrt{S_u}$, and \eqref{eq:rootstep} gives
\[
\tilde a_{u+1}\le\tilde a_u-c_2\alpha\sqrt{S_u}\le(1-c_3\alpha)\,\tilde a_u .
\]
By the first inequality in \eqref{eq:windowstep} the next window starts with a value $\sqrt{\mathcal E(w^{t_{n+1}})}$ that is at most the last value $\tilde a_{t_{n+1}}$ of the old window. Hence $\tilde a_u\le(1-c_3\alpha)^uB/\sqrt\kappa$ for all $u\le t$. Conversely $\sqrt{S_u}\le\max_i\norm{r_i^u}\le2\max_i\norm{w_i^u}\le\sqrt6\,a_u+4\varepsilon'\Delta$, and $4\varepsilon'\Delta\le\frac12\sqrt{\pmin}\,\Delta\le\frac12\sqrt{S_u}$. So $\sqrt{S_u}\le2\sqrt6\,\tilde a_u$, which proves the last bound.
\end{proof}

The last bound in \eqref{eq:windowrun} limits the time before a fit, because $S_u\ge\pmin\Delta^2$ before a fit. Let
\begin{equation}
T=\Big\lceil\frac{C_T}\alpha\log\frac e\Delta\Big\rceil,\qquad C_T\ge\frac1{c_3}\ \text{ so large that }\ \frac{24B^2}\kappa\,e^{-2c_3C_T}<\pmin .
\label{eq:polyT}
\end{equation}
Then $\frac{24B^2}\kappa(1-c_3\alpha)^{2T}\le\frac{24B^2}\kappa\big(\frac\Delta e\big)^{2c_3C_T}<\pmin\Delta^2$ for every $0<\Delta\le1$. So a run with the window property with a number $\varepsilon'\le\varepsilon'_0$ up to time $T$ fits exactly before or at time $T$. It remains to prove the window property. From here on the letters $C,c$ denote constants that depend only on the data and on the constants fixed so far.

\subsubsection{Counting code changes for all runs at once}

\paragraph{One unit.} Let $\tilde x_i$ be the input of the last hidden layer, that is, $h_{H-1,i}^0$ or $x_i$ for $H=1$, and put $G_{il}=\inner{\tilde x_i}{\tilde x_l}+1$, so $\abs{G_{il}}\le Cm$. Unit $j$ of this layer has the preactivations $z_{ij}=\inner{\mathsf w_j}{\tilde x_i}+b_j$ with its weight vector $\mathsf w_j$ and bias $b_j$, the outputs $h_{ij}=\gdel(z_{ij})$ and the readout column $v_j\in\R^k$. The vectors $(z_{ij}^0)_i$ are independent and identically distributed over $j$, and so are the numbers
\[
A_j=1+\max_i\abs{z_{ij}^0},
\]
which have Gaussian tails.

\paragraph{Histories.} A \emph{history} is a sequence $(r^t)_{t<T}$ of residual vectors $r^t\in((\Delta\Z)^k)^N$ with $\norm{r_i^t}\le C_r$ and $\alpha\sum_{t<T}X_t\le\Lambda$, where $X_t=\sum_ip_i\norm{r_i^t}$ and $L_t=\alpha\sum_{u<t}X_u$. For a given history let unit $j$ evolve by
\begin{equation}
v_j^{t+1}=v_j^t-\frac\alpha m\sum_lp_lr_l^th_{lj}^t,\qquad
z_{ij}^{t+1}=z_{ij}^t-\frac\alpha m\sum_lp_lG_{il}\,\sigma'(Q_\Delta(z_{lj}^t))\inner{v_j^t}{r_l^t},\qquad v_j^0=0 .
\label{eq:unit}
\end{equation}
The training run is this system driven by its own residuals. For a \emph{fixed} history the trajectories of the units are independent and identically distributed.

\begin{lemma}[Motion of one unit]
\label{lem:unitmove}
There are constants $C_1,C$ such that for $m\ge C$, every history, all $s<t\le T$ and all $i$
\begin{equation}
\norm{v_j^t}\le\frac{CA_j}m,\qquad\abs{z_{ij}^t-z_{ij}^s}\le C_1A_j\,\frac{L_t-L_s}m\le\frac12A_j .
\label{eq:unitmove}
\end{equation}
\end{lemma}

\begin{proof}
As long as $\abs{z_{ij}^t}\le2A_j$, we have $\abs{h_{ij}^t}\le CA_j$, and \eqref{eq:unit} with $L_t\le\Lambda$ gives $\norm{v_j^t}\le CA_j/m$. Insert this bound and $\abs{G_{il}}\le Cm$ into the second part of \eqref{eq:unit}. The result is the first inequality for $z$. For $m\ge2C_1\Lambda$ the right side is at most $\frac12A_j$, so $\abs{z_{ij}^t}\le2A_j$ holds at the next time as well. Induction over $t$ completes the proof.
\end{proof}

\begin{lemma}[Few units are close to a threshold, at every time]
\label{lem:nearthreshold}
For $m\ge C$, every history, every time $s\le T$, every $i$ and every $0\le\mathsf l\le\Lambda$,
\begin{equation}
\E\Big[A_j\,\ind\Big\{z_{ij}^s\text{ lies within }C_1A_j\frac{\mathsf l}m\text{ of a threshold}\Big\}\Big]\le C\Big(\frac{\mathsf l}{m\Delta}+\frac1m+\Delta\Big).
\label{eq:near}
\end{equation}
\end{lemma}

\begin{proof}
\emph{Two kinds of rare units.} Let $c_1>0$ be a small constant. Units with $A_j>c_1m$ contribute at most $C/m$. For ReLU call a unit \emph{bad} if $\abs{z_{lj}^0}\le C_5A_j/m+2\Delta$ for some $l$, with a large constant $C_5$. For fixed $\mathsf w_j$ and $l$, the biases in an interval of length one that make the unit bad through $l$ form a set of length at most $C(A_j/m+\Delta)$. So bad units contribute at most $C(\frac1m+\Delta)$. By \eqref{eq:unitmove} the slopes $\sigma'(Q_\Delta(z_{lj}^t))$ of the other ReLU units never change.

\emph{Two starts that lead to the same threshold.} Fix $\mathsf w_j$ and an interval $I$ of length one, let $\mathsf A$ be the supremum of $A_j$ over the biases $b\in I$, and put $\mathsf r=C_1\mathsf A\mathsf l/m$. Compare the two starts with biases $b$ and $b+\beta$ in $I$, and suppose that both trajectories are within $\mathsf r$ of the \emph{same} threshold at time $s$. By \eqref{eq:unitmove} $\abs\beta\le C\mathsf A/m\le1$. Let $y_l^t$ be the difference of the two values of $z_{lj}^t$ and $\mathsf Y=\max_{l,\,t\le s}\abs{y_l^t}$.

\emph{The difference stays close to $\beta$.} By \ref{q3} the outputs of the two units differ by at most $\sbar(\mathsf Y+\Delta)$, so by \eqref{eq:unit} their columns $v_j^t$ differ by at most $\frac Cm(\mathsf Y+\Delta)$. For $\tanh$, GELU and SiLU the function $\sigma'$ is Lipschitz continuous, and the slopes differ by at most $C(\mathsf Y+\Delta)$. For ReLU the slopes of two units that are not bad agree, because $z_{lj}^0$ and $z_{lj}^0+\beta$ could have different signs only if $\abs\beta\ge C_5\mathsf A/(2m)$, which is impossible for a large $C_5$. Inserting the bounds into \eqref{eq:unit} gives
\[
\abs{y_l^t-\beta}\le\frac{C\mathsf A}m(\mathsf Y+\Delta)\qquad(t\le s).
\]
For small $c_1$ therefore $\mathsf Y\le2(\abs\beta+\Delta)$ and $\abs{y_i^s}\ge\frac12\abs\beta-\frac{C\mathsf A}m\Delta$. Since $\abs{y_i^s}\le2\mathsf r$, we get $\abs\beta\le4\mathsf r+\frac{C\mathsf A}m\Delta$.

\emph{Counting.} So the biases in $I$ that lead close to a given threshold form a set of length at most $4\mathsf r+\frac{C\mathsf A}m\Delta$. By \eqref{eq:unitmove} at most $C/\Delta$ thresholds matter for $b\in I$. The total length is at most $C\mathsf A(\frac{\mathsf l}{m\Delta}+\frac1m)$. The bias has the standard Gaussian density. Multiply by $\mathsf A$, sum over the unit intervals $I$ with the largest density in $I$ as weight, and take the mean over $\mathsf w_j$. The claim follows, because $A_j$ has Gaussian tails.
\end{proof}

\begin{lemma}[All histories at once]
\label{lem:allhistories}
For every $\varepsilon\in(0,1]$ there are constants $C_\varepsilon,c_\varepsilon>0$ such that for $m\ge\frac{C_\varepsilon}\alpha\log^2\frac e\Delta$ the following holds with probability at least $1-C_\varepsilon e^{-c_\varepsilon m}$, simultaneously for all histories, all $s\le T$, all $i$ and all $0\le\mathsf l\le\Lambda$:
\begin{equation}
\frac1m\sum_{j=1}^mA_j\,\ind\Big\{z_{ij}^s\text{ within }C_1A_j\frac{\mathsf l}m\text{ of a threshold}\Big\}\le C\Big(\frac{\mathsf l}{m\Delta}+\frac1m+\Delta+\varepsilon\Big),\qquad\frac1m\sum_{j=1}^mA_j^2\le C .
\label{eq:uniform}
\end{equation}
Here $C$ does not depend on $\varepsilon$.
\end{lemma}

\begin{proof}
The second bound concerns the start alone and holds with probability at least $1-Ce^{-cm}$. For the first bound fix a history and $s,i,\mathsf l$. The left side is an average of $m$ independent terms with Gaussian tails, and \cref{lem:nearthreshold} bounds its mean. By Bernstein's inequality the average exceeds its mean by more than $\varepsilon$ with probability at most $e^{-c\varepsilon^2m}$. It remains to count the choices. The entries of a history are grid points of absolute value at most $C_r$, so there are at most $(C/\Delta)^{kNT}$ histories. The indicator increases with $\mathsf l$, so the multiples of $\Delta$ and $\Lambda$ itself suffice for $\mathsf l$; rounding $\mathsf l$ up adds at most $\frac1m$ to the bound. By \eqref{eq:polyT} the logarithm of the number of all choices is at most $\frac C\alpha\log^2\frac e\Delta$, which is at most $\frac c2\varepsilon^2m$ for a large $C_\varepsilon$.
\end{proof}

In particular \eqref{eq:uniform} holds for the history of the training run, although this history depends on the units.

\subsubsection{The window property and the end of the proof}

Residuals $r^0,\dots,r^{t-1}$ with $t\le T$ form an \emph{admissible} history if their continuation by zeros is a history.

\begin{lemma}[Window property]
\label{lem:windowprop}
Let $m\ge C$ and $\varepsilon\in(0,1]$. On the event \eqref{eq:gram} and the event \eqref{eq:uniform} for this $\varepsilon$ the following holds. If $t\le T$ and the residuals of the training run before step $t$ form an admissible history, then the run has the window property up to time $t$ with the number $\varepsilon'=C\big(\frac1m+\Delta+\varepsilon\big)$, where $C$ does not depend on $\varepsilon$.
\end{lemma}

\begin{proof}
Let $s<s'\le t$ and $\mathsf l=L_{s'}-L_s\le\Lambda$. By \eqref{eq:wdef}
\[
w_i^{s'}-w_i^s=-(V_{s'}-V_s)\phi_i^{s'}-V_s(\phi_i^{s'}-\phi_i^s).
\]

\emph{First term.} By \eqref{eq:readoutrule} the first term is $\alpha\sum_{u=s}^{s'-1}\sum_lp_lr_l^u\inner{\phi_l^u}{\phi_i^{s'}}/m$. By \ref{q3}, \eqref{eq:unitmove} and the second part of \eqref{eq:uniform} every feature vector has moved by at most $\norm{\phi_i^u-\phi_i^0}^2\le C\sum_j(A_j/m+\Delta)^2\le Cm(\frac1m+\Delta)^2$. So replacing the inner products by $mK_{il}$ costs at most $C(\frac1m+\Delta)\,\mathsf l$.

\emph{Second term.} By \eqref{eq:unitmove} $\norm{v_j^s}\le CA_j/m$. By \ref{q3} $h_{ij}$ changes between $s$ and $s'$ by at most $\sbar\abs{z_{ij}^{s'}-z_{ij}^s}\le CA_j\mathsf l/m$, plus $\sbar\Delta$ if the code changes. The code can change only if $z_{ij}^s$ lies within $C_1A_j\mathsf l/m$ of a threshold. By \eqref{eq:uniform}
\[
\norm{V_s(\phi_i^{s'}-\phi_i^s)}\le\frac Cm\sum_jA_j\Big(A_j\frac{\mathsf l}m+\Delta\,\ind\{\cdot\}\Big)\le C\Big(\frac{\mathsf l}m+\Delta\Big(\frac{\mathsf l}{m\Delta}+\frac1m+\Delta+\varepsilon\Big)\Big),
\]
where $\ind\{\cdot\}$ is the indicator in \eqref{eq:uniform}. The factor $\Delta$ in front of the count is decisive: a change of a code costs only $\Delta$. Both terms together deviate from the sum in \eqref{eq:window4} by at most $\varepsilon'(\mathsf l+\Delta)$.
\end{proof}

\begin{proof}[Proof of \cref{thm:polylog}]
\emph{Choice of the last constants.} Choose $\varepsilon$, a spacing $\Delta_0$ and a width $m_0$ such that the number $\varepsilon'$ of \cref{lem:windowprop} is at most $\varepsilon'_0$ for $\Delta<\Delta_0$ and $m\ge m_0$. Let the constant $C$ in \eqref{eq:polylog} be at least $m_0$, at least the least width of \cref{lem:unitmove}, and at least the constant $C_\varepsilon$ of \cref{lem:allhistories}.

\emph{Coarse grids.} For $\Delta\ge\Delta_0$ and a large $C$ in \eqref{eq:polylog} the width is at least $C_0/\Delta$, and the claim is contained in \cref{app:rate}, where the lower layers may also be frozen: for full batches $s_t=S_t$, so \eqref{eq:drift} gives $\mathsf d_{t+1}^2\le\rho\,\mathsf d_t^2$ without expectations.

\emph{Fine grids.} Let $\Delta<\Delta_0$. The events \eqref{eq:gram} and \eqref{eq:uniform} hold together with probability at least $1-Ce^{-cm}$. We show by induction on $t\le T$: if no fit has occurred before time $t$, then the residuals before step $t$ form an admissible history and the run has the window property up to time $t$. For $t=0$ both statements are empty. Suppose that they hold for $t<T$ and that no fit has occurred before time $t+1$. By \cref{lem:windowrun} $\norm{r_i^t}\le C_r$ and $L_{t+1}\le\Lambda$, so the residuals before step $t+1$ form an admissible history. \Cref{lem:windowprop} gives the window property up to time $t+1$.

\emph{Conclusion.} By \cref{lem:windowrun} $\Loss_t=\frac12S_t\le\frac{12B^2}\kappa(1-c_3\alpha)^{2t}$ up to the first fit, and by \eqref{eq:polyT} a fit occurs at the latest at time $T\le\frac C\alpha\log\frac e\Delta$. From then on nothing moves, and the loss stays zero.
\end{proof}
\section{Random minibatches (\cref{thm:random})}
\label{app:random}

\Cref{lem:residuallength} bounds the summed residual length for the worst order, with a constant that is exponential in $N$. For random draws this section bounds the probability that the length is large. We first bound the length of a run up to a stopping time, and then choose the stopping time as the first exit of the hidden weights from the neighborhood of their start.

\subsection{The residual length up to a stopping time}

Let $M$ be the number of fresh independent draws per step and $c_0=1-e^{-1}$. Let $\mathsf e$ be a stopping time and put
\[
T=\min\{\tau,\mathsf e\},\qquad L=\alpha\sum_{t<T}X_t .
\]
Recall $\zbig,C_2$ from \eqref{eq:C2} and $\rho=1-\alpha/(4C_2)$. Throughout this subsection we assume that at every step $t<T$ there are numbers $0<\mathsf d_t\le A$, known before the draw, such that
\begin{equation}
\mathsf d_{t+1}^2\le \mathsf d_t^2-\frac\alpha4s_t,\qquad\norm{r_i^t}^2\le\zbig \mathsf d_t^2,\qquad S_t\ge\frac{\mathsf d_t^2}{C_2} .
\label{eq:hyp}
\end{equation}
If $T<\infty$, a number $\mathsf d_T\ge0$ is also given, and the first inequality includes the last step before $T$. For $n\ge0$ define the sums
\begin{equation}
\mathsf Y_n=\alpha\sum_{t<\min\{n,T\}}\mathsf d_t,\qquad\mathsf B_n=\alpha\sum_{t<\min\{n,T\}}\frac{s_t}{\mathsf d_t},\qquad L_n=\alpha\sum_{t<\min\{n,T\}}X_t .
\label{eq:threesums}
\end{equation}

\begin{lemma}[The distance pays for the length]
\label{lem:pay}
For every $n$, $\mathsf B_n\le8A$ and $L_n^2\le8A\,\mathsf Y_n$.
\end{lemma}

\begin{proof}
From $\mathsf d_{t+1}-\mathsf d_t\le(\mathsf d_{t+1}^2-\mathsf d_t^2)/(2\mathsf d_t)$ and \eqref{eq:hyp},
\begin{equation}
\mathsf d_{t+1}-\mathsf d_t\le-\frac{\alpha s_t}{8\mathsf d_t}\qquad(t<T).
\label{eq:pay}
\end{equation}
Summing over $t$ gives $\frac18\mathsf B_n\le\mathsf d_0\le A$. By Jensen's inequality $X_t\le\sqrt{s_t}=\sqrt{\mathsf d_t}\sqrt{s_t/\mathsf d_t}$, and the Cauchy--Schwarz inequality gives $L_n^2\le\mathsf Y_n\mathsf B_n\le8A\,\mathsf Y_n$.
\end{proof}

A long path thus needs a large sum $\mathsf Y_n$ while $\mathsf B_n$ stays bounded. The mean of $s_t/\mathsf d_t$ is $S_t/\mathsf d_t\ge\mathsf d_t/C_2$, so $\mathsf B_n$ grows on average at least like $\mathsf Y_n/C_2$. The next lemma turns the comparison into a supermartingale.

\begin{lemma}[A supermartingale]
\label{lem:supermartingale}
The process
\[
\mathsf M_n=\exp\Big\{\frac M{\alpha\zbig A}\Big(\frac{c_0}{C_2}\mathsf Y_n-\mathsf B_n\Big)\Big\}
\]
is a nonnegative supermartingale with $\mathsf M_0=1$.
\end{lemma}

\begin{proof}
For $n\ge T$ the process is constant. Let $t<T$. The numbers $\mathsf x_i=\norm{r_i^t}^2/(\zbig A\mathsf d_t)$ lie in $[0,1]$ by \eqref{eq:hyp} and $\mathsf d_t\le A$, and $\sum_ip_i\mathsf x_i=S_t/(\zbig A\mathsf d_t)\ge\mathsf d_t/(\zbig AC_2)$. For the $M$ independent draws $I_1,\dots,I_M$ of step $t$ we have $\frac{M}{\zbig A}\cdot\frac{s_t}{\mathsf d_t}=\sum_l\mathsf x_{I_l}$. The chord bound $e^{-x}\le1-c_0x$ on $[0,1]$ gives
\[
\E_t\exp\Big\{-\frac M{\zbig A}\cdot\frac{s_t}{\mathsf d_t}\Big\}\le\Big(1-\frac{c_0\mathsf d_t}{\zbig AC_2}\Big)^M\le\exp\Big\{-\frac{c_0M\mathsf d_t}{\zbig AC_2}\Big\}.
\]
Multiply by $\exp\{\frac{c_0M\mathsf d_t}{\zbig AC_2}\}$, which is known before the draw. The result is $\E_t[\mathsf M_{t+1}/\mathsf M_t]\le1$.
\end{proof}

\begin{lemma}[Residual length up to a stopping time]
\label{lem:length}
Under \eqref{eq:hyp}, for $0<\alpha\le\frac14$ and $u\ge0$
\begin{equation}
\P(L\ge u)\le\exp\Big\{\frac M{\alpha\zbig}\Big(8-\frac{c_0u^2}{8A^2C_2}\Big)\Big\},\qquad \E\big[\Loss_t\ind\{{\mathsf e}>t\}\big]\le\frac{\zbig A^2}2\rho^t .
\label{eq:lengthtail}
\end{equation}
For full batches $L\le8A\sqrt{C_2}$ on every path.
\end{lemma}

So long residual sums need many unlucky draws, and larger batches and smaller steps make them rarer.

\begin{proof}
\emph{Tail.} On $\{L_n\ge u\}$ \cref{lem:pay} gives $\mathsf Y_n\ge u^2/(8A)$ and $\mathsf B_n\le8A$, so $\mathsf M_n\ge\exp\{\frac M{\alpha\zbig}(\frac{c_0u^2}{8A^2C_2}-8)\}$. By \cref{lem:supermartingale} $\E\mathsf M_n\le1$, and Markov's inequality bounds $\P(L_n\ge u)$ by the first expression in \eqref{eq:lengthtail}. Let $n\to\infty$; the events $\{L_n\ge u'\}$ increase to a set that contains $\{L\ge u\}$ for every $u'<u$, and the bound is continuous in $u$.

\emph{Loss.} Let $D_t=\mathsf d_t^2\ind\{t<T\}$. A fit or the event $\{\mathsf e=t+1\}$ can only replace $D_{t+1}$ by zero, so \eqref{eq:hyp} and $\E_ts_t=S_t$ give $\E_tD_{t+1}\le(1-\frac\alpha{4C_2})D_t$ and $\E D_t\le A^2\rho^t$. On $\{{\mathsf e}>t\}$ the loss is at most $\frac12\zbig D_t$: before a fit by \eqref{eq:hyp}, and after a fit because it is zero.

\emph{Full batches.} If $s_t=S_t$, then $s_t/\mathsf d_t\ge \mathsf d_t/C_2$, so $\mathsf Y_n\le C_2\mathsf B_n\le8AC_2$ and $L_n\le8A\sqrt{C_2}$ by \cref{lem:pay}.
\end{proof}

\subsection{Proof of the theorem}

Fix an initialization in $\mathcal G$ and let
\begin{equation}
\mathsf e=\inf\{t:d_h(\psi_t)>\delta\Delta\},\qquad\mathcal A=\{\mathsf e=\infty\} .
\label{eq:exit}
\end{equation}
So $\mathcal A$ is the event that the hidden weights stay close to their start forever.

\begin{lemma}[An exit is unlikely]
\label{lem:exit}
Put
\begin{equation}
U_m=\frac{\delta m\Delta}{C_h},\qquad u_0=A\sqrt{\frac{128C_2}{c_0}} .
\label{eq:Um}
\end{equation}
If $U_m\ge u_0$, then
\[
\Psgd(\mathcal A^c)\le\exp\Big\{-\frac{c_0MU_m^2}{16\,\alpha\zbig A^2C_2}\Big\},
\]
and for full batches $\mathcal A^c$ is empty.
\end{lemma}

\begin{proof}
\emph{The assumption \eqref{eq:hyp} holds.} For $t<\mathsf e$ \cref{lem:drift} applies, also to the step that leads to the exit. So \eqref{eq:hyp} holds with $\mathsf d_t=\sqrt m\dist_F(V_t,\mathcal S)$, and $\mathsf d_t\le\mathsf d_0\le A$ by \cref{lem:interp}. Before a fit $\mathsf d_t>0$ by the second part of \eqref{eq:drift}.

\emph{An exit needs a long path.} Let $\mathsf e<\infty$. Nothing moves after a fit, so $\mathsf e\le\tau$ and $T=\mathsf e$. By \cref{lem:motion} $\delta\Delta<d_h(\psi_{\mathsf e})\le\frac{C_h}mL$, that is, $L>U_m$.

\emph{Probability.} By \eqref{eq:lengthtail} $\Psgd(\mathsf e<\infty)\le\exp\{\frac M{\alpha\zbig}(8-\frac{c_0U_m^2}{8A^2C_2})\}$. Since $U_m\ge u_0$, $8\le\frac{c_0U_m^2}{16A^2C_2}$, and the first claim follows. For full batches $L\le8A\sqrt{C_2}<u_0\le U_m$, so an exit is impossible.
\end{proof}

\begin{proof}[Proof of \cref{thm:random}]
\emph{Rate and fitting time.} The second part of \eqref{eq:lengthtail} is the bound for $\Esgd[\Loss_t\ind_{\mathcal A}]$, with $\frac12\zbig A^2$ in place of $C$. On $\{\tau>t,{\mathsf e}>t\}$ we have $S_t\ge\pmin\Delta^2$, so Markov's inequality gives
\[
\Psgd(\tau>t)\le\Psgd(\mathcal A^c)+\frac{\zbig A^2}{\pmin\Delta^2}\rho^t .
\]
Letting $t\to\infty$ on $\mathcal A$ shows that almost every run in $\mathcal A$ reaches an exact fit.

\emph{Exit probability.} The bound of \cref{lem:exit} equals $\exp\{-\mathsf c\,M(m\Delta)^2/\alpha\}$ with $\mathsf c=c_0\delta^2/(16\zbig A^2C_2C_h^2)$.

\emph{Width.} The condition $U_m\ge u_0$ reads $m\Delta\ge C_hu_0/\delta$. Let $C_1$ be the maximum of $C_hu_0/\delta$, $N$, $4$ and $2\log(D_0+1)/q$ with $D_0,q$ from \eqref{eq:eventprob}. For $m\ge C_1/\Delta$ then $\Pinit(\mathcal G^c)\le e^{-qm/2}$, and the theorem holds with $c_1=\min\{\mathsf c,q/2\}$ and $C=\zbig A^2/\pmin$.

\emph{Polynomial bounds.} By \eqref{eq:kappa}, \eqref{eq:constants}, \eqref{eq:tolerances}, \eqref{eq:eventprob}, \eqref{eq:C2} and \eqref{eq:Ch}, for fixed $H$ and bounded inputs the numbers $C_h$, $u_0$, $1/\delta$, $D_0$, $1/q$, $C_2$ and $1/\mathsf c$ are bounded by a polynomial in $N,k,1+B,\kappa^{-1},\pmin^{-1}$, and hence so are $1/c_1$, $C$ and $C_1$. The degree of the polynomial grows with $H$, because \eqref{eq:tolerances} raises the tolerance to the third power in every layer.
\end{proof}

\subsection{Finite grids}
\label{app:finite}

The unbounded grid $\Delta\Z$ is a convenience. Clip the hidden codes at $\pm R$ for a multiple $R\ge1$ of $\Delta$, that is, replace $\gdel$ by $\sigma\circ\mathsf{clip}_R\circ Q_\Delta$ and $g_0$ by $\sigma\circ\mathsf{clip}_R$ with $\mathsf{clip}_R(s)=\max\{-R,\min\{R,s\}\}$. Clipping is monotone, odd and does not increase distances or second moments, so $\abs{\gdel-g_0}\le\sbar\Delta/2$, \ref{q3} and all upper bounds of \cref{app:act,app:init} remain valid, and the backward slopes stay bounded by $\sbar$ whether or not clipped units are masked. The number $a_*$ stays positive, because $Z_s\,\mathsf{clip}_R(Q_h(Z_s))\ge0$, and the product is at least $\frac12$ for $\abs{Z_s}\ge1$ and every $h\le1$. In the proof of \cref{lem:firstgram} the case $h>0$ needs a single threshold. In the case $h=0$ every activation has a kink where its argument passes $R$, and possibly at $0$ and $-R$; for almost every $w$ no difference $w^\T(x_i-x_l)/\sqrt d$ is $0$, $\pm R$ or $\pm2R$, so the kinks of different inputs at $R$ meet no other kink. So $\zeta_*>0$, and \cref{thm:rate,thm:travel,thm:random} and \cref{prop:lower,cor:approx} hold with constants that also depend on $R$. In \cref{thm:rate,thm:travel} the output grid can be finite as well: no output $V_t\phi_i^t$ is larger than $2\sqrt2A$ by \eqref{eq:stability} and by the bound $\norm{V_t}_F\le2A/\sqrt m$ of \cref{lem:energy}, so levels beyond $3A+1$ are never used.
\section{Depth}
\label{app:depth}
\subsection{Gram matrices of deep rounded networks}
\label{app:depthgram}

In this section the data, the labels and the sampling probabilities are fixed, and $\norm{x_i}\le\sqrt d$. The section proves part (i) of \cref{thm:depthtime} from the bottom up: first scalar recursions for the squared length of one feature vector, then one layer with $N$ inputs, then all layers together. The letters $c,C>0$ denote absolute constants up to \cref{lem:floor}, and constants that depend only on the data, the labels and the probabilities $p_i$ afterwards. The constants never depend on $H,m,\Delta,\alpha$.

\subsubsection{Scalar recursions}

For $v\ge0$ and a standard Gaussian $G$ put $X_v=\sqrt{1+v}\,G$ and
\[
\mathsf F_\Delta(v)=\E\gdel(X_v)^2,\qquad\mathsf F=\mathsf F_0,\qquad\chi(v)=\E\sigma'(X_v)^2 .
\]
If the features of a layer have squared length $v$ per unit, the features of the next layer have squared length $\mathsf F_\Delta(v)$ per unit at infinite width. Let
\begin{equation}
I=[0,\tfrac65],\qquad\mathsf k_\sigma=0.54\text{ for }\tanh,\qquad\mathsf k_\sigma=\tfrac1{\sqrt3}\text{ for ReLU, GELU and SiLU.}
\label{eq:ksigma}
\end{equation}

\begin{lemma}[Scalar recursions]
\label{lem:scalar}
The following statements hold.
\begin{enumerate}[label=(\alph*)]
\item $0\le\mathsf F'\le\mathsf k_\sigma$ on $I$, and $\chi$ is Lipschitz continuous on $I$.
\item $\mathsf F$ maps $I$ into itself and has a unique fixed point $v_\sigma\in I$. The number $\chi_\sigma=\chi(v_\sigma)$ satisfies $\mathsf k_\sigma<\sqrt{\chi_\sigma}<1$. For $\tanh$, ReLU, GELU and SiLU, $v_\sigma=0.4639,\,1,\,0.8436,\,0.6304$ and $\chi_\sigma=0.3989,\,\frac12,\,0.4865,\,0.4133$.
\item For $0\le\Delta\le1$ and $v\in I$: $\mathsf F_\Delta(v)\le1.15$ and $\abs{\mathsf F_\Delta(v)-\mathsf F(v)}\le C\Delta^2$.
\end{enumerate}
\end{lemma}

So the squared lengths settle at $v_\sigma$, and rounding changes the lengths only at the order $\Delta^2$.

\begin{proof}
Let $\varphi_s$ be the density of $\N(0,s)$ with $s=1+v\in[1,\frac{11}5]$, write $X=X_v$, and let $\psi=\sigma^2$. The function $\psi'$ is Lipschitz continuous and $\abs{\psi'(x)}\le C\abs x$.

\emph{(a)} Differentiation under the integral gives $\mathsf F'(v)=\frac1{2s}\E[X\psi'(X)]$. For the three unbounded activations \eqref{eq:gate} gives $\psi(x)+\psi(-x)=x^2\big(\frac12+2(\mathsf h(x)-\frac12)^2\big)$. The function increases for $x>0$, so $\mathsf F'\ge0$. The Cauchy--Schwarz inequality, \cref{lem:slopes}(b) and \cref{lem:contract}(a) with $\mathsf E=U=X$ give
\[
\mathsf F'(v)=\frac{\E[X\sigma(X)\sigma'(X)]}s\le\frac{(\E\sigma(X)^2)^{1/2}(\E X^2\sigma'(X)^2)^{1/2}}s\le\sqrt{\tfrac12\cdot\tfrac23}=\frac1{\sqrt3}.
\]
For $\tanh$ we have $\mathsf F'(v)=\frac12\E\psi''(X)$ and $\sigma\sigma''=-2\sigma^2\sigma'\le0$, so $\mathsf F'(v)\le\chi(v)\le\frac1{\sqrt{2\pi}}\int\sech^4<0.54$, and $\mathsf F'\ge0$ because $\psi$ increases in $\abs x$. The function $\chi$ is Lipschitz continuous because $\partial_s\varphi_s$ is integrable, uniformly for $s\ge1$, and $\sigma'$ is bounded.

\emph{(b)} $\mathsf F\le1$ for $\tanh$, and $\mathsf F(v)\le\frac{1+v}2\le1.1$ on $I$ for the others by \cref{lem:slopes}(b). So $\mathsf F$ maps $I$ into itself, and by (a) $\mathsf F$ is a contraction with a unique fixed point. For ReLU $\mathsf F(v)=\frac{1+v}2$, so $v_\sigma=1$ and $\chi_\sigma=\P(G>0)=\frac12$. For the other activations the numbers are one-dimensional integrals of analytic functions with Gaussian decay, evaluated by trapezoidal sums, which converge exponentially fast. Hence $\sqrt{\chi_\sigma}\ge0.63>\mathsf k_\sigma+0.05$ in all cases.

\emph{(c)} The first bound is trivial for $\tanh$ and follows from \cref{lem:moments} for the others. For the second bound expand $\psi$ around $x$: $\abs{\psi(Q_\Delta(x))-\psi(x)-\psi'(x)(Q_\Delta(x)-x)}\le C\Delta^2$. On a rounding cell the factor $Q_\Delta(x)-x$ has mean zero, so subtracting the value of $\psi'\varphi_s$ at the center of the cell shows
\[
\Big|\int(Q_\Delta(x)-x)\,\psi'(x)\varphi_s(x)\,dx\Big|\le\tfrac{\Delta^2}2\int\abs{(\psi'\varphi_s)'}\le C\Delta^2 .\qedhere
\]
\end{proof}

\subsubsection{One layer}

Let $K$ be a positive semidefinite $N\times N$ matrix with diagonal entries in $I$. Let $Z\sim\N(0,K+\mathbf1\mathbf1^\T)$ and $y=g_\Delta(Z)$, and define
\begin{equation}
\begin{gathered}
M_\Delta(K)=\E[yy^\T],\qquad r_{ij}(K)=\big(K_{ii}+K_{jj}-2K_{ij}\big)^{1/2},\\
d(K)=\max_i\abs{K_{ii}-v_\sigma},\qquad D(K)=\max_{i,j}\abs{K_{ii}-K_{jj}}.
\end{gathered}
\label{eq:layerdefs}
\end{equation}
Here $r_{ij}(K)$ is the distance between two feature vectors with the Gram matrix $K$, $d(K)$ is the largest distance of a squared length from the limit $v_\sigma$, and $D(K)$ is the largest difference of two squared lengths. The variances of the $Z_i$ lie in $[1,\frac{11}5]$; they are at least one because of the common bias. Put $\Gamma_0=(x_i^\T x_j/d)_{ij}$. By the Gaussian initialization, $\Gamma_\ell$ is, conditionally on the earlier layers, the average of $m$ independent copies of $yy^\T$ with $K=\Gamma_{\ell-1}$, so its conditional mean is $M_\Delta(\Gamma_{\ell-1})$. The \emph{population recursion} replaces the average by its mean, $\Gamma_\ell=M_\Delta(\Gamma_{\ell-1})$. In the next lemmas $0\le\Delta\le1$ and $M=M_\Delta(K)$.

\begin{lemma}[Lengths]
\label{lem:layerlength}
$M_{ii}\le1.15$, $\abs{M_{ii}-\mathsf F(K_{ii})}\le C\Delta^2$ and $D(M)\le\mathsf k_\sigma D(K)+C\Delta^2$.
\end{lemma}

\begin{proof}
We have $M_{ii}=\mathsf F_\Delta(K_{ii})$. The first two claims are \cref{lem:scalar}(c), and the third follows from the second and \cref{lem:scalar}(a).
\end{proof}

\begin{lemma}[Distances]
\label{lem:layerdist}
The following statements hold.
\begin{enumerate}[label=(\alph*)]
\item $r_{ij}(M)\le\sqrt{2/3}\;r_{ij}(K)+2\Delta$.
\item $r_{ij}(M)\le\sqrt{\chi_\sigma+C\,d(K)}\;r_{ij}(K)+C\,D(K)+2\Delta$.
\end{enumerate}
\end{lemma}

So a layer contracts distances, up to an error of the order $\Delta$. Part (b) gives the exact factor once all squared lengths are close to $v_\sigma$.

\begin{proof}
By \ref{q1}, $y_i-y_j$ differs from $\sigma(Z_i)-\sigma(Z_j)$ by at most $\sbar\Delta\le2\Delta$. So it suffices to bound $\norm{\sigma(Z_i)-\sigma(Z_j)}_{L^2}$. Write $r=r_{ij}(K)$.

\emph{(a)} Put $\mathsf E=Z_i-Z_j$, which has variance $r^2$, and $U_s=Z_j+s\mathsf E$ for $0\le s\le1$. Because of the common bias $\Var U_s\ge1$. Minkowski's inequality and \cref{lem:contract}(a) give
\[
\norm{\sigma(Z_i)-\sigma(Z_j)}_{L^2}\le\int_0^1\norm{\mathsf E\,\sigma'(U_s)}_{L^2}ds\le\sqrt{2/3}\;r .
\]

\emph{(b)} Put $a_i=\sqrt{1+K_{ii}}$ and $G_i=Z_i/a_i$. The pair $(G_i,G_j)$ consists of standard Gaussian variables with some correlation $\varsigma$. For a Lipschitz function $f$ with Hermite coefficients $f_n$,
\begin{equation}
\E(f(G_i)-f(G_j))^2=2\sum_{n\ge1}(1-\varsigma^n)f_n^2\le2(1-\varsigma)\sum_{n\ge1}nf_n^2=2(1-\varsigma)\,\E f'(G_i)^2 .
\label{eq:hermite}
\end{equation}
Apply \eqref{eq:hermite} to $f(x)=\sigma(a_ix)$. The right side is $2(1-\varsigma)a_i^2\,\chi(K_{ii})=\norm{a_iG_i-a_iG_j}_{L^2}^2\,\chi(K_{ii})$. Moreover $\norm{a_iG_i-a_iG_j}_{L^2}\le r+\abs{a_i-a_j}$, $\abs{a_i-a_j}\le D(K)$, and $\norm{\sigma(a_iG_j)-\sigma(a_jG_j)}_{L^2}\le\sbar\abs{a_i-a_j}$. Together
\[
\norm{\sigma(Z_i)-\sigma(Z_j)}_{L^2}\le\sqrt{\chi(K_{ii})}\,\big(r+D(K)\big)+\sbar D(K),
\]
and $\chi(K_{ii})\le\chi_\sigma+C\,d(K)$ by \cref{lem:scalar}(a).
\end{proof}

For the smallest eigenvalue we split off an independent part of the Gaussian vector $Z$.

\begin{lemma}[Decoupling]
\label{lem:decouple}
Let $0<t'\le\sqrt{\lambda_{\min}(K)}$. Then $Z=S+t'G$ in law, with independent centered Gaussian vectors $S$ and $G\sim\N(0,I_N)$ and with $\Var S_i\ge1$, and
\begin{equation}
M\succeq\diag\big(\E\Var(y_i\mid S_i)\big)_{i\le N}.
\label{eq:decouple}
\end{equation}
\end{lemma}

\begin{proof}
Since $K\succeq t'^2I_N$, the matrix $K-t'^2I_N+\mathbf1\mathbf1^\T$ is a covariance matrix with diagonal entries at least one; let $S$ have this covariance. Given $S$ the coordinates of $y$ are independent, so $M\succeq\E[\operatorname{Cov}(y\mid S)]$ is at least the diagonal matrix in \eqref{eq:decouple}.
\end{proof}

\begin{lemma}[The smallest eigenvalue contracts at most by the factor $\chi_\sigma$]
\label{lem:layereigen}
With $t=\sqrt{\lambda_{\min}(K)}$ and the constant $a_*$ of \cref{app:init}
\[
\lambda_{\min}(M)\ge\max\big\{a_*^2,\ \chi_\sigma-C(d(K)+t+\Delta)\big\}\,t^2 .
\]
\end{lemma}

\begin{proof}
Let $t>0$ and take $t'=t$ in \cref{lem:decouple}. Define two functions of $s\in\R$, the average slope of the rounded and of the smooth activation around $s$,
\[
\mathsf b(s)=t^{-1}\E[G_ig_\Delta(s+tG_i)],\qquad\mathsf a(s)=t^{-1}\E[G_i\sigma(s+tG_i)]=\E\sigma'(s+tG_i).
\]
The Cauchy--Schwarz inequality gives $\Var(y_i\mid S_i)\ge\big(\E[G_iy_i\mid S_i]\big)^2=t^2\mathsf b(S_i)^2$. By \eqref{eq:decouple} it suffices to bound $\E\mathsf b(S_i)^2$ from below. Let $w=\Var Z_i$.

\emph{First bound.} Gaussian regression gives $\E[tG_i\mid Z_i]=(t^2/w)Z_i$, hence $\E\mathsf b(S_i)=\E[Z_ig_\Delta(Z_i)]/w\ge a_*$, and $\E\mathsf b(S_i)^2\ge a_*^2$ by Jensen's inequality.

\emph{The smooth slope.} Since $\sigma'$ is bounded and has bounded variation, $\int\abs{\sigma'(s+t\mathsf g)-\sigma'(s)}^2ds\le Ct\abs{\mathsf g}$ for every $\mathsf g$. The density of $S_i$ is bounded, so $\E\Var(\sigma'(Z_i)\mid S_i)\le\E\abs{\sigma'(S_i+tG_i)-\sigma'(S_i)}^2\le Ct$. As $\mathsf a(S_i)=\E[\sigma'(Z_i)\mid S_i]$,
\[
\E\mathsf a(S_i)^2=\E\sigma'(Z_i)^2-\E\Var(\sigma'(Z_i)\mid S_i)\ge\chi_\sigma-C(d(K)+t).
\]

\emph{The difference of the slopes.} We have $\E[\mathsf a(S_i)(\mathsf b(S_i)-\mathsf a(S_i))]=t^{-1}\E\big[(g_\Delta-\sigma)(Z_i)\,\E[\mathsf a(S_i)G_i\mid Z_i]\big]$. With $\mathsf v^2=w-t^2$ the conditional law given $Z_i=z$ is $S_i=\frac{\mathsf v^2}wz+\frac{\mathsf vt}{\sqrt w}\xi$ and $G_i=\frac twz-\frac{\mathsf v}{\sqrt w}\xi$ with a standard Gaussian $\xi$. The function $\mathsf a$ is smooth, and integration by parts in $\xi$ gives
\[
\E[\mathsf a(S_i)G_i\mid Z_i]=\frac{tZ_i}w\,\E[\mathsf a(S_i)\mid Z_i]-\frac{t\mathsf v^2}w\,\E[\mathsf a'(S_i)\mid Z_i].
\]
Here $\abs{\mathsf a}\le\sbar$, and $\int\abs{\mathsf a'}$ is at most the total variation of $\sigma'$, so $\E\abs{\mathsf a'(S_i)}\le C$. The right side therefore has mean absolute value at most $Ct$. Since $\abs{g_\Delta-\sigma}\le\sbar\Delta/2$, $\abs{\E[\mathsf a(\mathsf b-\mathsf a)]}\le C\Delta$.

\emph{Second bound.} $\mathsf b^2\ge\mathsf a^2+2\mathsf a(\mathsf b-\mathsf a)$, so $\E\mathsf b(S_i)^2\ge\chi_\sigma-C(d(K)+t+\Delta)$.
\end{proof}

\begin{lemma}[Rounding separates]
\label{lem:layergain}
There is an absolute constant $c_1>0$ with $\lambda_{\min}(M)\ge c_1\,\Delta\min\{\sqrt{\lambda_{\min}(K)},\Delta\}$.
\end{lemma}

So if $\lambda_{\min}(K)$ is far below $\Delta^2$, the next rounded layer increases the smallest eigenvalue again.

\begin{proof}
Let $\Delta>0$ and take $t'=\min\{\sqrt{\lambda_{\min}(K)},\Delta\}>0$ in \cref{lem:decouple}. The thresholds $(l+\frac12)\Delta$ in $[0,\frac32]$ are at least $c/\Delta$ in number and have distance $\Delta$. The variance of $S_i$ lies in $[1,\frac{11}5]$, so with probability at least $ct'/\Delta$ the variable $S_i$ is within $t'/4$ of one of these thresholds. Given such an $S_i$, each of the events $G_i\ge\frac12$ and $G_i\le-\frac12$ has probability at least $0.3$, and they put the code of $Z_i$ at $(l+1)\Delta$ or above and at $l\Delta$ or below. By \cref{lem:slopes}(a) the values of $y_i$ in the two cases differ by at least $\sigma((l+1)\Delta)-\sigma(l\Delta)\ge\Delta\sech^2(2)$. Hence $\Var(y_i\mid S_i)\ge c\Delta^2$ on an event of probability at least $ct'/\Delta$, and \eqref{eq:decouple} proves the claim.
\end{proof}

A consequence is a floor below which the smallest eigenvalue cannot fall, even with sampling errors.

\begin{lemma}[A floor for the smallest eigenvalue]
\label{lem:floor}
Let $c_1$ be the constant of \cref{lem:layergain}, and let $\mathsf g>0$ satisfy $\sqrt{\mathsf g}\le\frac12c_1\Delta$ and $\mathsf g\le\frac12c_1\Delta^2$. Let the diagonal entries of $\Gamma_{\ell-1}$ lie in $I$. If $\lambda_{\min}(\Gamma_{\ell-1})\ge\mathsf g$ and every entry of $\Gamma_\ell-M_\Delta(\Gamma_{\ell-1})$ is at most $\mathsf g/N$ in absolute value, then $\lambda_{\min}(\Gamma_\ell)\ge\mathsf g$.
\end{lemma}

\begin{proof}
By \cref{lem:layergain} $\lambda_{\min}(M_\Delta(\Gamma_{\ell-1}))\ge\min\{c_1\Delta\sqrt{\mathsf g},c_1\Delta^2\}\ge2\mathsf g$. The sampling error has operator norm at most $\mathsf g$.
\end{proof}

\subsubsection{All layers}

\paragraph{Definitions.} Let $J$ be the first integer $j\ge1$ with $\chi_\sigma^{j-1}\le\Delta^2$. From this layer on the factor $\chi_\sigma^\ell$ is at most $\Delta^2$. Put
\begin{equation}
\Lambda_\ell=\chi_\sigma^\ell+\Delta^2,\qquad\theta=\max\{\chi_\sigma^H,\Delta^2\},\qquad\varepsilon_{H,\Delta}=\frac{c_0\,\zeta_*^2\,\theta^2}{(N\min\{H,J\})^2},\qquad\bar\Delta=\Delta+\sqrt{\varepsilon_{H,\Delta}},
\label{eq:spectrumdefs}
\end{equation}
with an absolute constant $c_0\in(0,1]$ that is chosen small enough for the proofs below. The number $\varepsilon_{H,\Delta}$ is chosen such that the sampling errors of the first $\min\{H,J\}$ layers add up to at most $c_0\zeta_*\theta$, a small multiple of the smallest eigenvalue. We assume
\begin{equation}
\text{every entry of }\ \Gamma_\ell-M_\Delta(\Gamma_{\ell-1}),\ 1\le\ell\le H,\ \text{ is at most }\varepsilon:=\varepsilon_{H,\Delta}\text{ in absolute value.}
\label{eq:sampling}
\end{equation}
For the population recursion \eqref{eq:sampling} holds trivially. Under \eqref{eq:sampling} all diagonal entries of all $\Gamma_\ell$ are at most $1.15+\varepsilon\le\frac65$ by \cref{lem:layerlength}, so the lemmas on one layer apply to every layer. Four elementary facts are used:
\begin{equation}
J\Delta\le C,\qquad\varepsilon\le\theta\le\Lambda_\ell,\qquad\theta\le\chi_\sigma^{-1}\chi_\sigma^{\ell-1}\ \text{ for }\ell\le\min\{J,H\},\qquad\theta=\Delta^2\ \text{ if }J\le H .
\label{eq:theta}
\end{equation}
The first holds since $J\le C\log(e/\Delta)$, and the second is clear from the definitions. The last two hold because $\chi_\sigma\Delta^2<\chi_\sigma^{J-1}\le\Delta^2$ if $J\ge2$, and $\chi_\sigma^{H-1}>\Delta^2$ if $H<J$. For a fixed pair $i,j$ write
\[
d_\ell=d(\Gamma_\ell),\qquad D_\ell=D(\Gamma_\ell),\qquad r_\ell=r_{ij}(\Gamma_\ell).
\]

\begin{lemma}[Lengths and distances at every depth]
\label{lem:depthdist}
Under \eqref{eq:sampling}, for $1\le\ell\le H$, $d_\ell\le C(\mathsf k_\sigma^\ell+\Delta^2+\varepsilon)$ and $r_\ell^2\le C\Lambda_\ell$. In particular $\lambda_{\min}(\Gamma_\ell)\le\frac12r_\ell^2\le C\Lambda_\ell$.
\end{lemma}

\begin{proof}
\emph{Lengths.} \Cref{lem:layerlength} and \cref{lem:scalar}(a),(b) give
\[
d_\ell\le\mathsf k_\sigma d_{\ell-1}+C\Delta^2+\varepsilon,\qquad D_\ell\le\mathsf k_\sigma D_{\ell-1}+C\Delta^2+2\varepsilon .
\]
Iterating the first inequality proves the first claim.

\emph{Distances.} The sampling error changes $r_{ij}^2$ by at most $4\varepsilon$. By \cref{lem:layerdist} and the bound for $d_{\ell-1}$ there is a constant $C_1$ with
\[
r_\ell\le\sqrt{2/3}\,r_{\ell-1}+2\bar\Delta,\qquad
r_\ell\le\sqrt{\chi_\sigma}\,\big(1+C(\mathsf k_\sigma^\ell+\Delta^2+\varepsilon)\big)r_{\ell-1}+C_1D_{\ell-1}+2\bar\Delta .
\]
To remove the term with $D_{\ell-1}$, put $\mathsf B=C_1/(\sqrt{\chi_\sigma}-\mathsf k_\sigma)$ and $\mathsf T_\ell=r_\ell+\mathsf BD_\ell$. Since $C_1+\mathsf B\mathsf k_\sigma=\mathsf B\sqrt{\chi_\sigma}$,
\[
\mathsf T_\ell\le\sqrt{\chi_\sigma}\,\big(1+C(\mathsf k_\sigma^\ell+\Delta^2+\varepsilon)\big)\mathsf T_{\ell-1}+C\bar\Delta .
\]
For $\ell\le\min\{J,H\}$ the product of the brackets is bounded, since $J\Delta^2\le C$ and $\min\{J,H\}\varepsilon\le C$. Summing the geometric series gives $r_\ell\le\mathsf T_\ell\le C(\chi_\sigma^{\ell/2}+\bar\Delta)$. For $\ell>J$ the first recursion for $r_\ell$, started from $r_J\le C\bar\Delta$, gives $r_\ell\le C\bar\Delta$. As $\bar\Delta^2\le2\Delta^2+2\varepsilon\le C\Lambda_\ell$, we have $r_\ell^2\le C\Lambda_\ell$ in both cases.

\emph{Smallest eigenvalue.} Insert the unit vector $(e_i-e_j)/\sqrt2$, with standard basis vectors $e_i,e_j$, into the quadratic form of $\Gamma_\ell$.
\end{proof}

\begin{lemma}[Lower bound up to layer $J$]
\label{lem:depthlow}
Under \eqref{eq:sampling} there is an absolute constant $c>0$ with $\lambda_{\min}(\Gamma_\ell)\ge c\,\zeta_*\chi_\sigma^{\ell-1}$ for $1\le\ell\le\min\{J,H\}$.
\end{lemma}

\begin{proof}
Let $\mathsf l_\ell=\lambda_{\min}(\Gamma_\ell)$. By the definition of $\zeta_*$, $\mathsf l_1\ge\zeta_*-N\varepsilon\ge\frac12\zeta_*$. Let $2\le\ell\le\min\{J,H\}$. By \cref{lem:depthdist} $\sqrt{\mathsf l_{\ell-1}}\le C(\chi_\sigma^{\ell/2}+\bar\Delta)$, and \cref{lem:layereigen} gives
\[
\mathsf l_\ell\ge\mathsf a_\ell\mathsf l_{\ell-1}-N\varepsilon,\qquad\mathsf a_\ell=\max\big\{a_*^2,\ \chi_\sigma-C(\mathsf k_\sigma^\ell+\chi_\sigma^{\ell/2}+\bar\Delta)\big\}\le1 .
\]
Only an absolute number of these layers have $C(\mathsf k_\sigma^\ell+\chi_\sigma^{\ell/2}+\bar\Delta)>\frac12\chi_\sigma$, because $\sqrt\varepsilon$ is small by the choice of $c_0$ and $J\le C$ if $\Delta\ge c$. Moreover $\min\{J,H\}\bar\Delta\le J\Delta+\sqrt{c_0}\,\zeta_*\theta/N\le C$. Hence $\prod_{2\le j\le\ell}\mathsf a_j\ge c\chi_\sigma^{\ell-1}$, and
\[
\mathsf l_\ell\ge c\,\zeta_*\chi_\sigma^{\ell-1}-\min\{J,H\}N\varepsilon\ge c'\zeta_*\chi_\sigma^{\ell-1},
\]
where the last step uses $\min\{J,H\}N\varepsilon\le c_0\zeta_*\theta$, \eqref{eq:theta} and the smallness of $c_0$.
\end{proof}

\begin{lemma}[Spectrum at every depth]
\label{lem:spectrum}
Under \eqref{eq:sampling}, for $0<\Delta\le1$ and $1\le\ell\le H$,
\begin{equation}
c\,\Lambda_\ell\le\lambda_{\min}(\Gamma_\ell)\le C\Lambda_\ell,\qquad
\max_{i,j}r_{ij}(\Gamma_\ell)^2\le C\Lambda_\ell,\qquad c\le(\Gamma_\ell)_{ii}\le\tfrac65 .
\label{eq:spectrum}
\end{equation}
At width $m$ the condition \eqref{eq:sampling} fails with probability at most $2N^2He^{-cm\varepsilon_{H,\Delta}^2}$. The number $\varepsilon_{H,\Delta}$ is bounded below by a positive number that depends only on $H$ and the data, and by one that depends only on $\Delta$ and the data.
\end{lemma}

So the smallest eigenvalue falls by the factor $\chi_\sigma$ per layer down to the order $\Delta^2$ and stays there in all deeper layers.

\begin{proof}
\emph{Upper bounds.} See \cref{lem:depthdist} and the remark after \eqref{eq:sampling}.

\emph{Lower bound for $\ell<J$.} Here $\chi_\sigma^{\ell-1}>\Delta^2$, so \cref{lem:depthlow} gives $\lambda_{\min}(\Gamma_\ell)\ge c\Lambda_\ell$.

\emph{Lower bound for $J\le\ell\le H$.} By \cref{lem:depthlow} and $\chi_\sigma^{J-1}\ge\chi_\sigma\Delta^2$, $\lambda_{\min}(\Gamma_J)\ge\mathsf c\,\zeta_*\Delta^2$ for an absolute constant $\mathsf c>0$. Decrease $\mathsf c$ so that $\mathsf g=\mathsf c\,\zeta_*\Delta^2$ satisfies the conditions of \cref{lem:floor}. The sampling error satisfies $N\varepsilon\le c_0\zeta_*\Delta^2\le\mathsf g$ for small $c_0$, since $\theta=\Delta^2$ by \eqref{eq:theta}. Repeated application of \cref{lem:floor} gives $\lambda_{\min}(\Gamma_\ell)\ge\mathsf c\,\zeta_*\Delta^2$. For these layers $\chi_\sigma^\ell\le\Delta^2$, so $\Lambda_\ell\le2\Delta^2$.

\emph{Diagonal entries.} If $d_\ell\le\frac12v_\sigma$, then $(\Gamma_\ell)_{ii}\ge\frac12v_\sigma$. Otherwise \cref{lem:depthdist} gives $C(\mathsf k_\sigma^\ell+\Delta^2+\varepsilon)>\frac12v_\sigma$. So one of the three terms is at least a positive constant. In each case $\Lambda_\ell\ge c$: for the first term because then $\ell\le C$, and for the other two because $\Delta^2,\varepsilon\le\Lambda_\ell$. Hence $(\Gamma_\ell)_{ii}\ge\lambda_{\min}(\Gamma_\ell)\ge c$.

\emph{Probability.} Apply \cref{lem:concentration} with $\varepsilon=\varepsilon_{H,\Delta}$ to every layer, conditionally on the previous layer. The last claim holds because $\theta\ge\chi_\sigma^H$, $\theta\ge\Delta^2$ and $\min\{H,J\}\le H,J$.
\end{proof}

\subsection{Fitting time across depths (\cref{thm:depthtime})}
\label{app:depthtime}

The time to the exact fit is governed by the normalized Gram matrix of the last features. We first state what the proof uses about a run, then bound the time from above and from below under these conditions, and at the end verify the conditions.

\subsubsection{Conditions on a run}

Write
\begin{equation}
\Lambda=\chi_\sigma^H+\Delta^2,\qquad f_i=\frac{\phi_i^0}{\sqrt m},\qquad\mathsf K_{ij}=f_i^\T f_j,\qquad\mathsf a_i=\norm{f_i} .
\label{eq:timedefs}
\end{equation}
The conditions are that for some constants $c,C>0$ and some number $\mathsf L\ge1$
\begin{equation}
\mathsf K\succeq c\Lambda I_N,\qquad\max_{i,j}\norm{f_i-f_j}^2\le C\Lambda,\qquad c\le\mathsf a_i^2=\mathsf K_{ii}\le\tfrac32 ,
\label{eq:Kdepth}
\end{equation}
\begin{equation}
\norm{\phi_i^t-\phi_i^0}\le\frac{\Delta\sqrt m}{48\,\mathsf L},\qquad\norm{\phi_i^t}^2\le2m\quad\text{for all }i,t,\qquad L_\infty=\alpha\sum_tX_t\le\mathsf L .
\label{eq:runcond}
\end{equation}
The readout starts at $V_0=0$ and follows \eqref{eq:readoutrule}. The labels lie on the grid and are not all equal, as in \cref{thm:depthtime}. The constants $c,C$ below depend only on the constants in \eqref{eq:Kdepth}, the data, the labels and the $p_i$, and not on $\mathsf L$. Put
\begin{equation}
\mathsf h=\tfrac9{16}\Delta .
\label{eq:htime}
\end{equation}

\begin{lemma}[Comparison with fixed features]
\label{lem:compare}
Define errors $w_i^t\in\R^k$ by $w_i^0=y_i$ and
\begin{equation}
w_i^{t+1}=w_i^t+\alpha\sum_j\pi_j^t\,\mathsf K_{ij}\,r_j^t .
\label{eq:fixedrec}
\end{equation}
Under \eqref{eq:runcond}, for every schedule,
\begin{equation}
r_i^t=-w_i^t+e_i^t,\qquad\norm{e_i^t}_\infty\le\mathsf h,\qquad-\inner{r_i^t}{w_i^t}\ge\tfrac7{16}\norm{r_i^t}^2,\qquad\norm{r_i^t}\le\tfrac{16}7\norm{w_i^t} .
\label{eq:compare}
\end{equation}
\end{lemma}

So the true residuals agree, up to a fixed fraction of the spacing, with the residuals of a model whose features never move.

\begin{proof}
By \eqref{eq:fixedrec} $y_i-w_i^t=-\alpha\sum_{s<t}\sum_j\pi_j^s\mathsf K_{ij}r_j^s$. By \eqref{eq:readoutrule} $V_t\phi_i^t$ is the same sum with $\frac1m\inner{\phi_j^s}{\phi_i^t}$ in place of $\mathsf K_{ij}$. By \eqref{eq:runcond} the two kernels differ by at most $2\sqrt2\,\frac\Delta{48\mathsf L}$, so the two sums differ by at most $\mathsf L\cdot\frac{2\sqrt2\Delta}{48\mathsf L}\le\frac\Delta{16}$. The rounding of the output adds an error of at most $\frac\Delta2$ per coordinate. The first two claims follow. By \ref{q2} $-\inner{r_i^t}{w_i^t}=\inner{r_i^t}{r_i^t-e_i^t}\ge(1-\frac9{16})\norm{r_i^t}^2$, and the last claim follows with the Cauchy--Schwarz inequality.
\end{proof}

\subsubsection{Upper bound for the fitting time}

\begin{lemma}[Energy]
\label{lem:timeenergy}
Let $E_t=\sum_{i,j}(\mathsf K^{-1})_{ij}\inner{w_i^t}{w_j^t}$. Under \eqref{eq:Kdepth} and \eqref{eq:runcond}
\begin{equation}
E_{t+1}\le E_t-\tfrac38\alpha s_t,\qquad E_0\le\frac C\Lambda,\qquad S_t\le CE_t,\qquad E_t\le\frac C\Lambda\,S_t\ \text{ if }S_t>0 .
\label{eq:energystep}
\end{equation}
\end{lemma}

\begin{proof}
Insert \eqref{eq:fixedrec} into the quadratic form. The matrix $\mathsf K^{-1}$ cancels against $\mathsf K$, and by \eqref{eq:compare}, Jensen's inequality and $\mathsf K_{ii}\le2$
\[
E_{t+1}=E_t+2\alpha\sum_j\pi_j^t\inner{w_j^t}{r_j^t}+\alpha^2\Big\Vert\sum_j\pi_j^tr_j^tf_j^\T\Big\Vert_F^2\le E_t-2\alpha\cdot\tfrac7{16}s_t+2\alpha^2s_t\le E_t-\tfrac38\alpha s_t .
\]
By \eqref{eq:Kdepth} $E_t\le\frac C\Lambda\sum_i\norm{w_i^t}^2$, which gives the bound for $E_0$. The Cauchy--Schwarz inequality for the form $\mathsf K^{-1}$ gives $\norm{w_i^t}^2\le\mathsf K_{ii}E_t\le2E_t$, and \eqref{eq:compare} gives $S_t\le CE_t$. If $S_t>0$, then $S_t\ge\pmin\Delta^2$, and \eqref{eq:compare} gives $\sum_i\norm{w_i^t}^2\le CS_t$.
\end{proof}

\begin{lemma}[Upper bound]
\label{lem:timeupper}
Under \eqref{eq:Kdepth} and \eqref{eq:runcond}, if $\E_t\pi_i^t=p_i$ for the conditional mean given the past, then $\Psgd(\tau>t)\le C\Delta^{-4}e^{-c\alpha\Lambda t}$ for all $t$, and $\Esgd\tau\le C\log(e/\Delta)/(\alpha\Lambda)$.
\end{lemma}

\begin{proof}
We have $\E_ts_t=S_t$. By \eqref{eq:energystep} $\E_t[E_{t+1}\ind\{\tau>t+1\}]\le(1-c\alpha\Lambda)E_t\ind\{\tau>t\}$. Iterate this inequality, and use $S_t\le CE_t$, the bound $S_t\ge\pmin\Delta^2$ before the fit, and $\Lambda\ge\Delta^2$:
\[
\Psgd(\tau>t)\le\frac{\Esgd[S_t\ind\{\tau>t\}]}{\pmin\Delta^2}\le\frac C{\Lambda\Delta^2}e^{-c\alpha\Lambda t}\le C\Delta^{-4}e^{-c\alpha\Lambda t}.
\]
Summing $\min\{1,\cdot\}$ over $t$ gives the second claim.
\end{proof}

\subsubsection{Lower bound for the fitting time}

For the lower bound any schedule is allowed. If $\Lambda$ is small, all features are nearly parallel. One step then changes all errors by nearly the same amount, and the differences between the errors decay slowly. The lengths $\mathsf a_i$ may differ by much more than $\Lambda$, so we first divide the errors by the lengths. Define
\begin{equation}
\omega_i^t=\frac{w_i^t}{\mathsf a_i},\qquad\bar\omega^t=\frac1N\sum_i\omega_i^t,\qquad\mathsf M_t=\norm{\bar\omega^t}_\infty,\qquad\mathsf D_t=\max_i\norm{\omega_i^t-\bar\omega^t}_\infty,\qquad\mathsf h'=\frac{\mathsf h}{\min_i\mathsf a_i}\le C\Delta .
\label{eq:omegadefs}
\end{equation}
So $\mathsf M_t$ measures the common part of the normalized errors, and $\mathsf D_t$ measures their differences.

\begin{lemma}[Common part and differences]
\label{lem:common}
Under \eqref{eq:Kdepth} and \eqref{eq:runcond} there are numbers $\varrho_t\in[c,\frac32]$ with
\begin{align}
\mathsf M_{t+1}&\le(1-\alpha\varrho_t)\mathsf M_t+\alpha\varrho_t(\mathsf D_t+\mathsf h')+C\alpha\Lambda(\mathsf M_t+\mathsf D_t+\mathsf h'),\notag\\
\abs{\mathsf D_{t+1}-\mathsf D_t}&\le C\alpha\Lambda(\mathsf M_t+\mathsf D_t+\mathsf h').
\label{eq:common}
\end{align}
\end{lemma}

\begin{proof}
Since $2\mathsf a_i\mathsf a_j-2\mathsf K_{ij}=\norm{f_i-f_j}^2-(\mathsf a_i-\mathsf a_j)^2$, \eqref{eq:Kdepth} gives $\mathsf K_{ij}=\mathsf a_i\mathsf a_j(1-O(\Lambda))$. Put $\varrho_t=\sum_j\pi_j^t\mathsf a_j^2\in[c,\frac32]$. With \eqref{eq:compare} the recursion \eqref{eq:fixedrec} becomes
\[
\omega_i^{t+1}=\omega_i^t-\alpha\sum_j\pi_j^t\mathsf a_j^2\,\big(1-O(\Lambda)\big)\Big(\omega_j^t-\frac{e_j^t}{\mathsf a_j}\Big).
\]
Up to the terms of size $\alpha\Lambda$ the increment is the same for all $i$. So the differences change only by the terms of size $\alpha\Lambda$, which proves the second line. The first line follows with $\omega_j^t=\bar\omega^t+(\omega_j^t-\bar\omega^t)$.
\end{proof}

\begin{lemma}[The common part stays comparable to the differences]
\label{lem:MD}
Under \eqref{eq:Kdepth} and \eqref{eq:runcond} there are constants $\Lambda_0,c>0$ and $\mathsf k\ge2$ with the following property. If $\Lambda\le\Lambda_0$, then $\mathsf D_0\ge c$ and $\mathsf M_t\le\mathsf k(\mathsf D_t+\mathsf h')$ for all $t$.
\end{lemma}

\begin{proof}
Since the labels are not all equal and $\abs{\mathsf a_i-\mathsf a_j}\le\norm{f_i-f_j}\le C\sqrt\Lambda$, there is $\Lambda_0>0$ with $\mathsf D_0\ge c$ for $\Lambda\le\Lambda_0$. Let $\mathsf k\ge2$ be a constant with $\mathsf M_0\le\mathsf k\mathsf D_0$, and decrease $\Lambda_0$ so that $C\Lambda(\mathsf k+1)^2\le\varrho_*(\mathsf k-1)$ for $\Lambda\le\Lambda_0$, with the constant $C$ of \eqref{eq:common} and the lower bound $\varrho_*=c$ of all numbers $\varrho_t$ in \cref{lem:common}. We use induction on $t$. Let the bound hold at $t$ and put $\mathsf x=\mathsf D_t+\mathsf h'$. By \eqref{eq:common} $\mathsf D_{t+1}+\mathsf h'\ge\mathsf x-C\alpha\Lambda(\mathsf k+1)\mathsf x$ and
\[
\mathsf M_{t+1}-\mathsf k(\mathsf D_{t+1}+\mathsf h')\le\alpha\mathsf x\big[-\varrho_t(\mathsf k-1)+C\Lambda(\mathsf k+1)^2\big]\le0 .\qedhere
\]
\end{proof}

\begin{lemma}[Lower bound]
\label{lem:timelower}
Under \eqref{eq:Kdepth} and \eqref{eq:runcond} $\alpha\Lambda\,\tau\ge c\log(e/\Delta)$ for every schedule.
\end{lemma}

\begin{proof}
Let $\tau<\infty$ and let $\Lambda_0$ be the constant of \cref{lem:MD}.

\emph{Small $\Lambda$.} Let $\Lambda\le\Lambda_0$. By \eqref{eq:common} and \cref{lem:MD} there is a constant $C'$ with $\mathsf D_{t+1}+\mathsf h'\ge(1-C'\alpha\Lambda)(\mathsf D_t+\mathsf h')$. At an exact fit \eqref{eq:compare} gives $\norm{w_i^\tau}_\infty\le\mathsf h$, so $\mathsf D_\tau\le2\mathsf h'$ and $(1-C'\alpha\Lambda)^\tau(\mathsf D_0+\mathsf h')\le3\mathsf h'$. Decrease $\Lambda_0$ so that $C'\alpha\Lambda\le\frac12$. Then $-\log(1-C'\alpha\Lambda)\le2C'\alpha\Lambda$ and
\[
2C'\alpha\Lambda\,\tau\ge\log\frac{\mathsf D_0+\mathsf h'}{3\mathsf h'}\ge\log\frac c\Delta\ge c'\log\frac e\Delta ,
\]
where the last step uses $\Delta\le\sqrt{\Lambda_0}$ and a further decrease of $\Lambda_0$.

\emph{Large $\Lambda$.} Let $\Lambda>\Lambda_0$ and $\mathsf R_t=\max_i\norm{w_i^t}_\infty$. Since $\abs{\mathsf K_{ij}}\le2$, \eqref{eq:fixedrec} and \eqref{eq:compare} give $\mathsf R_{t+1}+\mathsf h\ge(1-2\alpha)(\mathsf R_t+\mathsf h)$. At an exact fit $\mathsf R_\tau\le\mathsf h$, so $4\alpha\tau\ge\log\frac{\mathsf R_0+\mathsf h}{2\mathsf h}$. At least one label entry is nonzero and lies on the grid, so $\mathsf R_0\ge\Delta$ and $\frac{\mathsf R_0+\mathsf h}{2\mathsf h}\ge\max\{\frac{25}{18},\frac{8\mathsf R_0}{9\Delta}\}$. Hence $\alpha\tau\ge c\log\frac e\Delta\ge\frac{c\Lambda_0}\Lambda\log\frac e\Delta$.
\end{proof}

\subsubsection{Proof of the theorem}

\begin{proof}[Proof of \cref{thm:depthtime}]
\emph{The event.} In \eqref{eq:tolerances} replace $\varepsilon_H$ by the smaller tolerance $\min\{\frac1{24A},\frac1{48L_*}\}$ with $L_*$ from \eqref{eq:Lstar}. All results of \cref{app:init,app:readout,app:travel,app:rate} remain valid with a larger constant $C_0$ and a smaller exponent in \eqref{eq:eventprob}. Intersect the event $\mathcal G$ with the event \eqref{eq:sampling} of \cref{lem:spectrum}, and take $C_H\ge C_0$ so large that $\frac1m\le\chi_\sigma^H$.

\emph{Part (i)} is \eqref{eq:spectrum}.

\emph{Part (ii).} We verify the two conditions. Since $\mathsf K_{ij}=(\Gamma_H)_{ij}+\frac1m$ and $\frac1m\le\Lambda$, \eqref{eq:spectrum} for $\ell=H$ and \eqref{eq:gram} give \eqref{eq:Kdepth}. By \cref{prop:stay} and \cref{lem:stability} with the new tolerance, whose proof gives $\norm{\phi_i(\psi)-\phi_i^0}\le\varepsilon_H\Delta\sqrt m$, \eqref{eq:runcond} holds with $\mathsf L=L_*\ge1$ for every schedule. So \cref{lem:timeupper} gives the upper bound in \eqref{eq:depthtime}, and \cref{lem:timelower} gives the lower bound for $\tau$ on every path and hence for its mean.
\end{proof}
\subsection{Logarithmic width (\cref{thm:depthwidth})}
\label{app:depthwidth}

In this section $0<\Delta\le1$ is fixed as well. The letters $c,C$ denote positive constants that depend only on the data, the labels, $\Delta$ and the $p_i$, and neither on $H$, $m$ and $\alpha\in(0,\frac14]$ nor on the confidence $\delta$ and the number $L$ below.

\paragraph{Order of the proof of part (i).} Backpropagated signals shrink by a constant factor per layer (\cref{lem:products}). Layers far below the output therefore hardly move, and with high probability none of their codes ever changes. We cut the network at a distance $L$ from the output, which depends on $\delta$ but not on $H$, and study a comparison run in which the codes of the lower layers are frozen (\cref{lem:frozen}). We then compare the movement of every lower preactivation with its distance to the next threshold (\cref{lem:cell,lem:frozenlaw}). The conclusion is that both runs coincide with high probability (\cref{prop:coincide}).

\subsubsection{Three facts about the random start}

First, a width of order $\log H$ keeps the examples separated in all $H$ layers at once.

\begin{lemma}[Gram matrices of all layers]
\label{lem:gramfloor}
There are $g\in(0,1]$ and $C$ such that $\Gamma_\ell\succeq gI_N$ and $(\Gamma_\ell)_{ii}\le\frac65$ for all $1\le\ell\le H$ and all $i$ with probability at least $1-2N^2He^{-m/C}$.
\end{lemma}

\begin{proof}
Let $c_1$ be the constant of \cref{lem:layergain}, and let $g=\min\{\frac12\zeta_*,\frac14c_1^2\Delta^2,\frac12c_1\Delta^2\}$. This number satisfies the conditions of \cref{lem:floor}. By \cref{lem:concentration} with $\varepsilon=g/(20N)$, except with the stated probability all entries of $\Gamma_\ell-M_\Delta(\Gamma_{\ell-1})$ are at most $\varepsilon$ in absolute value, for all layers. Then all diagonal entries are at most $1.15+\varepsilon\le\frac65$ by \cref{lem:layerlength}, $\lambda_{\min}(\Gamma_1)\ge\zeta_*-g\ge g$, and \cref{lem:floor} passes the bound $g$ on from layer to layer.
\end{proof}

Second, backpropagated signals shrink. For the matrix product of the backward pass let $D_{\ell,i}^0$ be the diagonal matrix of the initial slopes $\sigma'(Q_\Delta(\cdot))$ of layer $\ell$ on input $i$. In the next two lemmas $\tilde D_{\ell,i}$ denotes a diagonal matrix with entries in $[-\sbar,\sbar]$ that differs from $D_{\ell,i}^0$ in at most $\mathsf e_0m$ entries. Here $\mathsf e_0\in(0,1)$ is an absolute constant that the two lemmas fix.

\begin{lemma}[One factor]
\label{lem:onefactor}
There are absolute constants $\mathsf e_0,\mathsf s\in(0,1)$ with the following property. Put $c_*=0.03$. Fix $i$ and $\ell\ge2$, fix the positions of the changed entries of $\tilde D_{\ell,i}$, let the changed entries be $\pm\sbar$, let $u\in\R^m$ be a unit vector that depends only on the layers before $\ell$, and let $\mathsf R=\norm{\tilde D_{\ell,i}W_\ell^0u}^2$. Then, conditionally on the layers before $\ell$, $\E\exp\{\mathsf sm(\mathsf R-1+2c_*)\}\le1$.
\end{lemma}

\begin{proof}
Conditionally on the earlier layers $\mathsf R$ is an average over the $m$ units of independent variables $\xi^2\mathsf y$. Here $\xi$ is standard Gaussian, and $\mathsf y$ equals $\sigma'(Q_\Delta(U))^2$ with the preactivation $U$, or $\sbar^2$ at a changed position. The pair $(\xi,U)$ is centered and jointly Gaussian with $\Var U\ge1$, so \cref{lem:contract}(b) gives $\E[\xi^2\sigma'(Q_\Delta(U))^2]\le0.88=1-4c_*$. For $\mathsf e_0\sbar^2\le c_*$ the conditional mean of $\mathsf R$ is at most $1-3c_*$. Since $0\le\xi^2\mathsf y\le\sbar^2\xi^2$, there are absolute constants $C_2$ and $s_0\in(0,1)$ with $\log\E e^{s(\xi^2\mathsf y-\E\xi^2\mathsf y)}\le C_2s^2$ for $0\le s\le s_0$. With $\mathsf s=\min\{s_0,c_*/C_2\}$ the conditional mean in question is at most $\exp\{m(C_2\mathsf s^2-c_*\mathsf s)\}\le1$.
\end{proof}

\begin{lemma}[Backward products]
\label{lem:products}
There are absolute constants $c_3,\xi_0\in(0,1)$ and $C_3\ge1$ such that, after a possible decrease of $\mathsf e_0$, with probability at least $1-CH^2e^{-m}$ the following holds. For all $2\le a\le b\le H$, all $i$, all matrices $\tilde D_{\ell,i}$ as above and all $W_\ell$ with $\norm{W_\ell-W_\ell^0}_{\mathrm{op}}\le\xi_0$,
\[
\norm{\tilde D_{b,i}W_b\cdots\tilde D_{a,i}W_a}_{\mathrm{op}}\le C_3e^{-c_3(b-a+1)} .
\]
\end{lemma}

So signals shrink on their way down, even after a small motion of the weights and a change of a few slopes.

\begin{proof}
\emph{One starting vector, unchanged weights.} Let $W_\ell=W_\ell^0$ and fix the changed positions and the signs of the new entries $\pm\sbar$. Start with a unit vector $u_{a-1}$, put $u_\ell=\tilde D_{\ell,i}W_\ell^0u_{\ell-1}$ and $\mathsf R_\ell=\norm{u_\ell}^2/\norm{u_{\ell-1}}^2$, with $\mathsf R_\ell=0$ if $u_{\ell-1}=0$. \Cref{lem:onefactor} applies to every factor. As $\log\mathsf R\le\mathsf R-1$, for $n=b-a+1$ and $\mathsf k>0$
\[
\P\Big(\prod_{\ell=a}^b\mathsf R_\ell\ge e^{\mathsf k-c_*n}\Big)\le\P\Big(\sum_{\ell=a}^b(\mathsf R_\ell-1+2c_*)\ge\mathsf k+c_*n\Big)\le e^{-\mathsf sm(\mathsf k+c_*n)} .
\]

\emph{All starting vectors and all changes.} For small absolute $\mathsf e_0$ there are at most $e^{\mathsf sc_*m/2}$ choices of changed positions and signs in one layer. A $\frac12$-net of the unit sphere has at most $5^m$ points and loses a factor two in the norm. With $\mathsf k=(1+\log5)/\mathsf s$ the last estimate holds for all choices and all net points except with probability $e^{-m}$. Sum over the at most $NH^2$ triples $(i,a,b)$. A product with entries in $[-\sbar,\sbar]$ at the changed positions is a convex combination of products with the entries $\pm\sbar$, because the product is affine in every entry. So the claim holds for $W_\ell=W_\ell^0$ with a constant $C_3$ and with $2c_3$ in place of $c_3$.

\emph{Changed weights.} Expand the product with $W_\ell=W_\ell^0+(W_\ell-W_\ell^0)$. A term with $r$ perturbation factors consists of at most $r+1$ unperturbed intervals. Each perturbation factor contributes at most $\sbar\xi_0$. Summing all terms gives at most $C_3(e^{-2c_3}+C_3\sbar\xi_0)^n\le C_3e^{-c_3n}$ for small $\xi_0$.
\end{proof}

Third, we need the distance of a Gaussian vector to the thresholds, even if all its codes are known.

\begin{lemma}[Margins inside a cell]
\label{lem:cell}
Let $\mathsf y\sim\N(0,\Sigma)$ in $\R^N$ with $\Sigma\succeq gI_N$, let $\mathcal C$ be a cell $\{\mathsf y:Q_\Delta(\mathsf y)=\mathsf q\}$, and let $r_0=\sqrt N\Delta/(2\sqrt g)$. For $0\le l\le1$ the conditional probability given $\mathsf y\in\mathcal C$ that at least one coordinate of $\mathsf y$ is within $l\Delta/2$ of a threshold is at most
\[
l\;\E\big[N+r_0^2+r_0\,\norm{\Sigma^{-1/2}\mathsf y}\ \big|\ \mathsf y\in\mathcal C\big].
\]
\end{lemma}

\begin{proof}
The map $\mathsf y\mapsto\mathsf y'=\mathsf y+l(\mathsf q-\mathsf y)$ contracts the cube $\mathcal C$ towards its center, and every point of the image has distance at least $l\Delta/2$ from all thresholds. Let $p$ be the density of $\mathsf y$ and $v=\mathsf q-\mathsf y$. Then $\norm{\Sigma^{-1/2}v}\le r_0$ and
\[
\frac{p(\mathsf y')}{p(\mathsf y)}=\exp\Big\{-l\,\mathsf y^\T\Sigma^{-1}v-\frac{l^2}2v^\T\Sigma^{-1}v\Big\}\ge1-\mathsf x(\mathsf y),\qquad\mathsf x(\mathsf y)=l\,r_0\norm{\Sigma^{-1/2}\mathsf y}+\frac{l^2r_0^2}2 .
\]
A change of variables shows that the image has probability at least $\int_{\mathcal C}(1-l)^N(1-\mathsf x)\,p\ge\int_{\mathcal C}(1-Nl-\mathsf x)\,p$. Subtract from $\int_{\mathcal C}p$ and divide by $\int_{\mathcal C}p$.
\end{proof}

\subsubsection{A run with frozen lower layers}

Put
\begin{equation}
A=\max\{1,\norm Y_F/\sqrt g\},\qquad L\ge0\ \text{an integer},\qquad s=\max\{H-L,0\},
\label{eq:cut}
\end{equation}
and call the layers $\ell\le s$ \emph{lower} layers and the others \emph{upper} layers. The \emph{frozen run} starts at the same point and uses the same minibatches and update rules as the original run, with one change: the codes of the lower layers, and hence their features and their slopes $\sigma'(Q_\Delta(\cdot))$, are kept at their initial values in the forward and in the backward pass. The weights of all layers, including the lower ones, are still updated. The two runs coincide as long as no code of a lower layer changes in the original run.

\paragraph{The event $\mathcal G_L$.} Apply the construction of \cref{app:init} to the upper layers $s+1,\dots,H$ with inputs $h_{s,i}^0$, with $A$ from \eqref{eq:cut}, and with the tolerances \eqref{eq:tolerances} started at $\varepsilon_H=\min\{\frac1{24A},\frac\Delta{192A^2},\sqrt{\mathsf e_0}\}$. The recursion stops at $j=s+1$; put $\delta_L=\varepsilon_s$, which takes the place of $\delta$. Let $\mathcal G_L$ be the intersection of the events of \cref{lem:spectrum,lem:gramfloor,lem:products}, of $\norm{W^0_\ell}_{\mathrm{op}}\le8$ for $\ell\ge2$, and of the threshold counts of \cref{lem:count} for the upper layers with the numbers $\beta_j$.

\begin{lemma}[Probability of the event and stability]
\label{lem:upperstable}
The following statements hold.
\begin{enumerate}[label=(\alph*)]
\item $\delta_L$ and all $\beta_j$ are at least $\exp(-C3^L)$. If $m\ge\exp(C3^L)+C\log(2H)$, then $\Pinit(\mathcal G_L^c)\le CH^2e^{-m/C}+Ce^{-\sqrt m/C}$.
\item On $\mathcal G_L$, if the weights and biases of the upper layers together are within distance $\delta_L\Delta$ of their start, then in the frozen run $\norm{\phi_i-\phi_i^0}\le\varepsilon_H\Delta\sqrt m$ for all $i$, and in each upper layer at most $\mathsf e_0m$ codes per example differ from the initial ones.
\end{enumerate}
\end{lemma}

\begin{proof}
\emph{(a)} The recursion $\varepsilon_{j-1}=\varepsilon_j^3/(160\sbar^3D)$ has at most $L$ steps, and each step multiplies $\log(1/\varepsilon_j)$ by three up to an additive constant. The first claim follows. The threshold counts fail with probability at most $NL\exp\{-\frac m2e^{-C3^L}\}$, which is at most $Ce^{-\sqrt m/C}$ if $m\ge\exp(C'3^L)$ with a large $C'$. The other events have the exceptional probability $CH^2e^{-m/C}$.

\emph{(b)} The proof of \cref{lem:stability} applies to the upper layers with the same constant $D=10+R_x$: for $s\ge1$ the inputs of layer $s+1$ do not change, so the proof of \cref{lem:onemotion} gives $v_{s+1}\le2d_h$. The result is the bound for the features. By the proof of \cref{lem:onemotion} at most $5\beta_jm+mv_j^2/(\beta_j\Delta)^2\le\varepsilon_j^2m\le\mathsf e_0m$ codes of layer $j$ differ from the initial ones.
\end{proof}

\begin{lemma}[Estimates for the frozen run]
\label{lem:frozen}
There are constants $C,c_4>0$ with the following property if $m\ge\exp(C3^L)+C\log(2H)$. On $\mathcal G_L$ and for every schedule, the frozen run satisfies for all times
\begin{equation}
\norm{V_t}_F\le\frac{2A}{\sqrt m},\qquad\alpha\sum_tX_t\le\frac{4A^2}\Delta,\qquad
\sum_t\frac\alpha m\sum_i\pi_i^t\norm{\delta_{\ell,i}^t}\le\frac C{m^{3/2}}e^{-c_4(H-\ell)}\quad(1\le\ell\le H)
\label{eq:frozen}
\end{equation}
and $\norm{\phi_i^t-\phi_i^0}\le\frac{\Delta^2\sqrt m}{192A^2}$ for all $i$. For the minibatches of \cref{thm:depthwidth} the frozen run reaches an exact fit almost surely.
\end{lemma}

\begin{proof}
We use induction over $T$ with the hypothesis that before every update up to time $T$ the upper layers are within distance $\delta_L\Delta$ and all $W_\ell$, $\ell\ge2$, are within distance $\xi_0$ of their start. The hypothesis holds for $T=0$.

\emph{Readout and residuals.} On $\mathcal G_L$ we have $F^\T F\succeq gmI_N$ by \cref{lem:gramfloor}. The proofs of \cref{lem:interp,lem:align,lem:onestep,lem:energy} use only this bound with $g$ in place of $\kappa$ and the stability of the features, which \cref{lem:upperstable}(b) provides. So \cref{lem:energy} gives $\norm{V_t}_F\le2A/\sqrt m$ and $\alpha\sum_ts_t\le4A^2$, including the update at time $T$. Since $\Delta X_t\le s_t$ by \ref{q2}, the first two bounds in \eqref{eq:frozen} follow.

\emph{Backpropagated signals.} In the frozen run
\[
\delta_{\ell,i}=D_{\ell,i}^t\big(D^t_{H,i}W_H\cdots D^t_{\ell+1,i}W_{\ell+1}\big)^\T\bar V_t^\T r_i ,
\]
and by \cref{lem:upperstable}(b) the slopes differ from the initial ones in at most $\mathsf e_0m$ entries per layer. So \cref{lem:products} gives $\norm{\delta_{\ell,i}}\le Ce^{-c_3(H-\ell)}\frac{2A}{\sqrt m}\norm{r_i}$. Summing over time with the bound for $\alpha\sum_tX_t$ proves the third bound.

\emph{Motion.} An update of the weights and biases of layer $\ell$ has norm at most $\frac\alpha m\sum_i\pi_i\norm{\delta_{\ell,i}}\cdot\max\{\sqrt{2m},R_x\}$, so the total displacement of layer $\ell$ is at most $\frac Cme^{-c_4(H-\ell)}$. If $m\ge\exp(C3^L)$ with a large $C$, the sum over all layers is below $\min\{\delta_L\Delta,\xi_0\}$ by \cref{lem:upperstable}(a). So the hypothesis holds for $T+1$.

\emph{Exact fit.} The bound for the features is \cref{lem:upperstable}(b) with $\varepsilon_H\le\Delta/(192A^2)$. \Cref{lem:lowerloss,lem:drift} hold with $g$ in place of $\kappa$ as well, and the proof of \cref{lem:contraction} uses only that the weights $\pi_i^t$ have the conditional means $p_i$. As in the proof of \cref{thm:rate}, $\Psgd(\tau>t)\to0$ for the frozen run.
\end{proof}

\subsubsection{The two runs coincide with high probability}

Fix the sequence of minibatches, which is independent of the start. For a lower layer $\ell$ and a unit $j$ define the largest possible motion of its preactivations along the frozen run,
\begin{equation}
\rho_{\ell j}=b_\ell\sum_t\frac\alpha m\sum_i\pi_i^t\abs{(\delta_{\ell,i}^t)_j},\qquad b_1=R_x^2,\quad b_\ell=2m\ (\ell\ge2).
\label{eq:rhodef}
\end{equation}

\begin{lemma}[Motion of the lower preactivations]
\label{lem:lowermotion}
Let $m$ satisfy the condition of \cref{lem:frozen}, and let the start lie in $\mathcal G_L$. In the frozen run no preactivation of unit $j$ in a lower layer $\ell$ ever moves by more than $\rho_{\ell j}$. If every initial preactivation of every unit $j$ in every lower layer $\ell$ has distance larger than $\rho_{\ell j}$ from the thresholds, the original run and the frozen run coincide for all times. The vectors $\rho_\ell=(\rho_{\ell j})_j$ satisfy
\begin{equation}
\norm{\rho_\ell}\le\frac C{\sqrt m}e^{-c_4(H-\ell)}\quad(2\le\ell\le s),\qquad\norm{\rho_1}\le\frac C{m^{3/2}}e^{-c_4(H-1)} .
\label{eq:rho}
\end{equation}
\end{lemma}

\begin{proof}
The inputs of layer $\ell$ are frozen. Extended by the entry one, they have squared norm at most $R_x^2$ for $\ell=1$ and, by \cref{lem:gramfloor}, at most $\frac65m+1\le2m$ for $\ell\ge2$. The first claim follows. Up to the first change of a lower code the two runs agree, and under the stated condition the first claim excludes the change. The bounds \eqref{eq:rho} are the third part of \eqref{eq:frozen} and the triangle inequality.
\end{proof}

The motion depends on the codes, and the codes contain information on the distance to the thresholds. The next lemma separates the two. For $2\le\ell\le s$ let $\mathcal F_\ell$ be the information in all initial codes of the lower layers and all initial weights and biases of the layers above $\ell$. Let $\mathsf y_j\in\R^N$ collect the initial preactivations of unit $j$ of layer $\ell$ on the $N$ inputs.

\begin{lemma}[Law of a frozen layer]
\label{lem:frozenlaw}
$\rho_\ell$ is a function of $\mathcal F_\ell$. Given $\mathcal F_\ell$, the vectors $\mathsf y_1,\dots,\mathsf y_m$ are independent, and $\mathsf y_j$ has the law $\N(0,\Sigma)$ with $\Sigma=\Gamma_{\ell-1}+\mathbf1\mathbf1^\T$, conditioned on its cell $\{Q_\Delta(\mathsf y_j)=\mathsf q_j\}$.
\end{lemma}

\begin{proof}
The forward pass of the frozen run uses only the codes of layer $s$ and the weights above $s$. The signal $\delta_{\ell,i}^t$ uses slopes, which are functions of codes, and the current weights above $\ell$, whose evolution involves only codes and weights above $\ell$. The first claim follows. Given the codes of layer $\ell-1$, the vectors $\mathsf y_1,\dots,\mathsf y_m$ are independent $\N(0,\Sigma)$ vectors, and the rest of $\mathcal F_\ell$ involves them only through their codes. The second claim follows.
\end{proof}

\begin{proposition}[Coincidence]
\label{prop:coincide}
There is a constant $C_5$ such that, if $m\ge\exp(C3^L)+C\log(2H)$, the original run and the frozen run coincide on $\mathcal G_L$ except with probability at most $C_5e^{-c_4L}$.
\end{proposition}

\begin{proof}
\emph{Layers $2\le\ell\le s$.} Let $\mathcal E_\ell\in\mathcal F_\ell$ be the event that $\Gamma_{\ell-1}\succeq gI$ and that $\rho_\ell$ satisfies \eqref{eq:rho}. The event $\mathcal E_\ell$ contains $\mathcal G_L$. Put $l_j=\min\{1,2\rho_{\ell j}/\Delta\}$ and $\psi_j=N+r_0^2+r_0\norm{\Sigma^{-1/2}\mathsf y_j}$ with $r_0$ from \cref{lem:cell}. By \cref{lem:frozenlaw} we may apply \cref{lem:cell} to every unit. With the Cauchy--Schwarz inequality and Jensen's inequality,
\begin{align*}
&\P\big(\mathcal E_\ell,\ \text{for at least one $j$ the vector }\mathsf y_j\text{ has a coordinate within }\rho_{\ell j}\text{ of a threshold}\big)
\le\E\Big[\ind_{\mathcal E_\ell}\sum_jl_j\,\E[\psi_j\mid\mathcal F_\ell]\Big]\\
&\qquad\le\frac C{\sqrt m}e^{-c_4(H-\ell)}\Big(\sum_j\E\big[\ind_{\{\Gamma_{\ell-1}\succeq gI\}}\psi_j^2\big]\Big)^{1/2}\le Ce^{-c_4(H-\ell)},
\end{align*}
because $\Sigma^{-1/2}\mathsf y_j$ is a standard Gaussian vector given layer $\ell-1$. If $l_j=1$ the bound of \cref{lem:cell} exceeds one, so the case is covered.

\emph{First layer.} Here $\rho_{1j}\le Cm^{-3/2}e^{-c_4(H-1)}$ for every unit, and \cref{lem:onecount} bounds the probability that one of the $Nm$ preactivations is so close to a threshold by $Ce^{-c_4(H-1)}$.

\emph{Sum.} Add the bounds over the lower layers $\ell\le s=H-L$ and use \cref{lem:lowermotion}.
\end{proof}

\subsubsection{Proof of part (i)}

\begin{proof}[Proof of \cref{thm:depthwidth}(i)]
\emph{An exact fit.} Let $L\ge0$ be the smallest integer with $C_5e^{-c_4L}\le\delta/4$. Then $3^L\le C\delta^{-C}$, so \cref{lem:frozen,prop:coincide} apply if $m\ge\exp(C\delta^{-C})+C\log(2H)$ with a large $C$, and $\Pinit(\mathcal G_L^c)\le\delta/4$ by \cref{lem:upperstable}(a). For every fixed sequence of minibatches the two runs coincide with probability at least $1-\delta/2$. Integrate over the minibatches. On $\mathcal G_L$ the frozen run fits almost surely by \cref{lem:frozen}. Hence $p_H(m)\ge1-\delta$.

\emph{The fitting time.} We apply the results of \cref{app:depthtime} to the frozen run with $\mathsf L=4A^2/\Delta$. On $\mathcal G_L$ the bounds \eqref{eq:Kdepth} hold with constants that do not depend on $\Delta$, by \cref{lem:spectrum} and $\frac1m\le\Delta^2$, and \eqref{eq:runcond} holds by \cref{lem:frozen}. Let $\tau'$ be the fitting time of the frozen run and $\Lambda=\chi_\sigma^H+\Delta^2$. With constants that depend only on the data, the labels and the $p_i$, \cref{lem:timelower} gives $\alpha\Lambda\tau'\ge c\log(e/\Delta)$ for every sequence of minibatches, and \cref{lem:timeupper} gives
\[
\Psgd(\tau'>t)\le C\Delta^{-4}e^{-c\alpha\Lambda t}\le\frac\delta2\qquad\text{for }t\ge\frac C{\alpha\Lambda}\log\frac e{\Delta\delta} .
\]
Since $\tau=\tau'$ with probability at least $1-\delta/2$, \eqref{eq:depthlaw} follows.
\end{proof}

\subsubsection{Proof of part (ii)}

If a hidden layer gives the same code to all inputs, no training is possible. We show that in a deep network of small width such a layer occurs with high probability. Define
\begin{equation}
\mathsf D_\ell=\frac1m\sum_i\norm{h_{\ell,i}^0}^2\ (\ell\ge1),\qquad\mathsf D_0=\frac1d\sum_i\norm{x_i}^2\le N,\qquad\mathsf b=\Big(\frac\Delta{20N}\Big)^N,\qquad\mathsf r=\mathsf b^m .
\label{eq:bcollapse}
\end{equation}

\begin{lemma}[Collapse of one layer]
\label{lem:collapse}
Conditionally on the layers up to $\ell$: the mean of $\mathsf D_{\ell+1}$ is at most $\frac12\mathsf D_\ell+N$, and if $\mathsf D_\ell\le8N$, then with probability at least $\mathsf r$ all units of layer $\ell+1$ have the code zero on all inputs.
\end{lemma}

\begin{proof}
The first claim follows from \cref{lem:moments}, and is trivial for $\tanh$. For the second claim let $\mathsf D_\ell\le8N$. The vector of the $N$ preactivations of a unit in layer $\ell+1$ is centered Gaussian, and its covariance has trace at most $9N$. The vector is the image of a standard Gaussian vector $\xi\in\R^N$ under a matrix of norm at most $3\sqrt N$. If every entry of $\xi$ is smaller than $\Delta/(7N)$ in absolute value, then all $N$ preactivations lie in $(-\frac\Delta2,\frac\Delta2)$ and all $N$ codes are zero. Such a vector $\xi$ occurs with probability at least $\mathsf b$, because a standard Gaussian variable lies in $[-x,x]$ with probability at least $2x\varphi(1)\ge0.48x$ for $x\le1$, where $\varphi$ is the standard Gaussian density. The $m$ units are independent.
\end{proof}

\begin{lemma}[Time of the collapse]
\label{lem:collapsetime}
Let $\mathsf T$ be the first layer $\ell\ge1$ in which all $N$ feature vectors agree. Then $\Pinit(\mathsf T>H)\le2\exp(-\frac14\mathsf b^mH)$.
\end{lemma}

\begin{proof}
Put $\mathsf V_\ell=1+\frac{\mathsf r}{4N}\mathsf D_\ell$. On $\{\mathsf T>\ell\}$ \cref{lem:collapse} gives
\[
\E\big[\mathsf V_{\ell+1}\ind\{\mathsf T>\ell+1\}\mid\text{layers up to }\ell\big]\le1-\mathsf r\,\ind\{\mathsf D_\ell\le8N\}+\frac{\mathsf r}{4N}\Big(\frac{\mathsf D_\ell}2+N\Big)\le\Big(1-\frac{\mathsf r}4\Big)\mathsf V_\ell .
\]
To check the last inequality, subtract the left side from the right side. For $\mathsf D_\ell\le8N$ the difference is $\frac{\mathsf r}2+\frac{\mathsf r\mathsf D_\ell}{8N}(1-\frac{\mathsf r}2)\ge0$, and for $\mathsf D_\ell>8N$ the difference is $-\frac{\mathsf r}2+\frac{\mathsf r\mathsf D_\ell}{8N}(1-\frac{\mathsf r}2)\ge0$, since $\mathsf r\le1$. As $\mathsf V_0\le2$, iteration gives $\Pinit(\mathsf T>H)\le2(1-\frac{\mathsf r}4)^H\le2\exp(-\frac14\mathsf rH)$.
\end{proof}

\begin{proof}[Proof of \cref{thm:depthwidth}(ii)]
If all inputs have the same features in one layer, they have the same features in all later layers. So outside the event of \cref{lem:collapsetime} all inputs have the same initial feature $\phi$ in the last layer. The predictions vanish because $V_0=0$, so $r_i^0=-y_i$ and the readout update is $\eta\big(\sum_i\pi_i^0y_i\big)\phi^\T=0$ for a centered minibatch. The hidden updates vanish with the readout. The state never changes. Since the labels are not all equal, the state is not a fit, which proves the first claim. If $m\le c\log H$, then $\mathsf b^mH\ge H^{1-c\log(1/\mathsf b)}\to\infty$ for $c<1/\log(1/\mathsf b)$, and the bound tends to zero.
\end{proof}
\section{Targets off the grid (\cref{thm:offgrid})}
\label{app:offgrid}

The proof uses one mechanism: the readout is the sum of all past updates, so a slowly growing readout forces the errors to average out. We first bound the growth of the readout, then derive the averages, then exclude that a prediction stays fixed, and then bound the accumulated excess loss from below.

\subsection{The readout grows slowly}

Throughout this section the assumptions of \cref{thm:offgrid} hold. Write $w_t$ for the readout including its bias $\mathsf b_t$, and $\phi_i^t$ for the last feature with the constant entry, so $\norm{\phi_i^t}\le\bar B$. Put $D_y=\max_i\abs{y_i}+\Delta/2$.

\begin{lemma}[Growth of the readout]
\label{lem:readoutgrowth}
Along every trajectory $\norm{w_{t+1}}^2\le\norm{w_t}^2-\frac\eta2\sum_i\pi_i^t(r_i^t)^2+\eta D_y^2$. In particular $\abs{\mathsf b_t}\le\norm{w_t}\le\norm{w_0}+D_y\sqrt{\eta t}$ and $\eta\sum_{t<T}\sum_i\pi_i^t(r_i^t)^2\le2\norm{w_0}^2+2\eta TD_y^2$.
\end{lemma}

\begin{proof}
The update is $w_{t+1}=w_t-\eta\sum_i\pi_i^tr_i^t\phi_i^t$. Since $\abs{w_t^\T\phi_i^t-r_i^t}\le\abs{y_i}+\Delta/2\le D_y$, we have $-2r_i^tw_t^\T\phi_i^t\le-2(r_i^t)^2+2D_y\abs{r_i^t}\le-(r_i^t)^2+D_y^2$. The squared step is at most $\eta^2\bar B^2\sum_i\pi_i^t(r_i^t)^2\le\frac\eta2\sum_i\pi_i^t(r_i^t)^2$ by Jensen's inequality and $\eta\le1/(2\bar B^2)$. Expanding the square and adding the two bounds gives the first claim. Summation gives the other claims.
\end{proof}

\subsection{The errors average to zero}

\begin{lemma}[Average errors]
\label{lem:avgerrors}
Almost surely $\frac1T\sum_{t<T}\sum_ip_ir_i^t\phi_i^t\to0$. Part (i) of \cref{thm:offgrid} holds.
\end{lemma}

\begin{proof}
\emph{Averages with the minibatch weights.} Sum the updates and use \cref{lem:readoutgrowth}:
\[
\frac1T\sum_{t<T}\sum_i\pi_i^tr_i^t\phi_i^t=\frac{w_0-w_T}{\eta T}\longrightarrow0 .
\]

\emph{Replacing $\pi_i^t$ by $p_i$.} Let $\mathsf X_t=\sum_i(\pi_i^t-p_i)r_i^t\phi_i^t$, a martingale difference. By Jensen's inequality and \cref{lem:readoutgrowth}, for a fixed start, $\sum_{t<T}\E\norm{\mathsf X_t}^2\le\bar B^2\sum_{t<T}\E\sum_i\pi_i^t(r_i^t)^2\le\bar B^2(\frac2\eta\norm{w_0}^2+2TD_y^2)$. Summation over dyadic blocks shows $\sum_t\E\norm{\mathsf X_t}^2/(t+1)^2<\infty$, so $\sum_t\mathsf X_t/(t+1)$ converges almost surely, and Kronecker's lemma gives $\frac1T\sum_{t<T}\mathsf X_t\to0$. Subtract the two averages.

\emph{The other claims of part (i).} The constant entry of the features gives $\frac1T\sum_{t<T}\sum_ip_ir_i^t\to0$. If the hidden layers are fixed and the $\phi_i$ are linearly independent, the coefficients $p_i\frac1T\sum_{t<T}r_i^t$ of a combination of the $\phi_i$ that tends to zero tend to zero as well.
\end{proof}

\begin{lemma}[Average excess over the grid loss]
\label{lem:avgexcess}
The first claim of part (iii) of \cref{thm:offgrid} holds: almost surely $\liminf_T\frac1T\sum_{t<T}(\Loss_t-\Loss_{\mathrm{grid}})\ge(\frac\Delta2-\max_i\abs{o_i})\abs{\bar o}$.
\end{lemma}

\begin{proof}
Let $\mathsf z_i^t=q_i^t-c_i\in\Delta\Z$, so $r_i^t=\mathsf z_i^t+o_i$. Then
\[
\tfrac12(r_i^t)^2-\tfrac12o_i^2=\tfrac12(\mathsf z_i^t)^2+\mathsf z_i^to_i\ge\Big(\frac\Delta2-\abs{o_i}\Big)\abs{\mathsf z_i^t},
\]
since $(\mathsf z_i^t)^2\ge\Delta\abs{\mathsf z_i^t}$. Average over $i$ with weights $p_i$ and over time. The average of $\sum_ip_i\abs{\mathsf z_i^t}$ is at least $\abs{\frac1T\sum_{t<T}\sum_ip_i\mathsf z_i^t}$, which converges to $\abs{\bar o}$ by \cref{lem:avgerrors}.
\end{proof}

\subsection{No prediction other than the target can last}

For a code vector $u\in(\Delta\Z)^N$ let
\begin{equation}
\mathsf Z_t(u)=\sum_i\pi_i^t(u_i-y_i),\qquad\mu(u)=\sum_ip_i(u_i-y_i).
\label{eq:Zu}
\end{equation}
The variables $\mathsf Z_0(u),\mathsf Z_1(u),\dots$ are independent and identically distributed with mean $\mu(u)$. If the predictions equal $u$ at step $t$, the bias moves by $-\eta\,\mathsf Z_t(u)$.

\begin{lemma}[No rest]
\label{lem:nostay}
Almost surely the predictions do not stay from any time on at a fixed code vector $u\ne y$. If $\mu(u)=0$ and $u\ne y$, then $\mathsf Z_t(u)$ has positive variance.
\end{lemma}

\begin{proof}
\emph{Variance.} The variance of a single draw of $u_i-y_i$ vanishes only if all numbers $u_i-y_i$ are equal. Equal numbers with mean zero vanish, and then $u=y$.

\emph{Consequence of rest.} Suppose that the predictions equal $u$ from a time $t_0$ on. Then $\mathsf b_t=\mathsf b_{t_0}-\eta\sum_{t_0\le j<t}\mathsf Z_j(u)$. By \cref{lem:readoutgrowth} the partial sums of $\mathsf Z_j(u)$ over $T$ steps are $O(\sqrt T)$.

\emph{Case $\mu(u)\ne0$.} The partial sums grow linearly by the strong law of large numbers, a contradiction.

\emph{Case $\mu(u)=0$.} The variance is positive. For each fixed $\mathsf k$ the central limit theorem shows that the sum over the block $[2^j,2^{j+1})$ exceeds $\mathsf k\sqrt{2^j}$ in absolute value with probability bounded away from zero for large $j$. The blocks are independent, so by the Borel--Cantelli lemma the excess occurs for infinitely many $j$, for every $\mathsf k$. The excess contradicts the bound $O(\sqrt T)$.

Take the countable union over the code vectors $u$ and over the times $t_0$.
\end{proof}

The exceptional set of targets in \cref{thm:offgrid} is
\begin{equation}
\mathcal N=\big\{y:\text{two different code vectors have equal loss, or }\mu(u)=0\text{ for a code vector }u\big\}.
\label{eq:nullset}
\end{equation}
For fixed $u\ne v$ each of the equations $\Loss(u)=\Loss(v)$ and $\mu(u)=0$ describes a hyperplane in $y$. So $\mathcal N$ lies in a countable union of hyperplanes and has volume zero.

\begin{lemma}[The loss]
\label{lem:nolimit}
Part (ii) of \cref{thm:offgrid} holds.
\end{lemma}

\begin{proof}
The last claim of (ii) is \cref{lem:nostay}. Only finitely many code vectors have loss below a given bound. If the loss converged to a unique optimum $\Loss(u)>0$, the predictions would eventually be constant and equal to $u\ne y$, contrary to \cref{lem:nostay}. For the first claim of (ii) let $y\notin\mathcal N$. A finite limit of $\Loss_t$ would again force an eventually constant prediction $u$, and $u\ne y$ since $\mu(u)\ne0$. Such a prediction contradicts \cref{lem:nostay}. A limit $+\infty$ is impossible by Fatou's lemma, since the expected time averages of $\Loss_t$ are bounded by \cref{lem:readoutgrowth}.
\end{proof}

\subsection{The accumulated excess loss}

Let $u$ be the unique best attainable prediction, with $\Loss(u)>0$, and write $\mathsf Z_t=\mathsf Z_t(u)$ and $\mu=\mu(u)$. Define
\begin{equation}
\varkappa=\inf_{v\ne u\ \text{attainable}}\frac{\Loss(v)-\Loss(u)}{\max_i\abs{v_i-u_i}} .
\label{eq:varkappa}
\end{equation}
The number $\varkappa$ is positive, because the quotient tends to infinity as $v$ grows and every bounded set contains finitely many codes.

\begin{lemma}[Excess pays for deviations]
\label{lem:excess}
For $0\le s<t\le T$
\begin{equation}
\Big|\sum_{j=s}^{t-1}\mathsf Z_j\Big|\le\frac{\abs{\mathsf b_s}+\abs{\mathsf b_t}}\eta+\frac{E_T}\varkappa .
\label{eq:excess}
\end{equation}
\end{lemma}

\begin{proof}
The bias update is $\mathsf b_{j+1}=\mathsf b_j-\eta\sum_i\pi_i^jr_i^j$. The batch residual $\sum_i\pi_i^jr_i^j$ differs from $\mathsf Z_j$ by at most $\max_i\abs{q_i^j-u_i}\le(\Loss_j-\Loss(u))/\varkappa$. Sum over $j$; the excess losses are nonnegative and add up to at most $E_T$.
\end{proof}

\begin{lemma}[Nonzero mean]
\label{lem:nonzeromean}
If $\mu\ne0$, then almost surely $\liminf_TE_T/T\ge\varkappa\abs\mu>0$, and $\liminf_T\E E_T/T\ge\varkappa\abs\mu$. For $y\notin\mathcal N$ the best attainable prediction is unique, has positive loss and satisfies $\mu\ne0$.
\end{lemma}

\begin{proof}
Take $s=0$ and $t=T$ in \eqref{eq:excess}, divide by $T$, and use \cref{lem:readoutgrowth} and the strong law of large numbers. As $E_T\ge0$, Fatou's lemma gives the second claim. The third claim is the definition \eqref{eq:nullset}, since $\Loss(u)=0$ would imply $u=y$ and $\mu(u)=0$.
\end{proof}

\begin{lemma}[Zero mean]
\label{lem:zeromean}
Let $\mu=0$. There are $C,\gamma>0$ such that for fixed starting parameters, all $T\ge1$ and all $\mathsf x\ge0$
\begin{equation}
\P(E_T\le\mathsf x)\le C\Big(\frac{1+\norm{w_0}^2+\mathsf x^2}T\Big)^\gamma .
\label{eq:smallexcess}
\end{equation}
\end{lemma}

\begin{proof}
Consider the dyadic numbers $\mathsf M\ge1+\norm{w_0}^2+\mathsf x^2$ with $2\mathsf M\le T$. On $\{E_T\le\mathsf x\}$ \cref{lem:excess,lem:readoutgrowth} bound the sum of $\mathsf Z_j$ over $[\mathsf M,2\mathsf M)$ by $C_{\mathsf z}\sqrt{\mathsf M}$ in absolute value, with a constant $C_{\mathsf z}$ that does not depend on $\mathsf M,\mathsf x,T$. The variance of $\mathsf Z_j$ is positive by \cref{lem:nostay}, since $u\ne y$. By the central limit theorem the bound holds with probability at most a number $\rho_0<1$ for large $\mathsf M$. The sums over different dyadic blocks are independent. The number of admissible $\mathsf M$ is at least $\log_2\frac T{1+\norm{w_0}^2+\mathsf x^2}-2$. Multiply the probabilities.
\end{proof}

\begin{proof}[Proof of \cref{thm:offgrid}]
Parts (i) and (ii) are \cref{lem:avgerrors,lem:nolimit}. For part (iii) \cref{lem:avgexcess,lem:nonzeromean} give the first bound, the linear growth, and the claim on almost every target vector. It remains to show the last two bounds of (iii) for a fixed start.

For $\mu\ne0$ both follow from \cref{lem:nonzeromean}. Let $\mu=0$. In \eqref{eq:smallexcess} take $\mathsf x=\mathsf c\sqrt T$ with a small constant $\mathsf c$. The right side is at most $\frac12$ for large $T$, so $\E E_T\ge\frac12\mathsf c\sqrt T$. For the almost sure bound let $\mathsf a>\mathsf a'>1/(2\gamma)$. At $T=2^j$ and $\mathsf x=\sqrt T/(\log T)^{\mathsf a'}$ the bound \eqref{eq:smallexcess} is of order $j^{-2\gamma\mathsf a'}$, which is summable. By the Borel--Cantelli lemma and the monotonicity of $E_T$, eventually $E_T\ge\sqrt T/(\log T)^{\mathsf a}$.
\end{proof}
\section{Quantized weights}
\label{app:weights}
\subsection{When the weights stop (\cref{thm:rest})}
\label{app:rest}
Once the weight code is constant, the average update of every readout weight is a constant $-g$. A weight stays at a level with a lower neighbor only if $g\le0$, and at a level with an upper neighbor only if $g\ge0$. These are the conditions for a minimum over the box, and they concern the true gradient of the last layer, because the STE gradient of the last layer is exact.

\paragraph{Definitions.} The assumptions of \cref{thm:rest} hold. The latent weights follow plain SGD; projection and Adam are treated at the end of the proof. There are finitely many weight codes, and the last features $\phi_i$, the logits $z_i=\hV\phi_i$ and the error signals $r_i=\nabla\ell_i(z_i)$ are functions of the weight code. All three therefore take finitely many values. For a weight code $\mathsf q$ let
\begin{equation}
G(\mathsf q)=\sum_ip_ir_i\phi_i^\T
\label{eq:Gq}
\end{equation}
be the gradient of the loss with respect to the readout, evaluated at $\mathsf q$. If $\mathsf q_t$ is the weight code at step $t$, the readout update is $-\eta_t(G(\mathsf q_t)+\xi_t)$ with the noise $\xi_t=\sum_i(\pi_i^t-p_i)\,r_i^t(\phi_i^t)^\T$. Let $\Omega_t=\sum_{s<t}\eta_s$ be the sum of the steps before $t$.

\begin{lemma}[The noise averages out]
\label{lem:restnoise}
Almost surely $\frac1{\Omega_{t+1}}\sum_{s\le t}\eta_s\xi_s\to0$ as $t\to\infty$.
\end{lemma}

\begin{proof}
The minibatch $\pi^t$ is independent of the past and has mean $p$, so $\xi_t$ is a martingale difference sequence, and $\norm{\xi_t}\le2\mathsf K$ for a bound $\mathsf K$ on all matrices $r_i\phi_i^\T$. Put $\bar\eta=\sup_t\eta_t$. For $t\ge1$ we have $\eta_t^2/\Omega_{t+1}^2\le\bar\eta\,(\Omega_{t+1}-\Omega_t)/(\Omega_{t+1}\Omega_t)=\bar\eta\,(1/\Omega_t-1/\Omega_{t+1})$. Hence $\sum_t\E\norm{\eta_t\xi_t/\Omega_{t+1}}^2<\infty$, and the martingale $\sum_t\eta_t\xi_t/\Omega_{t+1}$ converges almost surely. Since $\Omega_t\to\infty$, Kronecker's lemma gives the claim.
\end{proof}

\begin{lemma}[Each weight is pushed outward or not at all]
\label{lem:pushed}
Consider the event that the averages in \cref{lem:restnoise} tend to zero and that the weight code equals a fixed code $\mathsf q$ from a step $T_0$ on. Let $l$ be the final level of one readout weight and $g$ the corresponding entry of $G(\mathsf q)$. Then $g=0$ if $l$ lies between two other levels, $g\ge0$ if $l$ is the smallest level, and $g\le0$ if $l$ is the largest level. In every case
\begin{equation}
g\,(l-v)\le0\qquad\text{for every real $v$ between the smallest and the largest level.}
\label{eq:kktone}
\end{equation}
\end{lemma}

\begin{proof}
Let $w_t$ be the latent value of the weight. Summing the updates from $T_0$ to $t$ gives
\begin{equation}
w_{t+1}=-\Omega_{t+1}\,\big(g+o(1)\big)+O(1).
\label{eq:latentdrift}
\end{equation}
Suppose that $l$ is not the smallest level of its grid, and let $l'$ be the next lower level. Then $w_t\ge\frac12(l+l')$ for all $t\ge T_0$. If $g>0$, then \eqref{eq:latentdrift} gives $w_{t+1}\to-\infty$, a contradiction, so $g\le0$. In the same way $g\ge0$ if $l$ is not the largest level. The three cases and \eqref{eq:kktone} follow.
\end{proof}

\begin{proof}[Proof of \cref{thm:rest}]
There are countably many pairs $(\mathsf q,T_0)$. So almost surely on the event that the weight code changes only finitely often, \cref{lem:pushed} applies to the final code $\mathsf q$ and to all readout weights.

\emph{Inequality \eqref{eq:rest}.} Adding \eqref{eq:kktone} over all readout weights gives $\inner{G(\mathsf q)}{\hV-V}\le0$ for every $V\in\mathsf B$. The inequality is \eqref{eq:rest}, because $\inner{r_i\phi_i^\T}{\hV-V}=\inner{r_i}{(\hV-V)\phi_i}$.

\emph{Parts (i) and (ii).} For convex losses \eqref{eq:rest} gives
\[
\sum_ip_i\ell_i(V\phi_i)\ \ge\ \sum_ip_i\ell_i(\hV\phi_i)+\inner{G(\mathsf q)}{V-\hV}\ \ge\ \sum_ip_i\ell_i(\hV\phi_i) .
\]
The choice $V=0$ in \eqref{eq:rest} gives \eqref{eq:overconf}.

\emph{Part (iii).} Let $\ell_i(z)=\frac12\norm{z-y_i}^2$. For a weight code, an output $c$ and a unit $j$ with $(\phi_{i,j})_i\ne0$ the equation $\sum_ip_i(z_{i,c}-y_{i,c})\phi_{i,j}=0$ describes a hyperplane in the space of the targets. There are finitely many such hyperplanes. For targets outside their union no entry $g$ of a unit with nonzero features vanishes, so by \cref{lem:pushed} no such weight can rest between two other levels.

\emph{Projection.} Let the latent value be projected onto an interval $[a',b']$ that contains the grid, and let $l$ not be the smallest level. A projection from below ends at $a'$, whose nearest level is the smallest level of the grid, so no projection from below occurs after step $T_0$. Projections from above only decrease $w_t$. If $g>0$, the argument in the proof of \cref{lem:pushed} again gives $w_t\to-\infty$, a contradiction. The case that $l$ is not the largest level is symmetric. So \cref{lem:pushed} remains true, and with it all claims.

\emph{Full-batch Adam.} Let $0\le\beta_1,\beta_2<1$ be the averaging parameters and $\epsilon>0$ the regularizer of Adam. From step $T_0$ on the full-batch gradient $g$ of every readout weight is constant. The bias-corrected averages of the gradients and of their squares converge to $g$ and $g^2$, so for $g\ne0$ the update direction converges to $g/(\abs g+\epsilon)$, which has the sign of $g$. Since $\sum_t\eta_t=\infty$, the latent value diverges against the sign of $g$. So \cref{lem:pushed} remains true, and with it all claims.
\end{proof}
\subsection{A sharp threshold for rest (\cref{thm:threshold})}
\label{app:threshold}

The proof reads training as a random walk of the latent weights. One quadratic potential decreases on average while the signs of the weights disagree, at every noise level. The noise level decides what the walk does once the signs agree: below the threshold every weight drifts away from zero, and from the threshold on no such drift exists. The section first computes the drift of the walk, then the drift of the potential, then shows how the walk can reach any sign pattern, and then proves the three parts one after the other.

\subsubsection{The walk}

\paragraph{Conventions.} Let $n=d+k\ge3$. We call the coordinates of $\xi\in\R^n$ \emph{vertices}: $1,\dots,d$ are the latent hidden weights and $d+1,\dots,n$ the latent readout weights. Replacing $\xi_l$ by $\varepsilon_l\xi_l$ and $y$ by $\varepsilon_i\varepsilon_{d+j}y$ we may assume $\varepsilon=\mathbf 1$. A draw then has the pair $(i,j)$ with probability $\mu_i\nu_j$ and, independently, the label $1$ with probability $1-\theta$; a draw with the label $1$ is \emph{favorable}, and a draw with the label $-1$ is \emph{unfavorable}. A minibatch averages the updates of $M$ independent draws, and $\E_t$ is the conditional expectation given the first $t$ steps. For a function $u$ of the state, $\Delta u$ is its change in the next step; in this section $\Delta$ is not a spacing. A code is \emph{unanimous} if all signs agree and \emph{mixed} otherwise. Put
\begin{equation}
\begin{gathered}
s=\sign(\xi),\qquad\rho=\tanh\tfrac a2,\qquad\omega=1-2\theta,\qquad\mathsf q=\tfrac{\eta a}2,\qquad\bar s=\sum_i\mu_is_i,\qquad\bar t=\sum_j\nu_js_{d+j},\\
P=\diag(\mu_1,\dots,\mu_d,\nu_1,\dots,\nu_k),\qquad P_{\min}=\min_lP_{ll} .
\end{gathered}
\label{eq:thrdefs}
\end{equation}
As $\rho=(e^a-1)/(e^a+1)=1-2\theta_c$, the condition $\theta<\theta_c$ means $\rho<\omega$.

\begin{lemma}[Updates and loss]
\label{lem:thrupdate}
The following statements hold.
\begin{enumerate}[label=(\alph*)]
\item A draw $(i,j,y)$ changes $\xi_i$ by $\mathsf q(ys_{d+j}-\rho s_i)$ and $\xi_{d+j}$ by $\mathsf q(ys_i-\rho s_{d+j})$, and nothing else. Hence
\begin{equation}
\E_t\Delta\xi_i=-\mathsf q\mu_i(\rho s_i-\omega\bar t),\qquad\E_t\Delta\xi_{d+j}=-\mathsf q\nu_j(\rho s_{d+j}-\omega\bar s).
\label{eq:thrmean}
\end{equation}
\item The best codes are $\pm\mathbf 1$. The loss of a mixed code exceeds $\Loss_*=\phit(a)$ by at least $\mathsf g_0=a\omega\min_{i,j}\mu_i\nu_j$ and by at most $a\omega$.
\end{enumerate}
\end{lemma}

\begin{proof}
\emph{(a)} The derivative of $z\mapsto\log(1+e^{-yz})$ is $-\frac12(y-\tanh\frac z2)$, and $\tanh\frac{z_{ij}}2=\rho\,s_is_{d+j}$. Insert the identity as backward pass. The means follow from $\E y=\omega$.

\emph{(b)} Since $\phit(-a)-\phit(a)=a\omega$, the loss of a code exceeds $\phit(a)$ by $a\omega\sum_{s_i\ne s_{d+j}}\mu_i\nu_j$. The sum is empty exactly for the codes $\pm\mathbf 1$.
\end{proof}

\subsubsection{A potential that decreases while the signs disagree}

Define
\begin{equation}
\begin{gathered}
X=\sum_{i\le d}\xi_i,\qquad Z=\sum_{j\le k}\xi_{d+j},\qquad\Upsilon=X+Z,\\
\mathsf V=\xi^\T P^{-1}\xi-X^2-Z^2+\frac{\rho}{2(\rho+\omega)}(X-Z)^2,\qquad\mathsf W=\sqrt{1+\mathsf V} .
\end{gathered}
\label{eq:thrpotential}
\end{equation}
By the Cauchy--Schwarz inequality $\sum_i\xi_i^2/\mu_i\ge X^2$ and $\sum_j\xi_{d+j}^2/\nu_j\ge Z^2$, so $\mathsf V\ge0$. Clearly $\mathsf W\le1+C\norm\xi_1$.

\begin{lemma}[Drift of the potential]
\label{lem:thrdrift}
For every noise level
\begin{equation}
\nabla\mathsf V^\T\,\E_t\Delta\xi=-2\mathsf q\rho\big(\norm\xi_1-\tfrac12\Upsilon(\bar s+\bar t)\big).
\label{eq:thrdrift}
\end{equation}
The right side vanishes on unanimous codes and is at most $-2\mathsf q\rho P_{\min}\norm\xi_1$ on mixed codes. There are $R,c_0>0$ such that on mixed states with $\norm\xi_1>R$ we have $\E_t\Delta\mathsf W\le-c_0$ and, for small $\lambda>0$,
\begin{equation}
\E_te^{\lambda\Delta\mathsf W}\le1-\tfrac12c_0\lambda .
\label{eq:threxp}
\end{equation}
\end{lemma}

\begin{proof}
\emph{The identity.} Insert \eqref{eq:thrmean} into $\nabla\mathsf V^\T\E_t\Delta\xi$. All terms with $\omega\bar tX$ and $\omega\bar sZ$ cancel, and the result is
\[
-2\mathsf q\rho\Big(\norm\xi_1-\bar sX-\bar tZ+\tfrac12(X-Z)(\bar s-\bar t)\Big),
\]
which equals the right side of \eqref{eq:thrdrift}.

\emph{The sign.} On a unanimous code $\Upsilon(\bar s+\bar t)=2\norm\xi_1$. On a mixed code $\abs{\bar s+\bar t}\le2-2P_{\min}$: if the hidden weights carry both signs, then $\abs{\bar s}\le1-2P_{\min}$; the same holds for $\bar t$ if the readout weights carry both signs; otherwise $\bar s+\bar t=0$. Use $\abs\Upsilon\le\norm\xi_1$.

\emph{The square root.} The increments of $\xi$ are bounded, so the increments of $\mathsf W$ and the quadratic part of $\E_t\Delta\mathsf V$ are bounded, and $\E_t\Delta\mathsf W\le\E_t\Delta\mathsf V/(2\mathsf W)$ by concavity. Since $\mathsf W\le1+C\norm\xi_1$, we get $\E_t\Delta\mathsf W\le-c_0$ for large $R$. The bound \eqref{eq:threxp} follows from $e^x\le1+x+x^2$ for $\abs x\le1$, because $\Delta\mathsf W$ is bounded.
\end{proof}

\subsubsection{Short words of draws reach agreement}

A minibatch of $M$ equal favorable draws of one pair has a probability of at least a number $\mathsf p_0>0$ and moves only two vertices. If their signs agree, both move away from zero by $\mathsf q(1-\rho)$; otherwise both move towards zero by $\mathsf q(1+\rho)$ until a sign changes. A \emph{word} is a finite sequence of such minibatches.

\begin{lemma}[Words]
\label{lem:thrwords}
For all $R,B>0$ there is $\mathsf H$ such that from every mixed state with $\norm\xi_1\le R$, and from every unanimous state, a word of $\mathsf H$ minibatches leads to a unanimous code with $\abs{\xi_l}\ge B$ for all $l$. Every word of this length has a probability of at least $\mathsf p_0^{\mathsf H}$.
\end{lemma}

\begin{proof}
\emph{First} we create an agreeing pair. If no pair agrees, all hidden vertices have one sign and all readout vertices the other, and repeating one pair $(i,j)$ changes a sign after a bounded number of steps. If both signs change at once, a third vertex, which exists since $n\ge3$, agrees with $i$ or with $d+j$. \emph{Second} we repeat the agreeing pair $(i,j)$ until both vertices have an absolute value of at least $B+n(R+4\mathsf q)$. \emph{Third} we repeat the pairs of $d+j$ with every other hidden vertex and of $i$ with every other readout vertex, each until the signs agree and the new vertex has an absolute value of at least $B$. Every such pair costs $i$ or $d+j$ at most $R+4\mathsf q$, because a new vertex starts with an absolute value of at most $R+2\mathsf q$ and the last step overshoots by at most $\mathsf q(1+\rho)\le2\mathsf q$. Padding with repetitions of an agreeing pair gives a fixed length $\mathsf H$.
\end{proof}

\subsubsection{Below the threshold: part (i)}

\begin{lemma}[Agreement persists]
\label{lem:thrpersist}
Let $\rho<\omega$. There is $B>0$ such that from every state with the code $\mathbf 1$ and $\xi_l\ge B$ for all $l$ the code never changes with probability at least $\frac12$. From every state with the code $\mathbf 1$ the code first changes at step $\mathsf n$ with probability at most $Ce^{-c\mathsf n}$. The same holds for $-\mathbf 1$.
\end{lemma}

\begin{proof}
On the code $\mathbf 1$ every $\xi_l$ moves by independent bounded increments with mean $\mathsf qP_{ll}(\omega-\rho)>0$ by \eqref{eq:thrmean}, as long as the code does not change. If $\xi_l\ge B$ for all $l$, Hoeffding's inequality bounds the probability that the code ever changes by $C\sum_{\mathsf n\ge1}\exp(-c(B+\mathsf n)^2/\mathsf n)\le C'e^{-2cB}$, which is at most $\frac12$ for a suitable $B$. The second claim follows in the same way, and the code $-\mathbf 1$ is symmetric.
\end{proof}

\begin{proof}[Proof of \cref{thm:threshold}(i)]
Fix $R$ from \cref{lem:thrdrift}, $B$ from \cref{lem:thrpersist} and then $\mathsf H$ from \cref{lem:thrwords}. Let $\mathcal T$ be the set of states that are unanimous, or mixed with $\norm\xi_1\le R$.

\emph{Restarts.} We cut the run at random \emph{restart} times. From a state in $\mathcal T$ try the word of \cref{lem:thrwords}. If the word does not occur, restart after its $\mathsf H$ steps. If it occurs, restart when the code first changes, if ever. From a state outside $\mathcal T$ restart after one step. Let $J\le\infty$ be the time until the next restart.

\emph{One restart.} From $\mathcal T$ the probability of no further restart is at least $\varepsilon_0=\frac12\mathsf p_0^{\mathsf H}$, and $\P(\mathsf H+\mathsf n<J<\infty)\le Ce^{-c\mathsf n}$ by \cref{lem:thrpersist}. Since $\abs{\mathsf W_{t+J}-\mathsf W_t}\le CJ$, there are $\lambda,\gamma_0>0$ and $\mathsf b<1$ with
\begin{equation}
\E_t\big[e^{\gamma_0J+\lambda(\mathsf W_{t+J}-\mathsf W_t)}\ind\{J<\infty\}\big]\le\mathsf b .
\label{eq:restart}
\end{equation}
On $\mathcal T$ the left side tends to $\P(J<\infty)\le1-\varepsilon_0$ as $\lambda,\gamma_0\to0$, uniformly over $\mathcal T$ by the tail bound. Outside $\mathcal T$ we have $J=1$, and \eqref{eq:threxp} gives the bound for small $\lambda$ and then small $\gamma_0$.

\emph{All restarts.} Let $T_1<T_2<\cdots$ be the restart times, with $T_l=\infty$ after the last one, and $T_0=0$. The strong Markov property, \eqref{eq:restart} and $\mathsf W\ge0$ give $\E[e^{\gamma_0T_l}\ind\{T_l<\infty\}]\le\mathsf b^le^{\lambda\mathsf W_0}$. So there are almost surely finitely many restarts, and after the last one the word occurs and the code never changes again. Therefore
\[
\P\big(\Loss_u>\Loss_*\text{ for some }u\ge t\big)\le\sum_{l\ge0}\P\big(t-\mathsf H\le T_l<\infty\big)\le\frac{e^{\lambda\mathsf W_0-\gamma_0(t-\mathsf H)}}{1-\mathsf b},
\]
and $\mathsf W_0\le1+C\norm{\xi_0}_1$. The first bound of (i) follows.

\emph{Gaussian start.} A Gaussian start has $\E e^{C\norm{\xi_0}_1}<\infty$, which gives $\E[\Loss_t-\Loss_*]\le Ce^{-ct}$. Conversely, with positive probability a pair agrees at the start and a third vertex has the other sign, and with probability at least $\mathsf p_0^t$ the first $t$ minibatches repeat this pair, so $\E[\Loss_t-\Loss_*]\ge ce^{-Ct}$.
\end{proof}

\subsubsection{From the threshold on: the run does not settle}

\begin{lemma}[Mixed codes return]
\label{lem:thrreturn}
Let $\rho\ge\omega$. Almost surely $\Loss_t>\Loss_*$ infinitely often.
\end{lemma}

\begin{proof}
\emph{The code does not stay at $\mathbf 1$.} Suppose that the code equals $\mathbf 1$ from some step on. Then $\xi_l$ moves by independent bounded increments with mean $\mathsf qP_{ll}(\omega-\rho)\le0$. The increments are not almost surely zero, because $\rho<1$. A negative mean gives $\xi_l\to-\infty$, and a centered walk with bounded nonzero increments falls below every level almost surely, a contradiction in both cases. The code $-\mathbf 1$ is symmetric.

\emph{The code does not only jump between $\mathbf 1$ and $-\mathbf 1$.} If a minibatch reverses all signs, then repeating the draw that moves one vertex $\xi_l$ furthest in all $M$ places reverses $l$, changes at most two vertices and therefore leads to a mixed code, with a probability bounded below. The conditional Borel--Cantelli lemma gives infinitely many visits to mixed codes. Use \cref{lem:thrupdate}(b).
\end{proof}

\begin{proof}[Proof of \cref{thm:threshold}(iii)]
Let $\rho>\omega$. The first claim is \cref{lem:thrreturn}. By \eqref{eq:thrmean}, $s_l\,\E_t\Delta\xi_l\le-\mathsf qP_{ll}(\rho-\omega)<0$ for every vertex and every code, so $\sup_t\E e^{\lambda\abs{\xi_{l,t}}}<\infty$ for a small $\lambda>0$, and there is $R'$ with $\P(\norm{\xi_t}_1\le R')\ge\frac12$ for all $t$. From such a state a word of \cref{lem:thrwords}, with $R'$ in place of $R$, reaches a unanimous code. Then strengthen one pair $(i,j)$ and repeat an unfavorable draw, of probability $\mu_{i}\nu_{j'}\theta>0$, that contains $i$ and a third vertex $d+j'$ (or $d+j$ and a third vertex, if $k=1$), until the third vertex changes its sign. The resulting code is mixed and stays mixed while the pair $(i,j)$ is repeated with the label one. So the sequence of minibatches can be padded to a fixed length, and its probability is bounded below. Hence $\E[\Loss_t-\Loss_*]\ge c>0$ for all large $t$.
\end{proof}

\subsubsection{At the threshold: part (ii)}

Let $\rho=\omega$. By \eqref{eq:thrmean} $\E_t\Delta\Upsilon=0$, so $\Upsilon$ is a martingale with bounded increments. Let $B_t=1$ if the code at step $t$ is mixed and $B_t=0$ otherwise. We bound the mean number of steps with a mixed code. Define
\begin{equation}
G=\sqrt{1+\mathsf V+\Upsilon^2},\qquad f(x)=(1+\abs x)\log(1+\abs x)-\abs x,\qquad d_t=\E_t[f(\Upsilon_{t+1})-f(\Upsilon_t)] .
\label{eq:thrGf}
\end{equation}

\begin{lemma}[Two drift inequalities]
\label{lem:thrtwo}
There are $c,C,R>0$ with
\begin{align}
\E_t\Delta G&\le-cB_t+\frac C{1+\abs{\Upsilon_t}}\big(1-B_t+\ind\{\norm{\xi_t}_1\le R\}\big),\qquad\E G_T^2\le\E G_0^2+CT,\label{eq:thrGup}\\
\E_t\Delta G&\ge\frac c{1+\abs{\Upsilon_t}}-CB_t .\label{eq:thrGlow}
\end{align}
\end{lemma}

\begin{proof}
\emph{The form is positive definite.} $\mathsf V=0$ forces $\xi_i=\mu_iX$, $\xi_{d+j}=\nu_jZ$ and $X=Z$, and then $\Upsilon=2X=0$ gives $\xi=0$. So $G=\sqrt{1+\norm{\mathsf T\xi}^2}$ with an invertible matrix $\mathsf T$. Since $\E_t\Delta\Upsilon=0$, \eqref{eq:thrdrift} is also the linear part of the increment of $\mathsf V+\Upsilon^2$.

\emph{Upper bound.} By \cref{lem:thrdrift} the linear part of $\E_t\Delta(\mathsf V+\Upsilon^2)$ vanishes on unanimous codes and is at most $-2\mathsf q\rho P_{\min}\norm\xi_1$ on mixed codes, and the quadratic part is at most $C$. Hence $\E_t\Delta G^2\le C$, which gives the second bound. By concavity $\E_t\Delta G\le\E_t\Delta(\mathsf V+\Upsilon^2)/(2G)$, and $(1+\abs\Upsilon)/\sqrt2\le G\le1+C\norm\xi_1$. So $\E_t\Delta G\le C/(1+\abs\Upsilon)$ on unanimous codes, and $\E_t\Delta G\le-c$ on mixed codes with $\norm\xi_1>R$ for a large $R$. On mixed codes with $\norm\xi_1\le R$ both $\abs\Upsilon$ and $\Delta G$ are bounded.

\emph{The covariance on unanimous codes.} There the increment of $\xi$ has mean zero, and its covariance has a rank of at least $n-1\ge2$, because the increments $\pm\mathsf q(y-\rho)(e_i+e_{d+j})$ of single draws span a space of dimension $n-1$.

\emph{Lower bound.} The function $\mathsf y\mapsto\sqrt{1+\norm{\mathsf y}^2}$ has, on the segment from $\mathsf y$ to $\mathsf y+\mathsf u$ with a bounded $\mathsf u$, a second derivative of at least $c\norm{\mathsf u_\perp}^2/(1+\norm{\mathsf y})$, where $\mathsf u_\perp$ is the part of $\mathsf u$ orthogonal to $\mathsf y$. Indeed, at $\mathsf y'=\mathsf y+r\mathsf u$ the length of the part of $\mathsf u$ orthogonal to $\mathsf y'$ is $\norm{\mathsf y}\norm{\mathsf u_\perp}/\norm{\mathsf y'}$, because both products are the area of one parallelogram, so the second derivative is at least $\norm{\mathsf u_\perp}^2(1+\norm{\mathsf y}^2)/(1+\norm{\mathsf y'}^2)^{3/2}$. For $\mathsf u=\mathsf T\Delta\xi$ the mean of $\norm{\mathsf u_\perp}^2$ is bounded below by the rank bound. Taylor's formula and $\norm\xi_1=\abs\Upsilon$ on unanimous codes give \eqref{eq:thrGlow}.
\end{proof}

\begin{lemma}[Where the logarithm comes from]
\label{lem:thrlog}
The following statements hold.
\begin{enumerate}[label=(\alph*)]
\item $0\le d_t\le C/(1+\abs{\Upsilon_t})$, and $d_t\ge c/(1+\abs{\Upsilon_t})$ if at least one pair agrees, in particular on unanimous codes.
\item $\E f(\Upsilon_T)\le C\sqrt T\log T$ for large $T$.
\item If $\sum_{t<T}\E B_t\le\frac T2$ for all large $T$, then $\E f(\Upsilon_T)\ge c\sqrt T\log T$ for large $T$.
\end{enumerate}
\end{lemma}

\begin{proof}
\emph{(a)} The function $f$ is convex with $f''(x)=1/(1+\abs x)$. Taylor's formula gives the upper bound. If a pair agrees, a draw of this pair changes $\Upsilon$ by $\pm2\mathsf q(y-\rho)$, so $\E_t(\Delta\Upsilon)^2\ge c$, which gives the lower bound. On unanimous codes every pair agrees.

\emph{(b)} From $\log(1+\abs x)\le\log(1+\mathsf r)+\abs x/\mathsf r$ with $\mathsf r=\sqrt{T+1}$ we get $f(x)\le(1+\abs x)(\log(1+\mathsf r)+\abs x/\mathsf r)$. Use $\E\Upsilon_T^2\le C(1+T)$.

\emph{(c)} Since $\E_t(\Delta\Upsilon)^2\ge c$ on unanimous codes, $\E\Upsilon_T^2\ge c\sum_{t<T}(1-\E B_t)-C\ge c'T$ for large $T$. Azuma's inequality gives $\E\Upsilon_T^4\le CT^2$, so by the Paley--Zygmund inequality $\P(\abs{\Upsilon_T}\ge c\sqrt T)\ge c$. Since $f$ is even and increasing in $\abs x$, and $f(c\sqrt T)\ge c'\sqrt T\log T$ for large $T$, the claim follows.
\end{proof}

\begin{proof}[Proof of \cref{thm:threshold}(ii)]
\emph{Upper bound.} Let $R$ be the number of \cref{lem:thrtwo}, and let $\mathsf H$ be the length in \cref{lem:thrwords} for this $R$ and $B=1$. From a state with $\norm\xi_1\le R$ an agreeing pair appears within $\mathsf H$ steps with probability at least $\mathsf p_0^{\mathsf H}$ by \cref{lem:thrwords}. So by \cref{lem:thrlog}(a) the positive terms of \eqref{eq:thrGup} are at most $C\,\E_t\sum_{u=t}^{t+\mathsf H}d_u$. Summing \eqref{eq:thrGup} gives $c\sum_{t<T}\E B_t\le\E G_0+C\,\E f(\Upsilon_{T+\mathsf H+1})$, and \cref{lem:thrlog}(b) gives $\sum_{t<T}\E B_t\le C\sqrt T\log T$ for large $T$.

\emph{Lower bound.} By the upper bound the condition of \cref{lem:thrlog}(c) holds. Summing \eqref{eq:thrGlow} and using \cref{lem:thrlog}(a),(c) and $\E G_T\le C\sqrt T$ from \eqref{eq:thrGup},
\[
C\sum_{t<T}\E B_t\ge c\sum_{t<T}\E d_t-\E G_T\ge c\,\E f(\Upsilon_T)-C-C\sqrt T\ge c'\sqrt T\log T .
\]

\emph{Conclusion.} By \cref{lem:thrupdate}(b) $\Loss_t-\Loss_*$ lies between $\mathsf g_0$ and $a\omega$ on mixed codes and vanishes on unanimous codes. So the mean of $\mathsf Y_T=\sum_{t<T}(\Loss_t-\Loss_*)$ has the exact order $\sqrt T\log T$. Markov's inequality at $T=2^{\mathsf m}$, the Borel--Cantelli lemma and the monotonicity of $\mathsf Y_T$ give $\mathsf Y_T/T\to0$ almost surely, and \cref{lem:thrreturn} gives $\Loss_t>\Loss_*$ infinitely often.
\end{proof}
\subsection{Two runs with the same flips (\cref{thm:twins})}
\label{app:twins}

The proof first describes a family of weight codes, computes their outputs and gradients, and then shows that training only ever visits codes of the family. Throughout this section $H$ is odd and $x_i=y_iu_i$ with the coordinates of $u_i$ in $[A,B]$, $0<A\le B<1/d$, as in \cref{thm:twins}. With the logistic function $\sigma_0(s)=1/(1+e^{-s})$ we have $\phit'(s)=\sigma_0(s)-(1-\theta)$, which is increasing and vanishes at $s_\theta$. Let $b_j$ be the positive level of weight $j$.

For sign vectors $\varrho_1,\dots,\varrho_H\in\{-1,1\}^m$ and a sign $\mathsf s\in\{-1,1\}$ let $\mathsf C(\varrho,\mathsf s)$ be the weight code
\begin{equation}
\hW_1=\varrho_1\mathbf 1^\T,\qquad\hW_\ell=c\,\varrho_\ell\varrho_{\ell-1}^\T\quad(2\le\ell\le H),\qquad\hv=\mathsf s\,a\,\varrho_H .
\label{eq:twincode}
\end{equation}

\subsubsection{One code}

\begin{lemma}[Outputs and gradients]
\label{lem:twinpass}
For the code $\mathsf C(\varrho,\mathsf s)$:
\begin{enumerate}[label=(\alph*)]
\item $h_{\ell,i}=y_i\varrho_\ell$ for all $\ell$ and $i$, every example has the margin $y_iz_i=\mathsf s\,am$, and all activation derivatives in the backward pass equal one.
\item For minibatch weights $\pi_i$ and $\bar u=\sum_i\pi_iu_i\in[A,B]^d$ the gradients are
\begin{equation}
\begin{aligned}
G_{\hv}&=\phit'(\mathsf sam)\,\varrho_H,\\
G_{\hW_\ell}&=\mathsf s\,a\,\phit'(\mathsf sam)\,(cm)^{H-\ell}\,\varrho_\ell\varrho_{\ell-1}^\T\quad(2\le\ell\le H),\\
G_{\hW_1}&=\mathsf s\,a\,\phit'(\mathsf sam)\,(cm)^{H-1}\,\varrho_1\bar u^\T .
\end{aligned}
\label{eq:twingrad}
\end{equation}
\item If \eqref{eq:window} holds, then $\mathsf s\,\phit'(\mathsf sam)=\abs{\phit'(\mathsf sam)}>0$ for both values of $\mathsf s$. Every entry of the gradient is nonzero and has the sign of the deployed weight.
\end{enumerate}
\end{lemma}

So every gradient pulls its weight towards zero, whether the outputs have the right sign or the wrong sign.

\begin{proof}
\emph{(a)} Since $0<\mathbf 1^\T u_i<1$, the first preactivation is $\hW_1x_i=y_i(\mathbf 1^\T u_i)\varrho_1$, and $h_{1,i}=y_i\varrho_1$. If $h_{\ell-1,i}=y_i\varrho_{\ell-1}$, then $\hW_\ell h_{\ell-1,i}=y_i\,cm\,\varrho_\ell$ with $0<cm<1$, and $h_{\ell,i}=y_i\varrho_\ell$. Every preactivation is smaller than one in absolute value.

\emph{(b)} The error signal is $r_i=y_i\phit'(\mathsf sam)$. The signal that enters layer $H$ is $\hv\,r_i=\mathsf s\,a\,\phit'(\mathsf sam)\,y_i\varrho_H$, and multiplication by $\hW_{\ell+1}^\T=c\,\varrho_\ell\varrho_{\ell+1}^\T$ maps $\varrho_{\ell+1}$ to $cm\,\varrho_\ell$. Multiply the signals by the features of (a) and average.

\emph{(c)} By \eqref{eq:window}, $\phit'(am)>\phit'(s_\theta)=0$, and $\phit'(-am)<\phit'(0)=\theta-\frac12<0$. Compare \eqref{eq:twincode} with \eqref{eq:twingrad}.
\end{proof}

\begin{lemma}[Reversal of all signs]
\label{lem:twinreverse}
If all deployed weights change their signs, $\mathsf C(\varrho,\mathsf s)$ becomes $\mathsf C(\varrho',\mathsf s)$ with $\varrho'_\ell=(-1)^\ell\varrho_\ell$. All margins and the absolute values of all gradient entries stay the same.
\end{lemma}

\begin{proof}
For the first layer $-\varrho_1=\varrho'_1$, for $\ell\ge2$ $-\varrho_\ell\varrho_{\ell-1}^\T=\varrho'_\ell(\varrho'_{\ell-1})^\T$, and for the readout $-\mathsf sa\varrho_H=\mathsf sa(-1)^H\varrho_H$, since $H$ is odd. The other claims follow from \cref{lem:twinpass} for the new code with the same $\mathsf s$.
\end{proof}

\begin{lemma}[The two losses are extreme]
\label{lem:twinextreme}
$\phit(-am)=\phit(am)+(1-2\theta)am$, and $\phit(-am)$ is the largest loss of any weight code. Under \eqref{eq:window2} $\phit(am)$ is the smallest loss of any weight code.
\end{lemma}

\begin{proof}
The identity $\phit(-s)-\phit(s)=(1-2\theta)s$ follows from $\log(1+e^s)-\log(1+e^{-s})=s$. For every weight code the last features are signs, so $y_iz_i\in\{-am,-am+2a,\dots,am\}$. The function $\phit$ is convex, so its largest value on this set is $\max\{\phit(-am),\phit(am)\}=\phit(-am)$: the margin $-am$ for all examples is the worst. Now assume \eqref{eq:window2}. If $am-2a\ge s_\theta$, then $\phit(am-2a)<\phit(am)$, because $\phit$ increases on $[s_\theta,\infty)$, a contradiction. So $am-2a<s_\theta$, and every margin $s\le am-2a$ satisfies $\phit(s)\ge\phit(am-2a)\ge\phit(am)$, because $\phit$ decreases on $(-\infty,s_\theta]$. The margin $am$ for all examples is therefore the best.
\end{proof}

\begin{lemma}[Scales that satisfy both conditions]
\label{lem:twinscales}
For $m\ge2$ every $a$ with $s_\theta/m<a\le s_\theta/(m-1)$ satisfies \eqref{eq:window} and \eqref{eq:window2}, and for $m=1$ every $a>s_\theta$ does.
\end{lemma}

\begin{proof}
Let $m\ge2$ and put $\mathsf d=am-s_\theta>0$. The second derivative $\phit''=\sigma_0(1-\sigma_0)$ is even and strictly decreasing in the absolute value of its argument, and $\abs{s_\theta+s}>\abs{s_\theta-s}$ for $s>0$. Integrating twice from the minimizer gives $\phit(s_\theta+\mathsf d)<\phit(s_\theta-\mathsf d)$. The condition on $a$ is equivalent to $am-2a\le s_\theta-\mathsf d$, so $\phit(am-2a)\ge\phit(s_\theta-\mathsf d)>\phit(am)$. For $m=1$ the condition \eqref{eq:window2} reads $\phit(a)\le\phit(-a)$ and always holds.
\end{proof}

\subsubsection{The orbit}

\begin{proof}[Proof of \cref{thm:twins} for full batches]
\emph{The starting boxes.} Let $\mathsf g_j(\mathsf s)>0$ be the absolute value of the full-batch gradient entry of weight $j$ at $\mathsf C(\varrho,\mathsf s)$, and let $\mathsf g_j^*=\min\{\mathsf g_j(1),\mathsf g_j(-1)\}$. Choose $\eta$ so small that $\eta\,\mathsf g_j(\mathsf s)<b_j$ for all $j$ and both $\mathsf s$. Let $\mathcal S_+$ be the open box of latent weights whose signs are the signs of $\mathsf C(\varrho,1)$ and whose absolute values satisfy $0<\abs{w_j}<\eta\,\mathsf g_j^*$. The set $\mathcal S_-$ is the same box with the signs of $\mathsf C(\varrho,-1)$.

\emph{Claim.} For every start in the box of $\mathsf s$ and all $t$ the deployed code is $\mathsf C(\varrho,\mathsf s)$ for even $t$ and its reversal for odd $t$, and $0<\abs{w_j^t}<\eta\,\mathsf g_j(\mathsf s)$. At $t=0$ the claim holds by construction. If the claim holds at step $t$, all latent weights satisfy $\abs{w_j^t}<b_j$ and are updated, and by \cref{lem:twinpass}(c) and \cref{lem:twinreverse}
\[
w_j^{t+1}=w_j^t-\eta\,\mathsf g_j(\mathsf s)\sign(w_j^t)=-\sign(w_j^t)\big(\eta\,\mathsf g_j(\mathsf s)-\abs{w_j^t}\big).
\]
So the sign changes and the absolute value lies in $(0,\eta\,\mathsf g_j(\mathsf s))$ again.

\emph{Conclusion.} Every deployed weight flips at every step, and by \cref{lem:twinpass}(a) the loss is $\phit(\mathsf sam)$ at all times. \Cref{lem:twinextreme} gives the comparison of the two losses.
\end{proof}

\subsubsection{Weight decay and every order of the minibatches}

For minibatches only the gradients of the first layer vary: by \eqref{eq:twingrad} the absolute gradient entries of weight $j$ lie in an interval $[\mathsf L_j,\mathsf U_j]$ with $\mathsf L_j/\mathsf U_j\ge A/B$, as long as the code has the form $\mathsf C(\cdot,\mathsf s)$. The numbers $\mathsf L_j,\mathsf U_j$ depend on $\mathsf s$. Decoupled weight decay replaces $w$ by $\mathsf r w$ with $\mathsf r=1-\eta\lambda_{\mathrm w}$ in the update. For SGD put $\mathsf C_j=\mathsf L_j$ and $\mathsf D_j=\mathsf U_j$. For AdamW with averaging parameters $0\le\beta_1,\beta_2<1$, zero initial averages and regularizer $\epsilon>0$ put
\begin{equation}
\mathsf C_j=\frac{\mathsf L_j-\beta_1\mathsf U_j}{(1+\beta_1)(\mathsf U_j+\epsilon)},\qquad\mathsf D_j=\frac{\mathsf U_j}{\mathsf L_j+\epsilon},\qquad\text{and assume }\ \beta_1<\frac AB .
\label{eq:adamwCD}
\end{equation}
In both cases assume
\begin{equation}
0<1-\eta\lambda_{\mathrm w}<\min_{j,\mathsf s}\frac{\mathsf C_j}{\mathsf D_j} .
\label{eq:adamw}
\end{equation}

\begin{lemma}[Size of the optimizer step]
\label{lem:optstep}
Suppose that the gradient entries of weight $j$ at the steps $0,\dots,t$ alternate in sign and have absolute values in $[\mathsf L_j,\mathsf U_j]$, and that the entry at step $t$ has the sign of $w_j^t$. Then the direction of the optimizer has the sign of $w_j^t$ and an absolute value in $[\mathsf C_j,\mathsf D_j]$.
\end{lemma}

\begin{proof}
For SGD the claim is clear. For AdamW the bias-corrected first average is $\sum_{\mathsf k=0}^{t}\omega_{\mathsf k}g^{t-\mathsf k}$ with weights $\omega_{\mathsf k}$ proportional to $\beta_1^{\mathsf k}$ that sum to one. Measured in the direction of the current sign, two consecutive terms with $\mathsf k=2\mathsf i$ and $\mathsf k=2\mathsf i+1$ contribute at least $\omega_{2\mathsf i}(\mathsf L_j-\beta_1\mathsf U_j)$, and their total weight is $\omega_{2\mathsf i}(1+\beta_1)$. A last unpaired term contributes at least $\mathsf L_j$ times its weight. The first average therefore lies between $(\mathsf L_j-\beta_1\mathsf U_j)/(1+\beta_1)$ and $\mathsf U_j$. The square root of the bias-corrected second average lies in $[\mathsf L_j,\mathsf U_j]$. Divide.
\end{proof}

\begin{proof}[Proof of \cref{thm:twins} with weight decay]
Choose $\eta$ with $\eta\,\mathsf D_j<b_j$ for both values of $\mathsf s$, and let the starting boxes be $0<\abs{w_j}<\eta\min_{\mathsf s}\mathsf D_j$ with the signs as above. We show by induction that all signs alternate and $0<\abs{w_j^t}<\eta\,\mathsf D_j$. Let the claim hold up to step $t$. By \cref{lem:twinreverse} the code has the form $\mathsf C(\cdot,\mathsf s)$ at every step up to $t$. By \cref{lem:twinpass}(c) every gradient entry has the sign of its latent weight, so the entries at the steps $0,\dots,t$ alternate in sign, with absolute values in $[\mathsf L_j,\mathsf U_j]$. By \cref{lem:optstep} the new latent value is $\mathsf rw_j^t-\eta\,\mathsf d_j\sign(w_j^t)$ with $\mathsf d_j\in[\mathsf C_j,\mathsf D_j]$. Its sign is the opposite of $\sign(w_j^t)$, because $\eta\,\mathsf d_j-\mathsf r\abs{w_j^t}>\eta(\mathsf C_j-\mathsf r\,\mathsf D_j)>0$ by \eqref{eq:adamw}, and its absolute value is smaller than $\eta\,\mathsf D_j$. The induction is complete, and the loss is $\phit(\mathsf sam)$ at all times by \cref{lem:twinpass}(a). The decay is much stronger than usual: every step multiplies the latent weights by a fixed factor below $\min_{j,\mathsf s}\mathsf C_j/\mathsf D_j$.
\end{proof}
\subsection{The price of flipping (\cref{thm:price})}
\label{app:price}

The proof follows a potential that measures the distance of the latent readout from the best real readout. Every step decreases the potential by the excess loss, up to an error that comes from rounding. The section first introduces the setting, then inequalities for smooth convex functions, then the potential, then bounds for the rounding error, and then combines them.

\subsubsection{Setting}

Identify the readout $V\in\R^{k\times P}$ with the vector $w=\mathrm{vec}(V)\in\R^{\mathsf p}$, $\mathsf p=kP$. The law $\mathcal D$, the function $F(w)=\E_{\mathcal D}\,\ell(V\phi)$, the levels and the box $\mathsf B$ are those of \cref{sec:pricew}, and $\mathsf w_j\le\dw$ is the largest gap between neighboring levels of entry $j$. In this vector notation the latent readout $V_t$ is $w_t$ and the deployed readout $\hV_t$ is $q_t=\Qw(w_t)$.

\paragraph{The function $F$.} The conditions of \cref{thm:price} say that the losses $\ell$ are twice continuously differentiable and that $\E\norm\phi_1^2$, $\E\abs{\ell(0)}$ and $g^2=\E\sup_{V\in\mathsf B}\norm{\nabla\ell(V\phi)}^2\norm\phi^2$ are finite; for cross-entropy $\norm{\nabla\ell}^2\le2$, so $g^2\le2\E\norm\phi^2$. For $V'\in\mathsf B$ and any $V$ we have $\norm{\nabla\ell(V\phi)}\le\sup_{U\in\mathsf B}\norm{\nabla\ell(U\phi)}+\beta\norm{V-V'}\norm\phi$, with $\beta=\frac12$ for cross-entropy, so by dominated convergence $F$ is finite, convex and twice continuously differentiable on the whole space. Let $u$ minimize $F$ over $\mathsf B$, and let $d_0=\nabla F(u)$. Since $u$ is a minimizer over a box,
\begin{equation}
(d_0)_j(v_j-u_j)\ge0\qquad\text{for every }v\in\mathsf B\text{ and every }j .
\label{eq:kktbox}
\end{equation}

\paragraph{The updates.} The minibatch gradient $\mathsf G_t$, the average of $\nabla\ell(q_t\phi)\phi^\T$ over $M$ independent draws, has the conditional mean $\nabla F(q_t)$ and a conditional variance at most $\nu^2=g^2/M$. For full batches $\mathsf G_t=\nabla F(q_t)$ and $\nu=0$. The start $w_0$ is fixed; all expectations are conditional on the start. We allow a small systematic error $\mathsf e_t$ in the gradient, which \cref{thm:typical} needs, and consider
\begin{equation}
w_{t+1}=w_t-\eta_t(\mathsf G_t+\mathsf e_t),\qquad\E\max_{v,v'\in\mathsf B}\abs{\inner{\mathsf e_t}{v-v'}}\le\varepsilon,\qquad\eta_t\text{ nonincreasing},\qquad\Omega_T=\sum_{t<T}\eta_t .
\label{eq:priceupdate}
\end{equation}

\paragraph{Rounding errors.} For a fixed \emph{shift} $s\in\R^{\mathsf p}$ with $\abs{s_j}\le\frac12\mathsf w_j$ let
\begin{equation}
z_t=\text{projection of }w_t+s\text{ onto }\mathsf B,\qquad e_t=z_t-q_t .
\label{eq:zt}
\end{equation}
For $s=0$ the vector $e_t$ is the rounding error of the projected latent readout. The shift will balance the rounding errors in the mean.

\paragraph{Seminorms.} For cross-entropy with many classes a bound of the Hessian by a single matrix would lose a factor $k$. We therefore measure rounding errors in a seminorm $\mathsf N$ on $\R^{\mathsf p}$ with
\begin{equation}
e^\T\nabla^2F(w)e\le\mathsf N(e)^2\quad\text{for all }w,e,\qquad\mathsf N(e)^2\le\mathsf L_{\mathsf N}\norm e^2,
\label{eq:seminorm}
\end{equation}
and put
\begin{equation}
\mathsf R_{\mathsf N}^2=\max\Big\{\mathsf N(e)^2:\ \abs{e_j}\le\tfrac12\mathsf w_j\Big\},\qquad\text{and}\qquad
\mathsf R_\Lambda^2=\frac14\sum_{i,j}\abs{\Lambda_{ij}}\,\mathsf w_i\mathsf w_j\quad\text{if }\mathsf N(e)^2=e^\T\Lambda e .
\label{eq:RN}
\end{equation}

\subsubsection{Smooth convex functions in a seminorm}

The next lemma transfers the standard inequalities for smooth convex functions to a seminorm.

\begin{lemma}[Smoothness and co-coercivity in a seminorm]
\label{lem:seminorm}
Let $F:\R^n\to\R$ be convex and twice continuously differentiable, and let $\mathsf N$ be a seminorm with \eqref{eq:seminorm}. Let $K=\{e:\mathsf N(e)=0\}$ and $\mathsf N_*(g)=\sup\{g^\T e:\mathsf N(e)\le1\}$. Then:
\begin{enumerate}[label=(\alph*)]
\item $\nabla F(x)-\nabla F(y)\in K^\perp$ for all $x,y$, and $\mathsf N_*$ is finite on $K^\perp$;
\item $F(x+e)\le F(x)+\nabla F(x)^\T e+\frac12\mathsf N(e)^2$;
\item $F(y)\ge F(x)+\nabla F(x)^\T(y-x)+\frac12\mathsf N_*\big(\nabla F(y)-\nabla F(x)\big)^2$;
\item $\norm g^2\le\mathsf L_{\mathsf N}\mathsf N_*(g)^2$ and $\abs{g^\T e}\le\mathsf N_*(g)\mathsf N(e)$ for $g\in K^\perp$ and all $e$.
\end{enumerate}
\end{lemma}

\begin{proof}
(a) For $e\in K$, $e^\T\nabla^2F(w)e=0$ and $\nabla^2F(w)\succeq0$ give $\nabla^2F(w)e=0$ for every $w$, so $e^\T(\nabla F(x)-\nabla F(y))=\int_0^1e^\T\nabla^2F(y+s(x-y))(x-y)\,ds=0$. With $P$ the orthogonal projection onto $K^\perp$, the triangle inequality gives $\mathsf N(e)=\mathsf N(Pe)$, and $\mathsf N$ is a norm on the finite-dimensional space $K^\perp$, so $\mathsf N\ge c\norm\cdot$ there; hence $g^\T e=g^\T Pe\le\norm g\mathsf N(e)/c$ for $g\in K^\perp$. (b) is Taylor's formula with integral remainder. (c) If $K=\R^n$, then $K^\perp=\{0\}$, so $\nabla F(y)-\nabla F(x)=0$ by (a) and (c) is the convexity inequality. Otherwise, the convex function $\varphi(v)=F(v)-\nabla F(x)^\T v$ is smallest at $x$ and satisfies the same Hessian bound. Let $g=\nabla\varphi(y)=\nabla F(y)-\nabla F(x)\in K^\perp$ and $\mathsf N(e)=1$. By (b), $\varphi(x)\le\varphi(y-te)\le\varphi(y)-t\,g^\T e+\frac12t^2$ for every $t$, and $t=g^\T e$ gives $\varphi(x)\le\varphi(y)-\frac12(g^\T e)^2$. The supremum over $e$ gives (c). (d) For $g\in K^\perp$, $\norm g^2=g^\T g\le\mathsf N_*(g)\mathsf N(g)\le\mathsf N_*(g)\sqrt{\mathsf L_{\mathsf N}}\norm g$. The second inequality is the definition of $\mathsf N_*$ if $\mathsf N(e)>0$, and both sides vanish if $e\in K$.
\end{proof}

\subsubsection{The potential}

For $v\in\mathsf B$ define
\begin{equation}
\mathsf V_v(w)=\tfrac12\norm{w-v}^2-\tfrac12\dist(w,\mathsf B)^2,\qquad\mathsf V=\mathsf V_u .
\label{eq:potential}
\end{equation}

\begin{lemma}[One step of the potential]
\label{lem:potential}
$\mathsf V_v\ge0$. Let $w^+=w-\eta\,\mathsf G$ for a vector $\mathsf G$ and $\eta>0$, and let $z,z^+$ be the projections of $w,w^+$ onto $\mathsf B$. Then
\begin{equation}
\mathsf V_v(w^+)\le\mathsf V_v(w)-\tfrac12\norm{z^+-z}^2-\eta\,\mathsf G^\T(z^+-v) .
\label{eq:potstep}
\end{equation}
\end{lemma}

\begin{proof}
The projection $z$ is the point of $\mathsf B$ closest to $w$, so $\mathsf V_v(w)=\frac12\norm{w-v}^2-\frac12\norm{w-z}^2\ge0$. For every $v'\in\mathsf B$ the difference $\frac12\norm{w-v}^2-\frac12\norm{w-v'}^2=w^\T(v'-v)-\frac12\norm{v'}^2+\frac12\norm v^2$ is linear in $w$. With $v'=z^+$ therefore
\[
\mathsf V_v(w^+)=\tfrac12\norm{w^+-v}^2-\tfrac12\norm{w^+-z^+}^2=\tfrac12\norm{w-v}^2-\tfrac12\norm{w-z^+}^2-\eta\,\mathsf G^\T(z^+-v) .
\]
The projection inequality $\norm{w-z^+}^2\ge\norm{w-z}^2+\norm{z^+-z}^2$ completes the proof.
\end{proof}

Write
\begin{equation}
\mathsf h_t=\nabla F(q_t)-d_0,\qquad\mathsf D_t=d_0^\T(z_t-u)\ge0,
\label{eq:hD}
\end{equation}
where $\mathsf D_t\ge0$ by \eqref{eq:kktbox}. Let $\mathsf V_{\max}$ be the largest value of $\mathsf V(w_0+s)+\eta_0d_0^\T(z_0-u)$ over all shifts $s$, and put
\begin{equation}
\mathsf A_T=\frac{\mathsf V_{\max}}{\Omega_T}+\frac{\nu^2\sum_{t<T}\eta_t^2}{2\,\Omega_T}+\varepsilon .
\label{eq:AT}
\end{equation}
The term $\mathsf A_T$ collects the influence of the start, the noise of the minibatches and the systematic error.

\begin{lemma}[Sum over all steps]
\label{lem:pricesum}
For every shift $s$
\begin{equation}
\sum_{t<T}\eta_t\E\Big[\mathsf D_t+\mathsf h_t^\T(z_t-u)-\tfrac{\eta_t}2\norm{\mathsf h_t}^2\Big]\le\mathsf V(w_0+s)+\eta_0\mathsf D_0+\tfrac{\nu^2}2\sum_{t<T}\eta_t^2+\varepsilon\,\Omega_T\ \le\ \Omega_T\mathsf A_T .
\label{eq:pricesum}
\end{equation}
\end{lemma}

\begin{proof}
The numbers $\tilde w_t=w_t+s$ follow the same recursion as $w_t$, because the gradients depend only on the codes $q_t$. Apply \cref{lem:potential} with $v=u$ to $\tilde w_t$, with $\mathsf G_t+\mathsf e_t$ in place of $\mathsf G$. Write $\mathsf G_t=d_0+\mathsf h_t+\xi_t$ with the noise $\xi_t$. Then
\[
\mathsf V(\tilde w_{t+1})\le\mathsf V(\tilde w_t)-\tfrac12\norm{z_{t+1}-z_t}^2-\eta_t\mathsf D_{t+1}-\eta_t(\mathsf h_t+\xi_t)^\T(z_{t+1}-u)+\eta_t\max_{v,v'\in\mathsf B}\abs{\inner{\mathsf e_t}{v-v'}} .
\]
Split $z_{t+1}-u=(z_t-u)+(z_{t+1}-z_t)$. Young's inequality bounds $-\eta_t(\mathsf h_t+\xi_t)^\T(z_{t+1}-z_t)$ by $\frac12\norm{z_{t+1}-z_t}^2+\frac12\eta_t^2\norm{\mathsf h_t+\xi_t}^2$. The noise has conditional mean zero given the past. Taking expectations,
\[
\E\mathsf V(\tilde w_{t+1})\le\E\mathsf V(\tilde w_t)-\eta_t\E\mathsf D_{t+1}-\eta_t\E\big[\mathsf h_t^\T(z_t-u)\big]+\tfrac12\eta_t^2\big(\E\norm{\mathsf h_t}^2+\nu^2\big)+\eta_t\varepsilon .
\]
The steps are nonincreasing, so $\sum_{t<T}\eta_t\mathsf D_{t+1}\ge\sum_{t<T}\eta_t\mathsf D_t-\eta_0\mathsf D_0$. Summation and $\mathsf V\ge0$ prove the claim.
\end{proof}

\subsubsection{The excess loss and the rounding error}

\begin{lemma}[Convexity and smoothness]
\label{lem:bracket}
If $\eta_t\le\eta_0$ and $\eta_0\mathsf L_{\mathsf N}<1$, then
\begin{equation}
\mathsf D_t+\mathsf h_t^\T(z_t-u)-\tfrac{\eta_t}2\norm{\mathsf h_t}^2\ \ge\ F(q_t)-F(u)+d_0^\T e_t-\frac{\mathsf N(e_t)^2}{2(1-\eta_0\mathsf L_{\mathsf N})} .
\label{eq:bracket}
\end{equation}
\end{lemma}

\begin{proof}
Put $a=\mathsf N_*(\mathsf h_t)$; by \cref{lem:seminorm}(a) $\mathsf h_t\in K^\perp$. \Cref{lem:seminorm}(c) at $x=q_t$, $y=u$ gives $\nabla F(q_t)^\T(q_t-u)\ge F(q_t)-F(u)+\frac12a^2$. By \cref{lem:seminorm}(d), $\norm{\mathsf h_t}^2\le\mathsf L_{\mathsf N}a^2$ and $\abs{\mathsf h_t^\T e_t}\le a\,\mathsf N(e_t)$. Since $z_t=q_t+e_t$, $\mathsf D_t+\mathsf h_t^\T(z_t-u)=\nabla F(q_t)^\T(q_t-u)+d_0^\T e_t+\mathsf h_t^\T e_t$. So the left side of \eqref{eq:bracket} is at least
\[
F(q_t)-F(u)+d_0^\T e_t+\tfrac12(1-\eta_0\mathsf L_{\mathsf N})a^2-a\,\mathsf N(e_t),
\]
and completing the square in $a$ gives the claim.
\end{proof}

It remains to control the linear term $d_0^\T e_t$. Two ways are possible: a shift that makes the mean of $e_t$ vanish, or no shift and a comparison with the excess loss.

\begin{lemma}[A shift that balances the rounding errors]
\label{lem:shift}
For every shift $s$, all $t$ and all $j$
\begin{equation}
s_j-\tfrac12\mathsf w_j\le e_{t,j}\le s_j+\tfrac12\mathsf w_j .
\label{eq:shiftrange}
\end{equation}
There is a shift $s$ for which the weighted mean $\frac1{\Omega_T}\sum_{t<T}\eta_t\E e_{t,j}$ vanishes for every $j$. For this shift the weighted mean of $e_{t,j}^2$ is at most $\frac14\mathsf w_j^2$.
\end{lemma}

\begin{proof}
The entry $e_{t,j}$ depends on $s$ only through $s_j$. If $w_{t,j}$ lies between the smallest and the largest level, its distance to the nearest level $q_{t,j}$ is at most $\frac12\mathsf w_j$, so the bounds hold before the projection; the projection moves the value towards the level $q_{t,j}$, hence $e_{t,j}$ towards zero, and zero satisfies the bounds. If $w_{t,j}$ lies beyond an end level, then $q_{t,j}$ is this end level and $e_{t,j}$ lies between zero and $s_j$.

By \eqref{eq:shiftrange} the weighted mean of $e_{t,j}$ is nonnegative for $s_j=\frac12\mathsf w_j$, nonpositive for $s_j=-\frac12\mathsf w_j$, and continuous in $s_j$. The intermediate value theorem gives the first claim. A random variable $e$ with mean zero and values in $[-x,y]$ satisfies $(y-e)(e+x)\ge0$, so its second moment is at most $xy\le\frac14(x+y)^2$. Here the interval has length $\mathsf w_j$.
\end{proof}

\begin{lemma}[No shift]
\label{lem:noshift}
Let $s=0$. Then $\abs{e_{t,j}}\le\frac12\mathsf w_j$, so $\mathsf N(e_t)\le\mathsf R_{\mathsf N}$. Moreover $d_0^\T(q_t-z_t)\le\mathsf D_t$ and $d_0^\T e_t\ge-\frac12(F(q_t)-F(u))$.
\end{lemma}

\begin{proof}
The first claim is \eqref{eq:shiftrange}. Let $(d_0)_j\ne0$. Then $u_j$ is an endpoint of the $j$-th side of the box and hence a level. The nearest level $(q_t)_j$ of $(w_t)_j$ is also a nearest level of $(z_t)_j$, so $\abs{(q_t)_j-(z_t)_j}\le\abs{u_j-(z_t)_j}$. By \eqref{eq:kktbox} $(d_0)_j((q_t)_j-(z_t)_j)\le(d_0)_j((z_t)_j-u_j)$. Summing over $j$ gives $d_0^\T(q_t-z_t)\le\mathsf D_t$, that is, $d_0^\T(q_t-u)\le2\mathsf D_t$. Hence $d_0^\T e_t=\mathsf D_t-d_0^\T(q_t-u)\ge-\frac12d_0^\T(q_t-u)\ge-\frac12(F(q_t)-F(u))$ by convexity.
\end{proof}

\subsubsection{A bound for every finite number of steps}

\begin{proposition}[Finite horizon]
\label{prop:price}
Consider \eqref{eq:priceupdate} with $\eta_0\mathsf L_{\mathsf N}<1$, let $\mathsf A_T$ be the number \eqref{eq:AT}, and let
\[
\mathsf X_T=\frac1{\Omega_T}\sum_{t<T}\eta_t\,\E[F(q_t)]-\min_{\mathsf B}F
\]
be the average excess loss.
\begin{enumerate}[label=(\alph*)]
\item If $\mathsf N(e)^2=e^\T\Lambda e$ for a positive semidefinite matrix $\Lambda$, then $\mathsf X_T\le\mathsf A_T+\dfrac{\mathsf R_\Lambda^2}{2(1-\eta_0\mathsf L_{\mathsf N})}$.
\item For every seminorm $\mathsf N$, $\mathsf X_T\le2\mathsf A_T+\dfrac{\mathsf R_{\mathsf N}^2}{1-\eta_0\mathsf L_{\mathsf N}}$, and the right side can be halved if $d_0=0$.
\end{enumerate}
\end{proposition}

Only the price of rounding remains as $\Omega_T\to\infty$ and $\eta_t\to0$ without a systematic error.

\begin{proof}
\emph{(a)} Take the shift of \cref{lem:shift}. Take expectations in \eqref{eq:bracket} and average with the weights $\eta_t/\Omega_T$. The terms $d_0^\T e_t$ cancel. By the Cauchy--Schwarz inequality and \cref{lem:shift} the weighted mean of $\mathsf N(e_t)^2=\sum_{i,j}\Lambda_{ij}e_{t,i}e_{t,j}$ is at most $\mathsf R_\Lambda^2$. Insert \eqref{eq:pricesum}.

\emph{(b)} Take $s=0$. By \cref{lem:noshift} the right side of \eqref{eq:bracket} is at least $\frac12(F(q_t)-F(u))-\mathsf R_{\mathsf N}^2/(2(1-\eta_0\mathsf L_{\mathsf N}))$. Average, insert \eqref{eq:pricesum} and multiply by two. If $d_0=0$, the term $d_0^\T e_t$ vanishes and no factor $\frac12$ is lost.
\end{proof}

\subsubsection{The two geometries and the proof of the theorem}

Under (i) of \cref{thm:price} we take $\mathsf N(e)^2=e^\T\Lambda e$ with $\Lambda=\beta\,\E[\phi\phi^\T]\otimes I_k$. Under (ii) we take the \emph{spread seminorm} $\mathsf N(e)^2=\frac14\E[\rho(e\phi)^2]$, with $e$ read as a $k\times P$ matrix and $\rho(z)=\max_az_a-\min_az_a$.

\begin{lemma}[The two geometries]
\label{lem:geometries}
Both seminorms satisfy \eqref{eq:seminorm}.
\begin{enumerate}[label=(\roman*)]
\item In the first case $\mathsf L_{\mathsf N}\le\beta\E\norm\phi^2$ and $\mathsf R_{\mathsf N}^2\le\mathsf R_\Lambda^2\le\frac{\beta k}4\,\dw^2\,\E\norm\phi_1^2$.
\item In the second case $\mathsf L_{\mathsf N}\le\frac12\E\norm\phi^2$ and $\mathsf R_{\mathsf N}^2\le\frac14\,\dw^2\,\E\norm\phi_1^2$. For cross-entropy the first geometry with $\beta=\frac12$ is admissible as well.
\end{enumerate}
\end{lemma}

\begin{proof}
\emph{(i)} The Hessian of $F$ is $\E[\phi\phi^\T\otimes\nabla^2\ell(V\phi)]$ in a suitable ordering, so $0\preceq\nabla^2F\preceq\Lambda$, and $\mathsf L_{\mathsf N}=\norm\Lambda_{\mathrm{op}}\le\beta\E\norm\phi^2$. All gaps are at most $\dw$, so $\mathsf R_\Lambda^2\le\frac{\beta k}4\dw^2\sum_{j,l}\abs{\E[\phi_j\phi_l]}\le\frac{\beta k}4\dw^2\E\norm\phi_1^2$. The inequality $\mathsf R_{\mathsf N}^2\le\mathsf R_\Lambda^2$ is the triangle inequality for the sum $\sum\Lambda_{ij}e_ie_j$.

\emph{(ii)} The loss $\ell(z)=-\sum_a\varpi_az_a+\log\sum_ae^{z_a}$, with a label distribution $\varpi$, has the Hessian $\diag(\varsigma)-\varsigma\varsigma^\T$ with $\varsigma=\mathrm{softmax}(z)$, whatever $\varpi$. For $x\in\R^k$,
\[
x^\T\big(\diag(\varsigma)-\varsigma\varsigma^\T\big)x=\sum_a\varsigma_ax_a^2-\Big(\sum_a\varsigma_ax_a\Big)^2
\]
is the variance of a random variable that takes the value $x_a$ with probability $\varsigma_a$. A random variable with values in an interval of length $\rho(x)$ has a variance at most $\frac14\rho(x)^2$, its mean square distance to the midpoint. The Hessian of $\ell$ is bounded by $\frac12$ in operator norm and $\E\norm\phi^2<\infty$, so by dominated convergence $e^\T\nabla^2F(w)e=\E[(e\phi)^\T\nabla^2\ell(V\phi)(e\phi)]\le\frac14\E\rho(e\phi)^2=\mathsf N(e)^2$. The function $\rho$ is a seminorm on $\R^k$, so $\mathsf N$ is a seminorm by Minkowski's inequality, and $\rho(z)^2\le2\norm z^2$ gives $\mathsf L_{\mathsf N}\le\frac12\E\norm\phi^2$. If $\abs{e_j}\le\frac12\mathsf w_j$ for all $j$, every logit error satisfies $\abs{(e\phi)_a}\le\frac12\dw\norm\phi_1$, so $\rho(e\phi)\le\dw\norm\phi_1$. The last claim holds since the Hessian of $\ell$ is at most $\frac12I_k$.
\end{proof}

\begin{lemma}[An example with equality]
\label{lem:pricesharp}
For every $P,k$ there is an instance of (i) with constant features for which the left side of \eqref{eq:price} equals the right side. For even $P$ equality also holds if the minimum runs over the weight codes only.
\end{lemma}

\begin{proof}
Take the constant features $\phi=(1,\dots,1)\in\R^P$, the levels $\{0,\dw\}$ for every entry, $\ell(z)=\frac\beta2\norm{z-\frac{P\dw}2\mathbf1}^2$ and the same starting value for all latent weights. All weights of a row receive the same gradient, so the rows of $\hV_t$ are constant, and every logit is $0$ or $P\dw$ at every step. The loss is therefore $\frac{\beta k}8P^2\dw^2=\frac{\beta k}8\dw^2\norm\phi_1^2$ at every step. The real readout with all entries $\frac\dw2$ has the loss $0$. If $P$ is even, the weight code with half of the entries of every row at $\dw$ has the loss $0$ as well.
\end{proof}

\begin{proof}[Proof of \cref{thm:price}]
\emph{Preparation.} Fix the start; a random start is treated by conditioning on it, because $F$ is bounded on $\mathsf B$. Let $\epsilon\in(0,1)$ and choose $T_1$ with $\eta_{T_1}\mathsf L_{\mathsf N}\le\epsilon$. The first $T_1$ steps change the latent weights by an amount with $\E\norm{w_{T_1}-w_0}^2\le T_1\sum_{t<T_1}\eta_t^2g^2$, so the constant $\mathsf V_{\max}$ of the run that is restarted at $T_1$ has a finite mean. The first $T_1$ steps contribute a bounded amount to the weighted sum of the losses, because $F$ is bounded on $\mathsf B$.

\emph{Upper bound.} Apply \cref{prop:price} without systematic error from step $T_1$ on, conditionally on the first $T_1$ steps, and take expectations. As $\Omega_T\to\infty$ and $\eta_t\to0$, $\mathsf A_T$ tends to zero. Part (a) bounds the upper limit of the average excess by $\mathsf R_\Lambda^2/(2-2\epsilon)$. Let $\epsilon\to0$ and insert \cref{lem:geometries}(i). The result is \eqref{eq:price}. For cross-entropy part (a) with $\beta=\frac12$ gives the factor $\frac k{16}$, and part (b) with \cref{lem:geometries}(ii) gives the factor $\frac14$, or $\frac18$ if $d_0=0$.

\emph{Sharpness} is \cref{lem:pricesharp}.
\end{proof}
\subsection{A typical start (\cref{thm:typical})}
\label{app:typical}

Each hidden weight of a wide network receives a tiny update, so only the few hidden weights that start next to a threshold can ever flip. The features hardly change, and the readout pays the price of \cref{thm:price}. The section proves the three statements in this order.

\subsubsection{Setting}

\paragraph{Constants.} The letters $C,c$ denote positive constants that depend only on $H,k,b,\beta,g$, the hidden grid, the law of the hidden starts, the number of jumps of $\sigma$ and $c_0$. If $m$ is bounded by a constant, both claims of \cref{thm:typical} are trivial for a large $C$, so $m$ may be assumed large. Let $L$ be the largest hidden level, $n_1=d$ and $n_\ell=m$ for $\ell\ge2$. In the box all logits are at most $b$ in absolute value, so the error signals satisfy $\norm{r_i}\le C$. Everything before \cref{lem:typreadout} holds for every choice of the weights $\pi^t$, that is, for every minibatch.

\paragraph{Condition for quantized activations.} If $\sigma$ has jumps, we assume that the start is not degenerate, $\norm{h_{\ell,i}^0}^2\ge c_0m$ for all $i$ and all $1\le\ell<H$. For activations with the two values $\pm1$, also at the threshold, $c_0=1$. No condition is needed if $\sigma$ has no jumps. Let $\mathsf v$ be the variance of the deployed hidden weights at the start.

\subsubsection{Few hidden weights flip}

There is a constant $C_0$ such that with probability at least $1-\delta/4$
\begin{equation}
\norm{\hW_\ell^0}_{\mathrm{op}}\le C_0\sqrt m\qquad\text{for all }\ell\ge2 .
\label{eq:typop}
\end{equation}
Indeed the entries of $\hW_\ell^0$ are independent, bounded by $L$ and centered by symmetry. The net argument in the proof of \cref{lem:gram} and Hoeffding's inequality, which gives $\P(\abs{u^\T\hW_\ell^0v}>t\sqrt m)\le2e^{-t^2m/(2L^2)}$ for unit vectors $u,v$, bound the probability of an exception in one layer by $2e^{-m}$. Since $\delta\ge e^{-cm}$ with $c<1$, for large $m$ the exceptions in all layers together have probability at most $\delta/4$.

\begin{lemma}[Updates of hidden weights are tiny]
\label{lem:typupdate}
If $\norm{\hW_\ell}_{\mathrm{op}}\le2C_0\sqrt m$ for all $\ell\ge2$ at some step, the step changes every hidden weight of layer $\ell$ by at most $\eta C/\sqrt{m\,n_\ell}$. So as long as the condition holds, no hidden weight of layer $\ell$ moves further than
\begin{equation}
\mathsf r_\ell=\frac{C_1S}{m^{3/2}\sqrt{n_\ell}}
\label{eq:rell}
\end{equation}
during the first $T$ steps.
\end{lemma}

\begin{proof}
The backward slopes are at most one in absolute value. The signal at the last hidden layer has entries of size at most $C/m$, because $\abs{\hV_{cj}}\le b/m$, so its norm is at most $C/\sqrt m$. Every further layer multiplies the norm by at most $2C_0$. All entries of all hidden signals are therefore at most $C/\sqrt m$. The features are at most one in absolute value, and the factor $1/\sqrt{n_\ell}$ in \eqref{eq:typnet} gives the first claim. The second follows from $\eta T=S/m$.
\end{proof}

Call a hidden weight of layer $\ell$ \emph{fragile} if it starts within $\mathsf r_\ell$ of a threshold, and let $f_\ell$ be the number of fragile weights of layer $\ell$.

\begin{lemma}[Only fragile weights flip]
\label{lem:fragile}
With probability at least $1-\delta/4$
\begin{equation}
f_\ell\le C\Big(S\sqrt{\frac{n_\ell}m}+\log\frac2\delta\Big)\qquad\text{for all }\ell .
\label{eq:fragile}
\end{equation}
On the events \eqref{eq:typop} and \eqref{eq:fragile} only fragile weights flip during the first $T$ steps. So part (i) of \cref{thm:typical} holds.
\end{lemma}

\begin{proof}
\emph{Counting.} The latent weights have a bounded density, so a weight of layer $\ell$ is fragile with probability at most $C\mathsf r_\ell$, and layer $\ell$ has on average at most $CS\sqrt{n_\ell/m}\le CS$ fragile weights. Chernoff's inequality gives \eqref{eq:fragile}.

\emph{Induction over the steps.} As long as only fragile weights have flipped, $\norm{\hW_\ell-\hW_\ell^0}_{\mathrm{op}}\le2L\sqrt{f_\ell}\le C_0\sqrt m$, because $S$ and $\log\frac1\delta$ are at most $cm$. So \cref{lem:typupdate} applies to the next step, and a weight that is not fragile keeps its code.
\end{proof}

\subsubsection{The features hardly change}

Let
\begin{equation}
\mathsf d_\ell=\max_{t\le T}\Big(\frac1m\sum_ip_i\norm{h_{\ell,i}^t-h_{\ell,i}^0}^2\Big)^{1/2}
\label{eq:dell}
\end{equation}
be the largest root mean square change of a feature in layer $\ell$. We show $\mathsf d_H\le C\omega$ with the number $\omega$ of \cref{thm:typical}.

\begin{lemma}[Activations without jumps]
\label{lem:nojumps}
Let $\sigma$ have no jumps. On the events \eqref{eq:typop} and \eqref{eq:fragile} $\norm{h_{H,i}^t-h_{H,i}^0}\le C(S/\sqrt m+\log\frac2\delta)$ for all $i$ and $t\le T$, so $\mathsf d_H\le C\omega$ with $\omega=S/m+\log(2/\delta)/\sqrt m$.
\end{lemma}

\begin{proof}
A row of $\hW_\ell$ with $f$ flips changes its preactivation by at most $2Lf/\sqrt{n_\ell}$. So the preactivations $u_{\ell,i}$ of layer $\ell$ satisfy
\begin{equation}
\norm{u_{\ell,i}^t-u_{\ell,i}^0}\le\frac{2Lf_\ell}{\sqrt{n_\ell}}+C_0\norm{h_{\ell-1,i}^t-h_{\ell-1,i}^0},\qquad h_{0,i}^t=h_{0,i}^0 .
\label{eq:preact}
\end{equation}
Since $\sigma$ has Lipschitz constant one, the same bound holds for $\norm{h_{\ell,i}^t-h_{\ell,i}^0}$. Iterate over the layers and insert \eqref{eq:fragile}.
\end{proof}

If $\sigma$ has jumps, a small change of a preactivation can change an output by up to two, so we count the units whose output crosses a jump. Let $f$ be the smallest integer above the bound $C(S+\log\frac2\delta)$ of \cref{lem:fragile} for the number of all fragile weights. A \emph{pattern} is a choice of at most $f$ hidden weights together with new levels for these weights. There are at most $e^{Cf\log m}$ patterns, and on the events \eqref{eq:typop} and \eqref{eq:fragile} the deployed hidden weights at every time arise from the start by one of the patterns. For a pattern and a layer $\ell$ let
\begin{equation}
\mathsf d_{\ell}'^{\,2}=\frac1m\sum_ip_i\norm{h_{\ell,i}-h_{\ell,i}^0}^2
\label{eq:dpattern}
\end{equation}
with the features $h_{\ell,i}$ after the change of the weights, and let $\mathsf n_\ell$ be the fraction of the units of layer $\ell$ for which a jump lies between the starting preactivation and the preactivation that the starting weights $\hW_\ell^0$ give for the changed features of layer $\ell-1$, averaged over the examples with the weights $p_i$.

\begin{lemma}[Units that cross a jump]
\label{lem:jumps}
Let $\sigma$ have jumps. The probability that a start satisfies $\norm{h_{\ell,i}^0}^2\ge c_0m$ for all $i$ and $1\le\ell<H$, but violates the following bound for at least one pattern and one layer $2\le\ell\le H$, is at most $\frac\delta4$:
\begin{equation}
\mathsf n_\ell\le C\Big(\mathsf d'_{\ell-1}\sqrt{\log\tfrac6{\mathsf d'_{\ell-1}}}+\frac1{\sqrt m}+\frac{f\log m+\log\frac2\delta}m\Big).
\label{eq:jumpstep}
\end{equation}
\end{lemma}

\begin{proof}
If $\mathsf v=0$, all deployed hidden weights start at zero, the preactivations of the units without a flipped weight never change, and the claim is trivial. Let $\mathsf v>0$.

\emph{One unit.} Fix a pattern and a layer $\ell\ge2$, and condition on the layers below $\ell$. Write $h_i^0$ and $h_i$ for the features of layer $\ell-1$ before and after the change, and put $\mathsf d_{(i)}^2=\frac1m\norm{h_i-h_i^0}^2$. These features do not depend on the starting weights $\hW_\ell^0$ of layer $\ell$. So the pairs of preactivations
\[
u_{ri}^0=\frac1{\sqrt m}\sum_j\hW_{\ell,rj}^0h_{ij}^0,\qquad u_{ri}=\frac1{\sqrt m}\sum_j\hW_{\ell,rj}^0h_{ij}
\]
of the units $r=1,\dots,m$ are independent and identically distributed. By Hoeffding's inequality $\P(\abs{u_{ri}-u_{ri}^0}>x)\le2e^{-x^2/(2L^2\mathsf d_{(i)}^2)}$. The variable $u_{ri}^0$ is a sum of independent centered terms of size at most $L/\sqrt m$ with total variance at least $\mathsf vc_0$, so by the Berry--Esseen theorem $u_{ri}^0$ lies within $x$ of a jump with probability at most $C(x+m^{-1/2})$. With $x=2L\mathsf d_{(i)}\sqrt{\log(6/\mathsf d_{(i)})}$ the Hoeffding bound becomes $2(\mathsf d_{(i)}/6)^2\le\mathsf d_{(i)}$, and the probability that a jump lies between $u_{ri}^0$ and $u_{ri}$ is at most $C\big(\mathsf d_{(i)}\sqrt{\log(6/\mathsf d_{(i)})}+m^{-1/2}\big)$.

\emph{Average over the examples.} As a function of $\mathsf d_{(i)}^2\in[0,4]$ the first term is increasing, and as the square root of a concave function the term is concave. By Jensen's inequality the average over the examples is at most $C\big(\mathsf d'_{\ell-1}\sqrt{\log(6/\mathsf d'_{\ell-1})}+m^{-1/2}\big)$.

\emph{All units and all patterns.} Bernstein's inequality for the $m$ independent units, with an exceptional probability of at most $\frac\delta{4H}e^{-Cf\log m}$, and the union bound over the patterns and the layers give \eqref{eq:jumpstep}.
\end{proof}

\begin{lemma}[Activations with jumps]
\label{lem:withjumps}
Let $\sigma$ have jumps. On the events \eqref{eq:typop}, \eqref{eq:fragile} and \eqref{eq:jumpstep} $\mathsf d_H\le C\omega$ with $\omega=\mathsf q^{2^{-H}}\log m$ and $\mathsf q=(S+\log\frac2\delta)/m$.
\end{lemma}

\begin{proof}
It suffices to bound $\mathsf d'_\ell$ for every pattern.

\emph{Recursion.} The units without a jump change by at most the change of their preactivation, and at most $f$ units have a flipped weight of their own. Hence $\mathsf d_\ell'^{\,2}\le C_0^2\,\mathsf d_{\ell-1}'^{\,2}+4\mathsf n_\ell+4f/m$ for $\ell\ge2$. In the first layer only the units with a flipped weight change, so $\mathsf d_1'^{\,2}\le4f/m\le C\mathsf q$.

\emph{Induction.} We show $\mathsf d'_\ell\le C\sqrt{\log m}\,(\mathsf q\log m)^{2^{-\ell}}$. If $\mathsf q\log m>1$, the bound is trivial because $\mathsf d'_\ell\le2$; so let $\mathsf q\log m\le1$. For $\ell=1$ the bound holds. If the bound holds for $\ell-1$, the first term of \eqref{eq:jumpstep} is at most $C\log m\,(\mathsf q\log m)^{2^{1-\ell}}$, because $\mathsf d'_{\ell-1}\ge\frac1m$ or the term is at most $\frac Cm\sqrt{\log m}$, and the other terms are smaller, because $\mathsf q\log m\ge\frac{\log m}{2m}$. Take the square root in the recursion.

\emph{Last layer.} For $\ell=H\ge2$ the bound is at most $C\omega$, and for $H=1$ the bound for $\mathsf d'_1$ is enough.
\end{proof}

\subsubsection{The readout}

\begin{lemma}[The readout follows the recursion with fixed features]
\label{lem:typreadout}
Let $F(V)=\sum_ip_i\ell_i(Vh_{H,i}^0)$, so that $\Loss_0^*=\min_{\mathsf B}F$. If $\mathsf d_H\le C\omega$, then $\abs{\Loss_t-F(\hV_t)}\le C\omega$ for $t\le T$, and the latent readout follows \eqref{eq:priceupdate} for the function $F$ with a systematic error $\varepsilon\le C\omega$ and with $\nu^2=Cm/M$, where $\nu=0$ for full batches.
\end{lemma}

\begin{proof}
For $V,V'\in\mathsf B$ the logits satisfy
\[
\norm{(V-V')(h_{H,i}^t-h_{H,i}^0)}\le\tfrac{2b\sqrt k}m\norm{h_{H,i}^t-h_{H,i}^0}_1\le\tfrac{2b\sqrt k}{\sqrt m}\norm{h_{H,i}^t-h_{H,i}^0} .
\]
In the box the gradients of the losses are bounded, so $\abs{\Loss_t-F(\hV_t)}\le C\mathsf d_H$. The difference $\mathsf e_t$ between the actual minibatch gradient and the minibatch gradient of $F$ satisfies, with $\tilde r_i=\nabla\ell_i(\hV_th_{H,i}^0)$,
\[
\inner{\mathsf e_t}{V-V'}=\sum_i\pi_i^t\Big[\inner{r_i^t}{(V-V')(h_{H,i}^t-h_{H,i}^0)}+\inner{r_i^t-\tilde r_i}{(V-V')h_{H,i}^0}\Big] .
\]
Both products are at most $C\norm{h_{H,i}^t-h_{H,i}^0}/\sqrt m$, the second one because $\norm{r_i^t-\tilde r_i}\le\beta\norm{\hV_t(h_{H,i}^t-h_{H,i}^0)}$. The features of step $t$ do not depend on the current draw, so the mean over the current minibatch is at most $C\sum_ip_i\norm{h_{H,i}^t-h_{H,i}^0}/\sqrt m\le C\mathsf d_H$. The bound for $\nu^2$ holds since $\norm{r_i}\le C$ and $\norm{h_{H,i}^0}^2\le m$.
\end{proof}

\begin{proof}[Proof of \cref{thm:typical}]
Part (i) is \cref{lem:fragile}. For part (ii) work on the events \eqref{eq:typop}, \eqref{eq:fragile} and, if $\sigma$ has jumps, \eqref{eq:jumpstep}. Together they fail with probability at most $\delta$. By \cref{lem:nojumps,lem:withjumps} $\mathsf d_H\le C\omega$, so \cref{lem:typreadout} applies. The quantities in \cref{prop:price}(a), with the first geometry of \cref{lem:geometries} and the spacing $\dw=2b/(mK)$, are
\[
\mathsf L_{\mathsf N}\le\beta m,\qquad\eta\mathsf L_{\mathsf N}\le\beta s<1,\qquad\mathsf R_\Lambda^2\le\frac{\beta k}4(m\dw)^2=\frac{\beta kb^2}{K^2},\qquad\mathsf V_{\max}\le\frac Cm,\qquad\Omega_T=\frac Sm .
\]
The bound for $\mathsf V_{\max}$ holds because all entries of the latent weights, of the shift and of the minimizer $u$ are of order $1/m$; its second term $\eta\,d_0^\T(z_0-u)$ is at most $Cs/m\le C/m$, because the error signals and the logits in the box are bounded and $s<1/\beta$. Hence $\mathsf V_{\max}/\Omega_T\le C/S$ and $\frac{\nu^2}2\eta\le Cs/M$. Inserting everything into \cref{prop:price}(a) and adding $\abs{\Loss_t-F(\hV_t)}\le C\omega$ proves (ii).
\end{proof}

\paragraph{When the comparison loss vanishes.} Let $\ell_i(z)=\frac12\norm{z-y_i}^2$, let $\mathsf H$ be the $m\times N$ matrix of the initial features, and suppose that $\mathsf H^\T\mathsf H\succeq\kappa_0mI_N$ and $b\ge\sqrt N\max_c\norm{Y_{c\cdot}}/\kappa_0$, where $Y_{c\cdot}$ is row $c$ of the matrix of the targets. The readout $V=Y(\mathsf H^\T\mathsf H)^{-1}\mathsf H^\T$ fits the data exactly. Each of its entries is the inner product of $(\mathsf H^\T\mathsf H)^{-1}Y_{c\cdot}^\T$ with a row of $\mathsf H$, whose norm is at most $\sqrt N$, so each entry is at most $\sqrt N\norm{Y_{c\cdot}}/(\kappa_0m)\le b/m$. Hence $V$ lies in the box, and $\Loss_0^*=0$. The price is then at most $\beta kb^2/(2(1-\beta s)K^2)$ with this $b$, so $K$ has to exceed a multiple of $\sqrt N\max_c\norm{Y_{c\cdot}}/\kappa_0$ for a small loss.
\subsection{Two certificates (\cref{thm:certificate,thm:netcert})}
\label{app:certificate}

\subsubsection{The certificate for the last layer}

We use the notation of \cref{app:price} without systematic error and with the shift $s=0$: $w_t$ and $q_t$ are the latent and the deployed readout, $z_t$ is the projection of $w_t$ onto $\mathsf B$, $u$ is a minimizer of $F$ over $\mathsf B$, and $\mathsf h_t,\mathsf D_t$ are defined in \eqref{eq:hD}. By \cref{lem:geometries} $\mathsf R_{\mathsf N}^2\le\mathsf R^2$ under (i) and under (ii). We first show that the certificate is valid, and then that the certificate becomes small.

\begin{lemma}[Validity]
\label{lem:certvalid}
For every $T$, $\frac1{\Omega_T}\sum_{t<T}\eta_tF(q_t)-F(u)\le\Gamma_T$ along every path, and the expectation of the left side is at most $\E\widehat\Gamma_T$. If all layers are trained and the last features are bounded, then for every fixed $V\in\mathsf B$, with the last features $\phi_i^t$ of step $t$,
\[
\frac1{\Omega_T}\sum_{t<T}\eta_t\,\E\Big[\Loss_t-\sum_ip_i\ell_i(V\phi_i^t)\Big]\le\E\widehat\Gamma_T .
\]
\end{lemma}

\begin{proof}
\emph{Exact gradients.} By convexity $F(q_t)-F(u)\le\inner{\nabla F(q_t)}{q_t-u}$. Average with the weights $\eta_t/\Omega_T$; the right side is at most the maximum over $V\in\mathsf B$, which is $\Gamma_T$.

\emph{Minibatches.} For every $V\in\mathsf B$ the identity $V_0-V_T=\sum_{t<T}\eta_t\mathsf G_t$ gives, along every path,
\begin{equation}
\widehat\Gamma_T\ \ge\ \frac1{\Omega_T}\sum_{t<T}\eta_t\inner{\mathsf G_t}{q_t}-\Big\langle\frac{V_0-V_T}{\Omega_T},V\Big\rangle=\frac1{\Omega_T}\sum_{t<T}\eta_t\inner{\mathsf G_t}{q_t-V}.
\label{eq:hatgamma}
\end{equation}
The code $q_t$ is determined before step $t$, so $\E[\inner{\mathsf G_t}{q_t-u}\mid\text{past}]=\inner{\nabla F(q_t)}{q_t-u}\ge F(q_t)-F(u)$. Take $V=u$ in \eqref{eq:hatgamma} and expectations term by term.

\emph{Moving features.} The features $\phi_i^t$ and the code $q_t$ do not depend on the current draw, so for every fixed $V\in\mathsf B$ the same computation gives $\E\inner{\mathsf G_t}{q_t-V}\ge\E[\Loss_t-\sum_ip_i\ell_i(V\phi_i^t)]$. Insert this into \eqref{eq:hatgamma}.
\end{proof}

To bound the certificate from above we split $q_t-V=(z_t-V)+(q_t-z_t)$. The first part belongs to the projected latent readout, the second part is the rounding error:
\begin{equation}
\Gamma_T\le\max_{V\in\mathsf B}I_T(V)+I\!I_T,\qquad I_T(V)=\frac1{\Omega_T}\sum_{t<T}\eta_t\inner{\nabla F(q_t)}{z_t-V},\qquad I\!I_T=\frac1{\Omega_T}\sum_{t<T}\eta_t\inner{\nabla F(q_t)}{q_t-z_t}.
\label{eq:certsplit}
\end{equation}

\begin{lemma}[The first part is a regret and vanishes]
\label{lem:certregret}
For full batches $\limsup_{T\to\infty}\max_{V\in\mathsf B}I_T(V)\le0$. For minibatches $\limsup_{T\to\infty}\E\max_{V\in\mathsf B}I_T(V)\le0$.
\end{lemma}

\begin{proof}
\emph{Full batches.} Let $v\in\mathsf B$. \Cref{lem:potential} gives $\mathsf V_v(w_{t+1})\le\mathsf V_v(w_t)-\frac12\norm{z_{t+1}-z_t}^2-\eta_t\inner{\nabla F(q_t)}{z_{t+1}-v}$. Adding $\eta_t\inner{\nabla F(q_t)}{z_t-z_{t+1}}\le\frac12\norm{z_{t+1}-z_t}^2+\frac12\eta_t^2\norm{\nabla F(q_t)}^2$ and summing,
\begin{equation}
\sum_{t<T}\eta_t\inner{\nabla F(q_t)}{z_t-v}\le\mathsf V_v(w_0)+\tfrac12\sum_{t<T}\eta_t^2\norm{\nabla F(q_t)}^2 .
\label{eq:certregret}
\end{equation}
The right side is at most $C+C\sum_{t<T}\eta_t^2$ uniformly over $v$ in the bounded box, and $\sum_{t<T}\eta_t^2/\Omega_T\to0$ because $\eta_t\to0$.

\emph{Minibatches.} Write
\begin{equation}
\mathsf G_t=\nabla F(q_t)+\xi_t,\qquad\E[\xi_t\mid\text{past}]=0,\qquad\E\norm{\xi_t}^2\le\nu^2,\qquad\text{so}\quad\E\Big\Vert\sum_{t<T}\eta_t\xi_t\Big\Vert\le\nu\Big(\sum_{t<T}\eta_t^2\Big)^{1/2}=o(\Omega_T).
\label{eq:certnoise}
\end{equation}
The same computation with $\mathsf G_t$ in place of $\nabla F(q_t)$ adds $-\sum_t\eta_t\inner{\xi_t}{z_t-v}$ to the right side of \eqref{eq:certregret}. The part with $z_t$ has mean zero, and the part with $v$ is at most $\max_{\mathsf B}\norm v\,\norm{\sum_t\eta_t\xi_t}$, whose mean is $o(\Omega_T)$. The number $\E\norm{\mathsf G_t}^2$ is bounded.
\end{proof}

\begin{lemma}[The rounding part, pointwise]
\label{lem:certround}
If $\eta_t\mathsf L_{\mathsf N}<2$, then
\begin{equation}
\inner{\nabla F(q_t)}{q_t-z_t}\le\Big[\mathsf D_t+\mathsf h_t^\T(z_t-u)-\tfrac{\eta_t}2\norm{\mathsf h_t}^2\Big]+\frac{\mathsf R_{\mathsf N}^2}{1-\eta_t\mathsf L_{\mathsf N}/2}.
\label{eq:certstep}
\end{equation}
\end{lemma}

\begin{proof}
Put $a_t=\mathsf N_*(\mathsf h_t)$. By \cref{lem:noshift} $d_0^\T(q_t-z_t)\le\mathsf D_t$ and $\mathsf N(q_t-z_t)\le\mathsf R_{\mathsf N}$, and \cref{lem:seminorm}(d) gives $\abs{\mathsf h_t^\T(q_t-z_t)}\le a_t\mathsf R_{\mathsf N}$. Since $\nabla F(q_t)=d_0+\mathsf h_t$, the left side of \eqref{eq:certstep} is at most $\mathsf D_t+a_t\mathsf R_{\mathsf N}$.

\Cref{lem:seminorm}(c) at $(q_t,u)$ and at $(u,q_t)$, added, gives $\mathsf h_t^\T(q_t-u)\ge a_t^2$, so $\mathsf h_t^\T(z_t-u)\ge a_t^2-a_t\mathsf R_{\mathsf N}$. By \cref{lem:seminorm}(d) $\norm{\mathsf h_t}^2\le\mathsf L_{\mathsf N}a_t^2$. So the bracket in \eqref{eq:certstep} is at least $\mathsf D_t+(1-\frac{\eta_t\mathsf L_{\mathsf N}}2)a_t^2-a_t\mathsf R_{\mathsf N}$. The difference of the two bounds is $2a_t\mathsf R_{\mathsf N}-(1-\frac{\eta_t\mathsf L_{\mathsf N}}2)a_t^2\le\mathsf R_{\mathsf N}^2/(1-\frac{\eta_t\mathsf L_{\mathsf N}}2)$.
\end{proof}

\begin{proof}[Proof of \cref{thm:certificate}]
\emph{Validity} is \cref{lem:certvalid}.

\emph{Full batches.} Choose $T_1$ with $\eta_{T_1}\mathsf L_{\mathsf N}<2$. The first $T_1$ steps contribute $O(1/\Omega_T)$ to $I\!I_T$, because the codes and their projections lie in the bounded box and $\nabla F$ is bounded there. \Cref{lem:pricesum} from step $T_1$ on, with $\nu=0$, bounds the weighted sum of the brackets in \eqref{eq:certstep} by $\mathsf V(w_{T_1})+\eta_{T_1}\mathsf D_{T_1}$. Hence $I\!I_T\le O(1/\Omega_T)+\frac1{\Omega_T}\sum_{T_1\le t<T}\eta_t\mathsf R_{\mathsf N}^2/(1-\eta_t\mathsf L_{\mathsf N}/2)$, whose upper limit is $\mathsf R_{\mathsf N}^2$ because $\eta_t\to0$. With \cref{lem:certregret} $\limsup_T\Gamma_T\le\mathsf R_{\mathsf N}^2\le\mathsf R^2$.

\emph{Minibatches.} With $\xi_t$ from \eqref{eq:certnoise} put $\bar\xi_T=\frac1{\Omega_T}\sum_{t<T}\eta_t\xi_t$. Then $\widehat\Gamma_T\le\Gamma'_T+\frac1{\Omega_T}\sum_{t<T}\eta_t\inner{\xi_t}{q_t}+\max_{\mathsf B}\norm V\,\norm{\bar\xi_T}$, where $\Gamma'_T$ is $\Gamma_T$ along the minibatch run. The middle term has mean zero, and $\E\norm{\bar\xi_T}\to0$. It remains to bound $\E\Gamma'_T$ through \eqref{eq:certsplit}. \Cref{lem:certregret} covers the first part. In the second part \cref{lem:pricesum} adds $\frac{\nu^2}2\sum_t\eta_t^2=o(\Omega_T)$, and \eqref{eq:certstep} holds along every path. Together $\limsup_T\E\widehat\Gamma_T\le\mathsf R_{\mathsf N}^2\le\mathsf R^2$.

\emph{Sharpness.} In the example of \cref{lem:pricesharp} with $k=P=1$, $F(v)=\frac\beta2(v-\frac\dw2)^2$ on the levels $\{0,\dw\}$, the latent weight moves towards the threshold $\frac\dw2$ from both sides, and dividing the sum of the updates by $\Omega_T$ shows that the weighted fraction of the time at the level $\dw$ tends to $\frac12$. The weighted average of $\inner{\nabla F(q_t)}{q_t-V}$ then tends to $\frac12\cdot\frac{\beta\dw}2V+\frac12\cdot\frac{\beta\dw}2(\dw-V)=\frac\beta4\dw^2$ for every $V\in[0,\dw]$, so $\Gamma_T\to\frac\beta4\dw^2=\mathsf R^2$. Independent copies of the example give every $k$.
\end{proof}

\subsubsection{The certificate for the whole network}

For $k$ outputs, \cref{thm:netcert}(i) and (ii) hold with $\sum_c\abs{\sum_ip_ir_{i,c}h(x_i)}$ under the maximum, $\sum_ip_i\inner{r_i}{z_i}$ as the first term and $k\beta$ in place of $\beta$; the proof is the same.

\begin{proof}[Proof of \cref{thm:netcert}]
\emph{(i)} Consider any network of width $m$ with units $h_1,\dots,h_m\in\mathcal H$ in the last hidden layer, readout weights $\abs{v_j}\le a$ and logits $z_i'=\sum_jv_jh_j(x_i)$. Convexity of the losses gives
\[
\Loss-\Loss'\le\sum_ip_ir_i(z_i-z_i')=\sum_ip_ir_iz_i-\sum_jv_j\sum_ip_ir_ih_j(x_i)\le\sum_ip_ir_iz_i+am\max_{h\in\mathcal H}\Big|\sum_ip_ir_ih(x_i)\Big|=\Gamma_{\mathrm{net}} .
\]
The second inequality uses $\abs{v_j}\le a$. Since $\abs h\le1$, the maximum is at most $\sum_ip_i\abs{r_i}$, which gives the bound from the outputs alone.

\emph{(ii)} The current units belong to $\mathcal H$ and $\abs{\hv_j}\le a$, so $\Gamma_{\mathrm{net}}\ge0$, and we may assume $\Gamma_{\mathrm{net}}>0$. Let $h_*$ attain the maximum, let $\varsigma$ be the sign of $-\sum_ip_ir_ih_*(x_i)$ and put $z_i'=\varsigma\,am\,h_*(x_i)$, so that $\sum_ip_ir_i(z_i'-z_i)=-\Gamma_{\mathrm{net}}$. For $0\le s\le1$ the logits $(1-s)z_i+sz_i'$ belong to the current units with readout weights $(1-s)\hv_j$ together with $m$ copies of $h_*$ with weights $s\varsigma a$, all in $[-a,a]$. Since $\abs{z_i'-z_i}\le2am$ and $\ell_i''\le\beta$, the loss of this network is at most $\Loss-s\Gamma_{\mathrm{net}}+2\beta a^2m^2s^2$. Take $s=\min\{1,\Gamma_{\mathrm{net}}/(4\beta a^2m^2)\}$. If $s<1$, the loss falls by $\Gamma_{\mathrm{net}}^2/(8\beta a^2m^2)$; if $s=1$, then $2\beta a^2m^2\le\Gamma_{\mathrm{net}}/2$, and the loss falls by at least $\Gamma_{\mathrm{net}}/2$.

\emph{(iii)} In the runs of \cref{thm:twins} the weight code has the form \eqref{eq:twincode} at every step, by the claim in the proof of \cref{thm:twins} and \cref{lem:twinreverse}, with $\mathsf s=1$ in the runs from $\mathcal S_+$ and $\mathsf s=-1$ in the runs from $\mathcal S_-$. By \cref{lem:twinpass}(a) $h_{H,i}=y_i\varrho_H$ and $y_iz_i=\mathsf sam$. So $r_i=y_i\phit'(\mathsf sam)$ and $\sum_ip_ir_iz_i=\mathsf sam\,\phit'(\mathsf sam)=am\abs{\phit'(\mathsf sam)}$ by \cref{lem:twinpass}(c). The maximum in $\Gamma_{\mathrm{net}}$ is at most $\sum_ip_i\abs{r_i}=\abs{\phit'(\mathsf sam)}$, and every current unit attains the value. Hence $\Gamma_{\mathrm{net}}=2am\abs{\phit'(\mathsf sam)}$. Finally $-\phit'(-am)=(1-\theta)-1/(1+e^{am})>1-2\theta$, because $am>s_\theta$ by \eqref{eq:window}.
\end{proof}
\section{Experimental details}
\label{app:experiments}
The simulations follow \cref{sec:setting,sec:weights}. The activation is $\tanh$ unless another one is named.

\paragraph{Random inputs (\cref{fig:main}).} The inputs are $N=8$ independent uniform unit vectors in $\R^8$, and the targets are uniform on $[-1,1]$, rounded to the grid. The network has two hidden layers, each step uses one example drawn uniformly, and $\alpha=\frac14$. The fit is tested every 16 steps. Widths 16 and 64 use 20 repetitions of data and initialization for each spacing, width 256 uses 10, and width 4 uses 20 at the spacing $\frac1{16}$. The spacings are $\frac12,\frac14,\dots,\frac1{256}$, and all 420 runs reach an exact fit. Between the spacings $\frac18$ and $\frac1{256}$ each halving of the grid adds 983, 2{,}064 and 4{,}621 steps to the median fitting time at the widths 16, 64 and 256 (least-squares slopes). In the limit of infinite width the hidden weights do not move, and each halving would cost $8\log2/(\alpha\lambda_{\min})$ steps with the smallest eigenvalue $\lambda_{\min}$ of the limiting Gram matrix, in the median $15{,}300$ steps over 200 draws of the inputs. The times at finite width are shorter, because the training of the hidden layers adds a term of order $1/m$ to the rate.

\paragraph{Fitting time at larger widths.} Data, network and $\alpha$ are as in the previous paragraph, but every step uses the full batch and the fit is tested every 32 steps. The spacings are $\frac12,\frac18,\frac1{32}$ and $\frac1{128}$. The widths 16, 64, 256 and 1{,}024 use ten random data sets for each spacing and the width 4{,}096 uses five. Of the 180 runs 179 reach an exact fit. The other run, at width 4{,}096 and spacing $\frac1{128}$, was stopped after 120{,}000 steps; its data set has the smallest $\lambda_{\min}$, and each halving of the grid would cost 38{,}000 steps at infinite width. For every data set we fit a line to the fitting time against $\log_2\frac1\Delta$ between the spacings $\frac18$ and $\frac1{128}$, and divide its slope by the value $8\log2/(\alpha\lambda_{\min})$ of the same data set. The medians of this ratio are $0.07$, $0.14$, $0.29$, $0.47$ and $0.69$ at the five widths (at width 4{,}096 over the four data sets with an exact fit). The time per halving thus grows with the width and stays below its finite limit.

\paragraph{Depth (\cref{fig:depth}).} The data are the two inputs $\pm1$ with labels $\pm1$, with full batches and $\alpha=\frac14$. \emph{(a)} At infinite width the features stay at their initial values. The curves show the steps of the readout recursion with the limiting Gram matrix of \cref{app:depthgram} for $\Delta=\frac14$; for the dashed curves the hidden layers are not rounded. \emph{(b)} $\Delta=1$, all layers are trained, and every run has at most $10^6$ steps. The number of random starts per marker is $4\cdot10^5$, $2\cdot10^5$, $10^5$, $4\cdot10^4$ and $2\cdot10^4$ for the widths 2, 3, 4, 6 and 8. Runs that would need more steps count as failures.

\paragraph{Targets off the grid (\cref{thm:offgrid}).} We use 16 random tasks with inputs as in \cref{fig:main}, two hidden layers of width 64, $\Delta=\frac18$, $\alpha=\frac14$ and one random example per step. The targets are random grid points plus independent uniform perturbations on $[-0.45\Delta,\,0.45\Delta]$. In 200{,}000 steps the runs reach the best rounded prediction between 6{,}616 and 27{,}904 times, and every run leaves it again thousands of times. The time average of the signed error stays below $0.0021\,\Delta$ in absolute value.

\paragraph{A loss of order $\Delta^2$ (\cref{cor:approx}).} We use $N=4$ orthogonal inputs in $\R^4$ of length $2$, targets drawn uniformly from $[-1,1]$, two hidden $\tanh$ layers, full batches, $\alpha=\frac14$, the widths 8, 32 and 128, the spacings $\frac12,\frac18,\frac1{32},\frac1{128}$, and ten random starts for each pair. Training takes 8{,}000 steps, or 6{,}000 at width 128. In the second half of training the largest loss lies between $0.29\,\Delta^2$ and $0.39\,\Delta^2$ for each of the twelve pairs, and the median of the average loss lies between $0.06\,\Delta^2$ and $0.09\,\Delta^2$.

\paragraph{A fixed width and fine grids (\cref{thm:polylog}).} One hidden $\tanh$ layer, $N=4$ random inputs in $\R^4$ of length $1.8$ with weight variance $\frac14$, targets uniform on $[-1,1]$ and rounded to the grid, full batches and $\alpha=\frac14$. For each of the widths 16, 32, 64 and 128 and each of the spacings $2^{-2},2^{-5},2^{-8},2^{-11},2^{-14}$ all 20 random starts reach an exact fit. The median number of steps lies between 184 and 250 at the spacing $2^{-2}$ and between 2{,}308 and 4{,}110 at $2^{-14}$. The product $m\Delta$ is between $0.001$ and $0.008$ at the finest spacing, far below the condition of \cref{thm:rate}.

\paragraph{One weight and two runs with the same flips (\cref{fig:story}).} \emph{(a,\,b)} The weight has the levels $0$ and $1$, the loss is $\frac12(q-y)^2$ for the deployed value $q$ and the target $y$, and the latent value starts at $0.06$ and moves by $-0.2\,(q-y)$ in every step. \emph{(c)} The network \eqref{eq:onebit} has $d=6$, $m=8$, $H=3$, $c=0.9/8$, $\theta=0.1$ and the scale $a=0.295$, inside the interval $(0.2747,\,0.3139]$ on which \eqref{eq:window} and \eqref{eq:window2} hold. There are $N=64$ inputs $x_i=y_iu_i$ with the coordinates of $u_i$ uniform in $[\frac1{30},\frac{19}{120}]$, full batches and the step $\eta=0.05$. Both runs use the same absolute values of the latent weights, drawn between 10 and 90 percent of the upper ends of the box $\mathcal S_+$. The two losses are $0.3262$ and $2.2142$ at all 1{,}000 steps.

\paragraph{Flips and loss on digit images (\cref{fig:flips}a).} The $8\times8$ digit images with ten classes are split with equal class shares into 1{,}437 images for training and 360 for testing. The networks have two hidden layers of width 16, and all weights and biases are quantized. W4A4 has weight codes $-7,\dots,7$ and 4-bit activations, W4A8 the same weights and 8-bit activations, and TA4 weight codes $-1,0,1$ and 4-bit activations. One positive scale per output unit and one per activation layer are trained with the step size rule of \citet{esser2020learned}. The batch size is 64, and training runs for 48 epochs or 1{,}104 steps. Cosine decay multiplies the base step by $0.55+0.45\cos(\pi t/1103)$, and the constant step size is the base step times $0.55$, so both have the same sum of steps. The base step is $0.12$ for SGD and $0.003$ for AdamW with decoupled weight decay $0.01$. A late flip is a change of a weight code in the last eight epochs. Over ten seeds for each of the three formats, cosine decay gives fewer late flips in 29 of 30 pairs with SGD and in 29 of 30 with AdamW, and a lower training loss in 27 and in 14 of 30.

\paragraph{Flips and loss on CIFAR-10 (\cref{tab:cifar}).} We train a ResNet-20 \citep{he2016deep} on the 50{,}000 training images of CIFAR-10 \citep{krizhevsky2009learning}, without data augmentation and without weight decay. The weights of all convolutions and of the last layer have four equally spaced levels in $[-r,r]$ with $r=1.5\,(2/(9c))^{1/2}$ for a convolution with $c$ output channels and $r=1$ for the last layer, and the activations are clipped to $[0,1]$ and rounded to four levels. Batch normalization is trained without quantization, and the latent weights of the convolutions are clipped at $\pm1.5\,r$. Training runs for 30 epochs with batches of 128 images. The base step is $0.05$ for SGD with momentum $0.9$ and $0.002$ for Adam; the step sizes were not tuned. Cosine decay multiplies the base step by $0.505+0.495\cos(\pi(t+\frac12)/T)$ at step $t=0,\dots,T-1$ and the constant step size by $0.505$, so both have the same sum of steps. Every setting has three seeds, and runs with the same seed form a pair. Cosine decay divides the late flips by a factor between $7.6$ and $8.4$ and lowers the loss by $24$ to $47$ percent in all six pairs. At the same schedule Adam has between $19$ and $33$ percent more late flips than SGD in all six pairs. Its loss is lower by $15$ to $29$ percent in five pairs and higher by $9$ percent in the sixth.

\begin{table}[t]
\centering
\small
\caption{\textbf{A ResNet-20 with two-bit weights and activations on CIFAR-10: Adam makes more flips than SGD and mostly ends with a lower loss.} Smallest and largest value over three seeds. Late flips are the changes of a deployed weight per $10^4$ weights and step, averaged over the last five epochs. The loss is the cross-entropy of the final deployed network over all training images. The gap is the difference between this loss and the loss of the best real last layer in the same range on the final features.}
\label{tab:cifar}
\vspace{4pt}
\begin{tabular}{@{}lcccc@{}}
\toprule
 & SGD, cosine & SGD, constant & Adam, cosine & Adam, constant \\
\midrule
Late flips & $2.2$--$2.4$ & $18.5$--$19.0$ & $2.9$--$3.0$ & $22.3$--$22.6$ \\
Training loss & $0.49$--$0.55$ & $0.68$--$0.73$ & $0.39$--$0.42$ & $0.59$--$0.74$ \\
Gap of the last layer & $0.017$--$0.023$ & $0.088$--$0.176$ & $0.016$--$0.023$ & $0.062$--$0.195$ \\
\bottomrule
\end{tabular}
\end{table}

\paragraph{The cost of flipping one layer (\cref{fig:flips}b).} We classify odd against even digits with the cross-entropy loss. The 64 features and the constant entry come from one fixed random hidden layer with $\tanh$ units, whose preactivations are rounded with $\Delta=\frac14$. The readout weights lie on the grid of spacing $\dw$ in $[-1,1]$. Training uses full batches, starts at the best real weights in the box and takes 12{,}000 steps of size $\frac1{2\lambda_{\max}}(1+t/400)^{-1/2}$, where $\lambda_{\max}$ is the largest eigenvalue of $\frac14\E\phi\phi^\T$, an upper bound for the second derivative of the loss; the weighted average of the loss runs over the last 8{,}000. The best real loss is $0.184$ on average over six random hidden layers, and the mean excess is $0.219$, $0.071$, $0.023$, $0.0079$, $0.0021$ and $0.0006$ for $\dw=1,\frac12,\dots,\frac1{32}$. The bound of \cref{thm:price} exceeds the measured values by factors between 90 and 265, because the bound allows the rounding errors of all weights to align. Independent and uniform rounding errors would cost $\dw^2\tr(\nabla^2F)/24=0.107\,\dw^2$, and the measured excess is between $2.0$ and $5.9$ times this value.

\paragraph{Rest of the last layer (\cref{thm:rest}).} Images, labels and hidden layers are those of the previous experiment. The last layer has two or four equally spaced levels in $[-r,r]$ with $r=2^{-12},2^{-10},\dots,1$. The latent weights start uniformly at random in this range, and training uses the constant step size $\frac1{2\lambda_{\max}}$ for 40{,}000 steps with full batches, or for 60{,}000 steps with minibatches of 64 draws. We say that a run is at rest if no weight flips in its second half. With six random hidden layers there are 84 runs of each kind. In 30 of them every weight of the best real last layer sits at $\pm r$. With full batches these 30 runs come to rest with exactly the best real loss, and the other 54 do not come to rest. With minibatches 27 of the 30 runs come to rest, again with exactly the best real loss, and the other three end within $5\cdot10^{-7}$ of this loss; of the 54 runs one shows no flip in its second half, with a loss within $5\cdot10^{-8}$ of the best.

\paragraph{The noise threshold (\cref{thm:threshold}).} The network has $d=k=4$, uniform pair probabilities and the scale $a=\log3$, so that $\theta_c=\frac14$. The step is $\eta=2/\log3$, each step uses a single draw, and the latent weights start as independent standard Gaussian variables. At step 8{,}192 the numbers of runs at a suboptimal code among 4{,}096 runs are 0, 1{,}165 and 3{,}983 for $\theta=\frac18,\frac14,\frac38$.

\paragraph{A typical start (\cref{thm:typical}).} The targets are $\frac12\sin(2x_{i,1})+0.15\sign(x_{i,2})$ at $N=24$ inputs drawn uniformly from $[-1,1]^8$, with the squared loss. The hidden weights have one bit and Gaussian latent starts, the readout has 33 levels with $b=2$, so that the price term is $0.004$, and $s=\frac12$. Training takes $T=8\sqrt m$ steps, that is $S=4\sqrt m$, from three random starts. We use $\tanh$, the sign function, and a rounding of $\min\{1,\max\{-1,x\}\}$ to four levels, two and three hidden layers, the widths 64, 256 and 1{,}024, full batches, and minibatches of $M=4$ draws at the two smaller widths. No hidden weight flips in any of these runs, of up to 2{,}105{,}344 hidden weights. With one-bit activations and full batches the average loss lies in the ranges $0.021$--$0.033$, $0.012$--$0.014$ and $0.006$--$0.008$ at the three widths with two hidden layers, and $0.028$--$0.032$, $0.017$--$0.020$ and $0.008$--$0.010$ with three; the best real last layer reaches a loss below $0.0005$ at width 1{,}024. In longer runs of 2{,}000 steps with nine levels and $b=4$, at most five hidden weights ever flip at width 64 and at most one at width 256. We repeat the runs with the sign function and full batches for five new random starts and the widths 64, 256, 1{,}024, 4{,}096 and 8{,}192. The largest number of hidden weights that ever flip in a run is $0,0,1,4$ and $8$ at the five widths with two hidden layers, and $1,1,0,5$ and $15$ with three, of up to 134{,}283{,}264 hidden weights. The largest average loss of a run is $0.041$, $0.017$, $0.010$, $0.0056$ and $0.0042$ with two hidden layers and $0.046$, $0.023$, $0.013$, $0.0071$ and $0.0064$ with three. The mean excess over the best real last layer on the initial features falls like $m^{-0.47}$ and $m^{-0.45}$ (least-squares fits), close to the order $m^{-1/2}$ of the term $1/S$ in \cref{thm:typical}.

\end{document}